\pdfoutput=1
\documentclass[11pt]{article}
\usepackage[margin=1in]{geometry}
\usepackage{amsmath,amssymb,amsthm}
\usepackage{booktabs}
\usepackage{longtable}
\usepackage{capt-of}
\usepackage{needspace}
\usepackage{array}
\usepackage{rotating}
\usepackage{xcolor}
\usepackage{tikz}
\usetikzlibrary{arrows.meta}
\usepackage[numbers,sort&compress]{natbib}
\usepackage[hidelinks,hypertexnames=false]{hyperref}

\newtheorem{proposition}{Proposition}
\newcolumntype{L}[1]{>{\raggedright\arraybackslash}p{#1}}
\newcounter{gentable}
\newcommand{\gentable}[3]{\par\medskip\Needspace{18\baselineskip}\noindent\begin{minipage}{\linewidth}\captionof{table}{#3}\label{#2}\end{minipage}%
  \setcounter{gentable}{\value{table}}\nopagebreak{\emergencystretch=3em#1\par}\setcounter{table}{\value{gentable}}\par\medskip}
\providecommand{\rlnum}[1]{\ifcsname rl@#1\endcsname\csname rl@#1\endcsname\else\errmessage{rlnum: no value named #1}\fi}
\newcommand{\rlClosestWork}{$-0.0072$ $[-0.0398, +0.0295]$}
\newcommand{\rlPOneDelta}{$-0.0072$}
\newcommand{\rlPOneLow}{$-0.0398$}
\newcommand{\rlPOneHigh}{$+0.0295$}
\newcommand{\rlPOneLevel}{95\%}
\newcommand{\rlPOneP}{$0.5905$}
\newcommand{\rlPOneSeedShare}{0.62}
\newcommand{\rlPOneReading}{Descriptive only: the GSPO $-$ matched SFT contrast is seed-dominated (seed share 0.62), and three seeds cannot support a decision; bootstrap [$-$0.0398, +0.0295], per-seed t-interval [$-$0.0509, +0.0364]. (the bootstrap does not reject)}
\expandafter\newcommand\csname rl@A-03.1.delta\endcsname{$-0.0072$}
\expandafter\newcommand\csname rl@A-03.1.low\endcsname{$-0.0314$}
\expandafter\newcommand\csname rl@A-03.1.high\endcsname{$+0.0164$}
\expandafter\newcommand\csname rl@A-03.1.level\endcsname{95\%}
\expandafter\newcommand\csname rl@A-03.1.p\endcsname{$0.4798$}
\expandafter\newcommand\csname rl@A-03.1.seedshare\endcsname{0.79}
\expandafter\newcommand\csname rl@A-13.1.delta\endcsname{$-0.0136$}
\expandafter\newcommand\csname rl@A-13.1.low\endcsname{$-0.0421$}
\expandafter\newcommand\csname rl@A-13.1.high\endcsname{$+0.0110$}
\expandafter\newcommand\csname rl@A-13.1.level\endcsname{97.5\%}
\expandafter\newcommand\csname rl@A-13.1.p\endcsname{$0.7546$}
\expandafter\newcommand\csname rl@A-13.1.seedshare\endcsname{0.79}
\expandafter\newcommand\csname rl@A-13.2.delta\endcsname{$-0.0159$}
\expandafter\newcommand\csname rl@A-13.2.low\endcsname{$-0.0481$}
\expandafter\newcommand\csname rl@A-13.2.high\endcsname{$+0.0082$}
\expandafter\newcommand\csname rl@A-13.2.level\endcsname{97.5\%}
\expandafter\newcommand\csname rl@A-13.2.p\endcsname{$0.3930$}
\expandafter\newcommand\csname rl@A-13.2.seedshare\endcsname{0.74}
\expandafter\newcommand\csname rl@D-01.1.delta\endcsname{$-0.0128$}
\expandafter\newcommand\csname rl@D-01.1.low\endcsname{$-0.0443$}
\expandafter\newcommand\csname rl@D-01.1.high\endcsname{$+0.0189$}
\expandafter\newcommand\csname rl@D-01.1.level\endcsname{95\%}
\expandafter\newcommand\csname rl@A-10.1.delta\endcsname{$+0.0100$}
\expandafter\newcommand\csname rl@A-10.1.low\endcsname{$-0.0186$}
\expandafter\newcommand\csname rl@A-10.1.high\endcsname{$+0.0406$}
\expandafter\newcommand\csname rl@A-10.1.level\endcsname{95\%}
\expandafter\newcommand\csname rl@A-10.1.p\endcsname{$0.4899$}
\expandafter\newcommand\csname rl@A-17.1.delta\endcsname{$+0.0023$}
\expandafter\newcommand\csname rl@A-17.1.low\endcsname{$-0.0290$}
\expandafter\newcommand\csname rl@A-17.1.high\endcsname{$+0.0312$}
\expandafter\newcommand\csname rl@A-17.1.level\endcsname{95\%}
\expandafter\newcommand\csname rl@A-17.1.p\endcsname{$0.8071$}
\expandafter\newcommand\csname rl@D-11.1.delta\endcsname{$-0.0016$}
\expandafter\newcommand\csname rl@D-11.1.low\endcsname{$-0.0377$}
\expandafter\newcommand\csname rl@D-11.1.high\endcsname{$+0.0365$}
\expandafter\newcommand\csname rl@D-11.1.level\endcsname{95\%}
\expandafter\newcommand\csname rl@D-11.2.delta\endcsname{$+0.0024$}
\expandafter\newcommand\csname rl@D-11.2.low\endcsname{$-0.0290$}
\expandafter\newcommand\csname rl@D-11.2.high\endcsname{$+0.0352$}
\expandafter\newcommand\csname rl@D-11.2.level\endcsname{95\%}
\expandafter\newcommand\csname rl@D-11.3.delta\endcsname{$-0.0226$}
\expandafter\newcommand\csname rl@D-11.3.low\endcsname{$-0.0707$}
\expandafter\newcommand\csname rl@D-11.3.high\endcsname{$+0.0225$}
\expandafter\newcommand\csname rl@D-11.3.level\endcsname{95\%}
\expandafter\newcommand\csname rl@D-11.4.delta\endcsname{$+0.0097$}
\expandafter\newcommand\csname rl@D-11.4.low\endcsname{$-0.0186$}
\expandafter\newcommand\csname rl@D-11.4.high\endcsname{$+0.0407$}
\expandafter\newcommand\csname rl@D-11.4.level\endcsname{95\%}
\expandafter\newcommand\csname rl@D-11.5.delta\endcsname{$-0.0111$}
\expandafter\newcommand\csname rl@D-11.5.low\endcsname{$-0.0423$}
\expandafter\newcommand\csname rl@D-11.5.high\endcsname{$+0.0166$}
\expandafter\newcommand\csname rl@D-11.5.level\endcsname{95\%}
\expandafter\newcommand\csname rl@D-12.1.delta\endcsname{$+0.0011$}
\expandafter\newcommand\csname rl@D-12.1.low\endcsname{$-0.0299$}
\expandafter\newcommand\csname rl@D-12.1.high\endcsname{$+0.0289$}
\expandafter\newcommand\csname rl@D-12.1.level\endcsname{95\%}
\expandafter\newcommand\csname rl@D-12.2.delta\endcsname{$-0.0041$}
\expandafter\newcommand\csname rl@D-12.2.low\endcsname{$-0.0382$}
\expandafter\newcommand\csname rl@D-12.2.high\endcsname{$+0.0319$}
\expandafter\newcommand\csname rl@D-12.2.level\endcsname{95\%}
\expandafter\newcommand\csname rl@A-08.1.delta\endcsname{$0.1327$}
\expandafter\newcommand\csname rl@A-15.1.delta\endcsname{$-0.0703$}
\expandafter\newcommand\csname rl@A-15.1.low\endcsname{$-0.1321$}
\expandafter\newcommand\csname rl@A-15.1.high\endcsname{$-0.0122$}
\expandafter\newcommand\csname rl@A-15.1.level\endcsname{97.5\%}
\expandafter\newcommand\csname rl@A-15.1.p\endcsname{$0.01632$}
\expandafter\newcommand\csname rl@A-15.2.delta\endcsname{$-0.4187$}
\expandafter\newcommand\csname rl@A-15.2.low\endcsname{$-0.5050$}
\expandafter\newcommand\csname rl@A-15.2.high\endcsname{$-0.3254$}
\expandafter\newcommand\csname rl@A-15.2.level\endcsname{97.5\%}
\expandafter\newcommand\csname rl@A-15.2.p\endcsname{$<0.0001$}
\expandafter\newcommand\csname rl@A-22.1.delta\endcsname{$-0.3931$}
\expandafter\newcommand\csname rl@A-22.1.low\endcsname{$-0.4870$}
\expandafter\newcommand\csname rl@A-22.1.high\endcsname{$-0.2989$}
\expandafter\newcommand\csname rl@A-22.1.level\endcsname{97.5\%}
\expandafter\newcommand\csname rl@A-22.1.p\endcsname{$<0.0001$}
\expandafter\newcommand\csname rl@A-22.2.delta\endcsname{$-0.4132$}
\expandafter\newcommand\csname rl@A-22.2.low\endcsname{$-0.4984$}
\expandafter\newcommand\csname rl@A-22.2.high\endcsname{$-0.3225$}
\expandafter\newcommand\csname rl@A-22.2.level\endcsname{97.5\%}
\expandafter\newcommand\csname rl@A-22.2.p\endcsname{$<0.0001$}
\expandafter\newcommand\csname rl@D-05.2.delta\endcsname{$+0.3420$}
\expandafter\newcommand\csname rl@A-11.1.delta\endcsname{$-0.0951$}
\expandafter\newcommand\csname rl@A-11.1.low\endcsname{$-0.1743$}
\expandafter\newcommand\csname rl@A-11.1.high\endcsname{$-0.0172$}
\expandafter\newcommand\csname rl@A-11.1.level\endcsname{95\%}
\expandafter\newcommand\csname rl@A-11.1.p\endcsname{$0.02116$}
\expandafter\newcommand\csname rl@A-14.2.delta\endcsname{$-0.0078$}
\expandafter\newcommand\csname rl@A-14.2.low\endcsname{$-0.0592$}
\expandafter\newcommand\csname rl@A-14.2.high\endcsname{$+0.0405$}
\expandafter\newcommand\csname rl@A-14.2.level\endcsname{99\%}
\expandafter\newcommand\csname rl@A-14.2.p\endcsname{$1.000$}
\expandafter\newcommand\csname rl@A-14.2.seedshare\endcsname{0.52}
\expandafter\newcommand\csname rl@A-14.3.delta\endcsname{$-0.1275$}
\expandafter\newcommand\csname rl@A-14.3.low\endcsname{$-0.2839$}
\expandafter\newcommand\csname rl@A-14.3.high\endcsname{$-0.0116$}
\expandafter\newcommand\csname rl@A-14.3.level\endcsname{99\%}
\expandafter\newcommand\csname rl@A-14.3.p\endcsname{$0.02020$}
\expandafter\newcommand\csname rl@A-14.3.seedshare\endcsname{0.90}
\expandafter\newcommand\csname rl@A-14.4.delta\endcsname{$-0.0120$}
\expandafter\newcommand\csname rl@A-14.4.low\endcsname{$-0.0508$}
\expandafter\newcommand\csname rl@A-14.4.high\endcsname{$+0.0294$}
\expandafter\newcommand\csname rl@A-14.4.level\endcsname{99\%}
\expandafter\newcommand\csname rl@A-14.4.p\endcsname{$1.000$}
\expandafter\newcommand\csname rl@A-14.4.seedshare\endcsname{0.54}
\expandafter\newcommand\csname rl@A-14.5.delta\endcsname{$-0.0254$}
\expandafter\newcommand\csname rl@A-14.5.low\endcsname{$-0.0777$}
\expandafter\newcommand\csname rl@A-14.5.high\endcsname{$+0.0180$}
\expandafter\newcommand\csname rl@A-14.5.level\endcsname{99\%}
\expandafter\newcommand\csname rl@A-14.5.p\endcsname{$0.5562$}
\expandafter\newcommand\csname rl@A-14.6.delta\endcsname{$1.0254$}
\expandafter\newcommand\csname rl@A-14.6.low\endcsname{$0.8996$}
\expandafter\newcommand\csname rl@A-14.6.high\endcsname{$1.1594$}
\expandafter\newcommand\csname rl@A-14.9.delta\endcsname{$1.0416$}
\expandafter\newcommand\csname rl@A-14.10.delta\endcsname{$1.0757$}
\expandafter\newcommand\csname rl@A-12.1.delta\endcsname{$-0.0031$}
\expandafter\newcommand\csname rl@A-12.1.low\endcsname{$-0.0266$}
\expandafter\newcommand\csname rl@A-12.1.high\endcsname{$+0.0204$}
\expandafter\newcommand\csname rl@A-12.1.level\endcsname{95\%}
\expandafter\newcommand\csname rl@A-12.1.p\endcsname{$0.7108$}
\expandafter\newcommand\csname rl@A-12.1.seedshare\endcsname{0.48}
\expandafter\newcommand\csname rl@A-12.3.seedshare\endcsname{0.51}
\expandafter\newcommand\csname rl@D-03.1.delta\endcsname{$+0.0045$}
\expandafter\newcommand\csname rl@D-03.1.low\endcsname{$-0.0176$}
\expandafter\newcommand\csname rl@D-03.1.high\endcsname{$+0.0295$}
\expandafter\newcommand\csname rl@D-03.1.level\endcsname{95\%}
\expandafter\newcommand\csname rl@D-03.2.delta\endcsname{$-0.0067$}
\expandafter\newcommand\csname rl@D-03.2.low\endcsname{$-0.0636$}
\expandafter\newcommand\csname rl@D-03.2.high\endcsname{$+0.0504$}
\expandafter\newcommand\csname rl@D-03.2.level\endcsname{95\%}
\expandafter\newcommand\csname rl@A-18.1.delta\endcsname{$-0.0830$}
\expandafter\newcommand\csname rl@A-18.1.low\endcsname{$-0.1563$}
\expandafter\newcommand\csname rl@A-18.1.high\endcsname{$-0.0230$}
\expandafter\newcommand\csname rl@A-18.1.level\endcsname{98.75\%}
\expandafter\newcommand\csname rl@A-18.1.p\endcsname{$0.001120$}
\expandafter\newcommand\csname rl@A-18.3.delta\endcsname{$+0.0763$}
\expandafter\newcommand\csname rl@A-18.3.low\endcsname{$+0.0198$}
\expandafter\newcommand\csname rl@A-18.3.high\endcsname{$+0.1291$}
\expandafter\newcommand\csname rl@A-18.3.level\endcsname{98.75\%}
\expandafter\newcommand\csname rl@A-18.3.p\endcsname{$0.008960$}
\expandafter\newcommand\csname rl@A-19.1.delta\endcsname{$+0.0222$}
\expandafter\newcommand\csname rl@A-19.2.delta\endcsname{$+0.0177$}
\expandafter\newcommand\csname rl@A-20.1.delta\endcsname{$-0.1424$}
\expandafter\newcommand\csname rl@A-21.1.delta\endcsname{$-0.0073$}
\expandafter\newcommand\csname rl@A-21.1.low\endcsname{$-0.0433$}
\expandafter\newcommand\csname rl@A-21.1.high\endcsname{$+0.0300$}
\expandafter\newcommand\csname rl@A-21.1.level\endcsname{95\%}
\expandafter\newcommand\csname rl@A-21.1.p\endcsname{$0.6827$}
\expandafter\newcommand\csname rl@A-21.1.seedshare\endcsname{0.67}
\expandafter\newcommand\csname rl@DSC-PAIRING\endcsname{Pairing strings follow the registered pattern \textless{}model\textgreater{}\textbar{}\textless{}corpus\textgreater{}\textbar{}\textless{}warm-start arm\textgreater{}, with the claims file's model and corpus keys; the full list is part of the analysis registry (SHA-256 daa481e392f132056c96797fa8773568dae91441d5fc30a33474be041eea52c6).}
\expandafter\newcommand\csname rl@DSC-STREAMS\endcsname{All analyses use the registered seed 20261104 and stream ``'' except SEC-MC (stream ``SEC-MC'') and the pooled analysis's strata (``stratum/\textless{}corpus key\textgreater{}'').}
\expandafter\newcommand\csname rl@DSC-CALLS\endcsname{The registered calls were made as registered (P4 did not run, so the confirmatory family holds P1 alone); descriptive arms were added in separate calls on identical draws, and where a registered result exists, the identity of the draws was checked.}
\expandafter\newcommand\csname rl@arm.GE/gspo/P1.macro_f1_gold_present\endcsname{0.426}
\expandafter\newcommand\csname rl@arm.GE/gspo/P1.cardinality_pred\endcsname{1.070}
\expandafter\newcommand\csname rl@arm.GE/gspo/P1.cardinality_gold\endcsname{1.166}
\expandafter\newcommand\csname rl@arm.GE/bar4/P1.macro_f1_gold_present\endcsname{0.433}
\expandafter\newcommand\csname rl@arm.GE/bar4/P1.cardinality_pred\endcsname{1.130}
\expandafter\newcommand\csname rl@arm.GE/W[1-3].macro_f1_gold_present\endcsname{0.431}
\expandafter\newcommand\csname rl@arm.GE/W[1-3].cardinality_pred\endcsname{1.081}
\expandafter\newcommand\csname rl@arm.GE/W[0-2].macro_f1_gold_present\endcsname{0.434}
\expandafter\newcommand\csname rl@arm.GE/zs.macro_f1_gold_present\endcsname{0.141}
\expandafter\newcommand\csname rl@arm.GE/T31/bar.macro_f1_gold_present\endcsname{0.449}
\expandafter\newcommand\csname rl@arm.GE/zs_on.empty_share\endcsname{24.88\%}
\expandafter\newcommand\csname rl@arm.GE/zs_off.empty_share\endcsname{73.69\%}

\newcommand{\rlReadCount}{225}
\newcommand{\rlTitle}{Matched Supervision Is a Hard Bar}
\newcommand{\rlSubtitle}{No Detectable Gain from RL Post-Training for Small-LM Multi-Label Classification}
\newcommand{\rlAbstractU}{Descriptive only: the GSPO $-$ matched SFT contrast is seed-dominated (seed share 0.62), and three seeds cannot support a decision; bootstrap [$-$0.0398, +0.0295], per-seed t-interval [$-$0.0509, +0.0364].}

\providecommand{\rlnum}[1]{\ifcsname rl@#1\endcsname\csname rl@#1\endcsname\else\errmessage{rlnum: no value named #1}\fi}
\expandafter\newcommand\csname rl@v2.dev.vendor.point\endcsname{$-0.0178$}
\expandafter\newcommand\csname rl@v2.bvf.mean.gap\endcsname{$+0.0026$}
\expandafter\newcommand\csname rl@v2.bvf.s0.gap\endcsname{$+0.0105$}
\expandafter\newcommand\csname rl@v2.kl.GE/bar4/P1.kl\endcsname{0.0834}
\expandafter\newcommand\csname rl@v2.kl.GE/gspo/P1.kl\endcsname{0.113}
\expandafter\newcommand\csname rl@v2.train.bar4.hours\endcsname{0.045}
\expandafter\newcommand\csname rl@v2.train.bar4.trained\endcsname{1.106}
\expandafter\newcommand\csname rl@v2.train.goemotions/qwen3-1.7b/gspo.no_signal.s1\endcsname{81.89}
\expandafter\newcommand\csname rl@v2.train.goemotions/qwen3-1.7b/gspo.no_signal.s2\endcsname{80.41}
\expandafter\newcommand\csname rl@v2.train.goemotions/qwen3-1.7b/p3_think_off.no_signal.s1\endcsname{81.10}
\expandafter\newcommand\csname rl@v2.train.goemotions/qwen3-1.7b/p3_think_off.no_signal.s2\endcsname{92.36}
\expandafter\newcommand\csname rl@v2.train.goemotions/qwen3-1.7b/p3_think_on.no_signal.s0\endcsname{35.81}
\expandafter\newcommand\csname rl@v2.train.goemotions/qwen3-1.7b/p3_think_on.no_signal.s2\endcsname{39.88}
\expandafter\newcommand\csname rl@v2.train.goemotions/qwen3-1.7b/pool_verifier.no_signal.s0\endcsname{1.46}
\expandafter\newcommand\csname rl@v2.train.goemotions/qwen3-1.7b/pool_verifier.no_signal.s1\endcsname{82.44}
\expandafter\newcommand\csname rl@v2.train.goemotions/qwen3-1.7b/pool_verifier.no_signal.s2\endcsname{92.19}
\expandafter\newcommand\csname rl@v2.train.gspo.hours\endcsname{0.245}
\expandafter\newcommand\csname rl@v2.train.gspo.sampled\endcsname{0.223}
\expandafter\newcommand\csname rl@v2.train.gspo.trained\endcsname{4.412}
\expandafter\newcommand\csname rl@v2.train.openbookqa/qwen3-1.7b/gspo.no_signal.s0\endcsname{99.38}
\expandafter\newcommand\csname rl@v2.train.openbookqa/qwen3-1.7b/gspo.no_signal.s2\endcsname{99.85}
\expandafter\newcommand\csname rl@v2.train.w.hours\endcsname{0.062}
\expandafter\newcommand\csname rl@v2.cost.no_machine\endcsname{8.9}
\expandafter\newcommand\csname rl@v2.cost.planned\endcsname{150.5}
\expandafter\newcommand\csname rl@v2.cost.planned_overhead\endcsname{168.6}
\expandafter\newcommand\csname rl@v2.cost.runs\endcsname{187}
\expandafter\newcommand\csname rl@v2.cost.used\endcsname{137.9}

\hypersetup{pdftitle={\rlTitle: \rlSubtitle}, pdfauthor={Amirhossein Yousefiramandi}}

\title{\rlTitle:\\ \rlSubtitle\thanks{The registration fixed the title for every possible
outcome, and these are its words for an undecided main comparison. In the title, ``no detectable gain'' means that no gain was shown, not that a gain is excluded or that matched supervision is
better. The ``hard bar'' is the baseline that a claimed gain has to
clear, not a finding that this baseline is strong.}}
\author{Amirhossein Yousefiramandi\\ Independent Researcher}
\date{}

\begin{document}
\maketitle

\begin{abstract}
Reinforcement learning (RL) is increasingly used to post-train small language models for classification, where its reward can score label sets. Most gains are reported over the supervised model RL starts from, or over partly matched supervision, and so mix RL with
other training differences. In a pre-registered study, we ask whether RL beats
\emph{matched} supervised fine-tuning (SFT): same starting model, same prompts, at least as many passes. Of two confirmatory contrasts, one, on label-by-label classifiers, did not run, for engineering reasons; the other sets GSPO, the GRPO variant selected
on development data, against matched SFT with twice GSPO's passes, for Qwen3-1.7B on the 28-label corpus GoEmotions. It is undecided: GSPO scored slightly
lower in Macro-F1 on average, but the seeds disagreed on the sign and dominated the variance, so a gain is neither
shown nor ruled out. The sentence registered for this case, filled in, reads: ``\rlAbstractU'' Averaged over this and two other corpora, a registered secondary contrast shows no detectable gain and excludes all but
small ones, though seeds nearly dominate it too. We also show why comparing RL variants with each other can say little: by
default in the library TRL, and for equal advantages, the gradients of several GRPO variants differ only in token and
completion weights. For small models and about 2,000 labelled
examples, we recommend matched supervision as the baseline and more than three seeds.
\end{abstract}

\section{Introduction}
\label{sec:intro}

Reinforcement learning (RL) has become the standard second stage of training language models. It began with policy gradients~\citep{schulman2017ppo}
against a learned reward~\citep{ziegler2020finetuning,stiennon2020learning,ouyang2022training}.
Critic-free group methods such as GRPO (Group Relative Policy Optimization)~\citep{shao2024deepseekmath}, their variants~\citep{yu2025dapo,liu2025drgrpo,zheng2025gspo,minimax2025m1} and rewards that need
no labels~\citep{zuo2025ttrl,zhao2025intuitor,zhou2025evolrl} extend it, and two relatives train with supervised losses
instead: preference optimisation~\citep{rafailov2023dpo} and rejection sampling~\citep{yuan2023rft,zelikman2022star}.
These methods are applied beyond mathematics, including to classification with small
models~\citep{wang2026posttraining,he2025gencls,zeng2025gta,feng2025intent}. In multi-label classification the appeal
is direct: a reward can score the whole predicted set of labels, which a token-level loss only approximates.

\begin{figure}[!t]
\centering
\input{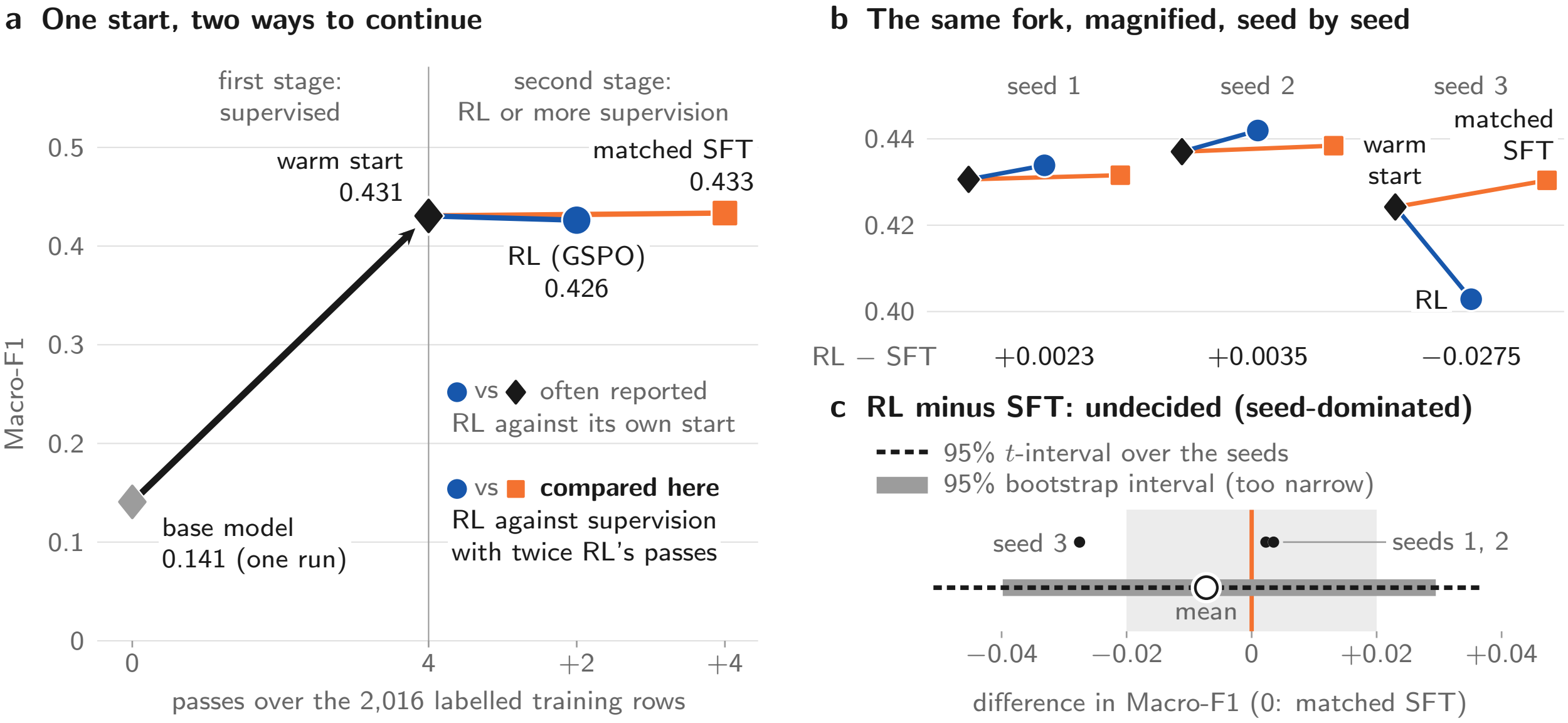}
\caption{\textbf{One start, two ways to continue: RL against matched SFT is undecided.} (a)~Mean and (b)~per-seed test-split scores
(exploratory) of Qwen3-1.7B on GoEmotions, continued from a shared warm start with RL (GSPO) or matched SFT on the same rows;
SFT gets twice RL's passes, compute is unmatched. RL ends slightly above matched SFT in seeds 1 and 2, further below in seed 3.
(c)~Seed-dominated: the seeds supply most variance, so nothing is decided; the bootstrap (seeds, rows, labels) is too narrow;
light band, $\pm$0.02, smallest effect of interest.}
\label{fig:main}
\end{figure}

What is usually missing is the right baseline. An RL stage begins with a \emph{warm start}, a model already fine-tuned on the
labelled data, and adds training passes over the same prompts. A reported gain over the warm start therefore mixes the RL
objective, the extra passes, and any tuning on the evaluation data. Separating the objective from the
rest needs \emph{matched SFT}: supervised fine-tuning (SFT) that continues from the same warm start, on the same prompts, for
at least as many passes.

Most studies that we found have no such baseline (Appendix~\ref{app:closest}). Wang et
al.~\citep{wang2026posttraining}, for example, train GRPO to generate sets of medical codes and compare it with the supervised
checkpoint it started from, not with more supervised training. A few studies of language models on multi-label tasks do train supervision further~\citep{singh2026graph,fesser2026posttraining,yang2026controllable,wei2026reinforcement}. Their answers differ, and none reports repeated training runs of both arms on these tasks (Section~\ref{sec:related}). We therefore ask, with
repeated runs:
\begin{quote}
\emph{Does RL post-training of a small language model beat matched supervision on multi-label text classification?}
\end{quote}
Figure~\ref{fig:main} shows the comparison and its outcome, which leaves the question open.

The question is harder than it looks. In the default configuration of the library TRL~\citep{vonwerra2020trl}, the gradients of several RL variants differ, for equal advantages, only in how they weight tokens and completions
(Section~\ref{sec:audit}), so comparing two of them can come close to comparing a method with itself. Scores can vary between
training seeds by as much as the gains of interest (Figure~\ref{fig:main}b), and one rare label can swing Macro-F1, which weights every label equally.
Most of the apparent findings of our earlier, less strict runs did not survive inspection; Section~\ref{sec:earlier}
turns the causes into a checklist.

We therefore registered the comparison, its statistics and the sentences that report its outcome before this study's first training run.
The confirmatory contrast sets matched SFT against GSPO (Group Sequence Policy Optimization)~\citep{zheng2025gspo}, the GRPO variant selected on development data,
on Qwen3-1.7B and the 28 labels of GoEmotions~\citep{demszky2020goemotions}, from three fresh seeds. Matched SFT trains for
twice as many passes as GSPO, a length also chosen on development data (Section~\ref{sec:design}). A second confirmatory contrast, on models that decide each label on its own, did not run, because its trainer failed a registered engineering check.

GSPO scored slightly below matched SFT on average, but the seeds disagreed on the sign, and most of the variance came from
them; by a registered rule, three seeds then cannot support a decision. We have neither shown nor ruled out that RL beats
matched supervision in this setting. On average, neither arm ended far from the warm start in Macro-F1 (exploratory;
Figure~\ref{fig:main}a, Section~\ref{sec:results}).

The study's other methods, models and corpora enter as registered secondary contrasts or descriptive rows
(Section~\ref{sec:breadth}). Averaged over GoEmotions and two other corpora, GSPO shows no detectable gain over matched SFT;
gains above \rlnum{A-12.1.high} Macro-F1 are excluded at 95\%, although this average passes the rule on seeds only narrowly.
In four registered contrasts, label-free and learned rewards scored below the warm start or plain GRPO, but at plain
GRPO's learning rate, which we did not check for them.

Our contributions are:
\begin{itemize}
  \item \textbf{A matched comparison.} RL and supervision share warm starts and prompts, and every possible reading of the
    contrast was written before this study scored any test data. The reading is descriptive only (Section~\ref{sec:results}).
  \item \textbf{A configuration audit.} We show when the GRPO-family variants can differ at all
    (Proposition~\ref{prop:collapse}), and measure how far the importance ratio between the trained and the sampling policy moves from one
    when each batch serves several updates (Section~\ref{sec:audit}).
  \item \textbf{A released gradient test.} It checks the proposition against the library's loss code, without a GPU
    (Section~\ref{sec:audit}).
\end{itemize}

\section{Related work}
\label{sec:related}

This section covers the work closest to this study. Appendix~\ref{app:closest} tabulates the closest studies, and
Appendix~\ref{app:further} adds further related work.

\paragraph{Group-relative policy gradients and their variants.}
GRPO~\citep{shao2024deepseekmath} replaced the learned value function of PPO~\citep{schulman2017ppo} with the mean
reward of a group of completions for the same prompt. Its successors change how token losses are aggregated and
normalised: Dr.~GRPO removes length and standard-deviation normalisation~\citep{liu2025drgrpo}, and DAPO uses a
token-level loss with asymmetric clipping and dynamic sampling~\citep{yu2025dapo}. Other successors change the
importance ratio: GSPO takes it per sequence~\citep{zheng2025gspo}, and CISPO clips the importance weight instead of
the update~\citep{minimax2025m1}. RLOO~\citep{kool2019buy,ahmadian2024back} returns to REINFORCE~\citep{williams1992simple} with a leave-one-out
baseline, and REINFORCE++~\citep{hu2025reinforcepp} keeps PPO's clipped objective without the critic and normalises
advantages over the whole batch. These papers compare variants mainly on mathematical-reasoning benchmarks (GSPO also
on coding, REINFORCE++ also on chat and logic puzzles, and RLOO on the travelling salesman problem~\citep{kool2019buy}
and on summarisation and dialogue preference data~\citep{ahmadian2024back}) and in their own training
configurations. In a tool-use study, none of seven such objectives, trained in TRL on single-turn rollouts, lifted a 4B
model above its SFT start by more than the spread between evaluation seeds. On multi-turn rollouts, GRPO taught a 2B model to finish far more of its
tasks; longer SFT did not~\citep{kumar2026loop}. We compare the variants on classification in one shared
configuration, and first ask when they can differ at all.

\paragraph{Credit assignment.}
A reward for a whole completion does not say which tokens earned it. VinePPO replaces the value network with Monte
Carlo value estimates to assign that credit more accurately~\citep{kazemnejad2025vineppo}. GDPO normalises each reward
separately, because normalising combined rewards the GRPO way can collapse distinct reward combinations into identical
advantages~\citep{liu2026gdpo}. A label set offers a natural finer unit of credit, the single label. Our two credit
arms give each label its own credit, applied either to the whole sequence or by causal reward-to-go.

\paragraph{Preference optimisation, rejection sampling and self-play.}
DPO turns a preference objective into a supervised loss on pairs~\citep{rafailov2023dpo}. IPO~\citep{azar2023ipo},
KTO~\citep{ethayarajh2024kto}, SimPO~\citep{meng2024simpo} and ORPO~\citep{hong2024orpo} change the loss, the
reference or the data it needs, and online DPO samples its pairs from the current policy~\citep{guo2024online}.
Rejection-sampling fine-tuning~\citep{yuan2023rft}, STaR~\citep{zelikman2022star}, ReST-EM~\citep{singh2023beyond}
and RAFT~\citep{dong2023raft} fine-tune on a model's own best samples, and SPIN~\citep{chen2024spin} contrasts the
model's samples with the gold targets. In our setting every pair comes from the same labelled rows the supervised
baseline sees. So these arms ask whether the preference form gets more out of the same labels. Only SPIN, whose
preferred answers are the gold ones, has a registered test against matched SFT. The other arms learn from the model's own
samples, ranked by the gold reward, and their comparison with matched SFT is exploratory (Section~\ref{sec:breadth}).

\paragraph{Rewards without labels.}
Test-time RL rewards agreement with the majority answer of the model's own samples~\citep{zuo2025ttrl}, and Intuitor
rewards the model's self-certainty~\citep{zhao2025intuitor}. EVOL-RL keeps the majority vote as its selection signal and
uses embedding-based novelty to refine credit among responses the vote treats alike, against a failure its authors
call selection-induced diversity collapse~\citep{zhou2025evolrl}. RL with random or spurious rewards can still improve
mathematical reasoning for some model families, though often not for others~\citep{shao2025spurious}, so a gain alone does not
show that a reward carried information. We include two label-free rewards as methods of their own, and a format-only
reward as a control; the control's one run gave no information (Section~\ref{sec:breadth}).

\paragraph{Set-level objectives and supervised losses.}
The F-measure does not decompose over labels, so maximising its expected value takes dedicated
methods~\citep{jansche2005maximum,jansche2007maximum,dembczynski2011exact,ye2012optimizing} or
thresholds~\citep{lipton2014optimal}, and other losses used as surrogates for it can incur a high worst-case
regret~\citep{waegeman2014bayes}. Whether exploiting label dependence helps depends on the loss being
minimised~\citep{dembczynski2012label}. A set-level policy gradient optimises a sample estimate of the same kind of
expected utility.

RL and supervision are also close relatives as objectives. Expected policy gradients integrate over all
actions, or sum over them when they are discrete, instead of using only the sampled
one~\citep{ciosek2018expected,ciosek2020expected}. For independent yes/no decisions, one per label and each
rewarded for being correct, that sum is a weighted binary cross-entropy gradient; this reading is ours, not theirs. Under
certain assumptions the SFT gradient is a policy gradient with an implicitly defined reward~\citep{wu2026dft}, and REAL
treats verifiable rewards as labels and reports that even a plain binary cross-entropy stays
stable~\citep{zhai2026real}. A difference between RL and supervision therefore has to be measured against a supervised arm
matched to the RL arm. The study's registered decision-level arms, in which the model answers yes or no for each label,
were built on this work. They did not run, because their trainer failed a registered engineering check
(Section~\ref{sec:design}).

\paragraph{RL on multi-label tasks.}
Several studies compare RL with the supervised model that it started from, not with further supervised training. Wang et al.~\citep{wang2026posttraining} compare
prompting, LoRA SFT and GRPO with a sample-level F1 reward for generative medical (ICD) coding with 1.5B and 4B models.
SFT gives the main gain, and GRPO, trained for three further epochs from the SFT checkpoint, raises micro-F1 further: by a
lot when all codes are predicted, and slightly on the 50 most frequent, where macro-F1 dips. No continued-SFT arm is
trained, so the RL objective and the extra epochs are not separated. The same holds for three other tasks. In extracting
attack techniques from cyber-threat text, GRPO raised the average F1~\citep{zhang2026retrieval}. In extracting findings
from radiology reports, it changed micro-F1 little in distribution and raised it by up to 2.9 points under distribution
shift~\citep{yu2026chestphenot}. On the official test set of SemEval-2018 E-c, one of our corpora, it raised Jaccard and
micro-F1 but lowered macro-F1, after training on labelled examples that the SFT model had not seen~\citep{zhu2026ntdh}. In
emergency toxicology, GRPO and SFT were trained separately from the same base model, and GRPO scored
higher~\citep{oberlander2026learning}. None of these five studies trains supervision further; ours does.

\paragraph{Supervision trained further on multi-label tasks.}
For language models on multi-label tasks with a fixed set of labels, we know of four studies that do train supervision further. Singh et al.\ treat ICD coding as a walk down the
code hierarchy and continue one supervised 4B model on the same 3,000 notes: with SFT for up to three epochs, or with GRPO
for one epoch at a tenth of the learning rate. On the 50 most frequent codes, the only label set on which they run GRPO,
it ties its starting point and ends 2.1 points of micro-F1 and 3.4 points of macro-F1 below continued
SFT~\citep{singh2026graph}. G.~Yang et al.\ label unsafe videos with two vision-language models. They compare three epochs of
GRPO from a one-epoch SFT model with SFT extended from one epoch to three. With a Jaccard reward, GRPO beats extended SFT
in Jaccard on one model and loses on the other, and its macro-F1 is lower on both. With either of two adaptive rewards, it
beats extended SFT on all four metrics on the first model and on two of the four on the
second~\citep{yang2026controllable}. Fesser et al.\ predict protein functions as sets of terms. GRPO, started from a
four-epoch SFT model and rewarded with the evaluation metric itself, ends far above SFT of every length tried, from 1 to 32
epochs~\citep{fesser2026posttraining}. Wei et al.\ name the diseases in radiology reports. GRPO raises micro-F1 over its SFT
start in eight of nine pairs of model and test set. In four of the nine it ends below the same SFT model trained further on
a tenth of the reports, with written reasoning added~\citep{wei2026reinforcement}. A fifth study has no fixed label set
(Table~\ref{tab:closest-other}): its models name emotions in free words, and there RL ended above a supervised arm trained on
the same two data sets~\citep{lian2026affectgptrl}. The answers of the four studies differ, and none of the four papers reports repeated training runs on these tasks.

\paragraph{RL on other classification tasks.}
For text classification, GenCLS++ adds rule-based RL after an SFT warm-up~\citep{he2025gencls}, and GTA combines a
cross-entropy-trained guess with an RL-rewarded answer~\citep{zeng2025gta}; in GTA's experiments plain GRPO trails SFT in
accuracy. On a language-understanding benchmark, PPO and SFT were each trained from the same 7B chat model to convergence,
and PPO scored higher~\citep{somayajula2025improving}. On discourse relations labelled at two levels, GRPO beats a
separately trained SFT model when its reward gives partial credit; with an exact-match reward, it can end above or below
it, depending on which level is written first~\citep{liu2026discourse}. In Feng et al.'s study of intent detection, whose supervised arm is matched in model, data and epochs, plain GRPO ties or
trails SFT when every intent is in training. It gains on most unseen intents, and the authors' curriculum
sampling lifts it above SFT in domain on MultiWOZ~\citep{feng2025intent}. RL has also been applied
to hierarchical patent classification~\citep{jiang2026reasoning}, diagnosis-related-group coding~\citep{wang2025drg} and
multimodal emotion recognition~\citep{zhao2025r1omni,lian2025affectgptr1,lian2026affectgptrl}. On a binary task, Alisyam et al.\ continue one supervised 1.5B model on 10,000 examples that it had got wrong, once with SFT
and once with GRPO: GRPO stays at the model's F1 of 0.833, and SFT reaches 0.837~\citep{alisyam2026soft}. We make the same
kind of comparison on label sets.

\paragraph{Earlier work, and studies without RL.}
Before LLMs, Yang et al.\ trained a sequence-to-set
multi-label classifier with a self-critical policy gradient~\citep{rennie2017selfcritical} on example-level F1, after maximum-likelihood
pre-training~\citep{yang2019seq2set}; an earlier preprint trained the policy gradient jointly with a maximum-likelihood
loss, or alone~\citep{yang2018seq2set}. For data in which only some positive classes are annotated, Jia et al.\ train a multi-label classifier network by
policy gradient after supervised pre-training; the reward combines the recall on the annotated classes with per-class
scores from a critic network trained with supervision, and the tasks are document-level relation extraction,
multi-label image classification and binary positive-unlabelled learning~\citep{jia2024combining}.
Two related studies train no RL. Ma et al.\ find that LLMs
generating multi-label outputs tend to suppress all but one label at each step and that fine-tuning amplifies this;
their evidence for RL comes from comparing base and instruction-tuned checkpoints~\citep{ma2025multilabel}.
Yousefiramandi and Cooney, in earlier work by this paper's author, compare two ways of fine-tuning decoder-only LLMs with
LoRA as classifiers: a head on the
final-token embedding matches or beats fine-tuned BERT-class encoders~\citep{devlin2019bert} on single-label patent classification with far fewer trained
parameters, while instruction tuning is competitive only for multi-label data and with large trainable
budgets~\citep{yousefiramandi2025finetuning}. Like the multi-label RL studies of LLMs above, this study combines the two lines: RL on label sets, with an LLM as the classifier.

\paragraph{What these baselines leave open.}
In most of the RL studies above, the supervised comparator is the model RL started from, or a supervised arm matched to RL
only in part (Appendix~\ref{app:closest}). In the four studies that train supervision on a multi-label task further, the answers differ,
and how much of each answer is due to the training seed is unknown. Our comparator is matched SFT, continued from the same
warm start on the same prompts for at least as many passes. The comparison was fixed before this study's first test read
and repeated over three training seeds, and its interval covers seeds, test rows and labels.

\paragraph{RL and supervised fine-tuning beyond classification.}
Comparisons on other tasks, mostly reasoning, give mixed results. On a card game and a navigation task, RL generalises
to unseen variants, while SFT tends to memorise~\citep{chu2025memorizes}. At similar performance on a new task, RL
preserves prior knowledge better~\citep{shenfeld2026razor}. On mathematical benchmarks, however, one re-evaluation
finds modest gains from most RL approaches and stronger generalisation from SFT~\citep{hochlehnert2025sober}. With
diverse prompts and chain-of-thought~\citep{wei2022chain} demonstrations from an RL-tuned model, SFT mostly matches or surpasses RL on two
decision-making benchmarks~\citep{lin2025debunk}. On a card game, RL restores much of the out-of-distribution
performance lost in SFT, but not all after severe overfitting~\citep{jin2025panacea}. In mathematics and code, RL
reduces distinct incorrect reasoning trajectories, and SFT adds distinct correct ones~\citep{matsutani2026squeezes}.

Three recent studies match the two arms more closely, and they too differ. On constituency parsing with a 32B model, GRPO
reaches an F1 of 96.52, and SFT continued from the same checkpoint on the same further sentences
96.00~\citep{zhao2026syntactic}. On a ranking task in structural mechanics, SFT and GRPO start from one checkpoint and see the
same prompts for the same number of steps. At a learning rate of $10^{-5}$ they end within 0.03 of each other in
held-out accuracy; at three and ten times that rate GRPO falls below its start, and SFT does not~\citep{li2026oraclephys}. In general
reasoning after training on mathematics, SFT on rollouts written by the RL-tuned model matches RL once it sees as many
rollouts as RL did~\citep{hou2026rethinking}. This study asks the same question of multi-label text classification.

\paragraph{Thinking before the answer.}
For classification, explicit reasoning may not help. In rule-based RL for image classification, answering without
thinking matches or beats thinking first on ten of eleven data sets~\citep{li2025think}, and GenCLS++ finds that text classification also does
better without reasoning steps~\citep{he2025gencls}. On hateful memes, in 15 of 16 comparisons, plain GRPO that explains before it labels scores below SFT that only labels;
in 12 of the 16, it scores above the same SFT model asked to explain first. In all 16, the authors' own GRPO variant, with a
warm-up on policy manuals, a curriculum and a further reward, scores above SFT that only labels~\citep{mei2026expohm}. Our registered thinking arms ask the same question of multi-label
text classification, net of the zero-shot gap between the two modes.

\paragraph{Judges and guards.}
RL also trains models that give a verdict. J1~\citep{whitehouse2026j1} and JudgeLRM~\citep{chen2025judgelrm}
train LLM judges with RL, and Chen et al.~\citep{chen2026rmr1} train generative reward models with RL and report gains
over SFT on exactly the same amount of data. RSafe trains a safety moderator with rule-based
RL~\citep{zheng2025rsafe}, while GuardReasoner follows reasoning SFT with DPO on hard samples, a preference method
rather than online RL~\citep{liu2025guardreasoner}. Their verdicts are one or a few fixed decisions per input; ours are sets of labels.

\paragraph{Adapters.}
Every arm that fine-tunes a generative language model uses LoRA adapters~\citep{hu2021lora}. Schulman and Thinking Machines Lab report that
LoRA matches full fine-tuning for policy-gradient RL even at rank one, and that attention-only LoRA underperforms LoRA
on all weight matrices, and underperforms MLP-only LoRA even at a matched parameter count~\citep{schulman2025lora}. For GRPO on small models, Ghosh et
al.\ find that layers and modules contribute very unevenly to LoRA training, and in their code experiments adapting
only a few layers recovered most of a regression~\citep{ghosh2026grpodynamics}. We fix the adapter placement by a
registered development-set check before any confirmatory run.

\paragraph{Pre-registration and training variance.}
Van Miltenburg et al.\ explore how to pre-register NLP studies and argue for registered
reports~\citep{vanmiltenburg2021preregistering}. Sagtani and Garg report a test, pre-registered after a pilot, of what 60
steps of GRPO add to an SFT model that diagnoses faults in synthetic training jobs. With one training seed, they find no
detectable improvement in distribution and a small one under distribution shift~\citep{sagtani2026marginal}. In machine-learning benchmarks, variance from hyperparameter choice,
initialisation and, above all, data sampling affects results markedly~\citep{bouthillier2021accounting}. Dodge et
al.\ find published comparisons of NLP models whose conclusion would have changed with more or less
computation~\citep{dodge2019show}. In deep RL for continuous control, different random seeds alone can give statistically different results~\citep{henderson2018deep}. Engstrom et al.\ find that
code-level optimisations, found only in implementations or described as auxiliary details, account for most of PPO's reward
gain over TRPO~\citep{schulman2015trpo} in such tasks~\citep{engstrom2020implementation}.
A blog post on reproducing PPO lists 37 implementation details~\citep{huang2022implementation}. This study
filed its design, its statistical instrument and its reading sentences before any training run, and it reports how much of
a contrast's bootstrap variance comes from the training seeds.

\section{Study design}
\label{sec:design}

The design was fixed in a registration filed before any training run. Later changes were filed as dated amendments;
the last paragraph of this section says which of them came after a result. Two distillation methods were added after all results
were known, under a registration text of their own; Appendix~\ref{app:distill} describes them, and the rest of this section is about
the study without them. Each listed model is read once per decoding
setting on a corpus's test split, after a freeze that fixed the list. Our earlier work had used GoEmotions' official test split four
times. None of these uses trained a policy or a reward model, and no score from them is used here
(Appendix~\ref{app:custody}).

\paragraph{One confirmatory contrast.}
The study has one confirmatory test: a policy-gradient method against matched SFT, on Qwen3-1.7B and the official
GoEmotions test split. Each training seed has its own warm start, a model fine-tuned for four epochs on 2,016 training
rows with the loss on the answer tokens only. Both arms continue from that warm start on the same rows: the RL arm for
two epochs, and matched SFT for four more epochs of supervised fine-tuning. The supervised arm thus makes twice as
many passes over the rows as the RL arm. The registration defines matched supervision with ``the same number of passes'';
a registered rule, described next, could double the length of this arm, and here it did.

\paragraph{How the two arms were chosen.}
Two registered rules chose the arms, from the development scores of runs with a separate selection seed, which never
enters the confirmatory test. The first set the length of matched SFT: four extra epochs instead of two only if they
scored more than 0.005 Macro-F1 higher, which they did. Both lengths still scored below the warm start itself. The second took the GRPO-family candidate with the best
development score among those that completed, keeping plain GRPO if it came within 0.005 of the best; it chose
GSPO~\citep{zheng2025gspo}. Both arms were then trained from three fresh seeds, and the confirmatory test uses only
those. The selection-seed runs of GSPO and of two-epoch matched SFT were also read on the test split, but not for this
test. The first enters the comparison of the policy-gradient variants, whose table says so (Table~\ref{tab:gen-pg});
the second is a descriptive row.

Every comparison with matched SFT for Qwen3-1.7B on GoEmotions uses the four-epoch version. On the other models and
corpora matched SFT trains two extra epochs, the registered default, because the length rule was applied only to
Qwen3-1.7B on GoEmotions.

\paragraph{What is not matched.}
The arms are not matched in compute: an RL epoch samples eight completions per prompt and trains on all of them, while
a supervised epoch trains on one target per prompt. In the main contrast, a GSPO run took \rlnum{v2.train.gspo.hours} GPU-hours on average and a run of matched SFT \rlnum{v2.train.bar4.hours}
(Appendix~\ref{app:compute}).
The software image of the cloud machines also changed during the study;
Table~\ref{tab:disclosures} names the image behind the contrast's warm starts and the image behind its two arms, as
the registration asks.

\paragraph{A second primary that did not run.}
The registration named a second confirmatory contrast, on single decisions: the model answers yes or no for each
label, and a policy gradient on these answers is compared with continued binary cross-entropy. Its trainer failed a
registered engineering check, which compared its scores and gradients with and without a prompt prefix shared across
the labels. The check failed on 8 November 2026, a week before the first development score that any selection used. In
32-bit arithmetic the scores with and without the shared prefix agreed. In the 16-bit arithmetic used for training, the
scores and some of the gradients differed by more than the registered tolerance; our record reads this as rounding, not as
a defect in the code. By the registered rule, the contrast above is then the only confirmatory one. The rule allowed a
repair until the policy-gradient method was selected, so the outcome was entered with that selection, on 20 November 2026
(Table~\ref{tab:amendments}).

\paragraph{Task.}
Each prompt holds an instruction to choose zero or more labels, the label names and one text. The model writes its
answer as a list, \texttt{labels: [\ldots]}, and one parser turns that answer into a label set, for the rewards and
for the metrics.

\paragraph{Data.}
Three multi-label corpora span 11 to 54 labels, and a fourth, multiple-choice corpus serves as a single-answer
control (Table~\ref{tab:data}).
\begin{itemize}
  \item \emph{GoEmotions}~\citep{demszky2020goemotions}: Reddit comments labelled with 27 emotions or neutral, 28
    labels in all. Its official validation split is halved by a hash of the row id. One half (dev-A) tunes
    hyperparameters and thresholds; the other (dev-B) selects the policy-gradient method and the length of matched
    SFT.
  \item \emph{SemEval-2018 E-c}~\citep{mohammad2018semeval}: tweets labelled with 11 emotions. Its test split is a held-out carve of the
    official training split, so its numbers are not comparable to the 2018 leaderboard. The official test file is
    never fetched.
  \item \emph{arXiv-54}: paper abstracts labelled with 54 subject categories, an AAPD-style
    reconstruction~\citep{yang2018sgm}. Its training and development rows are a fresh draw from a public dataset of arXiv metadata~\citep{permutans2025arxiv},
    a reorganised version of an earlier one~\citep{nick007x2025arxiv}, and its 500-row test split is fixed by registered
    text hashes.
  \item \emph{OpenBookQA}~\citep{mihaylov2018openbookqa}: science questions with four answer options, added by a pre-result
    amendment as the multiple-choice control. In its reward, exact match takes the place of the Jaccard term; its metric is
    accuracy, and nothing is selected on it. It shares the other corpora's instruction, so its prompt asks for ``zero or
    more labels'' although every question has one answer.
\end{itemize}
The labelled training set of every language-model arm has about 2,000 rows, the regime the study's conclusions are
scoped to. The label-free arms and some learned-reward arms train on a separate pool of unlabelled GoEmotions texts,
and the encoders also train on larger labelled pools (Appendix~\ref{app:custody}). All data are loaded as exact files
at pinned commits. The test files of GoEmotions and OpenBookQA are fetched only inside the test-read jobs, with one
exception: the analysis also fetches OpenBookQA's pinned test file, for its answer keys, once that corpus's reads are
complete. The test rows of SemEval and arXiv-54 have no file of their own. They sit in the public files that the training
rows come from, and every other job that loads these files drops them in memory. Appendix~\ref{app:custody} gives the
custody details. In addition, 401 rows of an earlier GoEmotions training sample
were excluded from all training in this study because they were later used for evaluation or duplicate evaluation
texts.

\begin{table}[t]
\centering
\setlength{\belowcaptionskip}{6pt}
\caption{Three multi-label corpora and one multiple-choice control, all with training sets of about 2,000 rows. OpenBookQA's 2,016 training questions are a
hash-ranked draw from its 4,957 official ones. Each listed model is read once per decoding setting. OpenBookQA is scored
by accuracy, the other corpora by Macro-F1.}
\label{tab:data}
\small
\begin{tabular}{L{1.15in}rL{0.85in}L{1.85in}L{1.25in}}
\toprule
Corpus & Labels & Train & Development & Test \\
\midrule
GoEmotions & 28 & 2,016 & official validation, two hash halves (2,711 / 2,715) & official test, 5,427 \\
SemEval-2018 E-c & 11 & 2,016 & official validation, 886 & held-out carve of train, 1,500 \\
arXiv-54 (fresh draw) & 54 & 2,016 & 500 & project-registered, 500 \\
OpenBookQA & 4 options & 2,016 (of 4,957) & official validation, two hash halves (273 / 227) & official test, 500 \\
\bottomrule
\end{tabular}
\end{table}

\paragraph{Models.}
The main model is Qwen3-1.7B~\citep{yang2025qwen3}. We add four models: Qwen3-4B,
Gemma-3-1B-it~\citep{gemma2025gemma3}, Llama-3.2-1B-Instruct~\citep{meta2024llama32_1b_instruct}, from the Llama~3
family~\citep{grattafiori2024llama3}, and LFM2.5-1.2B-Instruct~\citep{liquidai2026lfm25_instruct}, whose family, LFM2.5, builds on the LFM2 architecture~\citep{liquidai2025lfm2},
and which passed a registered speed gate, a limit on its step and evaluation times relative to the main model's. Two further models
were planned. Qwen3.5-2B~\citep{qwen2026qwen35_2b} failed its own speed
gate and was dropped before any of its arms ran. LiquidAI d1-3B (decision model)~\citep{liquidai2026d1_3b}, which
scores every label in one pass, failed a registered check of its gradients on GPU, so it enters only through a frozen
probe on its features (Section~\ref{sec:limitations}). Eval-only reference rows come from Qwen3-32B, quantised to
4-bit NormalFloat with double quantisation~\citep{dettmers2023qlora}, and from the LFM2.5 Instruct and
Thinking~\citep{liquidai2026lfm25_thinking} checkpoints. DeBERTa-v3-large encoders~\citep{he2021debertav3}, trained on
the 2,016 rows and, for GoEmotions and SemEval, on a larger training pool (Appendix~\ref{app:custody}), give a
non-generative reference; no larger training set is defined for the arXiv-54 fresh draw.

Every arm that fine-tunes a generative language model uses LoRA~\citep{hu2021lora}. The re-run of our earlier recipe
(Section~\ref{sec:earlier}) keeps that recipe's adapter settings, its dropout and attention-only placement included.
Every other arm has rank 32, $\alpha=16$ and no dropout, and places adapters on the linear
layers of every block, the feed-forward layers included (\emph{all-linear} adapters). A registered check on development data chose this placement
before any confirmatory run. It compared the two placements for the warm start and for two-epoch matched SFT, and its
rule moved all these arms to all-linear adapters if either of the two gained more than 0.005 Macro-F1. The warm start
did; matched SFT scored lower with all-linear adapters, not higher.

\paragraph{Methods.}
Table~\ref{tab:methods} lists the arms. All trained language-model arms are implemented in
TRL~\citep{vonwerra2020trl}, version 1.9.2; every pinned setting of every arm is asserted against the live trainer before
training, and a run whose settings differ is refused. PPO~\citep{schulman2017ppo} and VAPO~\citep{yue2025vapo}, which train
a value model, are left out: our outputs are short and single-turn, so the task is close to a bandit problem, and
critic-free methods suffice. The GRPO-family arms share one reward and one \emph{topology}, that is,
how many prompts a generation batch holds and over how many optimizer steps it is used. A generation batch holds 32
prompts with 8 sampled completions each, consumed over four optimizer steps, so each completion is up to three updates
stale. The reward is a format term with weight one plus three times the example-based Jaccard of the predicted and
gold label sets. For an empty or unparseable prediction, $-0.5$ replaces the Jaccard value before the weight of three is
applied, so an empty list earns $-0.5$ in all and an unparseable answer $-1.5$. On OpenBookQA, exact match takes the place
of the Jaccard term.
The reward scores one text at a time, while the primary metric, Macro-F1, averages over labels, so the RL arm is not
trained on the metric that decides the contrast. A registered secondary repeats the contrast on example-based Jaccard,
the metric inside the reward (Section~\ref{sec:results}).

Some arms change the Jaccard term. One label-free arm compares the prediction with a majority vote of the model's
own samples instead of the gold labels. The vote is taken label by label and keeps every label that more than half of the
eight samples contain, so the result need not equal any single sample. The other arm rewards the model's certainty in its
own answer. The
learned-reward arms use the score of a reward model trained on the labelled rows. In one group, GRPO trains on those
rows, and each row is scored by a reward model that was not trained on it; in the other, called \emph{pool RL}, GRPO
trains on the unlabelled pool. The two credit arms score each label on its own as right, wrong or missed. One applies
the total to every token of the completion; the other, called causal reward-to-go, gives each token only the credit of the
labels decided at or after it.

The preference and rejection-sampling arms learn from the model's own answers, eight per training prompt at temperature
0.7, scored with the shared reward. A preference pair sets the warm start's best-scoring answer against its worst-scoring
one, so the preferred answer need not be the gold label set; a prompt whose two rewards differ by less than 0.05 gives no
pair. KTO takes the same answers singly, as desirable and undesirable ones. RFT keeps a prompt's best answer only if it
names exactly the gold labels, and fine-tunes the warm start on the answers it kept. Since an answer is only a list of
labels, RFT trains on the gold label sets of those prompts that the model can already get right. RFT/STaR does this three
times, each time sampling from the model of the round before and fine-tuning the warm start anew. SPIN always prefers the
gold answer and rejects a sample of the current model, in two rounds of one epoch.

The re-run of the earlier recipe keeps that recipe's KL penalty and its dropout. Among the other language-model arms, only the label-free majority-vote arm, the learned-reward pool arms and the KL ablation have a KL penalty, and none uses dropout. Dropout would add noise to the importance ratio, and a KL penalty would add a loss term
of its own; both would blur the comparison of variants (Section~\ref{sec:audit}).

\begin{table}[t]
\centering
\setlength{\belowcaptionskip}{6pt}
\caption{Twenty post-training methods that generate label sets were registered before any run, and eighteen of them
ran as registered. The twenty fill the
policy-gradient, credit-granularity, preference, rejection-sampling and label-free rows; the learned-reward family was added
later by a pre-result amendment. Every arm that trains a language model further starts from the warm start, except the
thinking arms, which start from the base model, and the decision-level arms, which have a warm start of their own. Every arm's length is registered, and its final checkpoint is used.
``Not run (engineering)'' marks an arm that an engineering failure kept out before the freeze; the classification head
carries the same registered reading, although it was never scheduled. The tables print this status in place of a
result.}
\label{tab:methods}
\small
\begin{tabular}{L{0.24\linewidth}p{0.68\linewidth}}
\toprule
Family & Arms \\
\midrule
Prompting and supervised baselines & zero-shot; few-shot ($k=8$, with label definitions); warm start; matched SFT \\
GRPO-family policy gradient & GRPO~\citep{shao2024deepseekmath}; Dr.~GRPO~\citep{liu2025drgrpo};
  GSPO~\citep{zheng2025gspo}; CISPO~\citep{minimax2025m1}; RLOO~\citep{kool2019buy,ahmadian2024back};
  REINFORCE++ with a baseline~\citep{hu2025reinforcepp}, run as TRL's GRPO with batch-level advantage scaling;
  DAPO~\citep{yu2025dapo} (not run, engineering; a
  descriptive extension arm with the same pinned settings ran) \\
Credit granularity & per-label credit applied to the whole sequence; per-label credit by causal reward-to-go \\
Preference & DPO~\citep{rafailov2023dpo}; IPO~\citep{azar2023ipo}; KTO~\citep{ethayarajh2024kto};
  SimPO~\citep{meng2024simpo}; ORPO~\citep{hong2024orpo}; online DPO~\citep{guo2024online} (not run, engineering) \\
Rejection sampling and self-play & RFT, after~\citep{yuan2023rft}; RFT/STaR, the same in three rounds,
  after~\citep{zelikman2022star};
  SPIN~\citep{chen2024spin} \\
Label-free & label-by-label majority-vote reward, after TTRL~\citep{zuo2025ttrl}; self-certainty reward, after
  Intuitor~\citep{zhao2025intuitor}; both train on the unlabelled pool, not on the 2,016 training rows \\
Learned reward & GRPO with a cross-fitted Bradley--Terry~\citep{bradley1952rank} reward model (the verifier); pool RL
  with a reward model trained on the labelled rows (not label-free); its frozen-backbone ablation and two variants with a
  larger verifier (all three descriptive) \\
Thinking (from the base model, not the warm start) & GRPO with thinking on; GRPO with thinking off \\
Decision level (not run, engineering) & their own warm start, trained with binary cross-entropy; continued binary
  cross-entropy; a decision-level policy gradient; an exact expected-Jaccard loss, all at a yes/no readout; a LoRA
  classification head \\
One-seed ablations and variants & GRPO with a KL penalty; GRPO in the earlier one-group-per-batch topology; a
  format-only reward; a span-local credit variant \\
Reference rows & DeBERTa-v3-large encoders; frozen-LLM linear probes, including one on the decision model's
  features; a label-prior floor; Qwen3-32B (4-bit) zero- and few-shot; Qwen3-1.7B and Qwen3-4B zero-shot with thinking on
  and off; LFM2.5-1.2B-Thinking zero-shot \\
\bottomrule
\end{tabular}
\end{table}

\paragraph{Hyperparameters.}
The test split never informs a choice. Learning rates are screened on dev-A; the policy-gradient method and the length
of matched SFT are selected on dev-B. The supervised learning rate came from a three-point screen of the warm start,
run with attention-only adapters. Its best point was the largest rate on the grid, and the registration has no rule
for extending that grid. Matched SFT, the fine-tuning step of RFT and RFT/STaR, the other models and the other corpora
take this rate without a check of their own. The policy-gradient learning rate came from a five-point grid of
one-epoch runs of plain GRPO, with rules fixed in advance for runs that diverge and for a best point at the grid's edge.
It was kept after a two-epoch run that passed the registered checks for divergence and gradient health, although that
run scored below the warm start and below the one-epoch run at the same rate. The other GRPO-family variants and the two credit arms then checked half and twice that rate, and moved
only if one of them beat it by more than 0.005 Macro-F1. Under the same margin, the four other models and the two
thinking arms checked twice the rate, and Qwen3-4B also half of it. Qwen3-4B took half the rate and Gemma-3-1B-it
twice the rate; the others kept it (Table~\ref{tab:amendments} gives every chosen rate). DAPO's check runs trained, but
their output could not be stored, so DAPO has no checked rate (Section~\ref{sec:limitations}); its extension arm made
the same check and took twice the rate. The label-free and learned-reward arms, the one-seed ablations and variants,
the credit run on Llama-3.2-1B-Instruct, and every policy-gradient and credit arm on the other corpora took the shared
rate unchecked.

In the confirmatory contrast, the warm start and matched SFT train at a learning rate of $4\times10^{-4}$ with linear
decay and 16 rows per optimizer step. GSPO trains at a constant $10^{-4}$ on 64 completions per optimizer step, sampled at
temperature 0.7, and clips its ratio to $[1-3\times10^{-4},\,1+4\times10^{-4}]$. The registration's public text gives
further settings.

DPO's learning rate and $\beta$ were screened, and IPO and KTO take both over unchecked. ORPO and SPIN take that learning
rate with fixed coefficients, and SimPO has its own learning-rate screen at a fixed $\beta$. Both preference screens ended at the
smallest rate of their grids, and the registration has no rule for extending them either. The per-arm tables
(Appendix~\ref{app:tables}) mark each rate ``screened'', ``checked'' or ``transferred''. Appendix~\ref{app:dev} shows how the two
arms were chosen and gives the development scores; those of the selected arms are selection-biased.

\paragraph{Evaluation.}
All arms but the thinking ones decode greedily, with each model's turn-end token as the stop and a completion cap that
a registered rule derives from the training targets alone: 64 tokens for every model and corpus. The two thinking
arms, the one with thinking off included, and the zero-shot rows read beside them use the sampling settings that each
model's vendor gives for the mode, with a fixed seed and a cap of 1,024 tokens. As sensitivity checks, the two
confirmatory arms are read once more with the vendor's sampling settings, and the two thinking arms and the main
model's zero-shot rows beside them are read once more with greedy decoding. The primary metric is Macro-F1 over the
labels with at least one gold positive in the evaluation set; OpenBookQA is scored by accuracy. Micro-F1,
example-based Jaccard, subset accuracy, predicted cardinality (the number of labels predicted per text), and the
format, truncation and loop rates are reported beside it. Arms that output scores rather than label sets (encoders,
probes and the prior floor) use per-label thresholds, tuned on dev-A for GoEmotions and on the whole development split
for SemEval and arXiv-54. Batch sizes, caps and decoding settings were frozen before the test reads and are identical
for development and test.

\paragraph{Statistics.}
The contrast is estimated with a bootstrap that resamples training seeds, then evaluation rows, then labels.
Resampling the labels makes the target the gain one should expect on labels like these, not only on these 28; the
registered sentences call it \emph{label-general} Macro-F1. The two arms are paired by seed, because each seed's two
runs share a warm start, and both are scored on the same 50,000 draws. Where row and label noise dominate, this bootstrap
is conservative: in the registration's simulations its standard deviation was 1.27 to 2.32 times that of the sampling
distribution, so ``no detectable gain'' is easier to reach and the bounds are looser than they need to be. Where the seeds
dominate it errs the other way. With three seeds it understates the seed variance by a third, and in the registration's
simulations, at two strengths of seed noise and with no true difference, it rejected in 5.3\% and 11.7\% of the cases at
$\alpha=0.05$. The guard below exists for that case; with it the rates were 2.0\% and 1.7\%. It does not widen the interval
of a contrast whose seed share lies just below its limit. The point estimate is the observed difference,
and the decision is two-sided at $\alpha=0.05$. A contrast reads ``positive'', ``negative'' or ``no detectable gain;
gains above $U$ excluded'', where $U$ is the upper end of the interval. The registered smallest effect size of
interest (SESOI) is 0.02 Macro-F1; it separates a practically relevant difference from a merely detectable one. When a
test rejects, 0.02 is compared with the point estimate, so the interval may still reach closer to zero.

Three seeds are few, so a registered guard, the \emph{seed-share guard}, checks how much of the bootstrap variance comes
from resampling the seeds (the \emph{seed share}). When the seed share exceeds one half, a rejection stands only if a
$t$-interval over the per-seed differences agrees (where the arms are not paired by seed, the interval is built from each
arm's own per-seed scores; with three seeds it has two degrees of freedom either way, which for unpaired arms is the registered, cautious choice). In every other such case, a non-rejection included, the contrast is
\emph{seed-dominated}: no decision is claimed and no bound $U$ is given. The instrument and its
registered decision rules were implemented and unit-tested before registration. Points that the registration had left
open were settled by dated rulings, filed before any test metric was computed; those on the outputs that this second version adds were
filed later (Appendix~\ref{app:registration}).

The registration adjusts the confirmatory family by the max-T procedure of Westfall and
Young~\citep{westfall1993resampling}; with only one contrast left in that family, the adjustment changes nothing. Every
other comparison of the study is a registered secondary, decided within its own family with Bonferroni correction, or is
labelled descriptive. The families are not corrected against one another. Every other number, such as the mean score of a
single arm, is labelled \emph{exploratory}.

For Qwen3-1.7B on GoEmotions, the test reads of the warm start and of GSPO cover four training seeds, the selection seed
(seed 0) and the three fresh ones (seeds 1 to 3), and those of matched SFT the three fresh ones. Every other fine-tuned
arm read there has three seeds, 0 to 2, so the selection seed is among them, except two-epoch matched SFT and the one-seed
ablations and variants of Table~\ref{tab:methods}, which have the selection seed only. On the other models and corpora,
the warm start, matched SFT and GSPO have seeds 0 to 2, and any other fine-tuned language-model arm read there has one
seed. The encoders have three seeds everywhere.

\paragraph{Test reads.}
A \emph{test read} is one model's predictions on one test split. Every test read was listed at the freeze, before the
first one was made. Each listed model is read once under each decoding setting registered for its arm, which makes \rlReadCount{} test reads in
all, 177 of them on GoEmotions. A corpus's results stay unopened until all of its reads are stored. A read lost to an infrastructure failure can be restarted at
most three times, and only after a dated diagnosis. The analysis code was frozen and filed before any test metric was
computed. It takes the test labels of GoEmotions, SemEval and arXiv-54 from the label matrices stored by the test
reads of the arms that output scores, and OpenBookQA's from its public file, each after the corpus's reads were
complete (Appendix~\ref{app:custody}).

\paragraph{Amendments.}
All but five of the amendments were labelled pre-result, that is, filed before any development or test result of the runs
they added or changed. The label is meant narrowly. The amendment that added the learned-reward family was filed after the
other arms' first development scores were known. Two of the pre-result amendments also changed code used by runs that
already had development scores, or by further seeds of arms that had them; those runs carry a labelled deviation
(Table~\ref{tab:deviations}). Of the other five amendments, one changed only tools on our own host, before any test read.
Two were filed after the test reads had begun, and both are labelled deviations (Section~\ref{sec:limitations},
Appendix~\ref{app:registration}). One of these changed two software packages for encoder reads that had to be restarted. The other,
filed after the last test read and before any test metric, fixed where the test labels come from (see ``Test reads''
above). The last two came after all of the study's results. One concerns only the re-analysis of our earlier runs
(Appendix~\ref{app:reanalysis}), the other the analysis code of the other outputs that had been moved to this version (Appendix~\ref{app:registration}).

\section{The configuration audit: when do the variants differ?}
\label{sec:audit}

One method has to stand for RL in our main comparison, so we first ask when the candidates differ at all. The GRPO family
has grown by changing mainly four things: how advantages are scaled, how token losses are aggregated, whether the
importance ratio is taken per token or per sequence, and how that ratio is clipped or truncated
\citep{shao2024deepseekmath,yu2025dapo,liu2025drgrpo,zheng2025gspo,minimax2025m1}. The last two act through
the ratio between the current policy and the policy that sampled the completions; the first two change only how
completions and tokens are weighted. When that ratio is exactly one, the clipping changes have nothing to act on, and
truncation can at most rescale the loss by a constant. That much is folklore in the RL community: one
on-policy update leaves the ratio at one. For clipping it is also in print: with one on-policy update per batch, the ratio stays at one and clipping never
acts~\citep{shao2024deepseekmath,zhang2026ratio}, and Kumar states that GRPO and GSPO, among other losses, then
reduce to constant rescalings of one gradient~\citep{kumar2026loop}. We make it explicit for TRL's default
configuration~\citep{vonwerra2020trl}, state what remains of each variant, and check the statement against the library's own
code.

\begin{proposition}[on policy, the variants differ only in their weights]
\label{prop:collapse}
Assume one optimisation pass per generation batch, a gradient-accumulation count equal to the steps per generation (the
library default), no importance-sampling correction, no KL term ($\beta=0$), the
same advantages $\hat A_i$, and no entropy-based token selection, off-policy mask or entropy bonus. Then the
importance ratio is identically one, and the gradient of each GRPO-family loss type listed below, as implemented in
TRL version 1.9.2, is
\[
  g \;=\; -\sum_{i}\sum_{t} w_{it}\, \hat A_i\, \nabla_\theta \log \pi_\theta(o_{it}\mid q_i, o_{i,<t}),
\]
where only the weights $w_{it}$ differ. They fall into two classes:
\begin{itemize}
  \item \emph{sequence-mean} (GRPO, SAPO~\citep{gao2025sapo}, and GSPO with the GRPO loss type):
    $w_{it} = 1/(B\,|o_i|\,G)$;
  \item \emph{token-sum} (DAPO; CISPO with truncation bound $\varepsilon_{\max}\ge 1$; Dr.~GRPO; TRL's
    \texttt{bnpo} loss type):
    $w_{it} = 1/N_{\text{step}}$ (DAPO), $\min(1,\varepsilon_{\max})/N_{\text{step}}$ (CISPO), $1/(B\,L_{\max}\,G)$
    (Dr.~GRPO) and $1/(N_{\text{micro}}\,G)$ (\texttt{bnpo}).
\end{itemize}
With a bound below one, CISPO stays in the token-sum class, and its gradient is $\varepsilon_{\max}$ times DAPO's. This is
the library's default, where $\varepsilon_{\max}$ is 0.2; this study sets it to 5. The weights are those of a single training process. Here $B$ is the number of completions in a
micro-batch, $G$ the gradient-accumulation count, $|o_i|$ the length of completion $i$,
$L_{\max}$ the completion cap, and $N$ the number of completion tokens in the optimizer step or micro-batch.
\end{proposition}

\begin{proof}[Proof sketch]
No optimizer step falls between sampling and scoring, so the policy that sampled the completions is the policy being
updated, and every importance ratio $\rho$ is one. At $\rho=1$ no clipping bound is active and
$\nabla_\theta\rho=\nabla_\theta\log\pi_\theta$, so the clipped and the unclipped term have the same gradient. GSPO
takes one ratio per completion, whose gradient is the mean of the token gradients. SAPO replaces the clip by a smooth
function of the ratio whose slope at one is one. CISPO weights the log-probability by the truncated ratio, held
constant, which is $\min(1,\varepsilon_{\max})$. What remains of each loss is its own average over tokens and
completions, which gives the weights. The released test below checks each case against the library's code.
\end{proof}

The registration stated the proposition for every gradient-accumulation count that is a multiple of the steps per
generation. With a larger multiple the ratio is still one, but DAPO and CISPO then divide by a multiple of the token count
of each completion's own generation batch, so their weight is no longer $1/N_{\text{step}}$. We therefore state it for
equal counts.

Within a class the variants differ only by a scalar that is constant per step or per micro-batch, and the clipping
bounds have no effect. Two further identities hold under the same conditions, except that each method keeps its own advantages, and that RLOO also
needs dropout switched off, because its trainer computes the old log-probabilities in a pass of its own. RLOO~\citep{kool2019buy,ahmadian2024back} is a constant multiple of Dr.~GRPO with unscaled advantages; that the advantages
of these two methods agree up to a factor is already in the Dr.~GRPO paper~\citep{liu2025drgrpo}. REINFORCE++ with a baseline~\citep{hu2025reinforcepp} is
GRPO with batch-level advantage scaling, up to one scalar per batch: the library divides by the standard deviation of the
raw rewards, the method by that of the centred ones. ``The same gradient up to a scale'' is not ``the same run''.
Adam~\citep{kingma2015adam} absorbs a constant scale, but not one that varies between steps, and not when gradient-norm
clipping acts on only some of the steps, or in only one of the two runs. The two classes also
weight sequences differently: the sequence-mean class gives every completion the same total weight, while the
token-sum class weights long completions more. For equal advantages, the proposition therefore leaves two ways of
weighting the completions. It does not say that runs of the token-sum class behave alike, because their scales can vary
between steps (DAPO and CISPO) or between micro-batches (\texttt{bnpo}). Outside its assumptions the variants keep their own differences: DAPO refills zero-variance
groups and masks truncated completions, and GRPO scales its advantages while Dr.~GRPO does not.

\begin{figure}[t]
\centering
\input{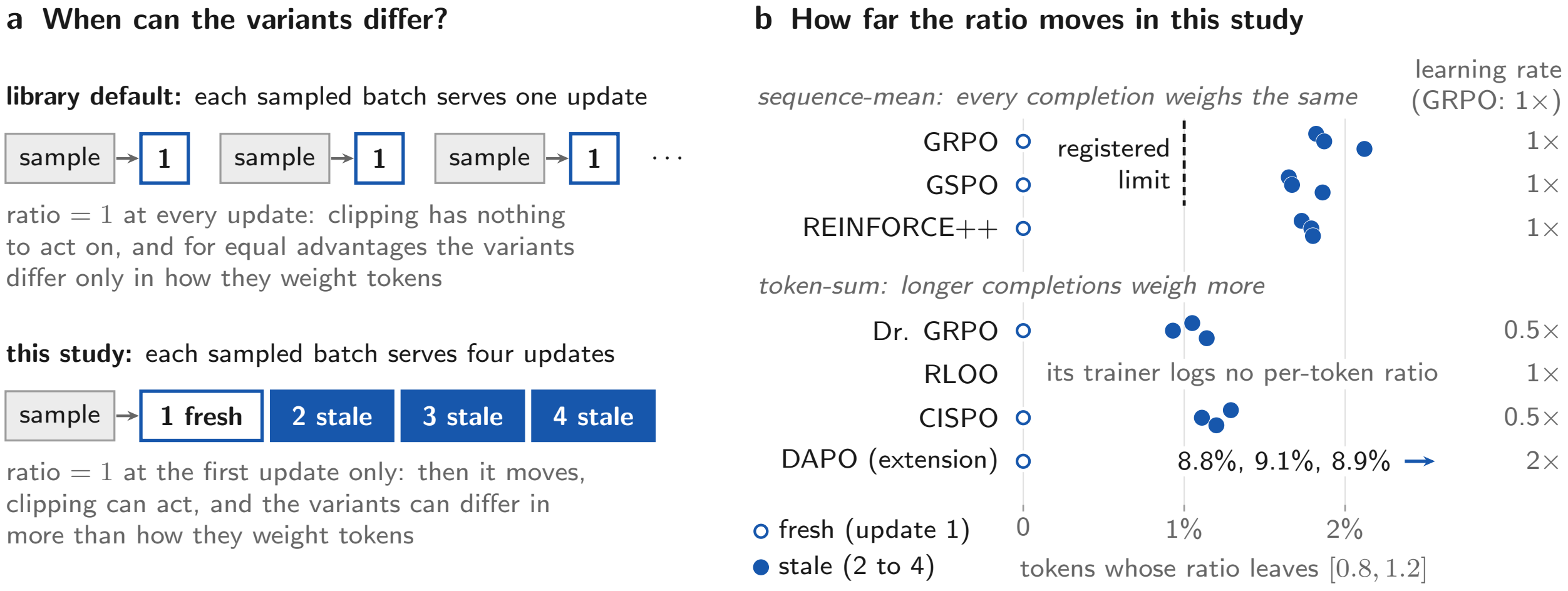}
\caption{\textbf{One update per batch, equal advantages: GRPO variants differ only in their token weights.} (a)~The importance ratio
compares the policy in training with the one that sampled the completions, so it is one at a batch's first update. (b)~The share
of tokens whose ratio leaves $[0.8, 1.2]$ (run medians) for Qwen3-1.7B on GoEmotions; a filled dot is one run, an open ring all
three. Beyond the dashed limit, the registered prediction that GRPO and GSPO are nearly equivalent could not be tested; this
says nothing about scores.}
\label{fig:audit}
\end{figure}

\paragraph{In our earlier runs the ratio was one.}
The earlier runs (Section~\ref{sec:earlier}) used each generation batch once, on policy. The ratio was therefore one
throughout, as in Proposition~\ref{prop:collapse}. Their
main recipe also had a KL term ($\beta=0.04$), which the proposition leaves out; it adds a term to the gradient but does
not change the ratio. A batch held eight completions, and for Llama-3.2-1B, the model of most of those runs,
all eight answered one prompt. The batch was then also the group, and for that reason two of the variants tried on this model were no-ops. Our
own reweighting of each prompt's advantages towards rare labels then rescaled the batch to its old mean absolute
advantage, which undoes a weight that the whole batch shares. (One run left the rescaling out; there the weight did change
the size of the gradient from step to step.) AVSPO~\citep{he2026avspo} adds virtual reward samples to a group whose rewards
are all equal; our adaptation placed them at the batch mean, which here is that same reward, so the advantages stayed zero.
Apart from the one run, we treat the results of these variants as no-ops, not as findings about the methods.

\paragraph{The registered topology breaks the conditions on purpose.}
In this study a generation batch of 32 prompts is consumed over four optimizer steps, so the ratio departs from one
on all but the first step of each generation batch. The variants can then differ; the diagnostics below measure how
far the ratio moves. Two settings remove differences that are unrelated to the variants: dropout is disabled, so the
policy that sampled a completion and the policy that scores it are the same function, and no KL term is added to the
loss. Every run logs the gradient norm and how often it was clipped. It also logs the spread of the log-ratio and the
shares of tokens clipped from below and from above, separately for \emph{fresh} completions, used at the first step
after generation, and for \emph{stale} ones, used at a later step (Figure~\ref{fig:audit}b shows
the share of tokens whose ratio leaves $[0.8, 1.2]$; Table~\ref{tab:gen-audit} adds the spread and RLOO's values). RLOO's trainer forms one
ratio per completion, so its spread and shares count completions, not tokens.

\paragraph{A released gradient test.}
We release a CPU test that checks the proposition against the library's own loss computation, not against a
re-implementation. For each loss type it builds the same small batch and compares gradients, not loss values, since
two losses with equal values can have different gradients. It checks four things:
\begin{enumerate}
  \item at ratio one, the gradients within a class are equal up to the predicted scalar, and RLOO's is a constant multiple
    of Dr.~GRPO's;
  \item CISPO's gradient equals DAPO's only when $\varepsilon_{\max}\ge 1$; below one it is $\varepsilon_{\max}$ times as
    large;
  \item the classes differ by the predicted length weighting;
  \item once the old log-probabilities are perturbed, GRPO separates from GSPO and SAPO, and DAPO from CISPO.
\end{enumerate}
It also checks the identity for REINFORCE++ stated above. The test needs no GPU and no model download. Rerun after a library update, it fails if any of these identities has
changed.

\paragraph{A registered near-equivalence prediction.}
Before any variant was trained, we registered which pairs should behave alike in the registered topology, and when.
The proposition implies near-equivalence close to ratio one, but only within a class and only for advantages that
agree up to a constant. That leaves three pairs: GRPO and GSPO; Dr.~GRPO and RLOO; and DAPO and CISPO. A pair is
eligible only if two conditions hold. First, both variants run at the same learning rate, since Adam absorbs a
constant scale only at one rate. Second, two run medians on stale completions stay below their limits in every run of
both variants: the share of tokens whose ratio lies outside $[0.8, 1.2]$ below 0.01, and the 95th percentile of the
absolute log-ratio below 0.05. An eligible pair
reads ``falsified'' if its interval excludes zero; otherwise it reads ``equivalent within 0.04 Macro-F1'' if the
interval lies inside $\pm 0.04$, and ``inconclusive'' if it does not. The margin of 0.04 is twice the smallest effect
of interest. The registration makes no prediction for a pair that is not eligible. It left some cases open. Rulings
filed before any test metric was computed, but after the development scores on which GSPO had been selected over GRPO were
known, settled them (Appendix~\ref{app:registration}): ``falsified'' takes precedence; a
pair that fails the seed-share guard (Section~\ref{sec:design}) reads ``inconclusive''; and with no eligible pair the
whole prediction reads ``not tested'', neither confirmed nor falsified, where the registration's remaining word was
``inconclusive''.
\begin{itemize}
  \item Dr.~GRPO and RLOO are ineligible: the registered learning-rate check moved Dr.~GRPO to half the shared rate.
  \item DAPO and CISPO cannot be compared, because DAPO did not run as registered; its extension arm is descriptive
    and cannot stand in for it.
\end{itemize}
That leaves GRPO and GSPO, which train at the same rate, and this pair is not eligible either. Most tokens stay close to ratio one: in all six runs, the median 95th-percentile absolute log-ratio is well below its
limit (Table~\ref{tab:gen-audit}). But about two tokens in a hundred move beyond the band $[0.8, 1.2]$, where the limit is one in a hundred, so no run
passes (Figure~\ref{fig:audit}, Table~\ref{tab:gen-pg}). These diagnostics are per token, as the registered rule
asks. GSPO's loss uses one ratio per completion and clips it to a much narrower band (Section~\ref{sec:design}). The rule does not look at that ratio, which moves further from
one than the per-token ratios do; in the run medians, the clipping was active on a share of 0.125 to 0.156 of the stale
completions (exploratory; Table~\ref{tab:gen-audit}).

With no eligible pair, the prediction reads not tested. The eligibility rule was fixed before any diagnostic was read; a
pair that fails it leaves the prediction untested, neither confirmed nor falsified. The strict rule cuts both ways: it keeps a claim
of equivalence from resting on runs whose ratios drifted, but it also shields the prediction from being falsified. When
the rule's exact reading was fixed, we already knew the development scores on which GSPO had been selected over GRPO
(Appendix~\ref{app:registration}).
Proposition~\ref{prop:collapse} itself is about gradients at ratio one: the gradient test checks it, and no comparison of
these runs could. The registered bound on the differences among the six variants that ran as registered is in
Section~\ref{sec:breadth}.

\paragraph{In short.}
As long as a generation batch serves a single update, the gradients of the GRPO-family variants differ, for equal advantages,
only in how they weight tokens and completions, so comparing two of them can say little. In this study each batch serves four updates; the ratio moves
on the last three, and there the variants can differ.

\Needspace{14\baselineskip}
\section{Does RL beat matched supervision?}
\label{sec:results}

\begin{figure}[t]
\centering
\definecolor{figink}{HTML}{191919}%
\definecolor{figsoft}{HTML}{666666}%
\definecolor{figpale}{HTML}{9C9C9C}%
\definecolor{figgrid}{HTML}{E1E1E1}%
\definecolor{figband}{HTML}{ECECEC}%
\definecolor{figrl}{HTML}{1757AC}%
\definecolor{figrlpale}{HTML}{84B9F3}%
\definecolor{figsft}{HTML}{F47230}%
\definecolor{figenc}{HTML}{00B894}%
\begin{tikzpicture}
\node[anchor=base west,inner sep=0pt,align=left,font=\small\sffamily\bfseries,text=figink] at (0.000,6.150) {a};
\node[anchor=base west,inner sep=0pt,align=left,font=\footnotesize\sffamily\bfseries,text=figink] at (0.380,6.150) {RL minus matched SFT, five ways: undecided};
\node[anchor=base west,inner sep=0pt,align=left,font=\small\sffamily\bfseries,text=figink] at (12.620,6.150) {b};
\node[anchor=base west,inner sep=0pt,align=left,font=\footnotesize\sffamily\bfseries,text=figink] at (13.000,6.150) {Seed share};
\draw[figink,line width=1.1pt,dash pattern=on 2.5pt off 1.5pt] (5.950,5.720) -- (6.370,5.720);
\node[anchor=west,inner sep=0pt,align=left,font=\scriptsize\sffamily,text=figsoft] at (6.490,5.720) {$t$-interval};
\draw[figpale,line width=3.6pt] (8.300,5.720) -- (8.720,5.720);
\node[anchor=west,inner sep=0pt,align=left,font=\scriptsize\sffamily,text=figsoft] at (8.840,5.720) {bootstrap (too narrow)};
\fill[figband] (8.367,2.600) rectangle (9.900,5.450);
\draw[figpale,line width=0.5pt] (5.300,0.550) -- (5.300,0.480);
\node[anchor=north,inner sep=0pt,align=left,font=\scriptsize\sffamily,text=figsoft] at (5.300,0.420) {$-$0.10};
\draw[figpale,line width=0.5pt] (7.217,0.550) -- (7.217,0.480);
\node[anchor=north,inner sep=0pt,align=left,font=\scriptsize\sffamily,text=figsoft] at (7.217,0.420) {$-$0.05};
\draw[figpale,line width=0.5pt] (9.133,0.550) -- (9.133,0.480);
\node[anchor=north,inner sep=0pt,align=left,font=\scriptsize\sffamily,text=figsoft] at (9.133,0.420) {0};
\draw[figpale,line width=0.5pt] (11.050,0.550) -- (11.050,0.480);
\node[anchor=north,inner sep=0pt,align=left,font=\scriptsize\sffamily,text=figsoft] at (11.050,0.420) {+0.05};
\draw[figsft,line width=1.3pt] (9.133,0.550) -- (9.133,5.450);
\node[anchor=north,inner sep=0pt,align=left,font=\scriptsize\sffamily,text=figsoft] at (8.750,0.020) {difference (0: matched SFT)};
\node[anchor=west,inner sep=0pt,align=left,font=\scriptsize\sffamily\bfseries,text=figink] at (0.000,4.750) {Macro-F1 (main comparison,\\confirmatory)};
\node[anchor=east,inner sep=0pt,align=left,font=\scriptsize\sffamily,text=figsoft] at (5.050,4.750) {95\%};
\draw[figpale,line width=5.0pt] (7.607,4.750) -- (10.263,4.750);
\draw[figink,line width=1.4pt,dash pattern=on 2.5203pt off 1.5122pt] (7.181,4.750) -- (10.530,4.750);
\fill[white] (8.856,4.750) circle (0.165);
\filldraw[draw=figink,fill=white,line width=0.8pt,line join=round] (8.856,4.750) circle (0.116);
\fill[white] (9.221,5.010) circle (0.060);
\filldraw[draw=figink,fill=figink,line width=0.8pt,line join=round] (9.221,5.010) circle (0.045);
\fill[white] (9.268,5.100) circle (0.060);
\filldraw[draw=figink,fill=figink,line width=0.8pt,line join=round] (9.268,5.100) circle (0.045);
\fill[white] (8.078,5.010) circle (0.060);
\filldraw[draw=figink,fill=figink,line width=0.8pt,line join=round] (8.078,5.010) circle (0.045);
\fill[figband] (13.000,4.620) rectangle (15.600,4.880);
\fill[figsoft] (13.000,4.620) rectangle (14.610,4.880);
\node[anchor=west,inner sep=0pt,align=left,font=\scriptsize\sffamily,text=figink] at (15.720,4.750) {0.62};
\node[anchor=west,inner sep=0pt,align=left,font=\scriptsize\sffamily,text=figink] at (0.000,3.750) {the same, labels held fixed};
\node[anchor=east,inner sep=0pt,align=left,font=\scriptsize\sffamily,text=figsoft] at (5.050,3.750) {95\%};
\draw[figpale,line width=3.6pt] (7.930,3.750) -- (9.761,3.750);
\draw[figink,line width=1.1pt,dash pattern=on 2.5203pt off 1.5122pt] (7.181,3.750) -- (10.530,3.750);
\fill[white] (8.856,3.750) circle (0.135);
\filldraw[draw=figink,fill=white,line width=0.8pt,line join=round] (8.856,3.750) circle (0.086);
\fill[white] (9.221,4.010) circle (0.060);
\filldraw[draw=figink,fill=figink,line width=0.8pt,line join=round] (9.221,4.010) circle (0.045);
\fill[white] (9.268,4.100) circle (0.060);
\filldraw[draw=figink,fill=figink,line width=0.8pt,line join=round] (9.268,4.100) circle (0.045);
\fill[white] (8.078,4.010) circle (0.060);
\filldraw[draw=figink,fill=figink,line width=0.8pt,line join=round] (8.078,4.010) circle (0.045);
\fill[figband] (13.000,3.620) rectangle (15.600,3.880);
\fill[figsoft] (13.000,3.620) rectangle (15.053,3.880);
\node[anchor=west,inner sep=0pt,align=left,font=\scriptsize\sffamily,text=figink] at (15.720,3.750) {0.79};
\node[anchor=west,inner sep=0pt,align=left,font=\scriptsize\sffamily,text=figink] at (0.000,2.900) {the same, decoded by sampling\\(descriptive)};
\node[anchor=east,inner sep=0pt,align=left,font=\scriptsize\sffamily,text=figsoft] at (5.050,2.900) {95\%};
\draw[figpale,line width=3.6pt] (7.436,2.900) -- (9.858,2.900);
\draw[figink,line width=1.1pt,dash pattern=on 2.5251pt off 1.5150pt] (6.682,2.900) -- (10.604,2.900);
\fill[white] (8.643,2.900) circle (0.135);
\filldraw[draw=figink,fill=white,line width=0.8pt,line join=round] (8.643,2.900) circle (0.086);
\fill[white] (9.133,3.160) circle (0.060);
\filldraw[draw=figink,fill=figink,line width=0.8pt,line join=round] (9.133,3.160) circle (0.045);
\fill[white] (9.063,3.250) circle (0.060);
\filldraw[draw=figink,fill=figink,line width=0.8pt,line join=round] (9.063,3.250) circle (0.045);
\fill[white] (7.732,3.160) circle (0.060);
\filldraw[draw=figink,fill=figink,line width=0.8pt,line join=round] (7.732,3.160) circle (0.045);
\fill[figband] (13.000,2.770) rectangle (15.600,3.030);
\fill[figsoft] (13.000,2.770) rectangle (14.776,3.030);
\node[anchor=west,inner sep=0pt,align=left,font=\scriptsize\sffamily,text=figink] at (15.720,2.900) {0.68};
\node[anchor=west,inner sep=0pt,align=left,font=\scriptsize\sffamily,text=figink] at (0.000,1.850) {example-based Jaccard};
\node[anchor=east,inner sep=0pt,align=left,font=\scriptsize\sffamily,text=figsoft] at (5.050,1.850) {97.5\%};
\draw[figpale,line width=3.6pt] (7.521,1.850) -- (9.554,1.850);
\draw[figink,line width=1.1pt,dash pattern=on 2.4727pt off 1.4836pt] (5.578,1.850) -- (11.644,1.850);
\fill[white] (8.611,1.850) circle (0.135);
\filldraw[draw=figink,fill=white,line width=0.8pt,line join=round] (8.611,1.850) circle (0.086);
\fill[white] (9.072,2.110) circle (0.060);
\filldraw[draw=figink,fill=figink,line width=0.8pt,line join=round] (9.072,2.110) circle (0.045);
\fill[white] (7.634,2.110) circle (0.060);
\filldraw[draw=figink,fill=figink,line width=0.8pt,line join=round] (7.634,2.110) circle (0.045);
\fill[white] (9.127,2.200) circle (0.060);
\filldraw[draw=figink,fill=figink,line width=0.8pt,line join=round] (9.127,2.200) circle (0.045);
\fill[figband] (13.000,1.720) rectangle (15.600,1.980);
\fill[figsoft] (13.000,1.720) rectangle (15.058,1.980);
\node[anchor=west,inner sep=0pt,align=left,font=\scriptsize\sffamily,text=figink] at (15.720,1.850) {0.79};
\node[anchor=west,inner sep=0pt,align=left,font=\scriptsize\sffamily,text=figink] at (0.000,1.000) {micro-F1};
\node[anchor=east,inner sep=0pt,align=left,font=\scriptsize\sffamily,text=figsoft] at (5.050,1.000) {97.5\%};
\draw[figpale,line width=3.6pt] (7.289,1.000) -- (9.449,1.000);
\draw[figink,line width=1.1pt,dash pattern=on 2.4724pt off 1.4835pt] (5.560,1.000) -- (11.486,1.000);
\fill[white] (8.523,1.000) circle (0.135);
\filldraw[draw=figink,fill=white,line width=0.8pt,line join=round] (8.523,1.000) circle (0.086);
\fill[white] (8.984,1.260) circle (0.060);
\filldraw[draw=figink,fill=figink,line width=0.8pt,line join=round] (8.984,1.260) circle (0.045);
\fill[white] (7.568,1.260) circle (0.060);
\filldraw[draw=figink,fill=figink,line width=0.8pt,line join=round] (7.568,1.260) circle (0.045);
\fill[white] (9.017,1.350) circle (0.060);
\filldraw[draw=figink,fill=figink,line width=0.8pt,line join=round] (9.017,1.350) circle (0.045);
\fill[figband] (13.000,0.870) rectangle (15.600,1.130);
\fill[figsoft] (13.000,0.870) rectangle (14.931,1.130);
\node[anchor=west,inner sep=0pt,align=left,font=\scriptsize\sffamily,text=figink] at (15.720,1.000) {0.74};
\draw[figink,line width=0.9pt,dash pattern=on 2.5pt off 1.5pt] (14.300,0.550) -- (14.300,5.450);
\node[anchor=south,inner sep=0pt,align=left,font=\scriptsize\sffamily,text=figsoft] at (14.300,5.500) {limit};
\node[anchor=north,inner sep=0pt,align=left,font=\scriptsize\sffamily,text=figsoft] at (13.000,0.420) {0};
\node[anchor=north,inner sep=0pt,align=left,font=\scriptsize\sffamily,text=figsoft] at (14.300,0.420) {0.5};
\node[anchor=north,inner sep=0pt,align=left,font=\scriptsize\sffamily,text=figsoft] at (15.600,0.420) {1};
\node[anchor=north,inner sep=0pt,align=left,font=\scriptsize\sffamily,text=figsoft] at (14.300,0.020) {share of the variance};
\end{tikzpicture}%
\caption{\textbf{Every version of the main comparison is seed-dominated, and none decides.} (a)~RL (GSPO) minus matched SFT, Qwen3-1.7B
on GoEmotions' test split: three seeds (dots), their mean (ring), the $t$-interval over the seeds and the bootstrap over seeds,
rows and labels (row 2: labels held fixed), at the level shown; light band, for Macro-F1 only, $\pm$0.02, the smallest effect of
interest. (b)~Where seeds supply over half the variance, the bootstrap is too narrow, and a registered rule withholds
decisions unless both intervals exclude zero. Table~\ref{tab:primary} gives the numbers.}
\label{fig:checks}
\end{figure}
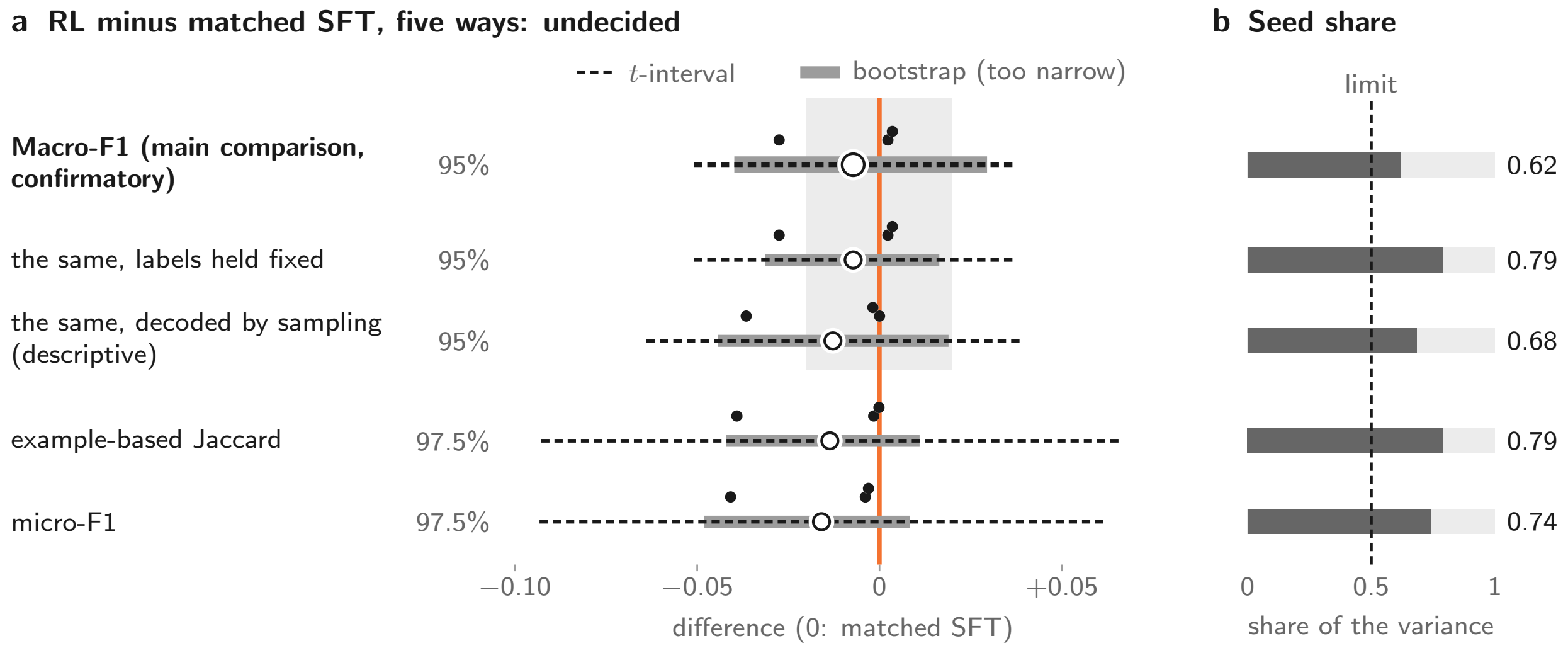

The confirmatory contrast leaves the question open. Its registered reading is:
\begin{quote}
\rlPOneReading
\end{quote}
On average, GSPO scores slightly below matched SFT (Figure~\ref{fig:main}). Seeds 1 and 2 favour GSPO by a few
thousandths of Macro-F1, and seed 3 favours matched SFT by 0.0275 (Table~\ref{tab:gen-main}). This spread between the
seeds makes up most of the bootstrap variance (Figure~\ref{fig:checks}, Table~\ref{tab:primary}), so the registered guard
withholds a decision, and we state no bound on the gain. In plain words, the contrast does not show that RL beats matched supervision, and it does not rule that out. The
registration fixed this paper's title for each possible reading, and it uses the words ``no detectable gain'' for a
seed-dominated contrast too; here they say only that no gain was shown.

The contrast was also less sensitive than the question needs, as the registration had said in advance. By the bootstrap's
spread alone, the smallest effect that it detects with 80\% power is 0.0476 Macro-F1, more than twice the smallest effect
of interest, and with 90\% power 0.0551. These values leave out the seed-share guard, which can only withhold a detection
and so lowers the sensitivity further.

\paragraph{How much did the second stage add?}
In Macro-F1, neither arm ends far from the warm start on average (Figure~\ref{fig:main}a): over the same three seeds, the warm start scores
\rlnum{arm.GE/W[1-3].macro_f1_gold_present}, matched SFT \rlnum{arm.GE/bar4/P1.macro_f1_gold_present} and GSPO
\rlnum{arm.GE/gspo/P1.macro_f1_gold_present}. On example-based Jaccard and micro-F1, both arms score below the warm start, and GSPO lowest. So on the test split GSPO
ends below its own starting point even on Jaccard, the metric inside its own reward.
All these scores are exploratory, and no registered test compares the two arms with the warm start
(Table~\ref{tab:gen-arms-ge}).

The first, supervised stage did the work: before it, the base model, zero-shot, scores \rlnum{arm.GE/zs.macro_f1_gold_present}
Macro-F1 (exploratory). A zero-shot baseline would therefore mislead. Measured against it, GSPO shows a large gain, but
matched SFT reaches \rlnum{A-14.6.delta} times that gain (95\% interval \rlnum{A-14.6.low} to \rlnum{A-14.6.high};
Table~\ref{tab:gen-ladder}). The interval includes 1, so this share does not show which arm gained more. On the other models and corpora, too,
the first stage moved the score further than either second stage did (exploratory; Figure~\ref{fig:breadth}).

\paragraph{Is the difference carried by a few labels?}
The registered checks cannot tell. With the 28 labels held fixed, a registered secondary, the contrast is still
seed-dominated (Figure~\ref{fig:checks}). Neither version rejects, so the registered test that would name the labels behind a gain or a loss does
not apply, and the combined reading that the registration defines is that of the confirmatory contrast. Leaving out one
label at a time does not change it: 0 of 28 single-label deletions change whether the 95\% interval excludes 0
(Table~\ref{tab:gen-loo}).

\paragraph{Does the answer change with the metric?}
No, it stays open. Even on example-based Jaccard, GSPO scores below matched SFT in each of the three seeds. In seeds 1
and 3 the gap is below 0.005, and seed 2 accounts for most of the mean difference. Micro-F1 shows the same pattern
(Figure~\ref{fig:checks}, Table~\ref{tab:gen-main}). In Macro-F1, seed 2 slightly favours GSPO, and it is seed 3 that favours matched SFT.
The Jaccard and micro-F1 contrasts form one secondary family, at 97.5\%, and both are seed-dominated, so we do
not claim a loss for RL either. A descriptive check that decodes both arms with the vendor's sampling settings gives a
similar picture: the mean difference is \rlnum{D-01.1.delta}, and it is seed-dominated too (Figure~\ref{fig:checks}).

\paragraph{What did RL change in the predictions?}
GSPO predicts slightly fewer labels per text than the warm start, \rlnum{arm.GE/gspo/P1.cardinality_pred} against
\rlnum{arm.GE/W[1-3].cardinality_pred}, while matched SFT predicts more, \rlnum{arm.GE/bar4/P1.cardinality_pred}; the gold
sets hold \rlnum{arm.GE/gspo/P1.cardinality_gold}. GSPO's micro-precision is nearly the same as that of matched SFT, and its
micro-recall is lower than that of the two others. The warm start has the highest micro-precision of the three. The form of
the answers is not the issue in any of the three arms: almost every answer can be parsed, none reaches the completion cap, and
fewer than 1\% name a label outside the label set. The values in this paragraph are exploratory
(Table~\ref{tab:gen-arms-ge}).

\paragraph{In short.}
The main comparison is undecided (seed-dominated): the three seeds disagree on the sign and supply most of the variance, so a gain of RL
over matched SFT is neither shown nor ruled out.

\section{Breadth: methods, models and corpora}
\label{sec:breadth}

\begin{figure}[t]
\centering
\input{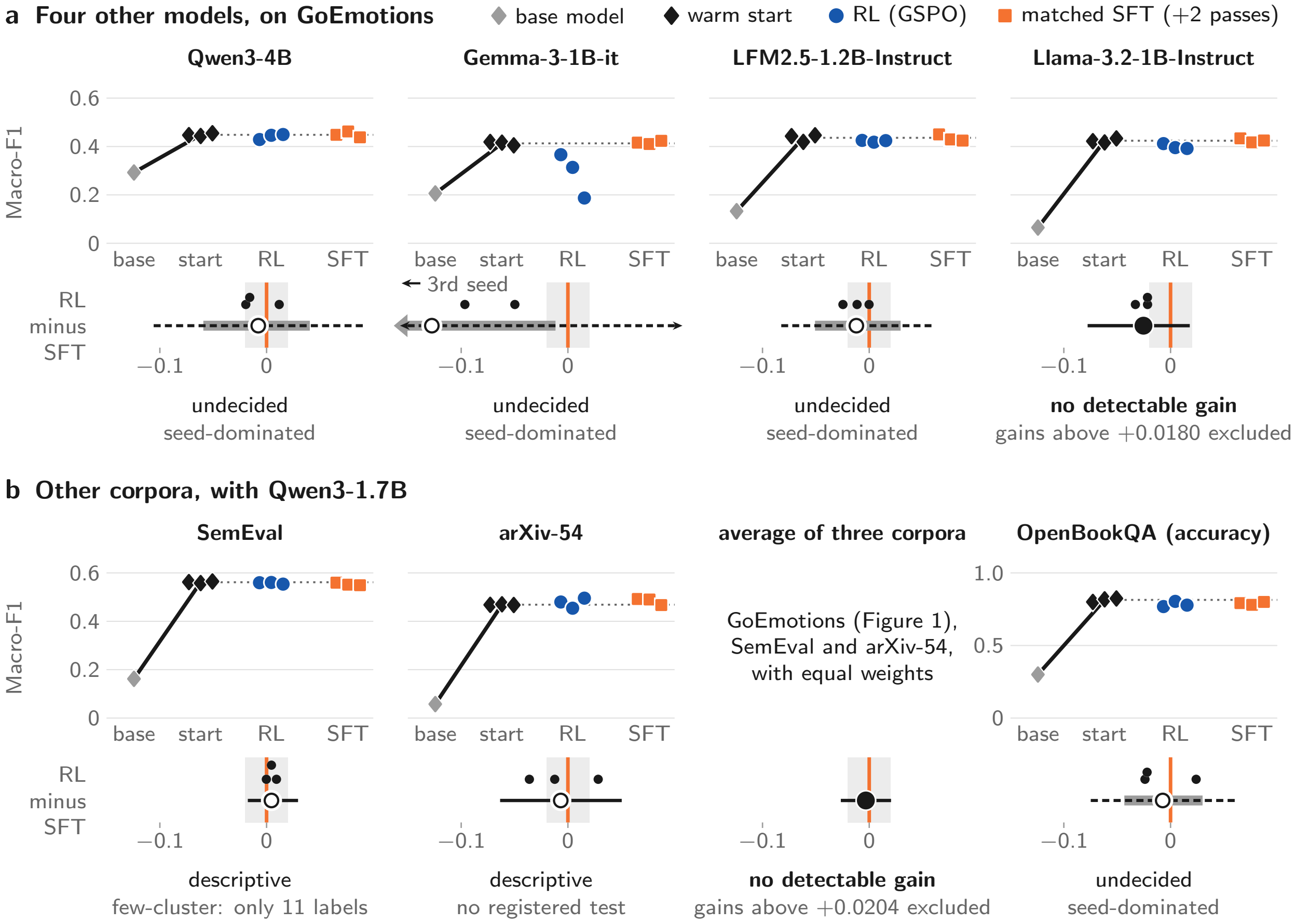}
\caption{\textbf{On other models and corpora: no detectable gain, or no decision.} Upper plots: each mark is one test-split run, the
dotted line the warm start's mean (exploratory). Lower strips, as in Figure~\ref{fig:checks}: RL minus matched SFT, with
bootstrap intervals at 99\% (a) or 95\% (b) over seeds, rows and, except for accuracy, labels; where the seeds dominate, they are
too narrow (grey), with a $t$-interval over the seeds (dashed, same level); arrows: beyond the axis. A filled mean is decided by a registered
test, an open one decides nothing.}
\label{fig:breadth}
\end{figure}

\begin{figure}[t]
\centering
\definecolor{figink}{HTML}{191919}%
\definecolor{figsoft}{HTML}{666666}%
\definecolor{figpale}{HTML}{9C9C9C}%
\definecolor{figgrid}{HTML}{E1E1E1}%
\definecolor{figband}{HTML}{ECECEC}%
\definecolor{figrl}{HTML}{1757AC}%
\definecolor{figrlpale}{HTML}{84B9F3}%
\definecolor{figsft}{HTML}{F47230}%
\definecolor{figenc}{HTML}{00B894}%
\begin{tikzpicture}
\draw[figgrid,line width=0.4pt] (4.500,0.950) -- (4.500,5.300);
\node[anchor=north,inner sep=0pt,align=left,font=\scriptsize\sffamily,text=figsoft] at (4.500,0.820) {0};
\draw[figgrid,line width=0.4pt] (5.793,0.950) -- (5.793,5.300);
\node[anchor=north,inner sep=0pt,align=left,font=\scriptsize\sffamily,text=figsoft] at (5.793,0.820) {0.1};
\draw[figgrid,line width=0.4pt] (7.087,0.950) -- (7.087,5.300);
\node[anchor=north,inner sep=0pt,align=left,font=\scriptsize\sffamily,text=figsoft] at (7.087,0.820) {0.2};
\draw[figgrid,line width=0.4pt] (8.380,0.950) -- (8.380,5.300);
\node[anchor=north,inner sep=0pt,align=left,font=\scriptsize\sffamily,text=figsoft] at (8.380,0.820) {0.3};
\draw[figgrid,line width=0.4pt] (9.674,0.950) -- (9.674,5.300);
\node[anchor=north,inner sep=0pt,align=left,font=\scriptsize\sffamily,text=figsoft] at (9.674,0.820) {0.4};
\draw[figsoft,line width=0.9pt,dash pattern=on 0.8pt off 1.6pt] (5.060,0.950) -- (5.060,5.450);
\node[anchor=base west,inner sep=0pt,align=left,font=\scriptsize\sffamily,text=figsoft] at (5.010,5.570) {ignoring the text: 0.043};
\node[anchor=north,inner sep=0pt,align=left,font=\scriptsize\sffamily,text=figsoft] at (7.087,0.420) {Macro-F1};
\node[anchor=base west,inner sep=0pt,align=left,font=\scriptsize\sffamily,text=figsoft] at (10.750,5.570) {compared with};
\node[anchor=base west,inner sep=0pt,align=left,font=\scriptsize\sffamily,text=figsoft] at (12.800,5.570) {difference};
\node[anchor=west,inner sep=0pt,align=left,font=\footnotesize\sffamily\bfseries,text=figink] at (0.000,5.600) {Rewards without labels};
\node[anchor=west,inner sep=0pt,align=left,font=\scriptsize\sffamily,text=figink] at (0.150,4.940) {majority vote of the model's\\own samples (TTRL-style)};
\draw[figgrid,line width=0.4pt] (4.500,4.940) -- (10.450,4.940);
\draw[figink,line width=1.3pt] (10.113,4.570) -- (10.113,5.310);
\draw[figink,line width=1.3pt] (9.203,4.570) -- (9.203,5.310);
\fill[white] (10.115,5.187) -- (10.209,5.070) -- (10.115,4.953) -- (10.020,5.070) -- cycle;
\filldraw[draw=figink,fill=figink,line width=0.8pt,line join=round] (10.115,5.161) -- (10.188,5.070) -- (10.115,4.979) -- (10.041,5.070) -- cycle;
\fill[white] (10.070,5.057) -- (10.164,4.940) -- (10.070,4.823) -- (9.975,4.940) -- cycle;
\filldraw[draw=figink,fill=figink,line width=0.8pt,line join=round] (10.070,5.031) -- (10.143,4.940) -- (10.070,4.849) -- (9.996,4.940) -- cycle;
\fill[white] (10.153,4.927) -- (10.247,4.810) -- (10.153,4.693) -- (10.058,4.810) -- cycle;
\filldraw[draw=figink,fill=figink,line width=0.8pt,line join=round] (10.153,4.901) -- (10.226,4.810) -- (10.153,4.719) -- (10.079,4.810) -- cycle;
\fill[white] (9.427,5.070) circle (0.105);
\filldraw[draw=figrl,fill=figrl,line width=0.8pt,line join=round] (9.427,5.070) circle (0.070);
\fill[white] (8.960,4.940) circle (0.105);
\filldraw[draw=figrl,fill=figrl,line width=0.8pt,line join=round] (8.960,4.940) circle (0.070);
\fill[white] (9.221,4.810) circle (0.105);
\filldraw[draw=figrl,fill=figrl,line width=0.8pt,line join=round] (9.221,4.810) circle (0.070);
\node[anchor=west,inner sep=0pt,align=left,font=\scriptsize\sffamily,text=figink] at (10.750,4.940) {the warm start};
\node[anchor=west,inner sep=0pt,align=left,font=\scriptsize\sffamily\bfseries,text=figink] at (12.800,5.120) {negative};
\node[anchor=west,inner sep=0pt,align=left,font=\scriptsize\sffamily,text=figink] at (12.800,4.760) {$-$0.0703 [$-$0.1321, $-$0.0122]};
\node[anchor=west,inner sep=0pt,align=left,font=\scriptsize\sffamily,text=figink] at (0.150,3.990) {the model's certainty in its\\own answer (Intuitor)};
\draw[figgrid,line width=0.4pt] (4.500,3.990) -- (10.450,3.990);
\draw[figink,line width=1.3pt] (10.113,3.620) -- (10.113,4.360);
\draw[figink,line width=1.3pt] (4.696,3.620) -- (4.696,4.360);
\fill[white] (10.115,4.237) -- (10.209,4.120) -- (10.115,4.003) -- (10.020,4.120) -- cycle;
\filldraw[draw=figink,fill=figink,line width=0.8pt,line join=round] (10.115,4.211) -- (10.188,4.120) -- (10.115,4.029) -- (10.041,4.120) -- cycle;
\fill[white] (10.070,4.107) -- (10.164,3.990) -- (10.070,3.873) -- (9.975,3.990) -- cycle;
\filldraw[draw=figink,fill=figink,line width=0.8pt,line join=round] (10.070,4.081) -- (10.143,3.990) -- (10.070,3.899) -- (9.996,3.990) -- cycle;
\fill[white] (10.153,3.977) -- (10.247,3.860) -- (10.153,3.743) -- (10.058,3.860) -- cycle;
\filldraw[draw=figink,fill=figink,line width=0.8pt,line join=round] (10.153,3.951) -- (10.226,3.860) -- (10.153,3.769) -- (10.079,3.860) -- cycle;
\fill[white] (4.584,4.120) circle (0.105);
\filldraw[draw=figrl,fill=figrl,line width=0.8pt,line join=round] (4.584,4.120) circle (0.070);
\fill[white] (4.841,3.990) circle (0.105);
\filldraw[draw=figrl,fill=figrl,line width=0.8pt,line join=round] (4.841,3.990) circle (0.070);
\fill[white] (4.664,3.860) circle (0.105);
\filldraw[draw=figrl,fill=figrl,line width=0.8pt,line join=round] (4.664,3.860) circle (0.070);
\node[anchor=west,inner sep=0pt,align=left,font=\scriptsize\sffamily,text=figink] at (10.750,3.990) {the warm start};
\node[anchor=west,inner sep=0pt,align=left,font=\scriptsize\sffamily\bfseries,text=figink] at (12.800,4.170) {negative};
\node[anchor=west,inner sep=0pt,align=left,font=\scriptsize\sffamily,text=figink] at (12.800,3.810) {$-$0.4187 [$-$0.5050, $-$0.3254]};
\node[anchor=west,inner sep=0pt,align=left,font=\footnotesize\sffamily\bfseries,text=figink] at (0.000,3.040) {Learned rewards};
\node[anchor=west,inner sep=0pt,align=left,font=\scriptsize\sffamily,text=figink] at (0.150,2.380) {learned reward, RL on\\the labelled rows};
\draw[figgrid,line width=0.4pt] (4.500,2.380) -- (10.450,2.380);
\draw[figink,line width=1.3pt] (9.977,2.010) -- (9.977,2.750);
\draw[figink,line width=1.3pt] (4.892,2.010) -- (4.892,2.750);
\fill[white] (9.697,2.510) circle (0.090);
\filldraw[draw=figrl,fill=white,line width=0.8pt,line join=round] (9.697,2.510) circle (0.056);
\fill[white] (10.262,2.380) circle (0.090);
\filldraw[draw=figrl,fill=white,line width=0.8pt,line join=round] (10.262,2.380) circle (0.056);
\fill[white] (9.971,2.250) circle (0.090);
\filldraw[draw=figrl,fill=white,line width=0.8pt,line join=round] (9.971,2.250) circle (0.056);
\fill[white] (4.543,2.510) circle (0.105);
\filldraw[draw=figrl,fill=figrl,line width=0.8pt,line join=round] (4.543,2.510) circle (0.070);
\fill[white] (4.556,2.380) circle (0.105);
\filldraw[draw=figrl,fill=figrl,line width=0.8pt,line join=round] (4.556,2.380) circle (0.070);
\fill[white] (5.577,2.250) circle (0.105);
\filldraw[draw=figrl,fill=figrl,line width=0.8pt,line join=round] (5.577,2.250) circle (0.070);
\node[anchor=west,inner sep=0pt,align=left,font=\scriptsize\sffamily,text=figink] at (10.750,2.380) {GRPO with\\gold reward};
\node[anchor=west,inner sep=0pt,align=left,font=\scriptsize\sffamily\bfseries,text=figink] at (12.800,2.560) {negative};
\node[anchor=west,inner sep=0pt,align=left,font=\scriptsize\sffamily,text=figink] at (12.800,2.200) {$-$0.3931 [$-$0.4870, $-$0.2989]};
\node[anchor=west,inner sep=0pt,align=left,font=\scriptsize\sffamily,text=figink] at (0.150,1.430) {learned reward, RL on\\the unlabelled pool};
\draw[figgrid,line width=0.4pt] (4.500,1.430) -- (10.450,1.430);
\draw[figink,line width=1.3pt] (10.113,1.060) -- (10.113,1.800);
\draw[figink,line width=1.3pt] (4.768,1.060) -- (4.768,1.800);
\fill[white] (10.115,1.677) -- (10.209,1.560) -- (10.115,1.443) -- (10.020,1.560) -- cycle;
\filldraw[draw=figink,fill=figink,line width=0.8pt,line join=round] (10.115,1.651) -- (10.188,1.560) -- (10.115,1.469) -- (10.041,1.560) -- cycle;
\fill[white] (10.070,1.547) -- (10.164,1.430) -- (10.070,1.313) -- (9.975,1.430) -- cycle;
\filldraw[draw=figink,fill=figink,line width=0.8pt,line join=round] (10.070,1.521) -- (10.143,1.430) -- (10.070,1.339) -- (9.996,1.430) -- cycle;
\fill[white] (10.153,1.417) -- (10.247,1.300) -- (10.153,1.183) -- (10.058,1.300) -- cycle;
\filldraw[draw=figink,fill=figink,line width=0.8pt,line join=round] (10.153,1.391) -- (10.226,1.300) -- (10.153,1.209) -- (10.079,1.300) -- cycle;
\fill[white] (5.018,1.560) circle (0.105);
\filldraw[draw=figrl,fill=figrl,line width=0.8pt,line join=round] (5.018,1.560) circle (0.070);
\fill[white] (4.556,1.430) circle (0.105);
\filldraw[draw=figrl,fill=figrl,line width=0.8pt,line join=round] (4.556,1.430) circle (0.070);
\fill[white] (4.729,1.300) circle (0.105);
\filldraw[draw=figrl,fill=figrl,line width=0.8pt,line join=round] (4.729,1.300) circle (0.070);
\node[anchor=west,inner sep=0pt,align=left,font=\scriptsize\sffamily,text=figink] at (10.750,1.430) {the warm start};
\node[anchor=west,inner sep=0pt,align=left,font=\scriptsize\sffamily\bfseries,text=figink] at (12.800,1.610) {negative};
\node[anchor=west,inner sep=0pt,align=left,font=\scriptsize\sffamily,text=figink] at (12.800,1.250) {$-$0.4132 [$-$0.4984, $-$0.3225]};
\end{tikzpicture}%
\caption{\textbf{Label-free and learned rewards scored below their registered comparators, each in one untuned recipe.} Each mark is one
run of Qwen3-1.7B on GoEmotions' test split (exploratory): filled circles are the arm, diamonds or open circles its comparator,
and a short upright bar marks each mean. The dotted line is the label-prior floor with tuned thresholds, which ignores the text
(one run, exploratory). Differences carry 97.5\% bootstrap intervals over seeds, rows and labels; all four arms took plain GRPO's
learning rate, unchecked.}
\label{fig:rewards}
\end{figure}
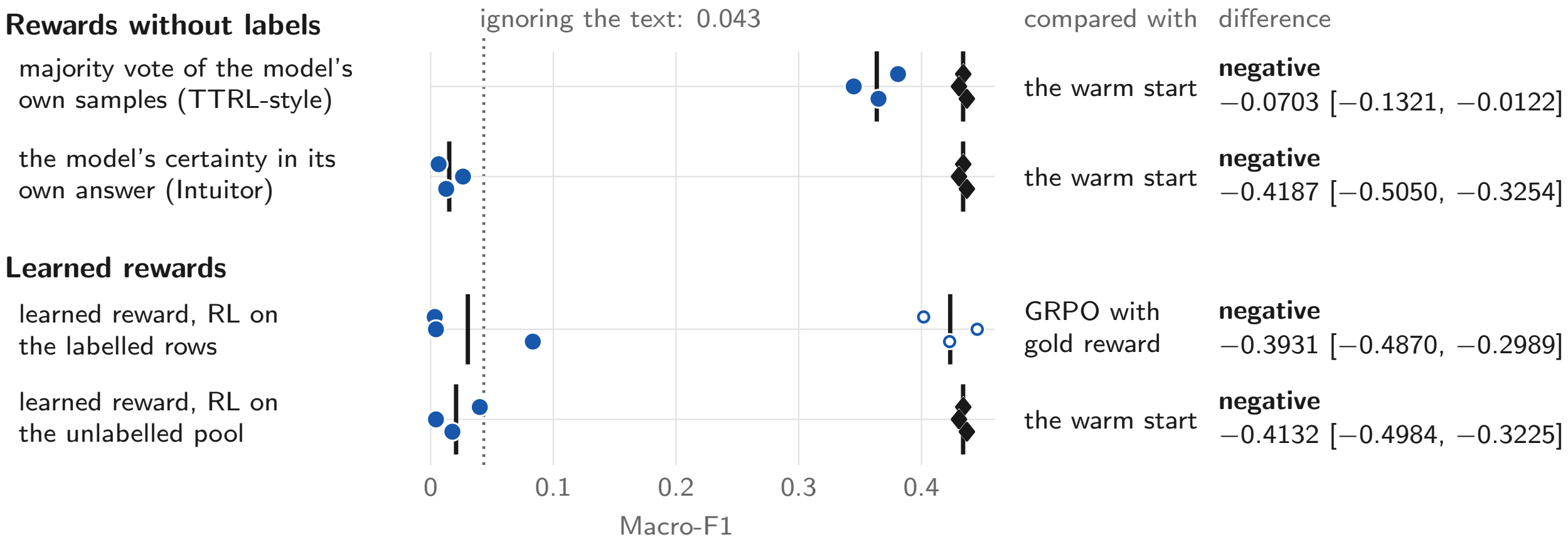

\begin{figure}[t]
\centering
\input{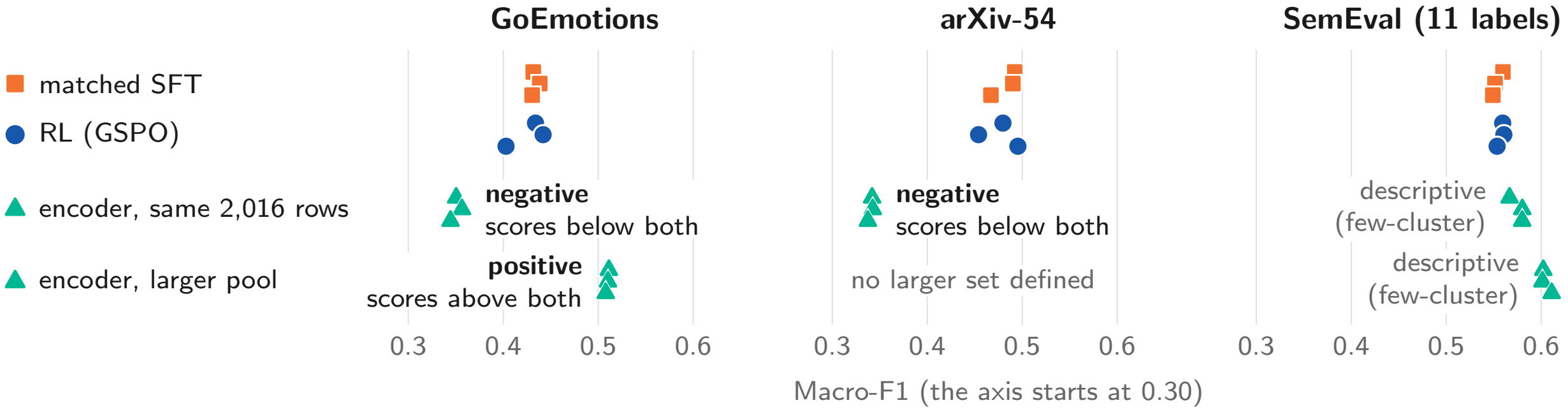}
\caption{\textbf{On the same rows, encoders score below both language-model arms on two corpora.} Each mark is one test-split run
(exploratory) of DeBERTa-v3-large or Qwen3-1.7B; three more encoder runs on the same arXiv-54 rows are only in
Table~\ref{tab:gen-arms-ax}. The words give the registered reading against both language-model arms; SemEval is descriptive
(few-cluster), because 11 labels are too few to resample reliably. The larger pool holds 35,283 rows on GoEmotions; neither
language-model arm was trained on it, and of these arms only the encoders use thresholds tuned on development data.}
\label{fig:encoders}
\end{figure}

The secondary contrasts give a mixed picture, and their comparators differ. Table~\ref{tab:breadth} lists the main ones with
their numbers, and Appendix~\ref{app:tables} all of them. Against matched SFT, GSPO shows no detectable gain on Llama-3.2-1B-Instruct or on the average of three
corpora; on the three other models and on OpenBookQA the contrast is seed-dominated (Figure~\ref{fig:breadth}). Self-play
shows no detectable gain over matched SFT either (Figure~\ref{fig:relatives}). Rewards without labels score below the warm start; in a
separate family, learned rewards score below plain GRPO or below the warm start (Figure~\ref{fig:rewards}). RL gains less
with thinking on than with thinking off (Figure~\ref{fig:thinking}). On GoEmotions and arXiv-54, an encoder trained on the
same rows scores below both language-model arms; on SemEval it scores above them (descriptive; few-cluster; 11 labels). On
GoEmotions, an encoder trained on many more rows scores above both (Figure~\ref{fig:encoders}).

\paragraph{Policy-gradient variants: the bound on their differences is wide.}
Six GRPO-family variants ran as registered. The simultaneous upper bound on the largest absolute Macro-F1 difference
among them is \rlnum{A-08.1.delta} (Table~\ref{tab:gen-pg} gives its level), so sizeable differences between the variants remain possible. The bound covers all their
15 pairs and includes the selection seed. It may also be too small: eleven of the pairs are seed-dominated, among them the
pair that sets the bound, GRPO and RLOO, and such intervals are too narrow. The bound compares the variants as tuned: Dr.~GRPO and CISPO train at half the
learning rate of the other four. DAPO did not run as registered, for an engineering reason, and its descriptive extension
arm is not part of the bound. The near-equivalence prediction reads not tested, because no pair was eligible
(Section~\ref{sec:audit}, Table~\ref{tab:gen-pg}).

\paragraph{Credit granularity: no detectable gain from reward-to-go.}
One credit arm gives each token only the credit of the labels decided at or after it; the other gives every token the
total. The first shows no detectable gain over the second, and gains above \rlnum{A-10.1.high} are excluded at 95\% (a
registered secondary; Table~\ref{tab:gen-methods}). Each arm trains at its own checked learning rate, so this compares two
tuned methods, not two credit rules at one rate.

\paragraph{Self-play, preference and rejection sampling: no detectable gain for self-play.}
SPIN has a registered secondary contrast with matched SFT. It shows no detectable gain, and gains above
\rlnum{A-17.1.high} are excluded at 95\%. The five preference methods and the two rejection-sampling methods have no
registered test. Their differences from matched SFT are exploratory (descriptive; not paired by seed) and lie between
\rlnum{D-11.3.delta} and \rlnum{D-11.4.delta}; Figure~\ref{fig:relatives} and
Table~\ref{tab:breadth} give each with its interval. None of the eight
contrasts is paired, because these arms were read at seeds 0 to 2 and four-epoch matched SFT at seeds 1 to 3. For SPIN
this is a listed deviation: the registration planned seeds 0 to 2 for both arms (Table~\ref{tab:deviations}). Online DPO
did not run, for an engineering reason, so the preference methods are reported without it.

\paragraph{Rewards without labels scored below the warm start.}
The two label-free arms start from the warm start and train on the unlabelled pool. A registered secondary family of two
compares them with that warm start at 97.5\% (Figure~\ref{fig:rewards}). Both read negative, and both observed differences exceed the smallest effect
of interest: \rlnum{A-15.1.delta} when the reward is agreement with a label-by-label majority vote of the model's own samples,
and \rlnum{A-15.2.delta} when it is the model's certainty in its own answer. At the same seeds, 0 to 2, the warm start scores
\rlnum{arm.GE/W[0-2].macro_f1_gold_present} (exploratory; Table~\ref{tab:gen-arms-ge}; Section~\ref{sec:results} averages it
over seeds 1 to 3). Both arms took plain GRPO's learning rate without a check of their own, so we cannot say how much of these
differences comes from the reward and how much from the setting. The certainty arm's mean score is near zero, below even that of the label-prior floor with tuned thresholds, which ignores the text (exploratory;
Table~\ref{tab:gen-arms-ge}). It is the outcome of one untuned recipe, not a finding about
certainty as a reward.

A second family of two, also at 97.5\%, asks whether the number of predicted labels per text changed. Both of its
contrasts are seed-dominated, so it decides nothing (Table~\ref{tab:gen-lf}). With the certainty reward the three runs
predicted between about 4 and 11 labels per text, where the warm start predicts about one (exploratory). They differ so much from one another
that three seeds cannot support a decision.

\paragraph{Learned rewards scored below their comparators.}
This family is separate from the label-free one, because its reward models were trained on the labelled rows. Its two
contrasts, a registered secondary family at 97.5\%, both read negative (Figure~\ref{fig:rewards}), and both observed differences again exceed the
smallest effect of interest. GRPO with a learned reward scores lower than GRPO with the gold reward
(\rlnum{A-22.1.delta}), and pool RL, which trains on unlabelled texts with a learned reward, scores lower than the warm
start (\rlnum{A-22.2.delta}). Both arms' mean scores are near zero, below even that of the same label-prior floor (exploratory; Table~\ref{tab:gen-arms-ge}).
These arms too took plain GRPO's learning rate unchecked, so this is the outcome of one untuned recipe, not a finding about
learned rewards in general. Where the best and the worst of eight sampled answers to a development text clearly differed, the reward models of these two
arms scored the better one higher in little more than half of the cases, averaged over three seeds; guessing gives one half (Appendix~\ref{app:dev}; descriptive). In a descriptive comparison, pool RL scores higher when the reward model's backbone is kept frozen
than when its LoRA adapter is trained along with its scoring head, by \rlnum{D-05.2.delta} (Table~\ref{tab:gen-ver}; we did not investigate the cause). Even so, the frozen-backbone arm scores below the warm
start (exploratory; Table~\ref{tab:gen-arms-ge}).

\paragraph{Thinking: RL gained less with thinking on.}
GRPO was trained from the base model with thinking on and with thinking off. A registered secondary asks in which mode it
gains more over the zero-shot model. It reads negative at 95\%: with thinking on, the gain is smaller, and the observed
difference exceeds the smallest effect of interest (\rlnum{A-11.1.delta}, conditional on one decoding seed;
Figure~\ref{fig:thinking}). This is a
statement about gains, not about levels. The model scores higher with thinking on both before RL and after it
(both descriptive; Table~\ref{tab:gen-think}). The two arms train for one epoch, not two like the other
GRPO arms. They also start from different places: before RL, the model gives no usable label for
\rlnum{arm.GE/zs_off.empty_share} of the texts with thinking off and for \rlnum{arm.GE/zs_on.empty_share} with thinking on
(exploratory; Table~\ref{tab:gen-arms-ge}).

\paragraph{Other models: no detectable gain on one, no decision on three.}
Together with the main model, the four other models form a registered secondary family of five at 99\%. On
Llama-3.2-1B-Instruct, GSPO shows no detectable gain over matched SFT; gains above \rlnum{A-14.5.high} are excluded, and
so are all gains of 0.02 or more. On Qwen3-4B, Gemma-3-1B-it and LFM2.5-1.2B-Instruct the contrast is seed-dominated. On
Gemma-3-1B-it the bootstrap alone would read negative, with a difference of \rlnum{A-14.3.delta}, but its three GSPO runs
score between 0.187 and 0.366 (exploratory; Figure~\ref{fig:breadth}a,
Table~\ref{tab:gen-arms-ge}), and the $t$-interval over the seeds includes zero.

The baseline trains less on these four models: matched SFT gets two extra epochs, not four. On three of them it still
reaches between \rlnum{A-14.9.delta} and \rlnum{A-14.10.delta} times GSPO's gain over the zero-shot model, but each of the
three 95\% intervals includes 1, so these shares do not show which arm gained more. For Gemma-3-1B-it this share is not
reported, because the interval of GSPO's gain includes zero (Table~\ref{tab:gen-ladder}).

\paragraph{Other corpora: no detectable gain on the average of three.}
A registered secondary averages the contrast over GoEmotions, SemEval and arXiv-54 with equal weights. GSPO shows no
detectable gain over matched SFT there; gains above \rlnum{A-12.1.high} are excluded at 95\%. That bound lies just above
0.02, so a gain of the smallest size of interest is not excluded. The reading is also close to the seed-share guard's
limit of one half: its seed share is \rlnum{A-12.1.seedshare}, and in one of its two registered sensitivity analyses the
share is \rlnum{A-12.3.seedshare}, just above that limit, so that analysis reads seed-dominated (Table~\ref{tab:gen-corpora}). Nor is this independent evidence,
since a third of the weight lies on the confirmatory contrast's own data. The average also inherits the weak
points of its parts: SemEval has only 11 labels, many arXiv-54 labels have few test positives, and matched SFT trains
four extra epochs on GoEmotions but two on the other corpora. Taken alone, SemEval and arXiv-54 are descriptive
(Table~\ref{tab:gen-corpora}).

OpenBookQA is the multiple-choice control, a boundary case with one correct answer per question. Its contrast, a
registered secondary in accuracy, is seed-dominated (Table~\ref{tab:gen-mc}). It is a weak test of RL in any case. In each
of the first 20 optimizer steps of its three GSPO runs, all eight completions of every prompt earned the same reward, so
those steps carried no learning signal; Table~\ref{tab:gen-methods} prints this state as ``no learning signal''.

\paragraph{Encoders: on the same rows, below the language-model arms on GoEmotions and arXiv-54; on many more rows of
GoEmotions, above them.}
A DeBERTa-v3-large encoder trained on the same 2,016 rows scores below matched SFT, on GoEmotions
(\rlnum{A-18.1.delta}) and on arXiv-54 (\rlnum{A-20.1.delta}). Trained on 35,283 labelled rows of GoEmotions, more than 17
times as many, it scores above matched SFT (\rlnum{A-18.3.delta}). The three contrasts with GSPO read the same way. All
six are registered secondaries, at 98.75\% on GoEmotions and 97.5\% on arXiv-54, and every observed difference exceeds the
smallest effect of interest (Figure~\ref{fig:encoders}, Table~\ref{tab:gen-enc}).

On SemEval the comparison is descriptive (few-cluster; 11 labels), and it points the other way. There the encoder scores
higher than both language-model arms even when it trains on the same rows, by \rlnum{A-19.1.delta} over matched SFT and by
\rlnum{A-19.2.delta} over GSPO, but both intervals include zero (Table~\ref{tab:gen-enc}).

The encoders use per-label thresholds tuned on development data, which the language models do not have, and one fixed
recipe whose learning rate we did not tune. We did not fine-tune the language models on the labels of the larger pool, so we
cannot say how
they would compare there.

\paragraph{Added after the results: two distillation methods, scored on development data only.}
On-policy distillation~\citep{agarwal2024onpolicy,gu2024minillm} lets the model sample its own answers and moves it, token by token, towards
the next-token distribution of a larger trained teacher. On-policy self-distillation, here modelled on Zhao et
al.~\citep{zhao2026selfdistilled}, takes the model's own starting point (the warm start), shown the correct answer, as the teacher. We added
both, for Qwen3-1.7B on GoEmotions only, after all results of this study were known, so they are exploratory. They train on the same 2,016
rows as matched SFT and have no test scores: the study's registration allows those only for models listed before the test set was
opened. The learning rates of the two methods were chosen on one half of the validation split. On the other half, dev-B, which the study used for selection, the
mean Macro-F1 over three seeds is 0.413 for on-policy distillation and 0.431 for on-policy self-distillation, against 0.437 for matched SFT and
0.447 for the warm start (seeds 1 to 3 for matched SFT, 0 to 2 for the others; exploratory for
every arm). All four differences, from matched SFT and from the warm start, have a 95\% bootstrap interval (over seeds, rows and labels) that includes zero.
For the difference of on-policy distillation from matched SFT, more than half of the bootstrap variance comes from the seeds, so its interval is too narrow.
Over the seeds alone, without the uncertainty from rows and labels, the 95\% $t$-interval (two degrees of freedom, Section~\ref{sec:design}) of on-policy distillation against
the warm start lies below zero; the other three include zero.
No interval is corrected for the number of comparisons, and the learning rate may be too high for both methods (Appendix~\ref{app:distill}).
These comparisons decide nothing, and we do not compare the two methods with each other, because they differ in teacher and loss at once.
Appendix~\ref{app:distill} gives the recipes, every run and the limits of these comparisons.

\paragraph{Arms reported only in the appendix.}
The other arms of Table~\ref{tab:methods} that ran are descriptive and enter no decision. The main model's few-shot row,
Qwen3-32B, the probes and the label-prior floor (also in Figure~\ref{fig:rewards}) are in Table~\ref{tab:gen-base}, the few-shot rows of the four other models
and the zero-shot rows of Qwen3-4B and LFM2.5-1.2B with thinking in Table~\ref{tab:gen-arms-ge}, and the one-seed ablations and variants in
Table~\ref{tab:gen-methods}. The two learned-reward arms with a larger reward model ended near zero Macro-F1
(exploratory; Table~\ref{tab:gen-arms-ge}). The format-only control gives no information: in the first 20 optimizer steps of
its one run, all completions of every prompt earned the same reward, so those steps carried no learning signal.

\paragraph{In short.}
Averaged over three corpora, GSPO shows no detectable gain over matched SFT, and gains above \rlnum{A-12.1.high} Macro-F1
are excluded at 95\%, although the seeds nearly dominate this average too. Label-free and learned rewards, at a learning rate that
we did not check for them, scored below their registered comparators.

\section{Silent failure modes in our earlier runs}
\label{sec:earlier}

This study replaces an earlier series of RL runs, mostly on GoEmotions with Llama-3.2-1B, made between June and
August 2026. Those runs produced several apparent findings, and most of them did not survive inspection. None of the
failures raised an error, so we list them as a checklist for anyone training classifiers with RL in TRL. Each item
names the problem and the check this study adds. The list quotes no score of those runs; the end of this section says what their
registered re-analysis shows (Appendix~\ref{app:reanalysis}). The half of the validation split that this study calls dev-B had
already been consulted about 110 times in that work, and some earlier training rows were later used for evaluation
(Appendix~\ref{app:custody}).

\begin{enumerate}
  \item \textbf{The older warm starts trained on the prompt as well as the answer.} Every warm start trained
    before a repair on 28 July 2026 used a full-sequence loss, not a completion-only loss. The registration
    lists this as a defect, and the choice is known to matter: a loss on the prompt as well often improves instruction
    tuning, most of all with long prompts and short outputs~\citep{shi2024instruction}. Scores from the two kinds of warm
    start are therefore not comparable. \emph{Check:} the loss mask is part of every supervised arm's asserted
    settings.
  \item \textbf{RL runs before 27 July 2026 used the same seed.} Until then the RL stage's seed never reached the
    trainer, so replicate runs were not independent replicates of the RL stage: they differed only through their
    warm starts, and their spread measures warm-start variation alone. \emph{Check:} every random stream is derived from
    the run's own seed by a stable hash, and provenance records it.
  \item \textbf{Arms did not share warm starts.} Differences between arms mixed the effect of the RL method with the
    effect of a different warm start. Together with the seed problem above, this meant that intervals pairing runs by
    seed index left out training-seed and warm-start variance and were too narrow. The registered re-analysis
    pairs those runs only where a shared warm start is verified, labels the comparisons that a defect touches as
    conditional on the defective pipeline, and marks single-seed intervals as excluding training-seed and warm-start
    variance. \emph{Check:} every
    arm records the hash of the adapter it started from, and paired contrasts require the same warm start per seed.
  \item \textbf{The library ran a different loss from the one named.} The ``GRPO'' runs used the DAPO loss type, which is the
    library's default, and the number of completions per prompt was overridden. \emph{Check:} the loss type, the clipping bounds,
    the advantage scaling and the number of completions are asserted against the live trainer before training.
  \item \textbf{One small generation batch per step, used once.} Each generation batch held eight completions and was consumed
    on policy, so the ratio was exactly one. For the two smallest models, Gemma-3-270M and Llama-3.2-1B, the batch was also a single prompt
    group; two of the variants tried on the latter, our own
    reweighting of advantages and an adaptation of AVSPO~\citep{he2026avspo}, were therefore no-ops, apart from one run (Section~\ref{sec:audit}); the filter of dynamic sampling, tried in one further run, could not act either (Appendix~\ref{app:reanalysis}). \emph{Check:} the topology is asserted to hold whole generation batches of several prompt
    groups, and the ratio diagnostics are logged by staleness.
  \item \textbf{The online-DPO prompts lacked their beginning-of-sequence token.} Their reference model, a frozen
    copy of the supervised policy, was correct. \emph{Check:} single-BOS and EOS invariants are tested on every
    tokenisation path, and online DPO keeps the literal BOS that its trainer expects.
  \item \textbf{Adapter, parser and end-of-sequence problems.} The earlier runs also had problems in their LoRA
    settings, in the parser that turns generated text into labels, and in their end-of-sequence handling.
    \emph{Check:} LoRA dropout is off and asserted in every arm except the re-run of the earlier recipe, one parser serves the rewards and the
    metrics, and every model stops on its own turn-end token.
  \item \textbf{Protocol slips.} The half now called dev-B had been consulted many times, as noted above; single-seed
    screen results were written up as general lessons; and a registered family of three comparisons was read without
    its third member. \emph{Check:} registration before training, the policy-gradient method and the length of matched
    SFT selected by fixed rules on dev-B, and each listed model read once per decoding setting on a test split.
\end{enumerate}

\paragraph{What we retract.} Three statements and one experiment from our earlier, unpublished analysis of those runs are
withdrawn; the registration's public text names them, so we list them here:
\begin{itemize}
  \item a claimed sixteen-fold saving in training budget, which compared optimizer steps rather than compute and did
    not rule out undertraining;
  \item the word ``robust'' for one reward-shaping result;
  \item a reported encoder improvement on development data, whose larger figure came from an encoder trained on the
    full official training split, including rows later assigned to a held-out evaluation set, and whose weights were
    not kept;
  \item one probe of RL under different decoding settings, which the registration calls ``a retracted RL $\times$
    decoding probe''; no result of it is used.
\end{itemize}
The earlier lessons about the learning rate, drawn from ten single-seed runs of one of our rewards that credit each label (``PLAA-vote with
anchors'' in Appendix~\ref{app:reanalysis}), are restated as what they were: one screen at a single seed. We now describe that reward as reward
shaping only and claim nothing about minority judgements, that is, about labels that only a minority of the annotators chose.

\paragraph{The earlier recipe did not reproduce its earlier scores.} Before the selection runs, we re-ran the earlier
recipe on this study's training rows and software. A registered check asked whether the development scores of three
earlier arms came back within a fixed tolerance. Two of the three did not. A fourth arm, registered only under a
condition, was not run. The difference between two of the arms kept its sign and stayed within its tolerance. A
registered diagnosis found no defect. The shortfall sat in a few rare labels, which fits the changed training rows and
software; no registered run separates the two. We report the check as failed; Appendix~\ref{app:recipe} gives the scores, the
tolerances and the full diagnosis (Table~\ref{tab:gen-t1}). We use no earlier number as a
baseline for the new results.

This version adds the registered re-analysis of those runs: their stored development predictions, scored again with 95\% intervals computed as in this study
(Appendix~\ref{app:reanalysis}). Over the eleven combinations of model and corpus, the pooled Macro-F1 difference between GRPO with the Jaccard reward and a separate SFT run of the same length as the RL arm's own
supervised stage has an interval that includes zero. All eleven comparisons carry the first four defects of the list above (the codes D1 to D4 in the appendix), so this is a
result about those runs, not about the reward. Eight further arms, in Table~\ref{tab:rlx-w45}, started from a repaired warm start and carry none
of the coded defects. Each was compared with this warm start and with SFT that trained on from it; of these sixteen Macro-F1 intervals, fifteen include zero, and one lies below it.

When the results were known, we added a summary that sets two kinds of SFT side by side. Against separate SFT runs of two epochs, the length of the RL arms' own supervised stage, most Macro-F1 intervals of the other arms include zero too, and about as many lie above it as below; most of those above belong to a reward from a language-model judge or from a model that had learned from one. On example-based Jaccard, more of these intervals lie above zero than below. All of these comparisons carry coded defects. Twelve other arms with three seeds, the eight of Table~\ref{tab:rlx-w45} among them, were compared with SFT that trained on for as many epochs as they did, the earlier counterpart of matched SFT. None of these twelve Macro-F1 intervals lies above zero (Figure~\ref{fig:rlx-bar}), but only one of the twelve arms had a judge's reward. One of the twelve, the best cell of a learning-rate screen, has a Macro-F1 interval above zero against the SFT that it started from. It carries no coded defect, but it had been chosen on these same texts. These results are descriptive and change no statement of this paper.

\section{Limitations}
\label{sec:limitations}

\paragraph{The claim is scoped.}
The confirmatory contrast is about one model, Qwen3-1.7B, and one corpus, GoEmotions. Secondary and descriptive
comparisons cover four more models of one to four billion parameters, two more multi-label corpora, with 11 and 54
labels, and one multiple-choice corpus. Every fine-tuned language model uses LoRA adapters and a labelled training set of
about 2,000 rows, and the primary metric is Macro-F1; two registered secondaries cover example-based Jaccard and
micro-F1. The supervised
baseline shares the RL arm's warm start and prompts and trains for at least as many passes (four epochs to two in the
confirmatory contrast), but it is not matched in compute. The study says nothing about RL on larger models, larger
training sets or newer model families such as Gemma~4~\citep{gemma2026gemma4} and LFM3~\citep{liquidai2026lfm3}, which
we did not test, nor about metrics it does not report. Where a contrast reads ``no detectable gain'', only gains above
the stated bound are excluded. It is not a proof of zero gain, and it does not exclude a loss.

\paragraph{One confirmatory contrast, three seeds, and no decision.}
A second registered primary did not run (Section~\ref{sec:design}), so the study has one confirmatory test, and the
registered seed-share guard withheld its decision. The study therefore shows neither that RL helps in the confirmatory
setting nor that it hurts, and it does not bound how much it could help there. The contrast was also not sensitive enough
for the question: by the bootstrap's spread alone, the smallest effect that it detects with 80\% power is 0.0476 Macro-F1,
more than twice the smallest effect of interest (Section~\ref{sec:results}). The guard also applied to the contrast with the labels held fixed, to
both other metrics, to both contrasts on the number of labels that the label-free arms predict, to three of the four other
models and to OpenBookQA. The bounds that we do state come from registered secondaries (Table~\ref{tab:breadth}),
and the average of three corpora passed the guard only narrowly. Three training seeds are few, and a study that wants a
decision about effects of this size needs more. For small models and about 2,000 labelled examples, we therefore recommend
measuring gains from RL against matched supervision, with more than three training seeds.

\paragraph{Some choices favour RL, others supervision.}
The policy-gradient method and the length of the supervised baseline were selected on development data from the separate
selection seed, so their development scores are selection-biased; the confirmatory test uses only the fresh seeds. The RL
arm was also tuned more than its baseline: its learning rate came from a five-point grid and was checked again for GSPO,
which was the best of six candidates, while matched SFT kept the warm start's rate unchecked and had two lengths to choose
from. If this difference in tuning biases the contrast, it favours RL. Other choices favour supervision. Matched SFT makes
twice as many passes, and its length was chosen on development data, while GSPO's was fixed at two epochs, although plain
GRPO had scored higher there after one (Section~\ref{sec:design}). The RL arm is also rewarded for example-based Jaccard,
not for Macro-F1. Averaged over the three fresh seeds, GSPO ends below its own warm start on both metrics on the
test split (exploratory; Table~\ref{tab:gen-arms-ge}). The result is therefore about this RL recipe, and a better-tuned one could compare
differently.

\paragraph{Much of the RL arm's sampling gave no signal.}
A prompt whose eight completions all earn the same reward gives no gradient. In the three GSPO runs of the main contrast this was so for \rlnum{v2.train.goemotions/qwen3-1.7b/gspo.no_signal.s2} to
\rlnum{v2.train.goemotions/qwen3-1.7b/gspo.no_signal.s1}\% of the prompts (Appendix~\ref{app:training}), so most of the sampling taught the policy nothing. Only DAPO's
extension arm, which is descriptive, replaced such prompts by others (Table~\ref{tab:gen-pg}). We do not report how GSPO's training
reward developed. The warm start may also leave RL little room: it trains
for four epochs, at the learning rate that gave the best supervised score. Others report that RL gains less, or ends lower,
after more supervised training: with more epochs in vulnerability detection~\citep{li2026sft} and
mathematics~\citep{kang2026quagmires}, and with more data in content moderation~\citep{liu2026moderation}. Our RL arm also
trains on prompts that its warm start had already seen. In autoformalisation, such reuse removed GRPO's
gain~\citep{su2026overlap}. A study of constituency parsing reports that using the whole training set for both stages was
consistently worse than splitting it. That study prints scores only for a set reused in part, and there the loss is small (an
F1 of 96.48 against 96.52)~\citep{zhao2026syntactic}. We tested neither a shorter warm start nor the gold reward on fresh prompts.

\paragraph{The data have a history.}
The half of the GoEmotions validation split used for selection (dev-B) had been consulted many times in earlier work.
Our earlier work had also used the official test split four times (Appendix~\ref{app:custody}): trained models were scored on it
in August 2026, three earlier models were scored on some of its texts for a figure, a diagnostic drew pairs of texts with a script that
reads this split too unless told otherwise, so some of these pairs may hold test texts, and all labels of the split were rebuilt from the individual annotations. None of this trained a policy or a
reward model, and this study uses no score from it. The first version of this paper named only the use of August 2026.
About 4,600 texts of the training pool also occur in a separate held-out
evaluation set, which is not one of this study's test splits; we may train on them and never evaluate on them. The
SemEval test split is a held-out carve of its training split, not deduplicated against the official test split, and is
not comparable to the 2018 leaderboard. arXiv-54 carries a risk of pretraining contamination, and OpenBookQA's test
split is likely in pretraining data. Appendix~\ref{app:custody} and Table~\ref{tab:disclosures} give the details.

\paragraph{The test labels rest on our own loader.}
The GoEmotions, SemEval and arXiv-54 test labels are those that the test-read jobs' own loader built from the pinned
data files. The analysis checked that every stored copy agreed, which finds a damaged copy but not a labelling error
common to the loader. OpenBookQA's answer keys have no reference written by the test-read jobs; they rest on the pinned
file's SHA-256 and on two independent reads of it. The analysis host runs Python 3.12 and the test-read jobs ran Python
3.13, whose Unicode versions can normalise text differently; the OpenBookQA training draw and test record were reproduced
exactly on the host. On 19 December 2026, before the amendment that sets this source was filed,
the host had also read OpenBookQA's training and validation files, which an earlier ruling kept off it; they hold no
test row. Table~\ref{tab:deviations} gives the full statement.

\paragraph{Some arms did not run.}
Online DPO, the decision-level arms and the decision model's trained arms failed registered engineering checks before
the freeze. The decision model's zero-shot rows did not run either, and the row of the smaller
d1-2B~\citep{liquidai2026d1_2b} was not computed. The decision model's failed check says nothing about how good that model
is: the check failed on the rounding of 16-bit numbers, and our inputs missed parts of the vendor's prompt format, a defect
that we found and never repaired (Table~\ref{tab:disclosures}). DAPO's learning-rate checks trained, but the training pipeline,
already fixed for the confirmatory contrast, refused to store an extra file that DAPO writes, so DAPO was stopped
there. The LoRA classification head was never scheduled to run. The registered off-task panel, five multiple-choice
benchmarks for the base model, the warm start, matched SFT and GSPO, was not computed, because its tool was never built
(Table~\ref{tab:status}). One planned model, Qwen3.5-2B, was dropped by its
registered speed gate: on the registered software stack, where its linear-attention layers ran without optional fused
kernels, its policy-gradient step took about twice as long as the main model's, against a limit of 1.5 times. The
registered rule then removed all of its arms before any of them ran. The rows of all these arms say so, and none of
them has a substitute in a decided comparison. The decision model's registered fallback, a frozen probe on its
features, ran as a descriptive row. So did a DAPO extension arm with the same pinned settings and its own checked
learning rate, twice the shared one; it keeps the extra file elsewhere. Its refills used
up most of its prompt budget (Table~\ref{tab:gen-pg}), so it trained for far fewer optimizer steps than the other
variants (Table~\ref{tab:gen-audit}). That arm was added after the other variants'
selection-seed development scores were known; the tables label it an extension arm.

\paragraph{Some registered outputs came late, and others never ran.}
On 6 December 2026, before any test metric existed, we moved several registered outputs to this second version, so that the first could
appear sooner. Among them are the compute of each
arm, the development scores, the training records, the divergence of each policy from its warm start, the table of the re-run recipe
and the re-analysis of our earlier runs (Appendices~\ref{app:compute} to~\ref{app:reanalysis}). The registration had asked for all of
them, but the code that computes them was written and filed when the test results were known. Apart from the check of the re-run recipe, whose
reading the first version had already given, they are descriptive, and no result or reading of the first version changed with them. Two more
registered outputs never ran. For the two confirmatory arms there is no comparison of the best and the final checkpoint, because the plan of
their training queue left out the setting that requests it; the warm starts have that comparison (Table~\ref{tab:gen-bvf}). For RFT there
is no divergence from the warm start, because the measurement was not set up.

\paragraph{Some encoder test reads ran in a changed environment.}
PyTorch~\citep{paszke2019pytorch}, CUDA and the pinned training packages, among them
Transformers~\citep{wolf2020transformers}, PEFT~\citep{mangrulkar2022peft} and TRL, were fixed and checked on every machine, but the cloud machines'
software image changed during the study and broke the tokenizer of the DeBERTa encoders. Four
test-read jobs on GoEmotions and SemEval, of three encoders each, were restarted under an amendment that pins the
tokenizer's two supporting packages. These reads therefore differ from the encoders' training environment in those
packages and in the image. Every working combination of the two packages that we tested gave the same tokenizer, but no
fingerprint of the tokenizer was recorded at training time to confirm it. Table~\ref{tab:disclosures} gives the image tags
and code versions behind the confirmatory contrast, and Table~\ref{tab:gen-enc} those on both sides of each encoder
contrast.

\section*{Availability}
\begin{sloppypar}
The study's code is in a public repository at \url{https://github.com/amirhossein-yousefi/matched-supervision-hard-bar}: the training, evaluation and
analysis code, that of the two added methods included; the configuration of every run; the manifests of code, software, models, data,
seeds and results; and the gradient test of Section~\ref{sec:audit}. The same repository holds the results files that the tables are
printed from, and its scripts print these tables from them again, without a GPU. It leaves out some parts and names each of them. The
program of the re-analysis (Appendix~\ref{app:reanalysis}) reads private files of our earlier project, so only its results, the code that
prints them and, in the registration repository, its hashes are public. The driver of the rented machines, the store that kept the
predictions sealed, and modules of the earlier project that no released command uses are given by name and hash only. GoEmotions' training rows are given only as hashes of their id lists, as
registered, so nobody can rebuild exactly those rows from the repository; those of the other three corpora can be rebuilt. The repository
holds no text of any corpus, no prediction for a single text and no trained model.
\end{sloppypar}

\begin{sloppypar}
The registration has a repository of its own, at
\url{https://github.com/amirhossein-yousefi/rl-classification-registration}. It holds every
filed list of hashes, the registration text of the two methods that were added later, with its note (Appendix~\ref{app:distill}), and, for each
timestamped filing, two OpenTimestamps proofs~\citep{opentimestamps}; the RFC~3161 tokens~\citep{adams2001tsp} are kept with the
study's private records. The public texts of the first registration and of the plan of the re-analysis are in the code repository. The
texts of the amendments, of the study's second registration (14 November 2026, Appendix~\ref{app:registration}), of the list of test
reads and of the analysis rulings are not public: readers can check their hashes and dates, but not their content.
\end{sloppypar}

\section*{Use of AI tools}
Claude (Anthropic) was used to write the training and evaluation code and to draft the text, with ideas and supervision
from the author. The author takes full responsibility for the content of this paper.

\bibliographystyle{plainnat}
\bibliography{refs}

\appendix
\section{Registration, amendments and deviations}
\label{app:registration}

\paragraph{Registration.}
The design, the statistical instrument (implemented and unit-tested beforehand), the confirmatory family, every
secondary family registered at that date with its size, the pre-written reading sentences and the cost and cut rules were filed on
5 November 2026, before any training run. Each filing is a list of SHA-256 hashes of the registered files. It is
committed to a registration repository and timestamped by two RFC~3161 authorities and two OpenTimestamps
calendars. Until 25 December 2026 no filing was public, and the timestamping services had received only a hash of each list. The repository has been
public since that day (see ``Availability''). It holds the OpenTimestamps proofs, pending when committed, which anyone can complete and check
with the OpenTimestamps client; the RFC~3161 tokens stay with the study's private records. The registration's text is public too, and its SHA-256 is among the hashes committed on 5 November 2026. The
same file has a private annex of review and custody notes, which stays unreleased; the hash of the whole file, annex
included, was committed as well.

The date in the name of a hash list or a tag is the day on which the entry was drafted; this paper gives the filing dates.
Eight entries were filed later than their names say, seven of them by one to four days and the freeze, which is named
23 November 2026, by nine. On 8 November 2026, before the repository was public, we rebuilt its history to remove three
timestamp tokens that contain e-mail addresses of the timestamp service. The hash lists and the OpenTimestamps proofs did
not change, and the commits kept their dates. Two earlier rebuilds, on 4 and 5 November 2026, came before the registration
was filed. They touched only the first entries, which record the author's decisions and have no timestamps, and changed
header lines of the lists, commit messages, commit dates and one file name, but no hash. The commit that filed the
registration was itself replaced once, before the next filing, to leave out another timestamp token; its hash list did not
change. The evidence for a date is therefore the timestamp proof, not the commit.

\paragraph{Amendments.}
Changes were filed as dated amendments, each with its own hashes and timestamps. All but five were labelled
pre-result: filed before any development or test result of the runs they added or changed. Of the five, one changed
only tools on our own host, before any test read, and carries no pre- or post-result label; it was filed on 22
November 2026 without a number, so Table~\ref{tab:amendments} does not list it (the filing of the freeze corrected three
of these tools once more, before the first test read). The other four, filed after the freeze,
are described below. Two of the pre-result amendments changed files on the code path of some runs that already had
development scores, or of further seeds of arms that had them; those runs carry a labelled path deviation (Table~\ref{tab:deviations}). Another
made the speed-gate cut permanent and adopted the decision model's frozen-probe fallback after those engineering
checks had failed; engineering measurements are not results as the registration defines them.

The amendments added a fourth corpus (OpenBookQA) and a learned-reward family, both requested by the author. That
family has two decided contrasts, GRPO with the learned reward against plain GRPO and pool RL against the warm start.
Both were fixed in a timestamped note before any development score of the plain GRPO arm, which trains for two epochs,
was read. The warm start's selection-seed scores and plain GRPO's one-epoch scores from the learning-rate screen were
already known. The family's larger-verifier arms, registered after the two-epoch scores were read, are descriptive. The
amendments also fixed engineering defects found in the first runs, moved training to a pre-resolved environment lock when
the cloud image changed, and registered one corpus's completion cap from its measurement.

A second registration, filed on 14 November 2026 after the set-up runs, set the remaining caps and the evaluation
settings from measurements. The freeze was filed on 2 December 2026, and the test reads ran from 2 to 6 December 2026.
Mechanical decisions were recorded as dated entries when their registered rules fired: the learning rates, the adapter
placement, the selected policy-gradient method, the supervised baseline's length, and the arms that did not run.
Table~\ref{tab:amendments} lists every numbered amendment and every mechanical decision with its date.

\paragraph{The analysis rulings.}
The analysis tool, \texttt{make\_tables.py}, was fixed by a hash-committed filing of 22 December 2026 before its
first use on any test label. The filing fixed its number formats and every sentence it prints, after the last test read
and before any test metric was computed. It also holds Amendment A-13, on where the test labels come from, a set of analysis
rulings for points the registration had left open, and a review of the code. The amendment is labelled post-result,
because the test reads had already been made, although nobody had seen their output. (On 18 December 2026, two text
searches by other projects on the same computer had read the bytes of stored files, about 200 test-prediction files among
them. They printed nothing from these files, and every stored file was checked against its hash again before the analysis.) Each ruling says whether it takes
the most conservative reading, and those that depart from the registration are listed as deviations. On 21 December 2026,
before the filing, we read the ratio diagnostics of four training logs to choose a number format. Two of these runs, one of
GRPO and one of GSPO, enter the eligibility rule of Section~\ref{sec:audit}. Both lay above its limit for the share of
tokens outside $[0.8, 1.2]$, so we knew before the filing that this pair would not be eligible. The rule was registered
before any variant was trained, its reading was fixed in our ruling of 6 December 2026, whose hash was
committed with the filing of 22 December, and neither changed. When the reading was fixed, the development scores on which
GSPO had been selected over GRPO had been known since 20 November 2026. The ruling says so itself, and adds that, on those
scores, a tested pair could well have been falsified.

\paragraph{The filings for this second version.}
Two more filings came after every result of the study was known, and both say so. Amendment A-14, filed on 3 January 2027, fixes how the
registered re-analysis of our earlier runs is computed (Appendix~\ref{app:reanalysis}). The other, filed on 3 January 2027, is an amendment of our analysis tools without a number, so
Table~\ref{tab:amendments} does not list it. It holds the code of
the other outputs that had been moved to this version, analysis rulings on them and every sentence that this code prints. No stored
prediction of the earlier runs was read for the re-analysis before Amendment A-14 was filed. The code of the other filing had already been run on the
study's own records, in logged rehearsals that looked for faults. They stored and showed no new score, only names, hashes, counts, times, tables with every number masked and the points at which
the code stopped, and they compared 102 development scores with the values already on record. The outputs were computed on 3 January 2027, and their tables were generated twice, the second time
from the stored records; every table came out identical.

\paragraph{From the test reads to the paper.}
The test reads were analysed on 22 December 2026. The study's tables were generated on that day and regenerated
twice on the same day, the second time from the stored test reads; every table came out identical. AI agents checked earlier
drafts; then the review panel of three AI agents that the registration asks for read the draft on 23 December 2026. These were
internal checks, not peer review. After the panel, the abstract, the introduction and parts of the results text were
shortened; the statement on AI tools was reworded; the two figures were replaced by eight new ones, and Tables~\ref{tab:primary} and~\ref{tab:breadth} moved to
Appendix~\ref{app:tables}; many captions and some passages elsewhere were reworded or extended; a note on the title was added; and references and
statements about other work were corrected and added. No result, reading or generated table changed. The first version was completed on 27 December 2026.

This second version was completed on 4 January 2027. It adds the registered outputs that had been moved out of the first
(Appendices~\ref{app:compute} to~\ref{app:reanalysis}), two exploratory methods, under a registration text of their own of 26 December 2026 and a note
of 27 December 2026 (Appendix~\ref{app:distill}), and the release of the code. It corrects two statements. The first version, the registration and
Table~\ref{tab:disclosures} say that GoEmotions' official test split had been read once before this study, but our records show four earlier uses
(Appendix~\ref{app:custody}). The first version also said that every batch of our earlier runs held a single prompt; this is true of the two
smallest models of those runs, not of the two larger ones (Sections~\ref{sec:audit} and~\ref{sec:earlier}). Section~\ref{sec:design} now also gives the degrees of freedom of the $t$-intervals,
and Section~\ref{sec:breadth} says how well the learned reward models ranked answers. Figure~\ref{fig:rlx-bar}, and what Section~\ref{sec:earlier} and
Appendix~\ref{app:reanalysis} say in summary about the two kinds of SFT, are not part of the re-analysis' plan; they were added when the results were known. The closest-work tables
are now written by the analysis code from a data file; three AI agents checked it against the cited papers, and eleven cells in ten rows were completed or worded more exactly; no number in them had been wrong, and no entry ``y'', ``partial'' or ``n'' changed.
Tables~\ref{tab:amendments} and~\ref{tab:deviations} were generated again with the rows that this version needs. The study's results and
readings and all other generated tables are the same. AI agents checked the new passages; the
review panel did not read them.

\paragraph{Where the numbers come from.}
The study's result numbers in the tables and figures are printed by the analysis code from the stored test reads, the training
logs and the run records; a separate script draws the figures and Tables~\ref{tab:primary} and~\ref{tab:breadth} from these
results and stops if a value differs from the generated tables. The analysis code also fills in most of the result numbers in the running text. The others, among them the per-seed
values and the values on power, were typed and checked against the tables. The corpus sizes in Table~\ref{tab:data}
were typed too, and checked against their source. The literature rows of Tables~\ref{tab:closest} to~\ref{tab:closest-other} come from a
data file in which every cell names the place in the cited paper that it was read from. The tables of
Appendices~\ref{app:compute} to~\ref{app:reanalysis} are printed by the code of the two later filings from the training records, the log
of the rented machines, the development scores, OpenBookQA's public development file, the measured KL divergences, the filed cost plan, the first version's results, the filed reading of the re-run recipe
(Table~\ref{tab:gen-t1}), and, for the earlier runs, their stored predictions, the verdicts that their own protocol had recorded and the registered power table (Table~\ref{tab:rlx-x13}); the script that draws the figures of these appendices compares every value
that it plots with the printed tables, except the scores of the learning-rate screens, which no table prints, and the hours of single
runs, of which the tables print the mean.

For the two added methods (Appendix~\ref{app:distill}), the runs themselves recorded the scores and the training losses of the learning-rate checks
and the shares of correct label sets; the warm start's dev-A score was fixed in the plan before the first run. The dev-B scores, those of the study's arms beside them included, come from an analysis script of their own, registered
before the first run. Before that run it reproduced the study's stored dev-B scores, as the registration text demands; on the answers of the
two methods it was run once, after all main runs of both were complete. Another script prints their figure, their table and the
sentences that quote them; these sentences were written before any dev-B score of the two methods had been looked at. Once
the scores were known, we added what the $t$-intervals over the seeds alone show (Section~\ref{sec:breadth} and
Appendix~\ref{app:distill}), with their degrees of freedom (there and in Section~\ref{sec:design}), the last paragraph of Appendix~\ref{app:distill} with its pointer in Section~\ref{sec:breadth}, and, in
Table~\ref{tab:distill}, the warm start's dev-A score, the training losses of the checks and, in its first note, what the $t$-interval leaves out. Section~\ref{sec:breadth} now also repeats from
Appendix~\ref{app:distill} that no interval is corrected for the number of comparisons, and we made some of the wording more exact. No result and
no reading changed.

\paragraph{Opening the test reads.}
The next sentences were fixed in the filing of 22 December 2026, before any corpus was opened; only their open fields were
filled in afterwards. In them, the \emph{ledger} is our append-only log. A read is \emph{claimed}
when it stands on the list fixed at the freeze, and \emph{banked} when its files are stored with their hashes.

Each corpus was opened for analysis once, by a write-once record whose SHA-256 was entered in the ledger before the
analysis parsed any test label or prediction; every later computation re-checked that the banked test reads had not
changed. Before the analysis parsed any test label or prediction of every corpus, every banked test-read file of those
corpora was re-hashed against the bank manifests and the jobs' own completion records. A corpus was analysed only after
every claimed test read of it had banked and the claims check found no problem in any corpus; GoEmotions and SemEval were
analysed only together, after the restarts of the two SemEval encoder jobs had banked. Corpora were opened in this order:
OpenBookQA, arXiv-54, and GoEmotions together with the SemEval carve, all on 22 December 2026. Before opening, the host
rebuilt the OpenBookQA training draw and reproduced every test-read job's draw record. The test labels the analysis used
(ids and label names; no text) stayed on the analysis host; only their SHA-256 was committed.

\paragraph{The one post-result amendment to a run.}
After the freeze, a change of the cloud image broke the tokenizer of the DeBERTa encoders, which ship no
fast-tokenizer file. Four test-read jobs, with three encoders each, failed before reading anything. The amendment pins
the two packages the tokenizer conversion depends on, sentencepiece~\citep{kudo2018sentencepiece} and protobuf. They are installed only for
test-read jobs that hold such a model, and setup checks their versions before any read. The four jobs were restarted
under the amendment, each charged one of its three infrastructure reruns.
Because the encoders' development scores existed and their arXiv-54 test reads had already been made, the amendment
is a labelled deviation for the two encoder arms. For every other arm it changed host tools only.

\paragraph{Other deviations and outcomes.}
\begin{itemize}
  \item The re-run of the earlier recipe (the tables' ``re-anchor'') failed its registered tolerance for two of the
    three arms that ran, with a registered diagnosis (Section~\ref{sec:earlier} and Table~\ref{tab:gen-t1}).
  \item The second confirmatory primary was not run (engineering), so the confirmatory family has one member.
  \item In the comparisons for Qwen3-1.7B on GoEmotions, the supervised baseline trains for four extra epochs, not
    two, by its registered selection rule.
  \item One amendment's code (A-3) was written by more parallel builders than the registration's process rule allowed;
    the rule was amended afterwards. The edited host tools of another amendment (A-5) were in use for less than 20
    minutes on 8 November 2026, before that amendment was filed.
  \item The registration planned to release the study's full code and the manifests of its data, seeds and results with
    the paper. The first version released only the gradient test and the registration's public text, which was decided after the results were
    known; this version releases the rest, except the parts that ``Availability'' names.
  \item Two exploratory methods were added after all results were known, under a registration text of their own
    (Appendix~\ref{app:distill}). They are an addition, not a deviation: they changed no registered arm, test, table or reading, and
    Tables~\ref{tab:amendments} to~\ref{tab:status} have no row for them.
\end{itemize}
The second and third items are outcomes of registered rules, not deviations. Table~\ref{tab:deviations} gives the
deviations one row each; the process deviations of the fourth item have no row there. Table~\ref{tab:status} gives the state of every
registered cell: how many test reads it has, or why it has none.

Table~\ref{tab:disclosures} holds the disclosures the registration asks for, as the first version printed them. Two of its rows are out of
date. One repeats the registration's statement that GoEmotions' official test split had been read once before, while our records show four
earlier uses (Appendix~\ref{app:custody}). The other announces a check of OpenBookQA's terms; had they barred research use, its rows would have
been withdrawn. The point was settled on 22 December 2026: the data set's page gives the licence as ``unknown'', we found nothing that forbids
research use, and the author kept the corpus. We release none of its data.

\paragraph{How to read the generated tables.}
The tables of Appendices~\ref{app:compute} to~\ref{app:reanalysis} and~\ref{app:tables}, except Tables~\ref{tab:primary} and~\ref{tab:breadth}, and Tables~\ref{tab:amendments}
to~\ref{tab:status} are written by the analysis code, and they keep the registration's short names so that each row can be traced to it:
\begin{itemize}
  \item \emph{RL-0} is the registration of 5 November 2026, and ``\S{}I-'' its section numbers. \emph{A-1} to
    \emph{A-14} are the amendments (A-10 was withdrawn and A-12 set aside before filing), and \emph{DIAG-n} the dated
    diagnosis entries.
  \item \emph{P1} is the confirmatory contrast, and \emph{P4} the second registered primary, which was not run.
    Names that begin with \emph{SEC-} are registered secondary families: SEC-FL holds the labels fixed, SEC-MET uses
    two other metrics, SEC-PG compares the policy-gradient variants, SEC-CREDIT the two credit arms, SEC-SPIN is
    self-play against matched SFT, SEC-LADDER the models, SEC-POOL the corpora, SEC-ENC the encoders, SEC-LF and
    SEC-CARD the label-free arms (metric and cardinality), SEC-VER the learned rewards, SEC-THINK the thinking arms
    and SEC-MC OpenBookQA. SEC-INT, SEC-P4D and SEC-P4T depend on P4 and were not computed. The number $m$ is the size of a family, over which its level is Bonferroni-corrected.
  \item \emph{W} is the warm start. \emph{PLAA} (per-label anchored advantages) is the earlier runs' name for our per-label credit; the
    anchors (Appendix~\ref{app:reanalysis}) are not used in this study. \emph{PLAA-scalar} and \emph{PLAA-RTG} are the two per-label credit arms: the credit
    applied to the whole sequence, and by causal reward-to-go.
  \item \emph{T1} is the group of runs that re-ran the earlier recipe (Section~\ref{sec:earlier}); its steps are L0 to
    L4. ``July'' in the tables means the earlier runs and their recipe. Codes such as \emph{T2-16} are the
    registration's cell numbers, \emph{C1} is the cut that removed Qwen3.5-2B, and \emph{GN2} and \emph{GN0b} are
    dated gates of the study's plan.
  \item \emph{RL-1} is the second registration, of the settings. \emph{T0} is the group of set-up runs, and \emph{T9}
    the test reads. \emph{BCE-W} is the decision-level arms' own warm start and \emph{EJ} the expected-Jaccard loss;
    neither ran. \emph{DeBERTa-2k} and \emph{DeBERTa-full} are the encoders trained on the 2,016 rows and on the
    larger pool (Appendix~\ref{app:custody}). \emph{TTRL-style} is the majority-vote reward; EMPO~\citep{zhang2025empo},
    another method without labels, was not run, because the registration judged it redundant with this arm.
    \emph{PLAA span-local} is the span-local credit variant, in which a label's credit goes only to that label's own tokens, and \emph{PLAA-vote} a reward of the earlier recipe whose re-run did not take
    place. $\tau$ is a decision threshold or, for the near-equivalence pairs of Table~\ref{tab:gen-pg}, the
    eligibility limit. ``Dev-A $\tau$'' means tuned on dev-A, or on the whole development split for SemEval and
    arXiv-54, which is not halved. $S$ is the number of seeds, and \emph{G4} the type of cloud GPU.
  \item \emph{Seed share} is the part of the bootstrap variance that comes from the training seeds. ``Practically
    relevant'' is printed only when the registered test rejects and the difference, in either direction, is at least the
    registered smallest effect size of interest (SESOI), 0.02.
  \item \emph{Healthy} marks a policy-gradient run that passed the registered gradient checks. \emph{No learning signal:
    all groups zero-variance} marks a run in whose first 20 optimizer steps all completions of every prompt earned the same
    reward. \emph{Code manifest v8} and the like are numbered versions of the study's code, and names such as
    \emph{GE-B.02} and \emph{SE.01} stand for single test-read jobs.
  \item In Appendices~\ref{app:compute} to~\ref{app:reanalysis}, ``exploratory'' and ``descriptive'' mean the same: no registered test rests on the number.
  \item Some arms have one name in the tables and another in the text and the figures. \emph{GRPO (July topology)} is GRPO with one prompt group per
    batch, \emph{GRPO with a trained verifier reward} is GRPO with the learned reward on the labelled rows, and \emph{unlabeled-pool RL with a reward
    model} is pool RL, with the learned reward on the unlabelled pool.
  \item A \emph{VM} is a rented machine, \emph{stack} means the software versions, and \emph{decision readouts} are the decision-level arms.
    \emph{DIAG-10} is the entry on the extra file for which DAPO was stopped (Section~\ref{sec:limitations}).
  \item In the tables of Appendix~\ref{app:reanalysis}, names such as \emph{E026} and \emph{R74} stand for earlier runs; the
    appendix explains the codes \emph{D1} to \emph{D6}.
  \item Some tables name other tables in words: ``the main table'' is Table~\ref{tab:primary}, ``the compute table''
    Table~\ref{tab:gen-compute} and ``the status table'' Table~\ref{tab:status}. ``The results file'' is the file in the repository that a
    table is printed from (see ``Availability'').
  \item ``Claimed'', ``banked'' and ``ledger'' have the meanings given above, under the opening of the test reads.
    The column ``Source'' of Table~\ref{tab:status} names the record behind a status: the claims file is the list of test
    reads that the freeze fixed, with its exclusions and their reasons; the cost table is the registration's list of cells;
    the RL-1 record belongs to the second registration; a ruled or ledger reading is a dated entry of ours.
\end{itemize}

\paragraph{How the bootstrap was run.}
\begin{sloppypar}
\rlnum{DSC-CALLS} \rlnum{DSC-STREAMS} \rlnum{DSC-PAIRING} A stream is a label that keeps the random draws of separate
analyses apart; ``'' is the empty label. Two arms with the same pairing string and the same seeds share their resampled seeds.
\end{sloppypar}

\gentable{{\footnotesize\setlength{\tabcolsep}{3pt}
\begin{longtable}{>{\raggedright\arraybackslash}p{0.12\linewidth}>{\raggedright\arraybackslash}p{0.12\linewidth}>{\raggedright\arraybackslash}p{0.7\linewidth}}
\toprule
Date & Status & Amendment or decision \\
\midrule
\endhead
2026-11-06 & filed & Amendment A-1 (filed 2026-11-06, before any result): failure diagnostics reach the analysis host before a VM is released, with log tails that keep no data row. \\
\addlinespace[3pt]
2026-11-07 & filed & Amendment A-2 (filed 2026-11-07, before any result): VM setup handles the optional packages that the pinned training libraries reject. \\
\addlinespace[3pt]
2026-11-08 & filed & Amendment A-3 (filed 2026-11-08, before any result): the training lock becomes the registered fallback lock; VM setup verifies the lock and runs a bounded GPU smoke; bring-up failures are counted per queue lineage. \\
\addlinespace[3pt]
2026-11-08 & filed & Amendment A-4 (filed 2026-11-08, before any result): code manifest version 3 fixes two code defects found by setup jobs, and a lost VM whose endpoint was released is ended. \\
\addlinespace[3pt]
2026-11-08 & filed & Amendment A-5 (filed 2026-11-08, before any result; host tools only): the setup report and the release of finished sessions are fixed. \\
\addlinespace[3pt]
2026-11-13 & filed & Amendment A-6 (filed 2026-11-13, before any result): OpenBookQA becomes a fourth training corpus with its own secondary, and the evaluation, caching, watcher and filing tools are extended (code manifest version 4). \\
\addlinespace[3pt]
2026-11-14 & decision & Cut C1 fired at T0 (the Qwen3.5-2B speed gate): Qwen3.5-2B's cells were not run. \\
\addlinespace[3pt]
2026-11-14 & decision & The decision readouts of LiquidAI d1-3B (decision model) were not run (engineering: gradient-parity gate failed); the registered fallback, a linear probe on its frozen features, applies. \\
\addlinespace[3pt]
2026-11-15 & filed & Amendment A-7 (filed 2026-11-15, before any result of the runs whose training it changes; three T1 runs with development metrics carry labelled path deviations): the July-recipe SFT arms take July's document fit, and the length cap of the other SFT and preference arms becomes 4,096 tokens (code manifest version 6). \\
\addlinespace[3pt]
2026-11-15 & decision & Mechanical decision (2026-11-15): the SFT learning-rate screen selects 4e-4. \\
\addlinespace[3pt]
2026-11-15 & decision & Mechanical decision (2026-11-15): the placement check switches every arm to all-linear LoRA. \\
\addlinespace[3pt]
2026-11-18 & filed & Amendment A-8 (filed 2026-11-18, before any arXiv-54 result): the arXiv-54 completion cap is 64 tokens, by the registered cap rule. \\
\addlinespace[3pt]
2026-11-18 & decision & Mechanical decision (2026-11-18): the policy-gradient learning rate is 1e-4, and the length rule selects +4 epochs for matched SFT. \\
\addlinespace[3pt]
2026-11-18 & decision & Mechanical decision (2026-11-18): the preference screens select DPO at learning rate 5e-6 with $\beta$ 0.03, and SimPO at 5e-6. \\
\addlinespace[3pt]
2026-11-18 & decision & Mechanical decision (2026-11-18): the learning-rate checks keep 1e-4 for GSPO, RLOO, REINFORCE++-baseline and PLAA-RTG and select 5e-5 for CISPO, Dr. GRPO and PLAA-scalar; the policy-gradient learning rate is confirmed at 2 epochs. \\
\addlinespace[3pt]
2026-11-18 & decision & DAPO did not run (engineering: DIAG-10). \\
\addlinespace[3pt]
2026-11-20 & filed & Amendment A-9 (filed 2026-11-20, after the seed-0 development results and before any result of the runs it adds or changes; the seed 1--2 runs of ten arms carry a labelled path deviation): it adds the trained-verifier reward family, matched SFT at +4 epochs for seeds 1--3 with its vendor-sampling row, the DAPO extension arm, an evaluation batch of 128 for the Qwen3-32B few-shot row and online DPO's step-0 tolerance. \\
\addlinespace[3pt]
2026-11-20 & decision & Mechanical decision (2026-11-20): the selected policy-gradient variant is GSPO at learning rate 1e-4, matched SFT trains +4 epochs, DPO runs at (5e-6, 0.03), P4 is not run, and the thinking secondary keeps its learning rate. \\
\addlinespace[3pt]
2026-11-21 & withdrawn & Amendment A-10 (drafted 2026-11-21): withdrawn before filing; its number is not reused. \\
\addlinespace[3pt]
2026-11-21 & decision & Online DPO did not run (engineering: DIAG-11 and DIAG-12). \\
\addlinespace[3pt]
2026-11-21 & decision & Mechanical decision (2026-11-21): the policy-gradient learning rate is 5e-5 for Qwen3-4B, 2e-4 for Gemma-3-1B-it, 1e-4 for LFM2.5-1.2B-Instruct and Llama-3.2-1B-Instruct, and 2e-4 for the DAPO extension arm. \\
\addlinespace[3pt]
2026-11-23 & decision & The classification head did not run (engineering). \\
\addlinespace[3pt]
2026-12-05 & filed & Amendment A-11 (filed 2026-12-05, after results existed): the SentencePiece extras for the restarted DeBERTa-v3-large test reads (code manifest version 16); a labelled deviation for the encoder arms. \\
\addlinespace[3pt]
2026-12-06 & decision & Ruling of 2026-12-06 (not an amendment; beside amendment A-3's bring-up rule): the bring-up failure bound of the last SemEval test-read queue was raised to 6 while no other queue was open, and returned to 3 after it. \\
\addlinespace[3pt]
2026-12-06 & set aside & Amendment A-12 (drafted 2026-12-06): set aside before filing; its number is not reused. \\
\addlinespace[3pt]
2026-12-22 & filed & Amendment A-13 (filed 2026-12-22, after the test reads, before any test metric): the test labels are taken from the scored test reads' gold matrices for GoEmotions, SemEval and arXiv-54, and fetched on the analysis host from the pinned public file for OpenBookQA, each after the corpus's completeness gate. \\
\addlinespace[3pt]
2027-01-03 & filed & Amendment A-14 (filed 2027-01-03, after the study's test results were known and before any re-analysis statistic): the runner of the registered re-analysis of the earlier runs, and rulings on points its plan left open: which seeds, vocabularies and row sets are used, how defect codes are pinned, how July's printed values are compared, which benchmarks are left out, and that the runs the plan keeps out of the report are not computed. \\
\addlinespace[3pt]
\bottomrule
\end{longtable}}
}{tab:amendments}{Every numbered amendment and every mechanical decision, in order of date.}
\gentable{{\footnotesize\setlength{\tabcolsep}{3pt}
\begin{longtable}{>{\raggedright\arraybackslash}p{0.95\linewidth}}
\toprule
Deviation \\
\midrule
\endhead
Amendment A-13 (filed 2026-12-22, after the test reads, before any test metric). The registration fetched test files only inside the marker-holding test-read jobs (RL-0 \S{}I-12.2); the generative test reads wrote predictions without gold labels, and the scored test reads also wrote the gold matrices. For GoEmotions, SemEval and arXiv-54, the analysis took the test labels from those gold matrices, written by 13, 6 and 6 scored test reads, and read no test split again. The copies had the registered test ids and row counts and agreed exactly with one another. For OpenBookQA, which had no scored read, the test file was fetched on the analysis host at its pinned commit after its test reads had banked. It reproduced every test-read job's record of the test split. A-13 itself changed no prediction, claim, setting or analysis; the analysis deviations decided with it are listed in their own rows of this table. \\
\addlinespace[3pt]
Amendment A-11 (filed 2026-12-05) changed the package environment of the restarted DeBERTa-v3-large test reads, and host tools, after results existed. For those encoder arms it is a labelled deviation: their development metrics existed, and arXiv-54's DeBERTa-v3-large test reads were banked. \\
\addlinespace[3pt]
Path deviation (ruling of 2026-11-20): after the seed-0 development metrics of ten arms existed, a file on the code path of their seed 1--2 runs was changed. The changed lines run only inside online DPO's own check. \\
\addlinespace[3pt]
Amendment A-7 (filed 2026-11-15) changed two files on the code path of three T1 runs (the Qwen3 July rung, L3 and L4) whose development metrics already existed. These are labelled path deviations. \\
\addlinespace[3pt]
The T1 re-anchor gate GN2 failed; its diagnosis is reported with the T1 table. \\
\addlinespace[3pt]
The d1 gradient-parity gate failed: the d1-3B rows read `not run (engineering: gradient-parity gate failed)', and the registered fallback row is reported instead. \\
\addlinespace[3pt]
DAPO was not run (engineering: DIAG-10); online DPO was not run (engineering: DIAG-11 and DIAG-12). \\
\addlinespace[3pt]
SEC-SPIN uses matched SFT at seeds 1--3, not at seeds 0--2 as registered, because the selected +4-epoch run at seed 0 had no test read. For the same reason SEC-ENC on GoEmotions compares the encoders with GSPO and matched SFT at seeds 1--3, the confirmatory arms, so GSPO's selection seed 0 is not used. \\
\addlinespace[3pt]
SEC-PG's bound covers 15 of the 21 registered pairs (DAPO not run), at the registered per-pair level (Bonferroni-21), which is more conservative than Bonferroni over 15 (simultaneous coverage at least 96.4\%). \\
\addlinespace[3pt]
The arXiv-54 full-train encoder cells ran, although the registration drops them when no larger training set is defined, and none is. Their reads are reported as exploratory, and SEC-ENC on arXiv-54 keeps m = 2. \\
\addlinespace[3pt]
Rare-tier Macro-F1 is reported for GoEmotions only. The registered code (rlmlc/eval/per\_class.py, tier\_breakdown) tiers labels by their training support, with GoEmotions' rare threshold at 100 training examples, and only GoEmotions has a banked record of that support (the label-prior baseline's training prevalences); SemEval and arXiv-54 read `not computed (no banked train support)'. \\
\addlinespace[3pt]
Loop rate: the flag set at generation (truncated outputs whose last 64 tokens repeat an 8-gram at least 3 times), not the registered definition; the raw text was not kept. \\
\addlinespace[3pt]
The registration placed exploratory labels and adapter hashes `in the claims file'; that file was frozen before the test reads, so they are recorded in the results record instead. \\
\addlinespace[3pt]
The cost checkpoints CP2 and CP3 were not entered in the ledger. No cut other than C1 fired: every cell on another cut line was claimed, was merged into a claimed cell, has no claimed test read of its own, or reads `not run' for an engineering reason. \\
\addlinespace[3pt]
The GoEmotions, SemEval and arXiv-54 test labels are those the test-read jobs' own loader built; the analysis checked that every banked copy agreed, which finds a damaged or mis-written copy but not a labelling error common to the loader code. The analysis host ran Python 3.12 and the test-read jobs Python 3.13 (Unicode 15.0 and 15.1 in text normalisation); the OpenBookQA training draw and test record were reproduced exactly on the host. On 2026-12-19, before the amendment was filed, the host had already read OpenBookQA's training and validation files, which an earlier ruling kept off it, to test that it can rebuild the training draw; they hold no test row. OpenBookQA's answer keys have no reference written by the test-read jobs; they rest on the pinned file's SHA-256 and on two independent reads of it. \\
\addlinespace[3pt]
The CPU-only image-check mode was not built before gate GN0b, so the Python and torch version check ran as setup's check on the first G4 VM. \\
\addlinespace[3pt]
The number of SemEval training rows with an empty gold set was not recorded: counting them would have meant reading, on the analysis host, the file that also holds the SemEval test rows. \\
\addlinespace[3pt]
Left out of the paper's first version (decided on 2026-12-06, before any test metric); added in the second version, after the test results were known: the KL divergence of each policy from its warm start, measured by the registered probes. No probe ran for RFT, whose entries read `not computed (engineering)'. \\
\addlinespace[3pt]
Left out of the paper's first version (decided on 2026-12-06, before any test metric); added in the second version, after the test results were known: the comparison of the warm starts' best and final checkpoints. \\
\addlinespace[3pt]
Left out of the paper's first version (decided on 2026-12-06, before any test metric); added in the second version, after the test results were known: the development-set tables, with the development-set halves of the vendor-sampling and common-greedy sensitivity rows, the reward models' pair accuracy and rank correlation on development data, OpenBookQA's development-set answer shares, and the plain self-consistency row, which has development data only. For SemEval and arXiv-54 the language models' values are recomputed over the whole split from the stored predictions of its two halves. \\
\addlinespace[3pt]
Left out of the paper's first version (decided on 2026-12-06, before any test metric); added in the second version, after the test results were known: the per-run training table (policy entropy at the first and last logged step, staleness diagnostics by rollout topology, zero-variance group shares and trainer run time) and the training-side disclosures of the OpenBookQA arms (GSPO's zero-variance group share; the DPO arm's pair counts and chosen-answer shares). The run statuses, the eligibility diagnostics of the near-equivalence prediction and the audit figure were already in the first version. \\
\addlinespace[3pt]
Left out of the paper's first version (decided on 2026-12-06, before any test metric); added in the second version, after the test results were known: the main table's matching columns (G4-hours from solo runs, optimizer steps, sampled and trained tokens, and trainable and total parameter counts) and the thinking contrast's G4-hours and tokens per document. They stand in a table of their own. \\
\addlinespace[3pt]
Left out of the paper's first version (decided on 2026-12-06, before any test metric); added in the second version, after the test results were known: the T1 re-anchor table, with the one-seed variants of the earlier recipe that the registration calls L1 to L4. \\
\addlinespace[3pt]
Left out of the paper's first version (decided on 2026-12-06, before any test metric); added in the second version, after the test results were known: the registered re-analysis of the earlier runs, under amendment A-14. \\
\addlinespace[3pt]
Left out of the paper's first version (decided on 2026-12-06, before any test metric); added in the second version, after the test results were known: the closest-work table generated whole by the analysis tool from its reference-checked literature record. \\
\addlinespace[3pt]
Left out of the paper's first version (decided on 2026-12-06, before any test metric); added in the second version, after the test results were known: the compute appendix (G4-hours from solo runs, optimizer steps and tokens per method family, and the planning budget against the spend). \\
\addlinespace[3pt]
The registered calendar was not kept, because the analysis tools were not ready. It set the analysis of the test reads by Dec 5, with a buffer to Dec 6; the tables by Dec 11; the review panel by Dec 13; the regeneration audit by Dec 15; and the first version by Dec 16, at the latest Dec 18, otherwise in January. These steps ran later, and the registration appendix gives their dates. The outputs left out of the first version have their own rows. \\
\addlinespace[3pt]
The best-versus-final development evaluations registered for GSPO and matched SFT at seeds 1--3, the confirmatory arms, never ran: the plan of their training queue left out the setting that requests them. The warm starts at seeds 0--3 have them. They are descriptive and were never used for selection. \\
\addlinespace[3pt]
The registration planned to release the study's code with the paper. The first version released only the gradient test and the registration's public text (decided on 2026-12-22, after the test results were known). The second version releases the training and analysis code, except the parts that its paragraph on availability names. \\
\addlinespace[3pt]
The registration states the condition of the proposition on collapse in a wider form. On 22 December 2026, after the test results were known, a check of the draft showed that this form was too wide; the paper states and proves the narrower one. \\
\addlinespace[3pt]
The near-equivalence prediction for the policy-gradient variants reads `not tested', where the registration's remaining word was `inconclusive' (filed on 22 December 2026, before any test metric was computed; development scores were known). \\
\addlinespace[3pt]
The registration and the paper's first version name one earlier read of the GoEmotions official test split, in August 2026. The project's records hold three more earlier uses, found on 28 December 2026: a figure that scored three earlier models on some of its texts, a diagnostic built from pairs of texts, and the step that rebuilt the labels from the individual annotations. None of them trained a policy or a reward model, and none chose a model or a setting. The second version names all four. \\
\addlinespace[3pt]
\bottomrule
\end{longtable}}
\par\smallskip\noindent{\footnotesize Where a deviation followed a result, its row names it. Of the deviations that the first version's table lists, those decided in December 2026 followed the runs' development metrics and the banking of test reads that nobody had parsed; no test metric existed when any of them was decided. What the second version adds or changes was decided after the study's test results were known, unless its row says otherwise.}
}{tab:deviations}{Deviations from the registration, one row each, except the two process
deviations that the text of this appendix names. The order of the closest-work tables differs as well
(Appendix~\ref{app:closest}).}
\gentable{{\footnotesize\setlength{\tabcolsep}{3pt}
\begin{longtable}{>{\raggedright\arraybackslash}p{0.95\linewidth}}
\toprule
Disclosure \\
\midrule
\endhead
Test-read restarts (infrastructure failures, RL-0 I-12.6): the GoEmotions DeBERTa-v3-large reads GE-B.02 and GE-B.03 (DIAG-16, DIAG-17) and the SemEval DeBERTa-v3-large reads SE.01 and SE.02 (DIAG-14, DIAG-15; bring-up failures DIAG-18). \\[3pt]
The GoEmotions, SemEval and arXiv-54 encoders were trained, and arXiv-54's encoders read, under one identical package environment; the restarted encoder test reads differ from it in the sentencepiece/protobuf pair and in the image. The tokenizer is the same; this claim is about the tokenizer only and rests on determinism, since no fingerprint was recorded at training time. \\[3pt]
P1's test reads ran in one environment: image release-colab-external-images\_20261118-060058\_RC00, code manifest v15. P1's training runs used two images, which the registration asks to disclose: the warm starts (image release-colab-external-images\_20261112-060057\_RC00, code manifest v8); matched SFT and GSPO (image release-colab-external-images\_20261118-060058\_RC00, code manifest v12). \\[3pt]
Matching: matched SFT continues from the same warm starts as GSPO, on the same training prompts. In P1 it trains +4 epochs, the length that the registered development-set rule chose for Qwen3-1.7B on GoEmotions, while GSPO trains 2; on the other models and corpora both train 2 epochs. The arms are not matched in compute. \\[3pt]
The software stack of this study is not byte-identical to that of the July 2026 runs. \\[3pt]
Share of the registered core runs complete: 84.1\% (122 of 145); the disclosed alternatives are 85.9\% with the unselected +2-epoch matched-SFT cell out of the denominator and 83.4\% with the arXiv-54 data job counted incomplete. \\[3pt]
Decode noise is not resampled by the bootstrap. \\[3pt]
Training-row custody: at least 274 of the July 2,000 training rows were later assigned, with their annotations, to a held-out evaluation set, and at most 127 share normalised text with the validation or test split. No new arm trains on these 401 rows. \\[3pt]
About 4,600 pool texts also occur in a separate held-out evaluation set. This paper may train on them and never evaluates on them. \\[3pt]
The GoEmotions official test split was read once before this registration (August 2026) with adapters of the July line. No adapter trained in this study was read then, and no earlier test score is used. \\[3pt]
dev-B (the July holdout half) had about 110 prior looks. \\[3pt]
The SemEval validation split was used before this registration, by three earlier runs. \\[3pt]
The SemEval carve was not deduplicated against the official test split. \\[3pt]
arXiv-54 carries a pretraining contamination risk. \\[3pt]
The arXiv-54 training and dev rows are a fresh draw from the pinned source, not the July rows. \\[3pt]
Under code manifest versions 1 to 3 every LiquidAI d1-3B (decision model) readout trunk lay outside the vendor's interface (no beginning-of-sequence token, no user turn, no question header); the readout-format fix was deferred as a known defect and never made. The failed gradient-parity report was measured on that frame; its verdict stands, since it failed on bf16 rounding. \\[3pt]
OpenBookQA's dataset card gives its licence as ``unknown''; the owner verifies the terms before release, and the pre-written outcomes of amendment A-6 apply. Its test split is likely in pretraining data (closed-book config). \\[3pt]
The Qwen3.5-2B speed gate that fired C1 ran with the Gated DeltaNet layers on transformers' torch path. \\[3pt]
Training rows with an empty gold set: none for GoEmotions and arXiv-54, as registered, and none for OpenBookQA, whose rows each have one answer key; for SemEval the number was not recorded. \\[3pt]
OOV labels: arXiv-54 552, in 6.74\% of the rows; GoEmotions 30029, in 2.24\% of the rows; OpenBookQA 0, in 0.00\% of the rows; SemEval 113, in 0.53\% of the rows. \\[3pt]
arXiv-54: 45 of 54 labels have at least one test positive and enter Macro-F1. \\[3pt]
Resumes and reruns: GSPO (GoEmotions, Qwen3-4B, seed 0): 1 infrastructure rerun, resumed at step 480; GSPO (GoEmotions, Qwen3-4B, seed 1): 1 infrastructure rerun, resumed at step 432; GSPO (GoEmotions, Qwen3-4B, seed 2): 1 infrastructure rerun, resumed at step 312; GRPO, thinking on (GoEmotions, Qwen3-1.7B, seed 2): 1 infrastructure rerun, resumed at step 120; resumes not recorded for the frozen-LLM linear probe (GoEmotions, 6 runs), label-prior floor (GoEmotions, 1 run), DeBERTa-2k (arXiv-54, 3 runs), DeBERTa-2k (GoEmotions, 3 runs), DeBERTa-2k (SemEval, 3 runs), DeBERTa-full (arXiv-54, 3 runs), DeBERTa-full (GoEmotions, 3 runs) and DeBERTa-full (SemEval, 3 runs). \\[3pt]
A failure of the encoder test reads' compiled sentencepiece and protobuf parts after the test-read marker would have counted as an infrastructure rerun of that read; this residual risk was accepted. \\[3pt]
The GoEmotions, SemEval and arXiv-54 test labels are those the test-read jobs' own loader built; the analysis checked that every banked copy agreed, which finds a damaged or mis-written copy but not a labelling error common to the loader code. The analysis host ran Python 3.12 and the test-read jobs Python 3.13 (Unicode 15.0 and 15.1 in text normalisation); the OpenBookQA training draw and test record were reproduced exactly on the host. On 2026-12-19, before the amendment was filed, the host had already read OpenBookQA's training and validation files, which an earlier ruling kept off it, to test that it can rebuild the training draw; they hold no test row. OpenBookQA's answer keys have no reference written by the test-read jobs; they rest on the pinned file's SHA-256 and on two independent reads of it. \\[3pt]
\multicolumn{1}{p{0.9\linewidth}}{\itshape Gradient health of the policy-gradient training runs (seeds in square brackets)} \\*
\multicolumn{1}{p{0.9\linewidth}}{GoEmotions, Qwen3-1.7B: healthy: CISPO [0--2], DAPO (extension arm) [0--2], Dr. GRPO [0--2], GRPO [0--2], GRPO ($\beta$ = 0.04) [0], GRPO (July topology) [0], GRPO with a trained verifier reward [0--2], GRPO with a trained Qwen3-4B verifier reward [0--2], GSPO [0--3], PLAA-RTG [0--2], PLAA-scalar [0--2], PLAA span-local [0], unlabeled-pool RL with a reward model trained on the labeled rows [0--2], unlabeled-pool RL with a Qwen3-4B reward model trained on the labeled rows [0--2], unlabeled-pool RL with a reward model trained on the labeled rows (backbone frozen) [0--2], REINFORCE++-baseline [0--2], RLOO [0--2], GRPO, thinking off [0--2], GRPO, thinking on [0--2]} \\
\multicolumn{1}{p{0.9\linewidth}}{GoEmotions, Qwen3-1.7B: no learning signal: all groups zero-variance: format-only control [0]} \\
\multicolumn{1}{p{0.9\linewidth}}{GoEmotions, Gemma-3-1B-it: healthy: GSPO [0--2]} \\
\multicolumn{1}{p{0.9\linewidth}}{GoEmotions, LFM2.5-1.2B-Instruct: healthy: GSPO [0--2]} \\
\multicolumn{1}{p{0.9\linewidth}}{GoEmotions, Llama-3.2-1B-Instruct: healthy: GSPO [0--2], PLAA-RTG [0]} \\
\multicolumn{1}{p{0.9\linewidth}}{GoEmotions, Qwen3-4B: healthy: GSPO [0--2]} \\
\multicolumn{1}{p{0.9\linewidth}}{arXiv-54 (AAPD-style, reconstructed), Qwen3-1.7B: healthy: GSPO [0--2]} \\
\multicolumn{1}{p{0.9\linewidth}}{OpenBookQA, Qwen3-1.7B: no learning signal: all groups zero-variance: GSPO [0--2]} \\
\multicolumn{1}{p{0.9\linewidth}}{SemEval (held-out carve of the official train split), Qwen3-1.7B: healthy: GSPO [0--2], PLAA-RTG [0]} \\
\bottomrule
\end{longtable}}
}{tab:disclosures}{The disclosures the registration asks for, as printed in the first version. ``The owner'' is the author, and a ``new arm'' is any arm
trained in this study. The rows on earlier reads of GoEmotions' test split and on OpenBookQA's terms are out of date; the text of this appendix
says what holds now.}
\gentable{{\footnotesize\setlength{\tabcolsep}{3pt}
\begin{longtable}{>{\raggedright\arraybackslash}p{0.1\linewidth}>{\raggedright\arraybackslash}p{0.38\linewidth}>{\raggedright\arraybackslash}p{0.3\linewidth}>{\raggedright\arraybackslash}p{0.14\linewidth}}
\toprule
Cell & What it is & Status & Source \\
\midrule
\endhead
T0-01 & Set-up: first runs on the first three machines & infrastructure & a cost-table role \\
T0-02 & Set-up: smoke tests of the seven models & infrastructure & a cost-table role \\
T0-03 & Set-up: smoke and gradient-parity tests of the LiquidAI d1 models & infrastructure & a cost-table role \\
T0-04 & Set-up: speed gates for Qwen3.5-2B and LFM2.5-1.2B & not a job (a setup tool step) & a ruled reading \\
T0-05 & Set-up: per-stage rates of each model & infrastructure & a cost-table role \\
T0-06 & Set-up: evaluation batch sizes and the thinking token cap & infrastructure & a cost-table role \\
T0-07 & Set-up: noise of the policy ratio, and GSPO's clip band & not a job (a setup tool step) & a ruled reading \\
T0-08 & Set-up: parity of packed and unpacked yes/no scoring & infrastructure & a cost-table role \\
T0-09 & Set-up: host-failure drill & read as met by T0's production episodes; no separate drill job ran & the RL-1 record \\
T0-10 & Set-up: allowance for one repeat of a failed set-up gate & not a job (a rerun allowance) & a ruled reading \\
T1-01 & Re-run of the earlier recipe: Llama-3.2-1B, W (4-bit), seeds 0--2 & re-anchor & a cost-table role \\
T1-02 & Re-run of the earlier recipe: Llama-3.2-1B, continued SFT (4-bit), seeds 0--2 & re-anchor & a cost-table role \\
T1-03 & Re-run of the earlier recipe: Llama-3.2-1B, L0: RL by the July recipe (DAPO, $\beta$ = 0.04, 4-bit), seeds 0--2 & re-anchor (gate GN2: the tolerance to three earlier runs) & a cost-table role \\
T1-04 & Re-run of the earlier recipe: Llama-3.2-1B, warm starts for L1 (bf16) and L2 (chat template), seed 0 & re-anchor & a cost-table role \\
T1-05 & Re-run of the earlier recipe: Qwen3-1.7B, warm start for L3 and L4, seed 0 & re-anchor & a cost-table role \\
T1-06 & Re-run of the earlier recipe: Llama-3.2-1B, L1: L0 in bf16, seed 0 & re-anchor ladder & a cost-table role \\
T1-07 & Re-run of the earlier recipe: Llama-3.2-1B, L2: L1 with the chat template, seed 0 & re-anchor ladder & a cost-table role \\
T1-08 & Re-run of the earlier recipe: Qwen3-1.7B, L3: L2 on Qwen3-1.7B, seed 0 & re-anchor ladder & a cost-table role \\
T1-09 & Re-run of the earlier recipe: Qwen3-1.7B, L4: L3 in this study's topology, seed 0 & re-anchor ladder & a cost-table role \\
T1-10 & Re-run of the earlier recipe: Llama-3.2-1B, the July recipe with the PLAA-vote reward ($\beta$ = 0), seed 0 & not run & a ledger reading of 2026-11-15 \\
T2-01 & Zero-shot & claimed (1 test read) & the claims file \\
T2-02 & Few-shot (k = 8) & claimed (1 test read) & the claims file \\
T2-03 & W, seeds 0--3 & claimed (4 test reads) & the claims file \\
T2-04 & SFT learning-rate screen, seed 0 & screen (dev-A) & a cost-table role \\
T2-05 & LoRA placement check, seed 0 & pre-freeze check (switching rule) & a cost-table role \\
T2-06 & Matched SFT, +2 epochs, seed 0 & claimed (1 test read) & the claims file \\
T2-07 & Matched SFT, +4 epochs, seed 0 (length selection) & selection of matched SFT's length for P1 & a cost-table role \\
T2-08 & Matched SFT, +2 epochs, seeds 1--3 & not run (registered: the length rule chose +4 epochs for matched SFT) & the claims file's exclusion \\
T2-08b & Matched SFT, +4 epochs, seeds 1--3 & claimed (3 test reads) & the claims file \\
T2-09a & GRPO, seed 0 & claimed (1 test read) & the claims file \\
T2-09b & GRPO, seeds 1--2 & claimed (2 test reads) & the claims file \\
T2-10a & Dr. GRPO, seed 0 & claimed (1 test read) & the claims file \\
T2-10b & Dr. GRPO, seeds 1--2 & claimed (2 test reads) & the claims file \\
T2-11a & DAPO, seed 0 & not run (engineering: DIAG-10) & the claims file's exclusion \\
T2-11b & DAPO, seeds 1--2 & not run (engineering: DIAG-10) & the claims file's exclusion \\
T2-12a & GSPO, seed 0 & claimed (1 test read) & the claims file \\
T2-12b & GSPO, seeds 1--2 & read under T2-16 & the claims file's merge \\
T2-13a & CISPO, seed 0 & claimed (1 test read) & the claims file \\
T2-13b & CISPO, seeds 1--2 & claimed (2 test reads) & the claims file \\
T2-14a & RLOO, seed 0 & claimed (1 test read) & the claims file \\
T2-14b & RLOO, seeds 1--2 & claimed (2 test reads) & the claims file \\
T2-15a & REINFORCE++-baseline, seed 0 & claimed (1 test read) & the claims file \\
T2-15b & REINFORCE++-baseline, seeds 1--2 & claimed (2 test reads) & the claims file \\
T2-16 & The selected variant (GSPO), seeds 1--3 & claimed (3 test reads) & the claims file \\
T2-17 & Policy-gradient learning-rate grid on GRPO, seed 0 & screen (dev-A) & a cost-table role \\
T2-18 & The grid's edge-rule extension, seed 0 & not run & a ledger reading of 2026-11-18 \\
T2-19 & Learning-rate checks for GSPO, CISPO and RLOO, seed 0 & LR check (dev-A) & a cost-table role \\
T2-20 & Learning-rate checks for PLAA-scalar and PLAA-RTG, seed 0 & LR check (dev-A) & a cost-table role \\
T2-19L & One-epoch points at the selected learning rate for GSPO, CISPO and RLOO, seed 0 & LR check (dev-A) & a cost-table role \\
T2-20L & One-epoch points at the selected learning rate for PLAA-scalar and PLAA-RTG, seed 0 & LR check (dev-A) & a cost-table role \\
T2-19D & Learning-rate checks for Dr. GRPO, seed 0 & LR check (dev-A) & a cost-table role \\
T2-19E & Learning-rate checks for DAPO, seed 0 & not run (engineering: DIAG-10) & a ledger reading of 2026-11-18 \\
T2-19F & Learning-rate checks for REINFORCE++-baseline, seed 0 & LR check (dev-A) & a cost-table role \\
T2-21a & PLAA-scalar, seed 0 & claimed (1 test read) & the claims file \\
T2-21b & PLAA-scalar, seeds 1--2 & claimed (2 test reads) & the claims file \\
T2-22a & PLAA-RTG, seed 0 & claimed (1 test read) & the claims file \\
T2-22b & PLAA-RTG, seeds 1--2 & claimed (2 test reads) & the claims file \\
T2-23 & PLAA span-local, seed 0 & claimed (1 test read) & the claims file \\
T2-24 & GRPO ($\beta$ = 0.04), seed 0 & claimed (1 test read) & the claims file \\
T2-25 & GRPO (July topology), seed 0 & claimed (1 test read) & the claims file \\
T2-26 & Format-only control, seed 0 & claimed (1 test read) & the claims file \\
T2-27 & Preference-pair harvest, seeds 0--2 & data step for offline preference & a cost-table role \\
T2-28 & DPO screen (learning rate and $\beta$), seed 0 & screen (dev-A); transfers to IPO, KTO, online DPO & a cost-table role \\
T2-29a & DPO, seed 0 & claimed (1 test read) & the claims file \\
T2-29b & DPO, seeds 1--2 & claimed (2 test reads) & the claims file \\
T2-30a & IPO, seed 0 & claimed (1 test read) & the claims file \\
T2-30b & IPO, seeds 1--2 & claimed (2 test reads) & the claims file \\
T2-31a & KTO, seed 0 & claimed (1 test read) & the claims file \\
T2-31b & KTO, seeds 1--2 & claimed (2 test reads) & the claims file \\
T2-32a & SimPO, seed 0 & claimed (1 test read) & the claims file \\
T2-32b & SimPO, seeds 1--2 & claimed (2 test reads) & the claims file \\
T2-33a & ORPO, seed 0 & claimed (1 test read) & the claims file \\
T2-33b & ORPO, seeds 1--2 & claimed (2 test reads) & the claims file \\
T2-34a & Online DPO, seed 0 & not run (engineering: DIAG-11/DIAG-12) & the claims file's exclusion \\
T2-34b & Online DPO, seeds 1--2 & not run (engineering: DIAG-11/DIAG-12) & the claims file's exclusion \\
T2-35 & SimPO learning-rate screen, seed 0 & screen (dev-A) & a cost-table role \\
T2-36a & RFT and RFT/STaR, seed 0 & claimed (2 test reads) & the claims file \\
T2-36b & RFT and RFT/STaR, seeds 1--2 & claimed (4 test reads) & the claims file \\
T2-37a & SPIN, seed 0 & claimed (1 test read) & the claims file \\
T2-37b & SPIN, seeds 1--2 & claimed (2 test reads) & the claims file \\
T2-38a & TTRL-style on a held-out unlabeled pool, seed 0 & claimed (1 test read) & the claims file \\
T2-38b & TTRL-style on a held-out unlabeled pool, seeds 1--2 & claimed (2 test reads) & the claims file \\
T2-39a & Intuitor, seed 0 & claimed (1 test read) & the claims file \\
T2-39b & Intuitor, seeds 1--2 & claimed (2 test reads) & the claims file \\
T2-40 & BCE-W readout, seeds 0--2 & not run (engineering) & the claims file's exclusion \\
T2-41 & Continued BCE readout, seeds 0--2 & not run (engineering) & the claims file's exclusion \\
T2-42 & EJ readout, seeds 0--2 & not run (engineering) & the claims file's exclusion \\
T2-43 & Decision-level PG, seeds 0--2 & not run (engineering) & the claims file's exclusion \\
T2-44a & Classification head, seed 0 & not run (engineering) & the claims file's exclusion \\
T2-44b & Classification head, seeds 1--2 & not run (engineering) & the claims file's exclusion \\
T2-45 & Learning-rate screen of the four decision-readout arms, seed 0 & not run (engineering) & a ruled reading \\
T2-46 & Learning-rate screen of the classification head, seed 0 & not run (engineering) & a ruled reading \\
T2-47 & Frozen-LLM linear probe & claimed (1 test read) & the claims file \\
T2-48 & Label-prior floor & claimed (1 test read) & the claims file \\
T2-49 & Qwen3-32B (4-bit) zero-shot & claimed (1 test read) & the claims file \\
T2-50 & Qwen3-32B (4-bit) few-shot (k = 8) & claimed (1 test read) & the claims file \\
T2-51 & The plain self-consistency row (development data only) & no test read (the plain self-consistency row is dev-B only) & the RL-1 record \\
T2-52 & Off-task panel: the base model, W, matched SFT and the selected variant, seeds 1--3 & not computed (engineering) & the RL-1 record \\
T2-53 & Vendor-sampling decodes of the selected variant and of matched SFT (+2 epochs), seeds 1--3 & claimed (3 test reads) & the claims file \\
T2-53b & Vendor-sampling decodes of matched SFT (+4 epochs), seeds 1--3 & claimed (3 test reads) & the claims file \\
T2-54a & Best-versus-final development evaluations of W, seeds 0--3 & descriptive (the warm starts' best and final checkpoints) & a cost-table role \\
T2-54b & Best-versus-final development evaluations of matched SFT, the selected variant and the decision readouts & not computed (engineering) & a ruled reading \\
T2-55a & GRPO with a trained verifier reward, seed 0 & claimed (1 test read) & the claims file \\
T2-55b & GRPO with a trained verifier reward, seeds 1--2 & claimed (2 test reads) & the claims file \\
T2-56a & Unlabeled-pool RL with a reward model trained on the labeled rows, seed 0 & claimed (1 test read) & the claims file \\
T2-56b & Unlabeled-pool RL with a reward model trained on the labeled rows, seeds 1--2 & claimed (2 test reads) & the claims file \\
T2-57a & Unlabeled-pool RL with a reward model trained on the labeled rows (backbone frozen), seed 0 & claimed (1 test read) & the claims file \\
T2-57b & Unlabeled-pool RL with a reward model trained on the labeled rows (backbone frozen), seeds 1--2 & claimed (2 test reads) & the claims file \\
T2-58a & GRPO with a trained Qwen3-4B verifier reward, seed 0 & claimed (1 test read) & the claims file \\
T2-58b & GRPO with a trained Qwen3-4B verifier reward, seeds 1--2 & claimed (2 test reads) & the claims file \\
T2-59a & Unlabeled-pool RL with a Qwen3-4B reward model trained on the labeled rows, seed 0 & claimed (1 test read) & the claims file \\
T2-59b & Unlabeled-pool RL with a Qwen3-4B reward model trained on the labeled rows, seeds 1--2 & claimed (2 test reads) & the claims file \\
T2-60 & Learning-rate checks for DAPO (extension arm), seed 0 & LR check (dev-A); descriptive (never a candidate for the selected variant; outside P1 and SEC-PG's bound) & a cost-table role \\
T2-61a & DAPO (extension arm), seed 0 & claimed (1 test read) & the claims file \\
T2-61b & DAPO (extension arm), seeds 1--2 & claimed (2 test reads) & the claims file \\
T3-1-01 & Qwen3-4B: zero-shot & claimed (1 test read) & the claims file \\
T3-1-02 & Qwen3-4B: few-shot (k = 8) & claimed (1 test read) & the claims file \\
T3-1-03 & Qwen3-4B: W, seeds 0--2 & claimed (3 test reads) & the claims file \\
T3-1-04 & Qwen3-4B: matched SFT, +2 epochs, seeds 0--2 & claimed (3 test reads) & the claims file \\
T3-1-05a & Qwen3-4B: the selected variant (GSPO), seed 0 & claimed (1 test read) & the claims file \\
T3-1-05b & Qwen3-4B: the selected variant (GSPO), seeds 1--2 & claimed (2 test reads) & the claims file \\
T3-1-06 & Qwen3-4B: DPO, seed 0 & claimed (1 test read) & the claims file \\
T3-1-07 & Qwen3-4B: learning-rate check of the selected variant, seed 0 & LR check (dev-A) & a cost-table role \\
T3-1-08 & Qwen3-4B: frozen-LLM linear probe & claimed (1 test read) & the claims file \\
T3-2-01 & Gemma-3-1B-it: zero-shot & claimed (1 test read) & the claims file \\
T3-2-02 & Gemma-3-1B-it: few-shot (k = 8) & claimed (1 test read) & the claims file \\
T3-2-03 & Gemma-3-1B-it: W, seeds 0--2 & claimed (3 test reads) & the claims file \\
T3-2-04 & Gemma-3-1B-it: matched SFT, +2 epochs, seeds 0--2 & claimed (3 test reads) & the claims file \\
T3-2-05a & Gemma-3-1B-it: the selected variant (GSPO), seed 0 & claimed (1 test read) & the claims file \\
T3-2-05b & Gemma-3-1B-it: the selected variant (GSPO), seeds 1--2 & claimed (2 test reads) & the claims file \\
T3-2-06 & Gemma-3-1B-it: DPO, seed 0 & claimed (1 test read) & the claims file \\
T3-2-07 & Gemma-3-1B-it: learning-rate check of the selected variant, seed 0 & LR check (dev-A) & a cost-table role \\
T3-2-08 & Gemma-3-1B-it: frozen-LLM linear probe & claimed (1 test read) & the claims file \\
T3-3-01 & LFM2.5-1.2B-Instruct: zero-shot & claimed (1 test read) & the claims file \\
T3-3-02 & LFM2.5-1.2B-Instruct: few-shot (k = 8) & claimed (1 test read) & the claims file \\
T3-3-03 & LFM2.5-1.2B-Instruct: W, seeds 0--2 & claimed (3 test reads) & the claims file \\
T3-3-04 & LFM2.5-1.2B-Instruct: matched SFT, +2 epochs, seeds 0--2 & claimed (3 test reads) & the claims file \\
T3-3-05a & LFM2.5-1.2B-Instruct: the selected variant (GSPO), seed 0 & claimed (1 test read) & the claims file \\
T3-3-05b & LFM2.5-1.2B-Instruct: the selected variant (GSPO), seeds 1--2 & claimed (2 test reads) & the claims file \\
T3-3-06 & LFM2.5-1.2B-Instruct: DPO, seed 0 & claimed (1 test read) & the claims file \\
T3-3-07 & LFM2.5-1.2B-Instruct: learning-rate check of the selected variant, seed 0 & LR check (dev-A) & a cost-table role \\
T3-3-08 & LFM2.5-1.2B-Instruct: frozen-LLM linear probe & claimed (1 test read) & the claims file \\
T3-4-01 & Llama-3.2-1B-Instruct: zero-shot & claimed (1 test read) & the claims file \\
T3-4-02 & Llama-3.2-1B-Instruct: few-shot (k = 8) & claimed (1 test read) & the claims file \\
T3-4-03 & Llama-3.2-1B-Instruct: W, seeds 0--2 & claimed (3 test reads) & the claims file \\
T3-4-04 & Llama-3.2-1B-Instruct: matched SFT, +2 epochs, seeds 0--2 & claimed (3 test reads) & the claims file \\
T3-4-05a & Llama-3.2-1B-Instruct: the selected variant (GSPO), seed 0 & claimed (1 test read) & the claims file \\
T3-4-05b & Llama-3.2-1B-Instruct: the selected variant (GSPO), seeds 1--2 & claimed (2 test reads) & the claims file \\
T3-4-06 & Llama-3.2-1B-Instruct: DPO, seed 0 & claimed (1 test read) & the claims file \\
T3-4-07 & Llama-3.2-1B-Instruct: learning-rate check of the selected variant, seed 0 & LR check (dev-A) & a cost-table role \\
T3-4-08 & Llama-3.2-1B-Instruct: frozen-LLM linear probe & claimed (1 test read) & the claims file \\
T3-5-01 & Qwen3.5-2B: zero-shot & not run (C1) & the claims file's exclusion \\
T3-5-02 & Qwen3.5-2B: few-shot (k = 8) & not run (C1) & the claims file's exclusion \\
T3-5-03 & Qwen3.5-2B: W, seeds 0--2 & not run (C1) & the claims file's exclusion \\
T3-5-04 & Qwen3.5-2B: matched SFT, +2 epochs, seeds 0--2 & not run (C1) & the claims file's exclusion \\
T3-5-05a & Qwen3.5-2B: the selected variant (GSPO), seed 0 & not run (C1) & the claims file's exclusion \\
T3-5-05b & Qwen3.5-2B: the selected variant (GSPO), seeds 1--2 & not run (C1) & the claims file's exclusion \\
T3-5-06 & Qwen3.5-2B: DPO, seed 0 & not run (C1) & the claims file's exclusion \\
T3-5-07 & Qwen3.5-2B: learning-rate check of the selected variant, seed 0 & not run (C1) & the RL-1 record \\
T3-5-08 & Qwen3.5-2B: frozen-LLM linear probe & not run (C1) & the claims file's exclusion \\
T3-4-09 & Llama-3.2-1B-Instruct: RFT, seed 0 & claimed (1 test read) & the claims file \\
T3-4-10 & Llama-3.2-1B-Instruct: PLAA-RTG, seed 0 & claimed (1 test read) & the claims file \\
T4-SE-01 & SemEval: zero-shot & claimed (1 test read) & the claims file \\
T4-SE-02 & SemEval: W, seeds 0--2 & claimed (3 test reads) & the claims file \\
T4-SE-03 & SemEval: matched SFT, +2 epochs, seeds 0--2 & claimed (3 test reads) & the claims file \\
T4-SE-04a & SemEval: the selected variant (GSPO), seed 0 & claimed (1 test read) & the claims file \\
T4-SE-04b & SemEval: the selected variant (GSPO), seeds 1--2 & claimed (2 test reads) & the claims file \\
T4-SE-05 & SemEval: LiquidAI d1-3B (decision model) zero-shot readout & not run (engineering: gradient-parity gate failed) & the claims file's exclusion \\
T4-AX-01 & arXiv-54: zero-shot & claimed (1 test read) & the claims file \\
T4-AX-02 & arXiv-54: W, seeds 0--2 & claimed (3 test reads) & the claims file \\
T4-AX-03 & arXiv-54: matched SFT, +2 epochs, seeds 0--2 & claimed (3 test reads) & the claims file \\
T4-AX-04a & arXiv-54: the selected variant (GSPO), seed 0 & claimed (1 test read) & the claims file \\
T4-AX-04b & arXiv-54: the selected variant (GSPO), seeds 1--2 & claimed (2 test reads) & the claims file \\
T4-AX-05 & arXiv-54: LiquidAI d1-3B (decision model) zero-shot readout & not run (engineering: gradient-parity gate failed) & the claims file's exclusion \\
T4-SE-06 & SemEval: PLAA-RTG, seed 0 & claimed (1 test read) & the claims file \\
T4-SE-07 & SemEval: DPO, seed 0 & claimed (1 test read) & the claims file \\
T4-SE-08 & SemEval: RFT, seed 0 & claimed (1 test read) & the claims file \\
T4-AX-00 & arXiv-54: the training and validation sets, rebuilt from the pinned source & data job (billed VM time) & a cost-table role \\
T4-ENC-GE-2k & DeBERTa-2k, seeds 0--2 & claimed (3 test reads) & the claims file \\
T4-ENC-GE-full & DeBERTa-full, seeds 0--2 & claimed (3 test reads) & the claims file \\
T4-ENC-SE-2k & SemEval: DeBERTa-2k, seeds 0--2 & claimed (3 test reads) & the claims file \\
T4-ENC-SE-full & SemEval: DeBERTa-full, seeds 0--2 & claimed (3 test reads) & the claims file \\
T4-ENC-AX-2k & arXiv-54: DeBERTa-2k, seeds 0--2 & claimed (3 test reads) & the claims file \\
T4-ENC-AX-full & arXiv-54: DeBERTa-full, seeds 0--2 & claimed (3 test reads) & the claims file \\
T4-OB-00 & OpenBookQA: loader check and token cap & a set-up job (no evaluation and no test read) & the RL-1 record \\
T4-OB-01 & OpenBookQA: zero-shot & claimed (1 test read) & the claims file \\
T4-OB-02 & OpenBookQA: few-shot (k = 8) & claimed (1 test read) & the claims file \\
T4-OB-03 & OpenBookQA: W, seeds 0--2 & claimed (3 test reads) & the claims file \\
T4-OB-04 & OpenBookQA: matched SFT, +2 epochs, seeds 0--2 & claimed (3 test reads) & the claims file \\
T4-OB-05a & OpenBookQA: the selected variant (GSPO), seed 0 & claimed (1 test read) & the claims file \\
T4-OB-05b & OpenBookQA: the selected variant (GSPO), seeds 1--2 & claimed (2 test reads) & the claims file \\
T4-OB-06 & OpenBookQA: DPO, seed 0 & claimed (1 test read) & the claims file \\
T4-OB-07 & OpenBookQA: RFT, seed 0 & claimed (1 test read) & the claims file \\
T5-01 & GRPO from the base model, thinking on, seeds 0--2 & claimed (3 test reads) & the claims file \\
T5-02 & GRPO from the base model, thinking off, seeds 0--2 & claimed (3 test reads) & the claims file \\
T5-03 & Learning-rate check of GRPO, thinking on, seed 0 & LR check (dev-A) & a cost-table role \\
T5-04 & Learning-rate check of GRPO, thinking off, seed 0 & LR check (dev-A) & a cost-table role \\
T5-05 & Zero-shot, thinking on & claimed (1 test read) & the claims file \\
T5-06 & Zero-shot, thinking off & claimed (1 test read) & the claims file \\
T5-07 & GRPO, thinking on, common greedy decoding, seeds 0--2 & claimed (3 test reads) & the claims file \\
T5-08 & GRPO, thinking off, common greedy decoding, seeds 0--2 & claimed (3 test reads) & the claims file \\
T5-09 & Zero-shot, thinking on and off, common greedy decoding & claimed (2 test reads) & the claims file \\
T5-10 & Qwen3-4B zero-shot, thinking on & claimed (1 test read) & the claims file \\
T5-11 & Qwen3-4B zero-shot, thinking off & claimed (1 test read) & the claims file \\
T5-12 & LFM2.5-1.2B-Thinking zero-shot & claimed (1 test read) & the claims file \\
T6-01 & LiquidAI d1-3B (decision model): zero-shot readout & not run (engineering: gradient-parity gate failed) & the claims file's exclusion \\
T6-02 & LiquidAI d1-3B (decision model): BCE-W readout, seeds 0--2 & not run (engineering: gradient-parity gate failed) & the claims file's exclusion \\
T6-03 & LiquidAI d1-3B (decision model): continued BCE readout, seeds 0--2 & not run (engineering: gradient-parity gate failed) & the claims file's exclusion \\
T6-04 & LiquidAI d1-3B (decision model): EJ readout, seeds 0--2 & not run (engineering: gradient-parity gate failed) & the claims file's exclusion \\
T6-05 & LiquidAI d1-3B (decision model): decision-level PG, seeds 0--2 & not run (engineering: gradient-parity gate failed) & the claims file's exclusion \\
T6-06 & LiquidAI d1-3B (decision model): learning-rate screen of its four trained readouts, seed 0 & not run (engineering: gradient-parity gate failed) & the RL-1 record \\
T6-07 & d1-2B zero-shot & not computed (engineering) & the claims file's exclusion \\
T6-08 & LiquidAI d1-3B (decision model): frozen-LLM linear probe on its features & claimed (1 test read) & the claims file \\
T9-GE-A & Test reads: GoEmotions, the Qwen3-1.7B arms without thinking & test read (each registered adapter once; marker before generation) & a cost-table role \\
T9-GE-B & Test reads: GoEmotions, the other models, the encoders, the verifier-reward arms and the DAPO extension arm & test read (each registered adapter once; marker before generation) & a cost-table role \\
T9-GE-C & Test reads: GoEmotions, the thinking arms and rows & test read (each registered adapter once; marker before generation) & a cost-table role \\
T9-SE & Test reads: SemEval & test read (each registered adapter once; marker before generation) & a cost-table role \\
T9-AX & Test reads: arXiv-54 & test read (each registered adapter once; marker before generation) & a cost-table role \\
T9-OB & Test reads: OpenBookQA & test read (each registered adapter once; marker before generation) & a cost-table role \\
\multicolumn{4}{p{0.9\linewidth}}{T2-16, T2-53, T3-1-05a, T3-1-05b, T3-2-05a, T3-2-05b, T3-3-05a, T3-3-05b, T3-4-05a, T3-4-05b, T4-SE-04a, T4-SE-04b, T4-AX-04a, T4-AX-04b, T4-OB-05a, T4-OB-05b for GRPO, Dr. GRPO, DAPO, CISPO, RLOO and REINFORCE++-baseline: not applicable (the selected variant is GSPO) (source: the claims file's exclusion)} \\
\multicolumn{4}{p{0.9\linewidth}}{T2-53 for matched SFT (+2 epochs): not run (registered: the vendor-sampling row admits only matched SFT at +2 epochs, and the selected length is +4 epochs) (source: the claims file's exclusion)} \\
\multicolumn{4}{p{0.9\linewidth}}{T3-1-07, T3-2-07, T3-3-07, T3-4-07 for GRPO, Dr. GRPO, DAPO, CISPO, RLOO and REINFORCE++-baseline: not applicable (the selected variant is GSPO) (source: a ruled reading)} \\
\multicolumn{4}{p{0.9\linewidth}}{T5-01, T5-07 for GRPO, thinking on (registered fallback arm): not applicable (registered fallback arm; the cell ran its arm) (source: the claims file's exclusion)} \\
\multicolumn{4}{p{0.9\linewidth}}{T5-02, T5-08 for GRPO, thinking off (registered fallback arm): not applicable (registered fallback arm; the cell ran its arm) (source: the claims file's exclusion)} \\
\multicolumn{4}{p{0.9\linewidth}}{T5-03 for GRPO, thinking on (registered fallback arm): not applicable (registered fallback arm; the cell ran its arm) (source: a ruled reading)} \\
\multicolumn{4}{p{0.9\linewidth}}{T5-04 for GRPO, thinking off (registered fallback arm): not applicable (registered fallback arm; the cell ran its arm) (source: a ruled reading)} \\
\addlinespace[3pt]
\multicolumn{4}{p{0.9\linewidth}}{\itshape Off-task panel} \\*
\multicolumn{4}{p{0.9\linewidth}}{not computed (engineering)} \\
\bottomrule
\end{longtable}}
\par\smallskip\noindent{\footnotesize Cut C1 fired at T0: Qwen3.5-2B's cells read `not run (C1)'.}
}{tab:status}{Every registered cell: what it is, what became of it, and the record that says so.}

\section{Data custody}
\label{app:custody}

\begin{itemize}
  \item \textbf{Training rows.} 401 rows of an earlier GoEmotions training sample are excluded from all training in this study.
    At least 274 were later assigned, with their annotations, to a held-out evaluation set; at most 127 share
    normalised text with the validation or test split. They are replaced by 417 rows ranked by a salted hash among pool
    rows whose gold labels pass GoEmotions' two-vote rule; with the 1,599 rows that remain, they make the 2,016. The salt was fixed from the approved design's hash before
    any data was drawn.
  \item \textbf{Shared pool texts.} About 4,600 texts of the training pool also occur in a separate held-out
    evaluation set. This study may train on them and never evaluates on them.
  \item \textbf{Unlabelled pool.} The label-free arms and the learned-reward pool arms train on prompts drawn from
    33,267 GoEmotions training texts outside the 2,016 training rows, without using their labels.
  \item \textbf{Encoder training pools.} Besides the 2,016 rows, the DeBERTa encoders of GoEmotions and SemEval also
    train on a larger pool. For GoEmotions this pool holds 35,283 rows; the whole official training split is never
    used. For SemEval it is the official training split minus the test carve. No larger training set is defined for
    the arXiv-54 fresh draw, so the registration drops the larger-pool encoder runs there. They ran all the same, on
    the same 2,016 rows. This is a listed deviation (Table~\ref{tab:deviations}); their results are shown as
    exploratory and enter no decision.
  \item \textbf{Earlier uses of the test split.} Our earlier work had used GoEmotions' official test split four times. In August 2026,
    adapters of the earlier runs were scored on it. In July 2026, a figure scored three earlier models on up to 40 of its texts per rare or
    mid-frequency label, and a diagnostic was built from pairs of texts by a script that reads this split too unless told otherwise, so some of
    these pairs may hold test texts. The step that rebuilt the
    labels from the individual annotations processed all official rows, those of this split included. None of these uses trained a
    policy or a reward model. The earlier work's own record of the split, written in July 2026 before the use of August, adds that the other three
    chose no model and no setting. No
    adapter trained in this study was involved, and this study uses no earlier test score. The
    registration and the first version of this paper name only the use of August 2026; we found the others in our records on 28 December 2026.
  \item \textbf{Earlier looks at development data.} The half of the
    GoEmotions validation split used for selection (dev-B) had about 110 earlier looks. The SemEval validation split was used by three earlier runs.
  \item \textbf{SemEval.} The test carve holds 1,500 rows of the official training split, outside the earlier
    2,000-row training sample, with normalised-text groups kept together and groups that occur in the validation split
    excluded. It was not deduplicated against the official test split, which is never fetched.
  \item \textbf{arXiv-54.} The 500 registered test rows are found inside the test-read job by a hash join over the public
    dataset~\citep{permutans2025arxiv} at commit \texttt{1bfcc055}. Training and development rows are a fresh draw from the
    same dataset, not the earlier rows. The task
    follows AAPD~\citep{yang2018sgm} in spirit only, and pretraining contamination is possible.
  \item \textbf{Test labels in the analysis.} The generative test reads wrote predictions only; the scored test reads,
    those of the arms that output scores (encoders, probes and the prior floor), also wrote the gold matrix of the test
    rows. For GoEmotions, SemEval and arXiv-54 the analysis used those gold matrices and read no test split again: every
    copy (13, 6 and 6) had the registered test ids and row count and agreed with every other cell by cell. The scored
    reads' predictions were also recomputed from their stored scores, and every recomputed prediction agreed. For
    OpenBookQA, after every test read had banked, the analysis host fetched the test file at its pinned commit (size and
    SHA-256 checked), kept only row ids and answer keys, and checked them against each test-read job's record of the test
    split. An amendment filed before any test metric was computed fixed these sources and their order: first the check
    that every read of the corpus is complete, then a dated opening entry, then the labels.
  \item \textbf{Loading.} Every file is fetched by exact name at a pinned commit and checked by size and hash. The test
    files of GoEmotions and OpenBookQA are fetched only inside test-read jobs, under a marker written before generation;
    the one exception is OpenBookQA's test file, which the analysis fetched again, for its answer keys, after that corpus's
    reads were complete. The test rows of SemEval and arXiv-54 sit in the public files that the training rows come from.
    Only the test-read jobs keep them; every other job that loads these files drops them in memory. A corpus's results stayed unread until all of its reads were stored.
\end{itemize}

\section{Closest work}
\label{app:closest}

Tables~\ref{tab:closest} to~\ref{tab:closest-other} list the closest prior studies of RL post-training for classification
and for judging, as each paper reports them: first multi-label tasks, then other text classification, then other modalities,
judges and guards. The registration planned to open this list with Wang et al.~\citep{wang2026posttraining}, who now lead
Table~\ref{tab:closest-start}; the multi-label studies that train supervision further (Table~\ref{tab:closest}) come
first, because they are closer to our question.

\begin{sidewaystable}
\centering
\setlength{\belowcaptionskip}{6pt}
\caption{Four earlier studies of language models on multi-label tasks train supervision further than RL's starting point,
and their answers differ. Every row gives what its paper reports; the last one is this study. This study's supervised arm is matched in warm start and prompts, with at least as many
passes. \emph{SFT arm matched?}: whether the paper trains a supervised arm matched to its RL arm (y, partial or n; what is
matched in brackets or after the colon). \emph{RL $-$ SFT}: as reported, or computed from the paper's table cells; in points,
except fractions for this study, whose cell is the confirmatory contrast (Qwen3-1.7B, GoEmotions) with its 95\% bootstrap
interval. n.r.: not reported.}
\label{tab:closest}
\scriptsize
\setlength{\tabcolsep}{3pt}
\begin{tabular}{L{0.85in}L{1.15in}L{0.7in}L{0.95in}L{0.4in}L{1.0in}L{0.8in}L{1.05in}L{1.3in}}
\toprule
Study & Task & Labels & Model & LoRA & Reward & Metric RL moved & SFT arm matched? & RL $-$ SFT as reported \\
\midrule
\citet{singh2026graph} & ICD-10-CM coding as a walk down the code hierarchy, MIMIC-IV~\citep{johnson2023mimic} & 50 (all 15,761 without RL) & Qwen3-4B-Instruct-2507 & y & mean of set F1 and path F1 & none: ties the starting point & y (warm start, data): SFT continued on the same 3,000 notes for up to 3 epochs, GRPO for 1 at a tenth of the learning rate & 50 codes: micro $-$2.1, macro $-$3.4 \\
\addlinespace[2.5pt]
G.~Yang et al.~\citep{yang2026controllable} & labelling unsafe videos & 6 & Qwen2.5-VL-7B~\citep{bai2025qwen25vl}, Qwen3-VL-8B~\citep{bai2025qwen3vl} & SFT: y; RL: n.r. & set overlap (Jaccard; or a Tversky index~\citep{tversky1977features} with adaptive weights) + format & in-domain real videos: all four metrics up, except micro- and macro-F1 with the Jaccard reward on 8B (exact-match arm left out) & partial (data): SFT extended from 1 epoch to 3; RL 3 epochs from the 1-epoch model & Jaccard / macro-F1, same videos: Jaccard reward 7B +2.16 / $-$7.17, 8B $-$6.82 / $-$11.69; adaptive (global) 7B +7.51 / +5.05, 8B +1.36 / $-$2.05 \\
\addlinespace[2.5pt]
\citet{fesser2026posttraining} & protein function as a set of Gene Ontology~\citep{ashburner2000gene} terms; also DNA pathway and RNA target prediction (accuracy) & RNA: 5 candidates; DNA: 37 diseases; proteins n.r. & Qwen3-1.7B, 4B; Gemma~4 E2B; frozen biology encoders & y & F1 of the term set (proteins); format + correctness (DNA, RNA) & F$_{\max}$ (proteins) and accuracy up, except in-domain RNA accuracy on 1.7B & partial: proteins, SFT of 1 to 32 epochs, RL up to 8 after 4 of SFT; DNA, RNA, 8 passes in total per arm & best against best length, in / out of domain: proteins 1.7B +43.7 / +46.0, 4B +54.8 / +59.2. DNA, RNA (4 + 4 against 8 epochs): $-$12.5 to +10.8 / +3.9 to +13.8 \\
\addlinespace[2.5pt]
\citet{wei2026reinforcement} & diseases in radiology reports, 3 test sets & 13 & Llama~3.1 8B, Qwen2.5-3B, Phi-3-mini~\citep{abdin2024phi3} & SFT: n; RL: Llama only & 0.8 $\times$ mean of precision and recall + 0.2 $\times$ format & micro-F1 up in 8 of 9 pairs of model and test set & partial (warm start): SFT continued on 200 of RL's 2,000 reports, with written reasoning & micro-F1 $-$13.1 to +9.4 against the continued SFT (above it in 5 of 9 pairs); $-$0.9 to +8.5 against RL's start \\
\midrule
This study & multi-label text classification: GoEmotions, SemEval-2018 E-c, arXiv-54 & 28 / 11 / 54 & Qwen3-1.7B; four further models & y & format + 3 $\times$ example-based Jaccard & undecided (registered primary: Macro-F1) & y (warm start, prompts); SFT 4 epochs to RL's 2 in the confirmatory contrast & \rlClosestWork{} (seed-dominated) \\
\bottomrule
\end{tabular}%

\end{sidewaystable}

\begin{sidewaystable}
\centering
\setlength{\belowcaptionskip}{6pt}
\caption{The other studies of multi-label tasks compare RL with the model it started from, or with a separate supervised arm.
Every row gives what its paper reports. Three of the five fine-grained tasks of Mei et al.\ allow several
labels. Columns and abbreviations as in Table~\ref{tab:closest};
differences are in points (fractions for P.~Yang et al.). Section~\ref{sec:related} also discusses a classifier network
trained by policy gradient on partly annotated data~\citep{jia2024combining} and two studies without
RL~\citep{ma2025multilabel,yousefiramandi2025finetuning}.}
\label{tab:closest-start}
\scriptsize
\setlength{\tabcolsep}{3pt}
\begin{tabular}{L{0.85in}L{1.15in}L{0.7in}L{0.95in}L{0.4in}L{1.0in}L{0.8in}L{1.05in}L{1.3in}}
\toprule
Study & Task & Labels & Model & LoRA & Reward & Metric RL moved & SFT arm matched? & RL $-$ SFT as reported \\
\midrule
\citet{wang2026posttraining} & generative ICD coding, MIMIC-III~\citep{johnson2016mimic} and MIMIC-IV~\citep{johnson2023mimic} & 50 (Top-50); all codes, count n.r.\ (Full) & Qwen2.5-1.5B~\citep{qwen2025qwen25}, Qwen3-4B & y & sample-level F1 of the code set; 0 if malformed & vanilla GRPO: micro-F1 up; macro-F1 down (Top-50), mixed (Full) & n: GRPO adds 3 epochs to the SFT model; no continued-SFT arm & Top-50: micro +0.6 to +1.3, macro $-$0.6 to $-$0.2. Full: micro +3.8 to +12.8, macro $-$1.0 to +2.9 \\
\addlinespace[2.5pt]
\citet{yu2026chestphenot} & findings in chest X-ray reports, with status and evidence & 13 findings, 3 statuses & Qwen2.5-Instruct 0.5B, 1.5B, 3B & SFT: n (full); RL: n.r. & mean of precision and recall over finding--status pairs, + format & micro-F1 up, mostly under shift & n: GRPO adds 1 epoch to the 5-epoch SFT model & micro-F1: $-$0.3 to +0.3 in distribution, 0.0 to +2.9 on two shifted sets \\
\addlinespace[2.5pt]
\citet{zhang2026retrieval} & attack techniques in cyber-threat text, 4 test sets & 127 to 300 per test set; 1.0 to 3.3 per text & Ministral-8B-Instruct~\citep{mistral2024ministraux}, Qwen3-8B & y & 0.45 $\times$ precision + 0.45 $\times$ recall + 0.1 $\times$ format & F1 up, precision down & n: GRPO adds 1 epoch on examples that the 3-epoch SFT model gets wrong & average F1, parent techniques: Ministral +2.3 (+0.1 to +5.6 by test set), Qwen3 +0.8 \\
\addlinespace[2.5pt]
\citet{zhu2026ntdh} & SemEval-2018 E-c, trained with three other affect tasks & 11 & Qwen3-8B & SFT: n; RL: n.r. & exact match of the label set + 0.1 $\times$ format & Jaccard, micro-F1 up; macro-F1 down & n: GRPO continues the SFT model on other labelled examples & official test set: Jaccard +2.2, micro-F1 +1.0, macro-F1 $-$1.2 \\
\addlinespace[2.5pt]
\citet{oberlander2026learning} & substances in poisoning cases & 14 & Qwen3-4B-Instruct & y & sample-level F1 + format & micro-F1, macro-F1 & partial: same base model and data, no warm start; passes n.r. & micro-F1 +4.8, macro-F1 +4.6 \\
\addlinespace[2.5pt]
\citet{mei2026expohm} & hateful-meme classification, 3 data sets & binary; 3 to 7 fine-grained & Qwen2.5-VL-3B, 7B & y & accuracy with partial credit, + format; the authors' method adds a decision-entropy reward & F1 (plain GRPO): up in 2 of the 3 scores whose start is printed & partial: same data sets, 3 epochs each; SFT the better of two models; GRPO adds an SFT warm-up and explains before it labels & F1, against SFT that only labels: plain GRPO $-$8.7 to +0.6, the authors' method +1.3 to +10.9; against the same SFT asked to explain first: plain GRPO $-$7.1 to +9.2 \\
\addlinespace[2.5pt]
P.~Yang et al.~\citep{yang2019seq2set,yang2018seq2set} & text classification, before LLMs & 103 (RCV1-V2~\citep{lewis2004rcv1}); 54 (AAPD~\citep{yang2018sgm}, preprint only) & LSTM sequence-to-set & n/a & example-level F1 of the set, self-critical & micro-F1, Hamming loss & n: RL after 20 epochs of maximum likelihood (ACL), jointly or alone (preprint); baselines trained separately & micro-F1 vs maximum-likelihood sequence-to-sequence: +0.008 (RCV1-V2, ACL); preprint, full / simplified: +0.019 / +0.011 (RCV1-V2, where its baseline scores 0.003 lower), +0.007 / +0.014 (AAPD) \\
\bottomrule
\end{tabular}%

\end{sidewaystable}

\begin{sidewaystable}
\centering
\setlength{\belowcaptionskip}{6pt}
\caption{On other text-classification tasks, most supervised arms are matched to RL only in part, if at all. Every row gives what its paper reports. One of the seven data sets of He et al.\ is
multi-label. Columns and abbreviations as in Table~\ref{tab:closest}; differences are in points.}
\label{tab:closest-text}
\scriptsize
\setlength{\tabcolsep}{3pt}
\begin{tabular}{L{0.85in}L{1.15in}L{0.7in}L{0.95in}L{0.4in}L{1.0in}L{0.8in}L{1.05in}L{1.3in}}
\toprule
Study & Task & Labels & Model & LoRA & Reward & Metric RL moved & SFT arm matched? & RL $-$ SFT as reported \\
\midrule
\citet{he2025gencls} & text classification, 7 data sets, one of them multi-label & 5--326 & Qwen-2.5-7B-Instruct & n.r. & exact match (answer only); format + accuracy (with reasoning) & accuracy and macro-F1 up & n: RL continues the SFT warm-up & RL $-$ its warm-up, 4 public sets: accuracy +0.35 to +1.15, macro-F1 +0.74 to +1.42 \\
\addlinespace[2.5pt]
\citet{zeng2025gta} & single-label text classification, 4 data sets & 5, 18, 6, 5 & Qwen2.5-3B-Instruct, Qwen3-4B, Llama3.2-3B & n.r. & answer accuracy + format; cross-entropy on a guess & accuracy, weighted F1 & partial: 3--4 epochs per data set, not stated per arm & plain GRPO: accuracy $-$18.60 to $-$1.14, weighted F1 $-$18.50 to +2.75. GTA: accuracy +0.10 to +1.27, weighted F1 +0.07 to +9.48 \\
\addlinespace[2.5pt]
\citet{somayajula2025improving} & language understanding (GLUE~\citep{wang2019glue}), 9 tasks, 8 of them in the average & per task & LLaMA-2-7B-chat~\citep{touvron2023llama2} & y & correct label (STS-B: closeness to the gold score); penalty for a wrong format & average score up & partial: same chat model and tasks, both trained to convergence; no warm start & PPO, average: +6.3 (one model per task), +6.7 (one model for all) \\
\addlinespace[2.5pt]
\citet{alisyam2026soft} & contradiction between a product's title and its bullet points & 2 & Qwen2.5-1.5B-Instruct & y & +1 / $-$1 for a right / wrong label, $-$0.5 if unparseable & none: F1 ties the starting point & y (warm start, data): SFT continued on the same 10,000 examples; passes n.r. & F1 $-$0.4 \\
\addlinespace[2.5pt]
\citet{liu2026discourse} & implicit discourse relations at two levels, 2 corpora & 4 and 11; 4 and 14 & Llama-3.1-8B-Instruct; also Qwen-2.5-7B-Instruct (appendix) & SFT: y; RL: n.r. & exact match on both levels, or partial credit & accuracy, macro-F1 & partial: a separate SFT model of up to 8 epochs; RL starts after 3 epochs of SFT, RL epochs n.r. & Llama, corpus 1, fine level, accuracy / F1: fine label first +7.3 / +4.1 (partial credit), +6.4 / +2.9 (exact match); coarse label first +7.2 / +3.5, $-$2.8 / $-$2.4 \\
\addlinespace[2.5pt]
\citet{wang2025drg} & DRG coding from MIMIC-IV notes (one label per case) & over 700 & Qwen2.5-7B-Instruct & n.r. & rule-based format + accuracy & Pass@1 and Maj@8 up; Pass@8 down & partial: one data budget split between SFT and GRPO & Pass@1 over RL's own SFT start: about +10 (20\% subset), +6.5 to +8.2 on all data (vanilla GRPO; unstable run left out); over SFT on the whole subset: about $-$1 to +7 \\
\addlinespace[2.5pt]
\citet{feng2025intent} & intent detection: TODAssistant, MultiWOZ 2.2~\citep{zang2020multiwoz} & 10 (TODAssistant) & Qwen2.5-7B-Instruct & SFT: n; RL: n.r. & format + exact-match accuracy & accuracy & y (model, data, epochs) & in domain $-$2.0 and 0.0 (curriculum: +2.7); unseen-intent sets +74.3 on average; held-out domain $-$0.7 to +50.0 \\
\addlinespace[2.5pt]
\citet{jiang2026reasoning} & hierarchical patent classification (IPC section, class, subclass) & 8 / 117 / 500 used & Qwen-2.5-7B, Llama-3.1-8B; also 0.5B and 3B & n (full) & per-level partial credit or final answer, + 0.1 $\times$ length/format & accuracy, macro-F1 & partial: same SFT data, plus a GPT-5~\citep{singh2026gpt5} reasoning cold start and 1 GRPO epoch; SFT 3 epochs & US subclass, accuracy / F1: Qwen 7B +3.4 / +2.9; Llama 8B +2.3 / +1.2; Qwen 3B +1.3 / +1.1; Qwen 0.5B $-$0.4 / $-$1.3 \\
\bottomrule
\end{tabular}%

\end{sidewaystable}

\begin{sidewaystable}
\centering
\setlength{\belowcaptionskip}{6pt}
\caption{On other modalities, and for judges and guards, most supervised arms are unmatched or matched only in part. Every row gives what its paper reports. Columns and abbreviations as in Table~\ref{tab:closest};
differences are in points, except fractions for Zheng et al.}
\label{tab:closest-other}
\scriptsize
\setlength{\tabcolsep}{3pt}
\begin{tabular}{L{0.85in}L{1.15in}L{0.7in}L{0.95in}L{0.4in}L{1.0in}L{0.8in}L{1.05in}L{1.3in}}
\toprule
Study & Task & Labels & Model & LoRA & Reward & Metric RL moved & SFT arm matched? & RL $-$ SFT as reported \\
\midrule
\citet{li2025think} & few-shot image classification, 11 data sets (multimodal LLM) & 10 to 1,000; a 40\% subset, gold included, in the prompt (all if that is under 30; at most 100) & Qwen2-VL-2B-Instruct~\citep{wang2024qwen2vl} & n (full) & accuracy (no thinking); format + accuracy (thinking) & accuracy up & partial: same 4-shot data; RL from the base model without SFT; SFT epochs n.r. & mean accuracy: +13.74 (no thinking), +10.60 (thinking); SFT better than both on EuroSAT~\citep{helber2019eurosat} and Flowers102~\citep{nilsback2008flowers}, and than thinking on DTD~\citep{cimpoi2014dtd} \\
\addlinespace[2.5pt]
\citet{zhao2025r1omni} & video emotion recognition: DFEW~\citep{jiang2020dfew}, MAFW~\citep{liu2022mafw}; RAVDESS~\citep{livingstone2018ravdess} held out & open-vocabulary test; class counts n.r. & HumanOmni-0.5B~\citep{zhao2025humanomni} & n.r. & emotion-match accuracy + format & WAR, UAR & partial: same training sets; RL adds a 580-video reasoning cold start; SFT budget n.r. & WAR / UAR: DFEW +5.60 / +11.88; MAFW +7.24 / +9.65; RAVDESS +13.67 / +13.94 \\
\addlinespace[2.5pt]
\citet{lian2025affectgptr1}, an earlier preprint of the next row's study (same final scores) & open-vocabulary multimodal emotion recognition & open vocabulary & AffectGPT~\citep{lian2025affectgpt}; LLM size n.r. & SFT: y; RL: n.r. & emotion-wheel metric $\times$ length penalty, + auxiliary rewards & emotion-wheel metric & n: compared with the cold-start model & final model (no thinking): +6.19 over its cold start; with thinking, +3.97 (best reward set) and +0.83 (accuracy reward alone) over no RL \\
\addlinespace[2.5pt]
\citet{lian2026affectgptrl} & open-vocabulary multimodal emotion recognition & open vocabulary & AffectGPT with Qwen2.5-7B-Instruct & n.r. & emotion-wheel metric, + auxiliary rewards & emotion-wheel metric & partial: SFT on the same two data sets; its start n.r.; epochs: general maximum of 60 & +5.55 without a length penalty, +4.76 to +5.21 with one \\
\addlinespace[2.5pt]
\citet{chen2025judgelrm} & pairwise judging (JudgeLM~\citep{zhu2025judgelm}, PandaLM~\citep{wang2024pandalm}) & pairwise & Qwen2.5-Instruct~\citep{qwen2025qwen25} 3B--14B; Qwen3 4B, 8B & n.r. & structural + content rewards & F1, agreement & partial: same JudgeLM data and base model; 1 epoch (stated for all models) & F1, JudgeLM / PandaLM: 3B +9.56 / +6.02; 7B +1.67 / +7.07 \\
\addlinespace[2.5pt]
\citet{chen2026rmr1} & generative reward model (preference judgment) & pairwise & Qwen2.5-Instruct and distilled Qwen models, 7B--32B & n.r. & verifiable correctness of the preference & mean of RewardBench~\citep{lambert2025rewardbench}, RM-Bench~\citep{liu2025rmbench}, RMB~\citep{zhou2025rmb} & y (data; for distilled + SFT also the warm start) & +3.4 vs distilled + SFT; +3.8 vs Instruct + SFT; 32B, inferred from its Table 1 \\
\addlinespace[2.5pt]
\citet{liu2025guardreasoner} & guardrails: prompt and response harmfulness, refusal & binary per task & Llama 3.2 1B and 3B; Llama 3.1 8B & n (full) & no online RL: DPO on hard samples after reasoning SFT & F1 & n: DPO continues the reasoning-SFT model for 2 epochs; no continued-SFT arm & mean F1, DPO $-$ reasoning SFT: +0.97 (1B), +0.67 (3B), +0.70 (8B) \\
\addlinespace[2.5pt]
\citet{zheng2025rsafe} & safety moderation: prompt and response harmfulness & binary & Qwen2.5-7B-Instruct & n.r. & rule-based reward, trained with GRPO & accuracy, F1 & n: compared with an ablation without RL, not described as SFT & weighted mean vs that ablation: F1 +0.082, accuracy +0.074 \\
\bottomrule
\end{tabular}%

\end{sidewaystable}

\section{Further related work}
\label{app:further}

\paragraph{Further policy-gradient work.}
The DeepSeek-R1 study reports that pure RL can elicit reasoning without human-labelled reasoning
trajectories~\citep{guo2025deepseekr1}. Several methods aim for simplicity. ReMax builds on REINFORCE and needs no
value model~\citep{li2024remax}. GPG drops the critic, the reference model and the KL constraint~\citep{chu2026gpg}. OPO
combines exact on-policy training with a reward baseline meant to minimise gradient variance~\citep{hao2025baseline}.
Others change the loss. GMPO replaces GRPO's arithmetic mean of token-level rewards with the geometric
mean~\citep{zhao2026geometric}, $\lambda$-GRPO learns a parameter that controls token-level
weights~\citep{wang2025lambda}, and VESPO reshapes sequence-level importance weights for off-policy
training~\citep{shen2026vespo}. TPO builds a target distribution over scored completions and fits the policy to it by
cross-entropy~\citep{kaddour2026target}.

Other studies examine existing methods. Yao et al.\ give group-relative REINFORCE an off-policy
interpretation~\citep{yao2026offpolicy}. On mathematical reasoning, Xiong et al.\ trace GRPO's main advantage to
discarding prompts with only incorrect responses, not to reward normalisation~\citep{xiong2025minimalist}. Liu et al.\
reproduce common RL techniques and evaluate them in isolation~\citep{liu2026tricks}. Khatri et al.\ find, on
mathematics, that details such as loss aggregation and advantage normalisation mainly change compute efficiency, not
asymptotic performance~\citep{khatri2026scaling}. Mukherjee et al.\ report that plain SGD matches or outperforms AdamW~\citep{loshchilov2019adamw} in RL with verifiable rewards~\citep{mukherjee2026adam}.

\paragraph{RL and its base model.}
Several studies compare RL-trained and base models. In mathematics, coding and visual reasoning, RL-trained models
solve more problems with few samples each, and base models with many~\citep{yue2025incentivize}. Across reasoning
benchmarks, more questions lose a verified solution under RL than gain one at the sampling budgets
tested~\citep{wu2026leash}. Karan and Du report that iterative sampling brings base models close to RL in reasoning,
sometimes above it~\citep{karan2026sampling}. On toy tasks with sparse rewards, Clay et al.\ link RL's success to the
base model's probability of the desired behaviour~\citep{clay2026demystifying}.

\paragraph{Adapters, precision and efficiency.}
Tina applies LoRA during RL to a 1.5B base model~\citep{wang2026tina}. Lee and Tong design critic-free, LoRA-compatible
methods that operate on only a subset of the output tokens. With LoRA on a 1.5B model, these raised accuracy on two
arithmetic tasks by 19 points or more, while GRPO on all tokens gained 1.7 and 0.5 points over the base model; the authors
caution that GRPO may overfit under LoRA or need more tuning~\citep{lee2025token}. QeRL combines 4-bit NVFP4 quantisation
with LoRA, and its authors find that quantisation noise raises policy entropy~\citep{huang2026qerl}. Qi et al.\ trace
the numerical mismatch between training and inference policies to BF16 rounding, and report that FP16 effectively
removes it~\citep{qi2025fp16}.

\paragraph{Self-improvement and internal rewards.}
Some models judge their own work. Self-rewarding language models score their responses with judge prompts and train
with DPO on the resulting pairs~\citep{yuan2024selfrewarding}; meta-rewarding also has the model judge its own
judgements~\citep{wu2025metarewarding}. Other work uses the model's confidence. On reasoning tasks, two studies run RL
with negative entropy as the reward, without labels~\citep{prabhudesai2026maximizing,agarwal2025unreasonable}.
Self-certainty, computed from token distributions, selects among sampled answers without a reward
model~\citep{kang2025scalable}. Self-play methods can train without external data. One method trains two copies of a
base model, one proposing questions and one solving them, but its gains later decline~\citep{huang2026rzero}. Another
gives both roles to one model and checks tasks and answers by running code~\citep{zhao2025absolute}. SEAL trains a
model with RL to write its own fine-tuning data and update directives for new inputs, rewarding the updated model's
performance~\citep{zweiger2025selfadapting}. In self-distillation, the teacher can be the same model with extra
context: a reference solution~\citep{zhao2026selfdistilled}, an expert
demonstration~\citep{shenfeld2026selfdistillation} or textual feedback~\citep{hubotter2026reinforcement}.
Appendix~\ref{app:distill} describes two exploratory additions on our task: self-distillation with the correct labels as the extra
context, and distillation from a larger teacher.

Internal feedback can also fail. In one study on mathematical reasoning, entropy and self-certainty rewards initially
improved base models but could later leave them below their starting point, and helped instruction-tuned models
little~\citep{zhang2025lunch}. In another, majority-vote rewards helped at first, but prolonged RL ended in reward
hacking and sudden collapse~\citep{shafayat2025selftrain}. Co-rewarding seeks more stable training through agreement
across rephrased questions, a slowly updated teacher, or both~\citep{zhang2026corewarding}.

\paragraph{Finer credit.}
Fine-grained RLHF gives a reward after every segment, such as a sentence, and can combine reward models for different
types of feedback~\citep{wu2023finegrained}. On mathematical reasoning, SPO estimates an advantage for each response
segment by Monte Carlo sampling, without a critic~\citep{guo2025segment}. On competition mathematics and coding, PRIME
updates a process reward model during RL from policy samples and outcome labels alone~\citep{cui2026process}. RTO
derives a token-level reward from preference data with DPO, then optimises it with PPO~\citep{zhong2025reinforced}.
Rafailov et al.\ derive DPO in a token-level decision process and report qualitative signs that it performs some
credit assignment~\citep{rafailov2024secretly}.

\paragraph{Verifiers and decision readouts.}
Generative verifiers learn by next-token prediction, jointly on verifying and generating solutions to reasoning
problems, and score a solution by the probability of answering ``Yes''~\citep{zhang2025generative}. Other work obtains
class decisions from pretrained language models. Yin et al.\ treat zero-shot text classification as textual
entailment~\citep{yin2019benchmarking}. PET fine-tunes on a few labelled examples rewritten as cloze phrases, labels
further examples, then trains a classifier on them~\citep{schick2021exploiting}. LM-BFF fine-tunes on a few examples
with automatically generated prompts and selected demonstrations~\citep{gao2021making}. Contextual calibration
estimates a prompted model's bias towards each answer from a content-free input and corrects for
it~\citep{zhao2021calibrate}.

\paragraph{Reasoning and classification.}
Zhang et al.\ survey how reasoning LLMs are built and benchmarked~\citep{zhang2026survey}. A meta-analysis and new
experiments by Sprague et al.\ find that chain-of-thought prompting helps mainly on mathematical and logical
tasks~\citep{sprague2025cot}. Such prompting also lowers performance on some of the tasks where deliberation makes
humans worse~\citep{liu2025mind}. In zero-shot financial sentiment classification with three LLMs, neither prompted
nor built-in reasoning improved agreement with human labels~\citep{vamvourellis2025reasoning}. In single-label emotion
classification, a small model trained to write a generated rationale before the label was more accurate than one
trained on labels alone, but worse on the rarest emotion~\citep{henrichsen2025twostage}. Yu et al.\ distil several
techniques that generate intermediate reasoning into a model that answers directly, but their method fails for
chain-of-thought on mathematics~\citep{yu2024distilling}.

\paragraph{Multi-label metrics, data and encoders.}
Wu and Zhou define label-wise and instance-wise margins and prove that maximising them optimises different multi-label
performance measures~\citep{wu2017unified}. SemEval-2025 Task 11, not used here, is a shared task on text-based
emotion detection, with multi-label data in more than 30 languages~\citep{muhammad2025semeval}. For multi-label
emotion classification, SpanEmo casts the task as span prediction, with a loss for co-existing
emotions~\citep{alhuzali2021spanemo}, and Seq2Emo decides one emotion per decoding step and models emotion
correlations implicitly in a bidirectional decoder~\citep{huang2021seq2emo}. DeBERTa represents each word by separate
content and position vectors and adds absolute positions in the decoding layer~\citep{he2021deberta}; this study uses
the large version of its successor, DeBERTaV3 (Section~\ref{sec:design}).

\paragraph{Majority votes.}
Self-consistency is a decoding method for chain-of-thought prompting: it samples several reasoning paths for a
question and takes a majority vote over their final answers~\citep{wang2023selfconsistency}.

\paragraph{A note on names.}
Zhao et al.\ use the name d1 for a framework that trains masked diffusion language models to reason, by supervised
fine-tuning and RL~\citep{zhao2025d1}. It is unrelated to the LiquidAI decision models d1-3B~\citep{liquidai2026open}
and d1-2B~\citep{liquidai2026d1_2b}, which this study mentions and which answer in one forward pass.

\section{Compute}
\label{app:compute}

The registration asks what each arm cost; one of the study's analysis rulings adds how the planned hours compare with the hours used. The analysis code computes both from
the training jobs' own records and from our log of the rented machines. A GPU-hour here is one hour of one cloud machine with one
NVIDIA RTX PRO 6000 GPU, the only type that the study used; the tables call it a G4-hour. A run's time begins when its data have been
downloaded and ends when its results are packed, so it includes loading the model and the evaluations on the development set. Only runs
of one uninterrupted attempt are timed. Most runs that train on pairs of answers, or on a reward model fitted to such pairs, took pairs that an earlier job
had sampled, and their time leaves that sampling out (Table~\ref{tab:gen-train}). The tables of Appendices~\ref{app:compute} to~\ref{app:reanalysis} use short names;
Appendix~\ref{app:registration} explains them under ``How to read the generated tables''.

\begin{figure}[!htb]
\centering
\input{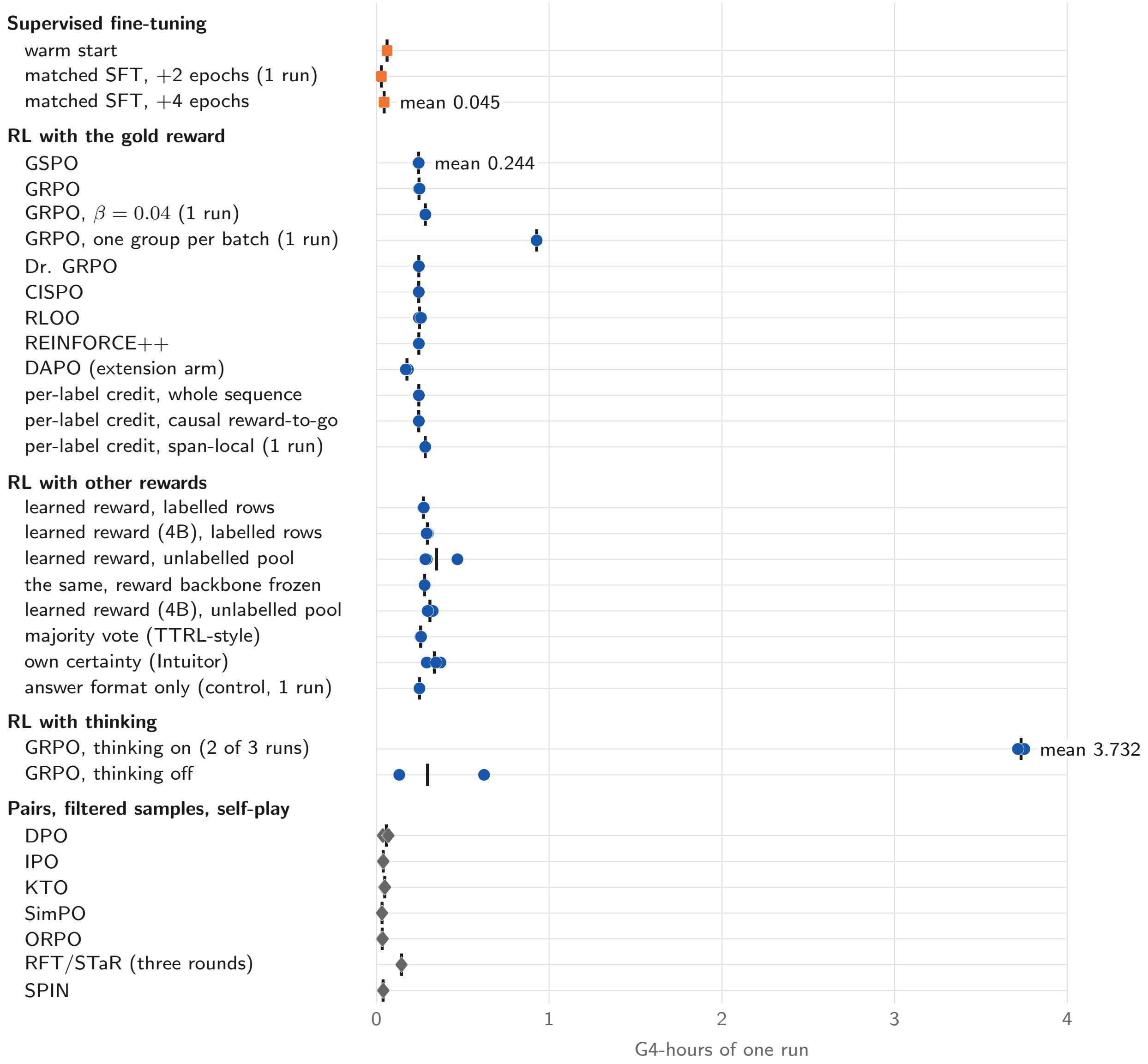}
\caption{\textbf{On the same rows, the RL arm took more machine time than matched SFT.} Each point is one run behind a test result of Qwen3-1.7B on GoEmotions, each bar an arm's mean; nearly equal runs cover each other. One G4-hour is one hour of a machine with one NVIDIA RTX PRO 6000 GPU. Left out are interrupted runs and, for most runs on pairs, their sampling; GSPO and the warm start have a fourth run, at the selection seed, which counts in their means but not in the main contrast.}
\label{fig:compute}
\end{figure}

Table~\ref{tab:gen-match} gives the cost of the main contrast. At each seed, both arms start from the same warm start, which took
\rlnum{v2.train.w.hours} hours on average, and train an adapter of the same size. From there, a GSPO run took \rlnum{v2.train.gspo.hours} hours on
average and a run of matched SFT \rlnum{v2.train.bar4.hours}. GSPO sampled \rlnum{v2.train.gspo.sampled} million tokens and trained on
\rlnum{v2.train.gspo.trained} million, which counts prompts and answers each time that they passed through training; matched SFT trained on
\rlnum{v2.train.bar4.trained} million. The RL arm thus took more machine time, although it made half as many passes over the rows.
The registration matched the two arms in training rows, not in compute, and no statement of this paper corrects for the difference.
Figure~\ref{fig:compute} shows every timed run that trained Qwen3-1.7B on GoEmotions and stands behind one of the study's test results.

\paragraph{The plan and the hours used.}
The registered plan was estimated again from measured rates on 13 November 2026, and an amendment extended it a week later. It then came to
\rlnum{v2.cost.planned} GPU-hours, or \rlnum{v2.cost.planned_overhead} with its 12\% overhead. The study used at most
\rlnum{v2.cost.used}. This is less than planned, but part of the planned hours belongs to jobs that never ran, above all the decision-level arms (the
table's ``decision readouts'') and the classification head (Table~\ref{tab:gen-compute}). The hours used are an upper bound: they count every machine from its request to its stop, with idle time, set-up, the learning-rate
screens, the re-run of the earlier recipe, failed and repeated jobs, the test reads and the requests that never got a machine, which alone make up \rlnum{v2.cost.no_machine}\% of them. The two methods of Appendix~\ref{app:distill} ran later, on another machine, and are in none of
these numbers.

\gentable{{\scriptsize\setlength{\tabcolsep}{2pt}
\begin{longtable}{>{\raggedright\arraybackslash}p{0.23\linewidth}>{\raggedleft\arraybackslash}p{0.205\linewidth}>{\raggedleft\arraybackslash}p{0.08\linewidth}>{\raggedleft\arraybackslash}p{0.075\linewidth}>{\raggedleft\arraybackslash}p{0.075\linewidth}>{\raggedleft\arraybackslash}p{0.09\linewidth}>{\raggedleft\arraybackslash}p{0.09\linewidth}>{\raggedleft\arraybackslash}p{0.085\linewidth}}
\toprule
Arm [seeds] & G4-h (solo runs only: one uninterrupted attempt) & Optimizer steps & Sampled tokens, millions & Trained tokens, millions & Trainable parameters, millions & Total parameters, millions & Generated tokens per test document \\
\midrule
\endhead
\multicolumn{8}{p{0.9\linewidth}}{\itshape GoEmotions, Qwen3-1.7B: the arms of the main table and their warm start} \\*
GSPO [1--3] & 0.245 (3 of 3 runs timed) & 504 & 0.223 & 4.412 & 34.87 & 1,755.44 & 6.9 \\
matched SFT (+4 epochs) [1--3] & 0.045 (3 of 3 runs timed) & 504 & -- & 1.106 & 34.87 & 1,755.44 & 7.1 \\
W [1--3] & 0.062 (3 of 3 runs timed) & 504 & -- & 1.106 & 34.87 & 1,755.44 & 6.9 \\
\addlinespace[3pt]
\multicolumn{8}{p{0.9\linewidth}}{\itshape GoEmotions, Qwen3-1.7B: the thinking contrast} \\*
GRPO, thinking on [0--2] & 3.732 (2 of 3 runs timed) & 252 & 8.196 & 10.226 & 34.87 & 1,755.44 & 469.9 \\
GRPO, thinking off [0--2] & 0.296 (3 of 3 runs timed) & 252 & 0.294 & 2.389 & 34.87 & 1,755.44 & 6.9 \\
zero-shot, thinking on & -- & -- & -- & -- & -- & -- & 595.3 \\
zero-shot, thinking off & -- & -- & -- & -- & -- & -- & 5.1 \\
\bottomrule
\end{longtable}}
\par\smallskip\noindent{\footnotesize G4-hours are each job's wall time on its G4 machine, from the end of its data download to its packaging, averaged over an arm's uninterrupted runs; the warm start W is reported in its own row and not added to the arms trained from it. Resumed runs are not timed (1 here). Steps, tokens and parameter counts are means over the arm's runs. A dash: no training run, or no sampling in training. Matched SFT shares the warm start and the training prompts with GSPO, not the compute: here it makes four passes over the prompts, GSPO two.}
\par\smallskip\noindent{\footnotesize All machines of the study together used 137.9 G4-hours, an upper bound, without the two methods added in this version (the compute table).}
}{tab:gen-match}{What the arms of the main contrast (Table~\ref{tab:primary}, called ``the main table'' in the first heading below) and of the thinking contrast cost to train. The two arms of the main contrast share the warm start and the
training rows, but not the compute: GSPO makes two passes over the rows, matched SFT four.}
\gentable{{\scriptsize\setlength{\tabcolsep}{2pt}
\begin{longtable}{>{\raggedright\arraybackslash}p{0.3\linewidth}>{\raggedleft\arraybackslash}p{0.05\linewidth}>{\raggedleft\arraybackslash}p{0.05\linewidth}>{\raggedleft\arraybackslash}p{0.085\linewidth}>{\raggedleft\arraybackslash}p{0.08\linewidth}>{\raggedleft\arraybackslash}p{0.08\linewidth}>{\raggedleft\arraybackslash}p{0.08\linewidth}>{\raggedleft\arraybackslash}p{0.095\linewidth}>{\raggedleft\arraybackslash}p{0.1\linewidth}}
\toprule
Method family & Runs & Solo runs & G4-hours of the solo runs & Planned G4-hours & Of these, never run & Optimizer steps & Sampled tokens, millions (runs) & Trained tokens, millions (runs) \\
\midrule
\endhead
\multicolumn{9}{p{0.9\linewidth}}{\itshape Training runs behind this paper's results} \\*
warm starts (W) & 25 & 25 & 1.42 & 1.45 & 0.26 & 12,600 & -- & 34.53 (25) \\
matched SFT & 25 & 25 & 0.91 & 1.08 & 0.27 & 7,056 & -- & 18.92 (25) \\
policy-gradient variants & 43 & 40 & 10.79 & 12.59 & 2.22 & 20,608 & 9.77 (40) & 204.21 (40) \\
per-label credit (PLAA) & 9 & 9 & 2.14 & 1.91 & 0.00 & 4,536 & 2.25 (9) & 39.78 (9) \\
ablations of GRPO and the format-only control & 3 & 3 & 1.46 & 4.57 & 0.00 & 5,040 & 0.69 (3) & 13.26 (3) \\
rewards from a trained verifier or reward model & 15 & 15 & 4.51 & 7.92 & 0.00 & 7,560 & 4.52 (15) & 67.20 (15) \\
label-free rewards & 6 & 6 & 1.78 & 1.63 & 0.00 & 3,024 & 3.56 (6) & 28.59 (6) \\
GRPO with thinking on and off & 6 & 5 & 8.35 & 9.65 & 0.00 & 1,512 & 25.47 (6) & 37.84 (6) \\
offline preference methods & 21 & 21 & 1.01 & 7.03 & 0.71 & 3,918 & not recorded & 6.04 (15) \\
RFT and RFT/STaR & 6 & 6 & 0.57 & 3.03 & 0.00 & 2,858 & not recorded & 6.12 (6) \\
SPIN & 3 & 3 & 0.12 & 1.60 & 0.00 & 288 & not recorded & 0.63 (3) \\
DeBERTa encoders & 18 & 18 & 2.15 & 4.95 & 0.00 & 91,305 & -- & not recorded \\
linear probes and the label-prior floor & 7 & 7 & 0.27 & 0.78 & 0.20 & -- & -- & -- \\
{\itshape all of them} & 187 & 183 & 35.48 & 58.19 & 3.66 & 160,305 & 46.26 (79) & 457.12 (153) \\
\addlinespace[3pt]
\multicolumn{9}{p{0.9\linewidth}}{\itshape Other planned work, not timed run by run} \\*
online DPO & -- & -- & -- & 2.22 & 2.22 & -- & -- & -- \\
decision readouts and the classification head & -- & -- & -- & 22.29 & 22.29 & -- & -- & -- \\
learning-rate screens, checks and selection runs & -- & -- & -- & 11.44 & 1.03 & -- & -- & -- \\
evaluation without training & -- & -- & -- & 6.93 & 1.44 & -- & -- & -- \\
set-up & -- & -- & -- & 11.40 & 0.00 & -- & -- & -- \\
re-run of the earlier recipe & -- & -- & -- & 21.57 & 2.41 & -- & -- & -- \\
test reads & -- & -- & -- & 16.48 & 0.00 & -- & -- & -- \\
\addlinespace[3pt]
\multicolumn{9}{p{0.9\linewidth}}{\itshape Planning budget against the spend} \\*
\multicolumn{9}{p{0.9\linewidth}}{Planned: 150.5 G4-hours, or 168.6 with the 12\% overhead of the plan (1,468 compute units).} \\
\multicolumn{9}{p{0.9\linewidth}}{Used by all machines, from request to stop: 137.9 G4-hours (1,201 compute units), an upper bound.} \\
\bottomrule
\end{longtable}}
\par\smallskip\noindent{\footnotesize Runs: the training runs whose test results this paper reports. Solo runs: those of one uninterrupted attempt; only they are timed, so where a family has other runs its G4-hours leave them out, while the planned hours cover them. Planned: the cost table as re-estimated from measured rates on 13 November 2026 and extended by an amendment on 20 November 2026. Never run: cells that the plan held and that did not run. A token total states in parentheses how many runs it covers; the others logged no count (not recorded) or have no such tokens, as supervised training samples none (a dash).}
\par\smallskip\noindent{\footnotesize One G4-hour is one hour of one cloud machine with one NVIDIA RTX PRO 6000 GPU; no other GPU type ran. The hours used count every machine from its request to its stop, with idle time, set-up, failed and repeated jobs, test reads and the requests that never got a machine (8.9\% of the hours). Compute units are the provider's billing unit. CU rate: 8.71 per G4-hour, the published rate that the registration names; we did not measure it.}
\par\smallskip\noindent{\footnotesize The seven runs of each of the two methods added in this version ran later, on another machine, and are in none of these numbers.}
}{tab:gen-compute}{Compute by method family, and the plan against the hours used.}

\section{Development scores}
\label{app:dev}

Table~\ref{tab:gen-dev} gives the development scores, run by run, of every arm whose test result this paper reports and of two rows that were never
read on test data: the seed-0 run of matched SFT with four extra epochs, and plain self-consistency, the majority vote over eight sampled answers. It adds the
development side of the two sensitivity checks on decoding (Section~\ref{sec:design}) and says how well the learned rewards rank answers on
development data: how often a reward model scores the best of a text's eight sampled answers above the worst, where the two clearly differ, and
Kendall's $\tau$-b~\citep{kendall1945treatment}, a rank correlation that allows for ties, over all eight. For GoEmotions and OpenBookQA the scores come from dev-B, for SemEval and arXiv-54 from the whole development split.
Rows marked ``selection-biased'' belong to GSPO, matched SFT with four extra epochs and DPO, whose choice, length or settings rest on
development scores of Qwen3-1.7B on GoEmotions. Every contrast that this paper decides is computed on test data.
We read the scores for this table after the test results were known. The choices themselves had been made and logged in November 2026
(Table~\ref{tab:amendments}).

With the vendor's sampling settings, GSPO minus matched SFT on dev-B is \rlnum{v2.dev.vendor.point} Macro-F1, with the same sign at all
three seeds. With greedy decoding, which the main contrast uses, the sign is also the same at all three seeds on dev-B (Table~\ref{tab:gen-dev}), but not on the test split
(Table~\ref{tab:gen-main}). Where the best and the worst of a text's eight sampled answers clearly differ, the five kinds of reward model scored the better one higher in
a share of the texts between 0.523 (GRPO with a learned reward) and 0.594 (pool RL with the frozen backbone), averaged over three seeds; guessing gives one half
(the last block of Table~\ref{tab:gen-dev}). All of this is
descriptive.

\begin{figure}[!htb]
\centering
\input{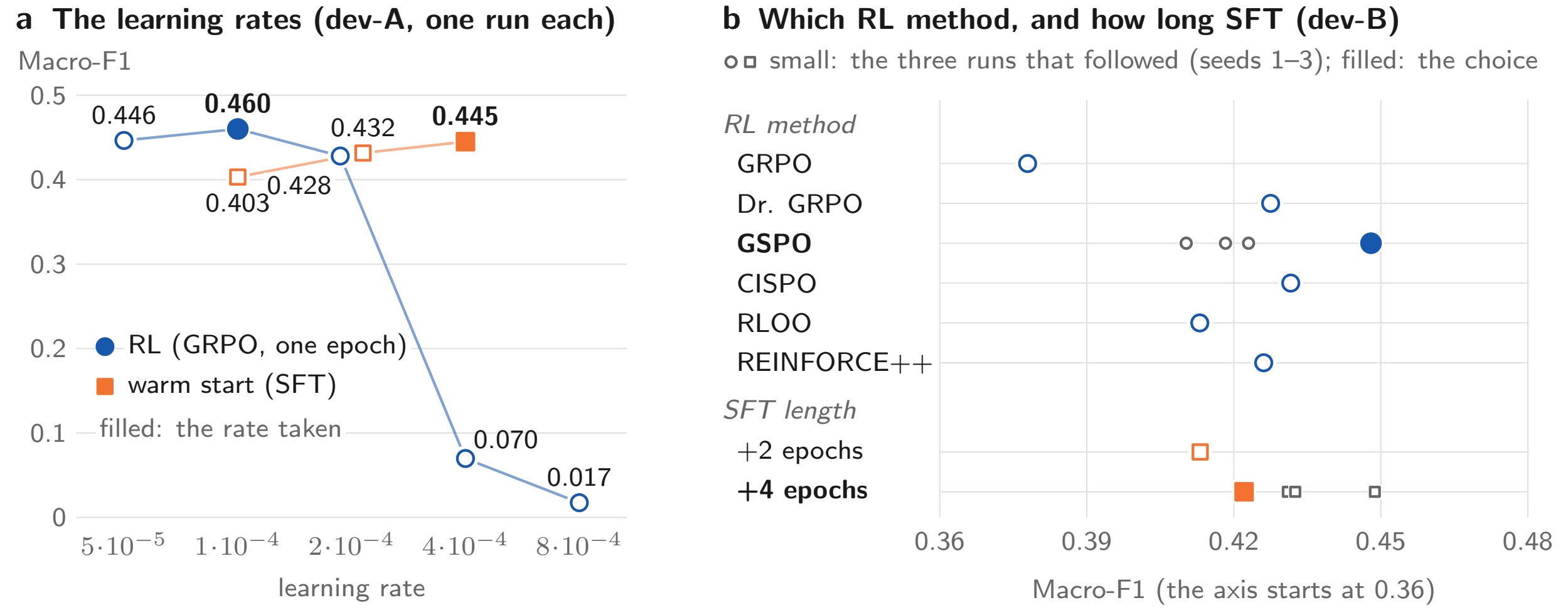}
\caption{\textbf{Each arm was chosen on a single run, and its later runs scored differently.} (a)~Two separate learning-rate screens at seed~0: GRPO after
one epoch, and the warm start, with attention-only adapters, after its four epochs. (b)~The seed-0 runs of the six policy-gradient methods that
had finished, and of matched SFT at both lengths; small open marks are the later runs, which the main contrast uses. All values are
development scores of Qwen3-1.7B on GoEmotions; those of the chosen arms are selection-biased.}
\label{fig:choice}
\end{figure}

\paragraph{How the two arms of the main contrast were chosen.}
Section~\ref{sec:design} gives the rules. Figure~\ref{fig:choice} shows most of the scores that these rules used: one run at each learning rate on dev-A, then one run of
each candidate on dev-B. The two curves of panel~(a) are not a comparison of two arms: the warm start's
screen trained adapters on the attention layers only, while every RL run in this figure, those of the screen included, started from a warm start with adapters on
all linear layers, whose dev-A score is higher (Table~\ref{tab:gen-bvf}). The runs that checked the learning rate for GSPO and for each other method are in the results file (see ``Availability''). GSPO scored
highest of the six policy-gradient methods that had finished, and matched SFT with four extra epochs scored above the one with two by more than the
registered margin of 0.005. The runs that followed show how little a single run says: the three later GSPO runs all scored lower than the run on which
GSPO was chosen, and the three later runs of matched SFT all scored higher than the run on which its length was chosen. As registered, the main contrast
leaves out the seed on which both choices were made.

\paragraph{The best checkpoint against the last one.}
Every arm is evaluated at its last checkpoint. The registration asks how much an earlier one would have gained. For the warm starts we can answer it. Over four seeds, the best of four saved checkpoints scored \rlnum{v2.bvf.mean.gap} above the last one on
dev-A on average. At seeds 1 to 3 the last one was itself the best, and at seed 0 the one before it scored \rlnum{v2.bvf.s0.gap} higher
(Table~\ref{tab:gen-bvf}). The best of four scores on the same texts is favoured by chance, so this
overstates what choosing among these four checkpoints would gain on new texts. For matched SFT
and GSPO the evaluations that this needs never ran (Section~\ref{sec:limitations}).

\gentable{{\footnotesize\setlength{\tabcolsep}{3pt}
\begin{longtable}{>{\raggedright\arraybackslash}p{0.27\linewidth}>{\raggedright\arraybackslash}p{0.055\linewidth}>{\raggedleft\arraybackslash}p{0.08\linewidth}>{\raggedright\arraybackslash}p{0.2\linewidth}>{\raggedleft\arraybackslash}p{0.09\linewidth}>{\raggedright\arraybackslash}p{0.2\linewidth}}
\toprule
Arm & Seeds & Macro-F1 & Per seed & Predicted cardinality & Mark \\
\midrule
\endhead
\multicolumn{6}{p{0.9\linewidth}}{\itshape GoEmotions, dev-B: 28 labels, 2,715 development texts; Macro-F1 averages the 28 labels with at least one positive there. Every number here is exploratory. Each is the mean over the arm's seeds, and an arm with one seed is a single run. The results file holds every metric for each seed, and those on dev-A.} \\*
GSPO (seeds 1--3) & 1--3 & 0.417 & 0.423, 0.410, 0.418 & 1.072 & selection-biased \\
matched SFT, +4 epochs (seeds 1--3) & 1--3 & 0.437 & 0.449, 0.431, 0.433 & 1.134 & selection-biased \\
GSPO, vendor sampling (seeds 1--3) & 1--3 & 0.417 & 0.431, 0.412, 0.407 & 1.071 & selection-biased \\
matched SFT, +4 epochs, vendor sampling (seeds 1--3) & 1--3 & 0.434 & 0.444, 0.427, 0.432 & 1.135 & selection-biased \\
W (seeds 1--3) & 1--3 & 0.446 & 0.464, 0.446, 0.430 & 1.084 &  \\
W (seeds 0--2) & 0--2 & 0.447 & 0.432, 0.464, 0.446 & 1.080 &  \\
zero-shot & 0 & 0.129 & -- & 0.328 &  \\
\bottomrule
\end{longtable}}
{\footnotesize\setlength{\tabcolsep}{3pt}
\begin{longtable}{>{\raggedright\arraybackslash}p{0.22\linewidth}>{\raggedright\arraybackslash}p{0.055\linewidth}>{\raggedleft\arraybackslash}p{0.08\linewidth}>{\raggedright\arraybackslash}p{0.175\linewidth}>{\raggedleft\arraybackslash}p{0.08\linewidth}>{\raggedleft\arraybackslash}p{0.1\linewidth}>{\raggedleft\arraybackslash}p{0.08\linewidth}>{\raggedleft\arraybackslash}p{0.09\linewidth}}
\toprule
Arm & Seeds & Accuracy & Per seed & Format failures, \% & Truncation rate (finish reason `length'), \% & Loop rate, \% & Predicted cardinality \\
\midrule
\endhead
\multicolumn{8}{p{0.9\linewidth}}{\itshape OpenBookQA, dev-B: 4 answer letters, 227 questions of the official validation split; accuracy, no Macro-F1.} \\*
zero-shot & 0 & 0.344 & -- & 0.00 & 0.00 & 0.00 & 0.837 \\
few-shot (k = 8) & 0 & 0.568 & -- & 0.00 & 0.00 & 0.00 & 1.154 \\
W & 0--2 & 0.806 & 0.811, 0.797, 0.811 & 0.00 & 0.00 & 0.00 & 1.000 \\
matched SFT (+2 epochs) & 0--2 & 0.769 & 0.780, 0.771, 0.758 & 0.00 & 0.00 & 0.00 & 1.000 \\
GSPO & 0--2 & 0.774 & 0.789, 0.753, 0.780 & 0.00 & 0.00 & 0.00 & 1.000 \\
DPO & 0 & 0.802 & -- & 0.00 & 0.00 & 0.00 & 1.000 \\
RFT & 0 & 0.780 & -- & 0.00 & 0.00 & 0.00 & 1.000 \\
\bottomrule
\end{longtable}}
{\footnotesize\setlength{\tabcolsep}{3pt}
\begin{longtable}{>{\raggedright\arraybackslash}p{0.26\linewidth}>{\raggedleft\arraybackslash}p{0.092\linewidth}>{\raggedleft\arraybackslash}p{0.092\linewidth}>{\raggedleft\arraybackslash}p{0.092\linewidth}}
\toprule
Arm & Multi-letter answers, \% & Empty answers, \% & Generated tokens per document \\
\midrule
\endhead
zero-shot & 12.78 & 39.21 & 5.9 \\
few-shot (k = 8) & 7.93 & 0.00 & 6.5 \\
W & 0.00 & 0.00 & 6.0 \\
matched SFT (+2 epochs) & 0.00 & 0.00 & 6.0 \\
GSPO & 0.00 & 0.00 & 6.0 \\
DPO & 0.00 & 0.00 & 6.0 \\
RFT & 0.00 & 0.00 & 6.0 \\
\bottomrule
\end{longtable}}
{\footnotesize\setlength{\tabcolsep}{3pt}
\begin{longtable}{>{\raggedright\arraybackslash}p{0.35\linewidth}>{\raggedleft\arraybackslash}p{0.09\linewidth}>{\raggedright\arraybackslash}p{0.3\linewidth}>{\raggedright\arraybackslash}p{0.18\linewidth}}
\toprule
Row & Point & Per-seed values & Mark \\
\midrule
\endhead
\multicolumn{4}{p{0.9\linewidth}}{\itshape Development halves of two sensitivity analyses, dev-B of GoEmotions (descriptive; no interval)} \\*
vendor sampling: GSPO $-$ matched SFT, +4 epochs (seeds 1--3) & $-0.0178$ & $-0.0132$, $-0.0148$, $-0.0253$; same sign & selection-biased \\
difference in differences, common greedy decoding (seeds 0--2) & $-0.1243$ & $+0.0514$, $+0.0735$, $+0.0354$; each minus $+0.1778$ &  \\
\bottomrule
\end{longtable}}
{\footnotesize\setlength{\tabcolsep}{3pt}
\begin{longtable}{>{\raggedright\arraybackslash}p{0.3\linewidth}>{\raggedright\arraybackslash}p{0.06\linewidth}>{\raggedleft\arraybackslash}p{0.09\linewidth}>{\raggedright\arraybackslash}p{0.18\linewidth}>{\raggedleft\arraybackslash}p{0.09\linewidth}>{\raggedright\arraybackslash}p{0.18\linewidth}}
\toprule
Arm & Seeds & Pair accuracy & Per seed & Kendall $\tau$-b & Per seed \\
\midrule
\endhead
\multicolumn{6}{p{0.9\linewidth}}{\itshape Reward models on dev-B of GoEmotions: 512 texts, 8 samples of the warm start for each (descriptive)} \\*
GRPO with a trained verifier reward & 0--2 & 0.523 & 0.511, 0.526, 0.532 & 0.071 & 0.065, 0.043, 0.106 \\
unlabeled-pool RL with a reward model trained on the labeled rows & 0--2 & 0.534 & 0.439, 0.546, 0.616 & 0.065 & $-0.102$, 0.058, 0.237 \\
unlabeled-pool RL with a reward model trained on the labeled rows (backbone frozen) & 0--2 & 0.594 & 0.561, 0.588, 0.634 & 0.178 & 0.147, 0.125, 0.261 \\
GRPO with a trained Qwen3-4B verifier reward & 0--2 & 0.550 & 0.484, 0.536, 0.630 & 0.114 & 0.027, 0.052, 0.262 \\
unlabeled-pool RL with a Qwen3-4B reward model trained on the labeled rows & 0--2 & 0.542 & 0.489, 0.531, 0.606 & 0.103 & 0.010, 0.064, 0.236 \\
\bottomrule
\end{longtable}}
\par\smallskip\noindent{\footnotesize Every number in this table is exploratory. These development scores were read for this table after the test results were known. That reading led to no choice, no change and no new run.}
\par\smallskip\noindent{\footnotesize W is the warm start, the language model after the first supervised fine-tuning. Matched SFT and the policy-gradient, preference, self-play, rejection-sampling and label-free arms continue from it; the arms trained with thinking on or off start from the base model.}
\par\smallskip\noindent{\footnotesize Each arm has the seeds of its row in the test tables, so GSPO and W have two rows each. Matched SFT, +4 epochs, has a second row for seed 0, on which its length was chosen; that run has no test result. The test tables' rows for seeds 1--2 of the two thinking arms are left out, because the rows for seeds 0--2 hold the same runs.}
\par\smallskip\noindent{\footnotesize Selection-biased: on dev-B, seed 0 chose GSPO among the policy-gradient variants and +4 over +2 epochs of matched SFT; DPO's learning rate and $\beta$ were chosen on dev-A. Learning rates were screened and checked on dev-A only. Earlier runs had looked at dev-B about 110 times.}
\par\smallskip\noindent{\footnotesize No method, training length or learning rate was chosen on SemEval, arXiv-54 or OpenBookQA.}
\par\smallskip\noindent{\footnotesize On OpenBookQA, where the reward is exact match, GSPO and DPO use the settings that were chosen on GoEmotions, by Macro-F1 and under the Jaccard reward of that corpus (transferred).}
\par\smallskip\noindent{\footnotesize Scored arms have two decision rules. The dev-A $\tau$ rule tunes one threshold per label on dev-A or, for SemEval and arXiv-54, on the whole development split, so there its numbers are labelled ``thresholds tuned on the same rows''. The rule $\tau$ = 0.5 tunes nothing.}
\par\smallskip\noindent{\footnotesize SemEval and arXiv-54 have no registered halves. Each language model was scored on two halves of the split; the values here are recomputed over all its rows from the stored predictions.}
\par\smallskip\noindent{\footnotesize The SemEval validation split was used before this registration, by three earlier runs.}
\par\smallskip\noindent{\footnotesize The plain self-consistency row (K = 8, W seed 1): dev-B only; no paired delta and no further analysis.}
\par\smallskip\noindent{\footnotesize A label is kept if more than half of the 8 samples hold it. A first job for this row named W seed 0, not the registered seed 1; the program refused it before any computation.}
\par\smallskip\noindent{\footnotesize An arm without a row did not run (the status table gives the reason), except the re-runs of the earlier recipe and the two methods added in this version, which have tables of their own. The learning-rate screens and checks and the test of where the adapters are placed stand in the results file only.}
\par\smallskip\noindent{\footnotesize Accuracy scores answers with more than one letter, unparseable answers and empty answers as wrong; their shares are reported per arm. Predicted cardinality is measured before that mapping. Macro-F1 over letters is not reported.}
\par\smallskip\noindent{\footnotesize OpenBookQA, dev-B: out-of-vocabulary answers, share per arm: zero-shot 0.00\%; few-shot (k = 8) 0.00\%; W 0.00\%; matched SFT (+2 epochs) 0.00\%; GSPO 0.00\%; DPO 0.00\%; RFT 0.00\%.}
\par\smallskip\noindent{\footnotesize OpenBookQA, dev-B, predicted letters: zero-shot A$\times$30, B$\times$31, C$\times$24, D$\times$24, other$\times$118; few-shot (k = 8) A$\times$67, B$\times$55, C$\times$48, D$\times$39, other$\times$18; gold A$\times$63, B$\times$66, C$\times$45, D$\times$53.}
\par\smallskip\noindent{\footnotesize Loop rate: the share of rows flagged at generation, i.e. truncated outputs whose last 64 tokens contain an 8-gram at least 3 times (the registration defines looping without the truncation and window conditions; the raw text was not kept).}
\par\smallskip\noindent{\footnotesize The truncation rate is the share of outputs whose finish reason is `length'. Where the flag stored at generation disagrees for some row, the flag's own rate is printed beside it.}
\par\smallskip\noindent{\footnotesize The difference in differences is GRPO with thinking on minus GRPO with thinking off, seed by seed, minus the same difference of the zero-shot rows (one run each), all under the same greedy decoding.}
\par\smallskip\noindent{\footnotesize Pair accuracy: of the texts whose best and worst sample clearly differ in the registered reward and both name a label, the share in which the reward model scores the better sample higher (a tie counts one half). Kendall $\tau$-b: between the two scores of a text's samples, averaged over the texts where it is defined. None of these texts was used to train a reward model. Each GRPO arm with a trained verifier reward has two reward models, each trained on about half of the training rows, and each text is scored by one of them, by the rule used in training.}
\par\smallskip\noindent{\footnotesize The comparison of the two sizes of reward model is confounded with their initialisation (W against the un-adapted Qwen3-4B).}
}{tab:gen-dev}{Development scores of every arm, run by run. GoEmotions and OpenBookQA show dev-B, SemEval and arXiv-54 their whole development split. Rows
marked ``selection-biased'' belong to GSPO, matched SFT with four extra epochs and DPO, whose choice, length or settings rest on such scores. After OpenBookQA's accuracies come its multi-letter and empty answers; the last
two blocks hold the development side of the two sensitivity checks on decoding and how well the learned rewards rank answers.}
\gentable{{\footnotesize\setlength{\tabcolsep}{3pt}
\begin{longtable}{>{\raggedright\arraybackslash}p{0.27\linewidth}>{\raggedleft\arraybackslash}p{0.09\linewidth}>{\raggedleft\arraybackslash}p{0.09\linewidth}>{\raggedleft\arraybackslash}p{0.09\linewidth}>{\raggedleft\arraybackslash}p{0.09\linewidth}>{\raggedleft\arraybackslash}p{0.09\linewidth}>{\raggedleft\arraybackslash}p{0.11\linewidth}}
\toprule
Warm start & Step 100 & Step 300 & Step 400 & Step 504 (final) & Best & Best $-$ final \\
\midrule
\endhead
\multicolumn{7}{p{0.9\linewidth}}{\itshape Warm starts on dev-A (2,711 texts): Macro-F1 at three saved steps and at the final step (descriptive; never used for selection)} \\*
W (seed 0) & 0.407 & 0.444 & 0.470 & 0.460 & 0.470 & $+0.0105$ \\
W (seed 1) & 0.380 & 0.442 & 0.457 & 0.470 & 0.470 & $+0.0000$ \\
W (seed 2) & 0.380 & 0.447 & 0.454 & 0.459 & 0.459 & $+0.0000$ \\
W (seed 3) & 0.265 & 0.438 & 0.456 & 0.458 & 0.458 & $+0.0000$ \\
mean over the seeds & 0.358 & 0.443 & 0.460 & 0.462 & 0.464 & $+0.0026$ \\
\midrule
matched SFT, +4 epochs, and GSPO (seeds 1--3) & \multicolumn{6}{>{\raggedright\arraybackslash}p{0.56\linewidth}}{not computed (engineering)} \\
the decision-readout arms and their warm start (seeds 0--2) & \multicolumn{6}{>{\raggedright\arraybackslash}p{0.56\linewidth}}{not computed (engineering)} \\
\bottomrule
\end{longtable}}
\par\smallskip\noindent{\footnotesize Best is the highest of the four values, so best $-$ final is never negative: taking the highest of four scores on the same texts favours it by chance. The study always used the final checkpoint.}
\par\smallskip\noindent{\footnotesize The three steps are the saved steps nearest to 1/4, 1/2 and 3/4 of the 504 optimizer steps. The learning rate of the warm starts was chosen on dev-A, at seed 0.}
\par\smallskip\noindent{\footnotesize The best-versus-final development evaluations registered for GSPO and matched SFT at seeds 1--3, the confirmatory arms, never ran: the plan of their training queue left out the setting that requests them. The warm starts at seeds 0--3 have them. They are descriptive and were never used for selection.}
}{tab:gen-bvf}{The warm starts' saved checkpoints on dev-A, by seed: the best of four against the last one. The row of the means averages each column over the four
seeds, so its best value is the mean of the seeds' best values.}

\section{Training records}
\label{app:training}

Table~\ref{tab:gen-train} summarises the training records of the \rlnum{v2.cost.runs} runs behind the study's test results: time, steps and
tokens; how often the reward gave a signal, and the policy's entropy; the ratio diagnostics under two ways of collecting completions;
the parameter counts; and the training side of the OpenBookQA arms. Table~\ref{tab:gen-kl} gives the distance of the GoEmotions policies of
Qwen3-1.7B from their warm starts. All of these numbers are descriptive.

\begin{figure}[!htb]
\centering
\input{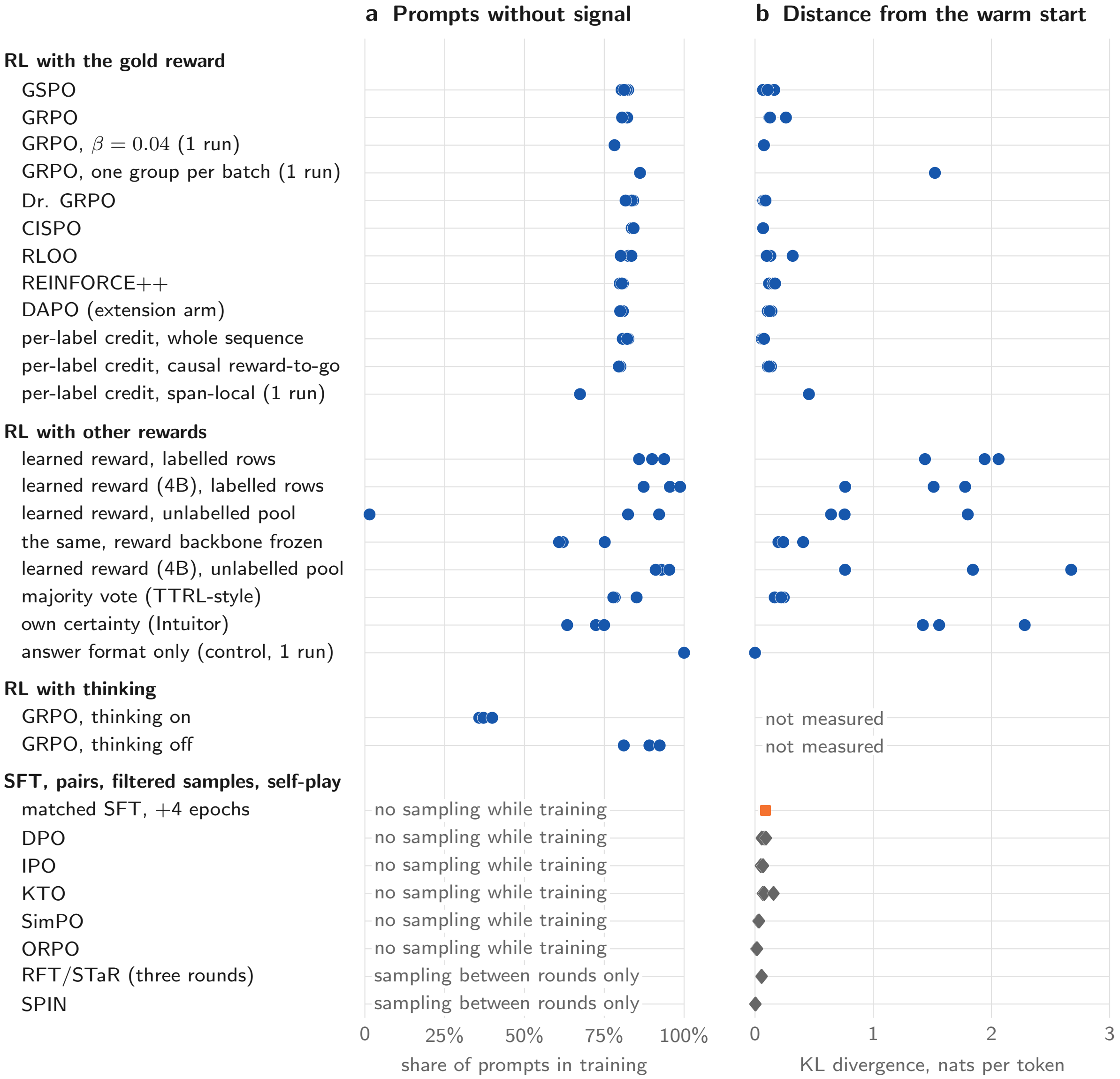}
\caption{\textbf{On about four in five prompts, GSPO's reward gave no signal.} (a)~The share of prompts without signal: all eight answers earned the same reward or, in the rows ``causal reward-to-go'' and ``span-local'', no token had an advantage. (b)~The KL divergence of each policy from its warm start, on its own greedy answers to 256 development texts. Each point is one run of Qwen3-1.7B on GoEmotions (descriptive; nearly equal ones cover each other); (b)~leaves out GSPO and two-epoch SFT at the selection seed.}
\label{fig:signal}
\end{figure}

\paragraph{How often the reward gave a signal.}
An RL method that compares the answers to one prompt learns nothing from the reward when all answers earn the same one. In the three GSPO
runs of the main contrast this happened for \rlnum{v2.train.goemotions/qwen3-1.7b/gspo.no_signal.s2} to
\rlnum{v2.train.goemotions/qwen3-1.7b/gspo.no_signal.s1}\% of the prompts (Figure~\ref{fig:signal}a; Table~\ref{tab:gen-train}). This fits policies that were already
sure of their answers: in these runs, the policy's entropy was low at the first step and lower still at the last. Where GRPO trained with thinking on, the
answers to one prompt earned different rewards more often, and the share was \rlnum{v2.train.goemotions/qwen3-1.7b/p3_think_on.no_signal.s0} to \rlnum{v2.train.goemotions/qwen3-1.7b/p3_think_on.no_signal.s2}\%,
against \rlnum{v2.train.goemotions/qwen3-1.7b/p3_think_off.no_signal.s1} to \rlnum{v2.train.goemotions/qwen3-1.7b/p3_think_off.no_signal.s2}\% with thinking off. The three runs of pool RL with the learned reward differ widely: in one,
\rlnum{v2.train.goemotions/qwen3-1.7b/pool_verifier.no_signal.s0}\% of the prompts gave no signal, in the other two \rlnum{v2.train.goemotions/qwen3-1.7b/pool_verifier.no_signal.s1} and
\rlnum{v2.train.goemotions/qwen3-1.7b/pool_verifier.no_signal.s2}\%; we did not look for the cause. For DAPO's extension arm
the figure shows the share among the prompts that the arm drew, before it replaced any. The format-only control and the three GSPO runs on OpenBookQA got no
signal in any of their first 20 optimizer steps (Section~\ref{sec:breadth}). Over the whole run, the same holds for every prompt of the
control and for \rlnum{v2.train.openbookqa/qwen3-1.7b/gspo.no_signal.s0} to \rlnum{v2.train.openbookqa/qwen3-1.7b/gspo.no_signal.s2}\% of the
prompts on OpenBookQA.

\paragraph{How far the policies moved.}
After training, the policies of Qwen3-1.7B on GoEmotions answered the same 256 development texts greedily, and we measured the KL divergence
of each policy's token distribution from its warm start's along those answers; Table~\ref{tab:gen-kl} and Figure~\ref{fig:signal}b name the arms that have no
value. As a check, each warm start was compared with itself; the value was zero. GSPO moved
\rlnum{v2.kl.GE/gspo/P1.kl} nats per token and matched SFT \rlnum{v2.kl.GE/bar4/P1.kl}. Averaged over their runs, four kinds of arm moved more
than one nat per token: GRPO with a learned reward, pool RL unless its reward model's backbone was frozen, the certainty reward, and the one run that
collects completions as the earlier recipe did. The measure does not use the true
labels, so it says how far a policy moved, not whether the move helped.

\paragraph{The ratio under two ways of collecting completions.}
In this study a completion is up to three updates old when it is used, so its importance ratio can move away from one. The earlier runs used
each batch at once, and then the ratio is one by construction; in those of the two smallest models, a batch also held a single prompt. Apart from the
re-runs of the earlier recipe (Appendix~\ref{app:recipe}), one arm of this study works in that way, and the third part of Table~\ref{tab:gen-train} puts it
beside plain GRPO. Each completion is used once. In the three runs of plain GRPO, the ratio was one for those used right after sampling; of the tokens in
those used one to three updates later, 1.8 to 2.1\% had a ratio outside $[0.8, 1.2]$ (the median over a run's logged steps).

\gentable{{\scriptsize\setlength{\tabcolsep}{2pt}
\begin{longtable}{>{\raggedright\arraybackslash}p{0.295\linewidth}>{\raggedleft\arraybackslash}p{0.16\linewidth}>{\raggedleft\arraybackslash}p{0.17\linewidth}>{\raggedleft\arraybackslash}p{0.09\linewidth}>{\raggedleft\arraybackslash}p{0.115\linewidth}>{\raggedleft\arraybackslash}p{0.115\linewidth}}
\toprule
Training runs [seeds] & G4-hours, solo runs only: mean ($k$ of $n$ runs timed) & Training loop only, minutes, run by run & Optimizer steps & Sampled tokens, millions & Trained tokens, millions \\
\midrule
\endhead
\multicolumn{6}{p{0.9\linewidth}}{\itshape GoEmotions, Qwen3-1.7B} \\*
GSPO [0--3] & 0.244 (4 of 4) & 13.7, 13.8, 13.8, 13.8 & 504 & 0.222 & 4.412 \\
matched SFT (+4 epochs) [1--3] & 0.045 (3 of 3) & 1.8, 1.8, 1.8 & 504 & -- & 1.106 \\
W [0--3] & 0.062 (4 of 4) & 1.8, 1.8, 1.8, 1.8 & 504 & -- & 1.106 \\
matched SFT (+2 epochs) [0] & 0.029 (1 of 1) & 0.9 & 252 & -- & 0.553 \\
GRPO [0--2] & 0.247 (3 of 3) & 13.9, 13.8, 14.1 & 504 & 0.226 & 4.416 \\
Dr. GRPO [0--2] & 0.245 (3 of 3) & 13.8, 13.8, 13.9 & 504 & 0.224 & 4.414 \\
CISPO [0--2] & 0.245 (3 of 3) & 13.9, 13.7, 13.8 & 504 & 0.224 & 4.413 \\
\bottomrule
\end{longtable}}
\par\smallskip\noindent{\footnotesize The training loop is given run by run, in the order of the seeds in square brackets; the other cells give the mean over the runs, and steps that differ between runs are listed. G4-hours: the wall time of a run's job on its machine, from the end of its data download to the packaging of its results. They include loading the model (and downloading it, where the machine did not have it yet), the job's development-set evaluations and, where the job did it, sampling the preference pairs or fitting the reward model. One G4-hour is one hour of one cloud machine with one NVIDIA RTX PRO 6000 GPU. Only solo runs are timed: runs of one uninterrupted attempt. The mean is over the timed runs. The hours of the warm start W stand in its own rows and are never added to the arms trained from it.}
\par\smallskip\noindent{\footnotesize On arXiv-54 a job first downloads the corpus's 42,776 source files, or checks the copies that an earlier job left on its machine. This took between 0.4 and 156.6 minutes per run and is left out of the G4-hours; the plan also counts it apart, once per machine.}
\par\smallskip\noindent{\footnotesize Training loop only: the trainer's own run time, which leaves out loading, sampling of pairs, evaluation and packaging. It is a part of the G4-hours and is not used to compute them; for RFT, RFT/STaR and SPIN it is the sum over the iterations, for DeBERTa over the epochs. Not solo: the run was resumed, and its trainer timed the last part only.}
\par\smallskip\noindent{\footnotesize Sampled tokens: the completion tokens that the policy generated during training. Trained tokens: the prompt and completion tokens passed through training, padding left out. A dash: the quantity does not exist for the method. Not recorded: it exists, but no count was logged, as for the samples behind the preference pairs, RFT and SPIN, for the trained tokens of SimPO, ORPO and DeBERTa, and for the DAPO extension arm, whose counter mixes the training batches with the draws it replaced.}
\par\smallskip\noindent{\footnotesize 8 of the 36 runs that train on preference pairs or on a reward model fitted to them sampled the pairs in their own job (DPO); the others took a stored set, so their G4-hours leave the sampling out.}
\par
{\scriptsize\setlength{\tabcolsep}{2pt}
\begin{longtable}{>{\raggedright\arraybackslash}p{0.23\linewidth}>{\raggedright\arraybackslash}p{0.11\linewidth}>{\raggedleft\arraybackslash}p{0.18\linewidth}>{\raggedleft\arraybackslash}p{0.215\linewidth}>{\raggedleft\arraybackslash}p{0.215\linewidth}}
\toprule
Training runs [seeds] & Gradient health & Prompt groups whose reward gives no gradient, \% & Policy entropy at the first logged step, nats & Policy entropy at the last logged step, nats \\
\midrule
\endhead
\multicolumn{5}{p{0.9\linewidth}}{\itshape GoEmotions, Qwen3-1.7B} \\*
GSPO [0--3] & healthy & 82.49, 81.89, 80.41, 81.23 & 0.0474, 0.0533, 0.0423, 0.0367 & 0.00967, 0.0253, 0.0386, 0.0218 \\
GRPO [0--2] & healthy & 82.17, 80.46, 80.58 & 0.0474, 0.0533, 0.0423 & 0.00876, 0.00880, 0.0147 \\
Dr. GRPO [0--2] & healthy & 84.08, 83.56, 81.67 & 0.0474, 0.0533, 0.0423 & 0.0134, 0.0137, 0.0112 \\
CISPO [0--2] & healthy & 83.88, 83.58, 84.18 & 0.0474, 0.0533, 0.0423 & 0.00642, 0.00710, 0.00878 \\
RLOO [0--2] & healthy & 82.51, 83.51, 80.16 & 0.0474, 0.0533, 0.0423 & 0.00800, 0.00677, 0.0331 \\
REINFORCE++-baseline [0--2] & healthy & 80.83, 79.81, 80.48 & 0.0474, 0.0533, 0.0423 & 0.0185, 0.00825, 0.00468 \\
PLAA-scalar [0--2] & healthy & 82.56, 80.78, 82.17 & 0.0474, 0.0533, 0.0423 & 0.00692, 0.0176, 0.0137 \\
\bottomrule
\end{longtable}}
\par\smallskip\noindent{\footnotesize Every run here samples from its policy during training. Prompt groups: the share of a run's prompt groups in which every advantage was zero, so the group's reward gives no gradient. With one reward per completion this means that all completions of the group earned the same reward; PLAA-RTG and PLAA span-local spread their reward over the tokens, and there no token had an advantage. For the DAPO extension arm the share is the one before it replaced such groups. Gradient health: healthy means that every logged loss and gradient norm was finite and that the gradient norm was not zero throughout the first 20 logged optimizer steps; no learning signal means that in each of these steps every group was of this kind. Entropy: per completion token, at the sampling temperature; the first logged step is the starting policy, before its first update.}
\par\smallskip\noindent{\footnotesize Resumed runs: GRPO with thinking on, seed 2 (at step 120), and GSPO on Qwen3-4B, seeds 0 (480), 1 (432) and 2 (312), once each. No other run was resumed, restarted or requeued. The gradient norms of all 50 SFT runs are healthy by the same rule.}
\par
{\scriptsize\setlength{\tabcolsep}{2pt}
\begin{longtable}{>{\raggedright\arraybackslash}p{0.12\linewidth}>{\raggedright\arraybackslash}p{0.08\linewidth}>{\raggedright\arraybackslash}p{0.12\linewidth}>{\raggedleft\arraybackslash}p{0.079\linewidth}>{\raggedleft\arraybackslash}p{0.079\linewidth}>{\raggedleft\arraybackslash}p{0.079\linewidth}>{\raggedleft\arraybackslash}p{0.079\linewidth}>{\raggedleft\arraybackslash}p{0.079\linewidth}>{\raggedleft\arraybackslash}p{0.079\linewidth}>{\raggedleft\arraybackslash}p{0.079\linewidth}}
\toprule
Rollout topology & Run & Age of the completions & Std.\ of $\log r$ & $|\log r|$ p95 & $r$ outside $[0.8, 1.2]$ & Clipped low & Clipped high & Gradient norm & Steps with clipped gradient, \% \\
\midrule
\endhead
registered & seed 0 & 0 steps & 0 & 0 & 0 & 0 & 0 & 0.663 & 26.98 \\
registered & seed 0 & 1--3 steps & 0.247 & 0.00570 & 0.0182 & 0.00790 & 0.00635 & 0.115 & 10.32 \\
registered & seed 1 & 0 steps & 0 & 0 & 0 & 0 & 0 & 0.640 & 19.84 \\
registered & seed 1 & 1--3 steps & 0.206 & 0.00906 & 0.0187 & 0.00708 & 0.00483 & 0.128 & 7.41 \\
registered & seed 2 & 0 steps & 0 & 0 & 0 & 0 & 0 & 0.753 & 27.78 \\
registered & seed 2 & 1--3 steps & 0.279 & 0.0117 & 0.0212 & 0.00858 & 0.00664 & 0.145 & 7.67 \\
July & seed 0 & 0 steps & 0 & 0 & 0 & 0 & 0 & 0 & 13.76 \\
\bottomrule
\end{longtable}}
\par\smallskip\noindent{\footnotesize Plain GRPO under this study's rollout topology (32 prompts of 8 completions per generation, used for 4 optimizer steps) and under the July topology (1 prompt of 8 completions, used for one). Each cell is a run's median over its logged steps, except the last column, the share of the steps whose gradient norm was above 1 and was scaled down. $r$ is the per-token ratio of the current policy to the one that sampled the completions. Clipped low and high: the shares of tokens where the loss clips the ratio, below 0.8 with a negative advantage and above 1.2 with a positive one. The July topology trains on every completion right after sampling it, so $r$ is 1 by construction and no completion is older.}
\par
{\scriptsize\setlength{\tabcolsep}{2pt}
\begin{longtable}{>{\raggedright\arraybackslash}p{0.34\linewidth}>{\raggedleft\arraybackslash}p{0.1\linewidth}>{\raggedleft\arraybackslash}p{0.16\linewidth}>{\raggedleft\arraybackslash}p{0.17\linewidth}>{\raggedleft\arraybackslash}p{0.17\linewidth}}
\toprule
Model & LoRA runs & Adapted modules & Trainable parameters & Total parameters \\
\midrule
\endhead
Qwen3-1.7B & 120 & 196 & 34,865,152 & 1,755,440,128 \\
Qwen3-4B & 10 & 252 & 66,060,288 & 4,088,528,384 \\
Gemma-3-1B-it & 10 & 182 & 26,091,520 & 1,025,977,472 \\
LFM2.5-1.2B-Instruct & 10 & 92 & 22,216,704 & 1,192,557,312 \\
Llama-3.2-1B-Instruct & 12 & 112 & 22,544,384 & 1,258,358,784 \\
DeBERTa-v3-large & -- & -- & not recorded & not recorded \\
LiquidAI d1-3B (decision model) & -- & -- & not recorded & not recorded \\
\bottomrule
\end{longtable}}
\par\smallskip\noindent{\footnotesize Counts read from the live model when training starts, equal in every LoRA run of a model. The total counts the base model and the trained adapter; the runs that also keep a frozen copy of the starting adapter as their reference (DPO, IPO, KTO, RLOO, GRPO with $\beta = 0.04$, TTRL-style and the pool arms) hold that many parameters more; SPIN makes its copy after these counts were read. The reward model of the verifier arms is not counted. The probes train a linear head on frozen features.}
\par
{\scriptsize\setlength{\tabcolsep}{2pt}
\begin{longtable}{>{\raggedright\arraybackslash}p{0.7\linewidth}>{\raggedleft\arraybackslash}p{0.24\linewidth}}
\toprule
OpenBookQA, Qwen3-1.7B: training-side disclosures & Value \\
\midrule
\endhead
GSPO [0--2]: prompt groups with zero reward variance, \% & 99.38, 99.43, 99.85 \\
DPO [0]: training questions sampled for pairs & 2,016 \\
DPO [0]: pairs kept & 3 \\
DPO [0]: questions dropped, best and worst sample identical & 2,013 \\
DPO [0]: questions dropped, reward gap too small & 0 \\
DPO [0]: chosen answer is exactly the gold letter, \% of the pairs & 100.00 \\
DPO [0]: chosen answer names more than one letter (a hedge), \% of the pairs & 0.00 \\
\bottomrule
\end{longtable}}
}{tab:gen-train}{Training records by arm, in five parts, each with its own header row: machine time, steps and tokens; reward signal and policy entropy; ratio diagnostics under two ways of collecting
completions (p95: the 95th percentile); parameter counts; and the training side of the OpenBookQA arms. SemEval's
headings name its test split; all runs were trained on rows outside it.}
\gentable{{\footnotesize\setlength{\tabcolsep}{3pt}
\begin{longtable}{>{\raggedright\arraybackslash}p{0.36\linewidth}>{\raggedright\arraybackslash}p{0.07\linewidth}>{\raggedleft\arraybackslash}p{0.1\linewidth}>{\raggedright\arraybackslash}p{0.35\linewidth}}
\toprule
Arm & Seeds & KL & Per seed \\
\midrule
\endhead
\multicolumn{4}{p{0.9\linewidth}}{\itshape KL divergence of each policy from its warm start, in nats per completion token (descriptive)} \\*
GSPO (seeds 1--3) & 1--3 & 0.113 & 0.0677, 0.163, 0.108 \\
matched SFT, +4 epochs (seeds 1--3) & 1--3 & 0.0834 & 0.0773, 0.0845, 0.0884 \\
matched SFT, +2 epochs (seed 0) & 0 & 0.0464 & -- \\
GRPO & 0--2 & 0.170 & 0.122, 0.127, 0.261 \\
Dr. GRPO & 0--2 & 0.0792 & 0.0693, 0.0797, 0.0885 \\
GSPO (seeds 0--2) & 0--2 & 0.111 & 0.103, 0.0677, 0.163 \\
CISPO & 0--2 & 0.0680 & 0.0686, 0.0670, 0.0684 \\
RLOO & 0--2 & 0.183 & 0.130, 0.0990, 0.319 \\
REINFORCE++-baseline & 0--2 & 0.147 & 0.118, 0.154, 0.170 \\
PLAA-scalar & 0--2 & 0.0670 & 0.0571, 0.0678, 0.0762 \\
PLAA-RTG & 0--2 & 0.121 & 0.136, 0.108, 0.119 \\
PLAA span-local & 0 & 0.456 & -- \\
GRPO ($\beta$ = 0.04) & 0 & 0.0754 & -- \\
GRPO (July topology) & 0 & 1.52 & -- \\
format-only control & 0 & 0 & -- \\
DPO & 0--2 & 0.0754 & 0.0767, 0.0572, 0.0924 \\
IPO & 0--2 & 0.0566 & 0.0528, 0.0492, 0.0677 \\
KTO & 0--2 & 0.100 & 0.0661, 0.0787, 0.157 \\
SimPO & 0--2 & 0.0305 & 0.0285, 0.0289, 0.0343 \\
ORPO & 0--2 & 0.0149 & 0.0158, 0.0117, 0.0170 \\
online DPO & 0 & \multicolumn{2}{>{\raggedright\arraybackslash}p{0.45\linewidth}}{not computed (online-DPO engineering failure; DIAG-11)} \\
online DPO & 1--2 & \multicolumn{2}{>{\raggedright\arraybackslash}p{0.45\linewidth}}{not computed} \\
RFT & 0--2 & \multicolumn{2}{>{\raggedright\arraybackslash}p{0.45\linewidth}}{not computed (engineering)} \\
RFT/STaR & 0--2 & 0.0548 & 0.0544, 0.0537, 0.0562 \\
SPIN & 0--2 & 0.00336 & 0.00362, 0.00296, 0.00350 \\
TTRL-style on a held-out unlabeled pool & 0--2 & 0.210 & 0.243, 0.166, 0.222 \\
Intuitor & 0--2 & 1.75 & 2.28, 1.56, 1.42 \\
GRPO with a trained verifier reward & 0--2 & 1.81 & 2.06, 1.94, 1.44 \\
unlabeled-pool RL with a reward model trained on the labeled rows & 0--2 & 1.07 & 0.643, 1.80, 0.758 \\
unlabeled-pool RL with a reward model trained on the labeled rows (backbone frozen) & 0--2 & 0.281 & 0.198, 0.407, 0.239 \\
GRPO with a trained Qwen3-4B verifier reward & 0--2 & 1.35 & 1.51, 1.78, 0.762 \\
unlabeled-pool RL with a Qwen3-4B reward model trained on the labeled rows & 0--2 & 1.76 & 1.84, 2.67, 0.761 \\
DAPO & 0--2 & \multicolumn{2}{>{\raggedright\arraybackslash}p{0.45\linewidth}}{not run (engineering: DIAG-10)} \\
DAPO (extension arm) & 0--2 & 0.123 & 0.139, 0.107, 0.123 \\
\multicolumn{4}{p{0.9\linewidth}}{DAPO (extension arm, identical pins; refill record relocated; DIAG-10)} \\
\bottomrule
\end{longtable}}
\par\smallskip\noindent{\footnotesize Each value is the mean, over the completion tokens, of KL(policy \textbar{}\textbar{} warm start) over the full vocabulary. The completions are the policy's own greedy ones, of at most 64 tokens, for the 256 dev-A texts with the lowest sha256 of their id; the end token is left out. The warm start is the one of the same seed, from which the policy was trained.}
\par\smallskip\noindent{\footnotesize KL is the mean over the arm's seeds, and an arm with one seed is a single run.}
\par\smallskip\noindent{\footnotesize As a check, each warm start (seeds 0--3) was also probed against itself; the value is 0 each time.}
\par\smallskip\noindent{\footnotesize The registered cost table plans no probe for the learning-rate screens and checks, for the test of where the adapters are placed, and for matched SFT, +4 epochs, at seed 0.}
}{tab:gen-kl}{How far the policies of Qwen3-1.7B on GoEmotions moved from their warm starts: the KL divergence on each policy's own greedy answers to 256
development texts. A row without a value gives its status.}

\section{The re-run of the earlier recipe}
\label{app:recipe}

Before the selection runs, the study repeated the recipe of our earlier runs on its own training rows and software
(Section~\ref{sec:earlier}). The registration had fixed, for each check, the earlier score and a tolerance. Table~\ref{tab:gen-t1} gives
every check, the registered reading and the full diagnosis; ``continued SFT'' in it is the earlier work's SFT that trained on (Appendix~\ref{app:reanalysis}). A fourth arm was registered under a condition and did not run: the one with the
PLAA-vote reward, which Appendix~\ref{app:reanalysis} calls ``PLAA-vote with anchors''. Table~\ref{tab:gen-t1l} follows four steps from the earlier recipe towards
this study's: a 16-bit base model, the chat template, Qwen3-1.7B, and this study's way of collecting completions. The last row still has the
earlier recipe's loss, learning rate and KL penalty. Every row is one run. The first row also belongs to the checks above; for the four
steps no reading was registered, so the table describes the path and explains nothing.

\gentable{{\footnotesize\setlength{\tabcolsep}{3pt}
\begin{longtable}{>{\raggedright\arraybackslash}p{0.3\linewidth}>{\raggedleft\arraybackslash}p{0.08\linewidth}>{\raggedright\arraybackslash}p{0.215\linewidth}>{\raggedleft\arraybackslash}p{0.08\linewidth}>{\raggedright\arraybackslash}p{0.085\linewidth}>{\raggedright\arraybackslash}p{0.145\linewidth}}
\toprule
Re-run arm & July & Re-run, seeds 0, 1, 2 & Mean & Tolerance & Result \\
\midrule
\endhead
\multicolumn{6}{p{0.9\linewidth}}{\itshape Levels: Macro-F1 over the 28 labels with at least one gold positive, on the full validation split (5,426 rows)} \\*
W (4-bit), seeds 0--2 & 0.4163 & 0.3914, 0.4032, 0.3980 & 0.3976 & $\pm0.015$ & miss ($-0.0187$) \\
continued SFT (4-bit), seeds 0--2 & 0.4297 & 0.4100, 0.4228, 0.4228 & 0.4185 & $\pm0.015$ & pass ($-0.0112$) \\
L0: RL by the July recipe (DAPO, $\beta$ = 0.04, 4-bit), seeds 0--2 & 0.4122 & 0.3836, 0.3913, 0.3852 & 0.3867 & $\pm0.015$ & miss ($-0.0255$) \\
the July recipe with the PLAA-vote reward ($\beta$ = 0), seed 0 & 0.4496 & -- & -- & $\pm0.015$ & not computed (T1-10 not run) \\
\addlinespace[3pt]
\multicolumn{6}{p{0.9\linewidth}}{\itshape Differences} \\*
L0 $-$ W (4-bit), paired by seed, seeds 0--2 & $-0.0040$ & $-0.0079$, $-0.0120$, $-0.0129$ & $-0.0109$ & $\pm0.02$ & pass; same sign, no flip \\
the July recipe with the PLAA-vote reward $-$ continued SFT (4-bit), seed 0 & $+0.0186$ & -- & -- & $\pm0.02$ & not computed (T1-10 not run) \\
\addlinespace[3pt]
\multicolumn{6}{p{0.9\linewidth}}{\itshape Reading} \\*
\multicolumn{6}{p{0.9\linewidth}}{re-anchor failed (diagnosis: no defect found; a rare-label shortfall consistent with the changed training rows and stack)} \\
\multicolumn{6}{p{0.9\linewidth}}{None of these runs was repeated after this reading.} \\
\addlinespace[3pt]
\multicolumn{6}{p{0.9\linewidth}}{\itshape Diagnosis: checked, with no defect found} \\*
\multicolumn{6}{p{0.9\linewidth}}{Format and parse: 0 format violations and 0 truncations; about 4.7 new tokens per output. The few out-of-vocabulary strings are invented labels (e.g. ``cute'', ``anxiety'', ``jealousy''), not misspellings of the 28 labels. 47 empty outputs occur across the 18 T1 evaluations (about 0.1\%).} \\
\multicolumn{6}{p{0.9\linewidth}}{Recipe: the July SFT arms run July's pinned settings and, since amendment A-7, July's way of shortening long documents, which always keeps the answer, at a maximum length of 1,024 tokens.} \\
\multicolumn{6}{p{0.9\linewidth}}{The metric: it gives July's three reference scores exactly.} \\
\addlinespace[3pt]
\multicolumn{6}{p{0.9\linewidth}}{\itshape Diagnosis: where the gap is} \\*
\multicolumn{6}{p{0.9\linewidth}}{Micro-F1 is close to July's (W: 0.544--0.547 against 0.549--0.553). The Macro-F1 shortfall sits in rare labels.} \\
\multicolumn{6}{p{0.9\linewidth}}{pride: 15 gold rows; F1 0.148 against July's 0.40; predicted 3 times on seed 0 against July's 5. It alone is about half of W's gap.} \\
\multicolumn{6}{p{0.9\linewidth}}{embarrassment $-$0.069, nervousness $-$0.054 (never predicted on seed 0, against July's 2), disgust $-$0.049, desire $-$0.042.} \\
\multicolumn{6}{p{0.9\linewidth}}{L0 inherits W's level: its paired difference keeps July's sign and is within tolerance.} \\
\addlinespace[3pt]
\multicolumn{6}{p{0.9\linewidth}}{\itshape Diagnosis: not separable on the analysis host} \\*
\multicolumn{6}{p{0.9\linewidth}}{The training rows changed (401 July rows excluded, 417 replacements; the training labels exist only on VMs, and the July train split is never read).} \\
\multicolumn{6}{p{0.9\linewidth}}{The stack changed (transformers 5.14.1, TRL 1.9.2, peft 0.20.0; the new evaluation engine), as disclosed in the registration.} \\
\multicolumn{6}{p{0.9\linewidth}}{No registered job evaluates a July adapter through the new engine, which would separate the two.} \\
\bottomrule
\end{longtable}}
}{tab:gen-t1}{Two of the three re-run arms missed their registered tolerance. Development scores of Llama-3.2-1B-Instruct
on the whole GoEmotions validation split. ``July'' is the mean of the earlier run's three seeds; only the score of the arm with the
PLAA-vote reward is that of seed~0. A check passes when the new mean lies within the tolerance; the difference that ran
must also keep July's sign, unless its size is at most 0.0035.}
\gentable{{\footnotesize\setlength{\tabcolsep}{3pt}
\begin{longtable}{>{\raggedright\arraybackslash}p{0.07\linewidth}>{\raggedright\arraybackslash}p{0.42\linewidth}>{\raggedleft\arraybackslash}p{0.13\linewidth}>{\raggedleft\arraybackslash}p{0.13\linewidth}>{\raggedleft\arraybackslash}p{0.18\linewidth}}
\toprule
Step & What changes & Warm start, Macro-F1 & After RL, Macro-F1 & Predicted cardinality, after RL \\
\midrule
\endhead
L0 & the earlier recipe: 4-bit base model, raw prompts & 0.391 & 0.384 & 1.012 \\
L1 & 16-bit base model & 0.422 & 0.423 & 1.004 \\
L2 & chat template & 0.411 & 0.420 & 1.010 \\
L3 & Qwen3-1.7B in place of Llama-3.2-1B & 0.409 & 0.439 & 1.023 \\
L4 & this study's rollout topology & 0.409 & 0.428 & 1.025 \\
\bottomrule
\end{longtable}}
\par\smallskip\noindent{\footnotesize Each step keeps the changes above it. Every score is on the whole official validation split of GoEmotions (5,426 texts), joined from its two halves; Macro-F1 averages the 28 labels with at least one positive there.}
\par\smallskip\noindent{\footnotesize Every number here is exploratory. Every row is one seed (seed 0), so every score is a single run. L0 is the re-run of the earlier recipe, whose three seeds have a registered reading of their own; for L1 to L4 no reading was registered, and no difference between the steps is tested.}
\par\smallskip\noindent{\footnotesize These are development scores. They were read for this table after the test results were known. That reading led to no choice, no change and no new run.}
\par\smallskip\noindent{\footnotesize L3 changes the base model, so its warm start is another model. L4 starts from the same warm start as L3.}
\par\smallskip\noindent{\footnotesize The warm starts were decoded with at most 64 new tokens, the runs after RL with at most 256, as registered.}
}{tab:gen-t1l}{Four steps from the earlier recipe towards this study's, one change at a time. The scores are development scores on the whole GoEmotions
validation split, and each row keeps the changes of the rows above it. Every row is one run with seed~0. Another seed would give another score, so the
difference between two rows is not the effect of one change.}

\section{Re-analysis of the earlier runs}
\label{app:reanalysis}

\paragraph{What it is for.}
Section~\ref{sec:earlier} lists what was wrong with our earlier runs. Their stored predictions still allow one thing: new intervals for
the comparisons that those runs were made for, with the defects named beside each one. The plan was registered with the study itself, on
5 November 2026; the tables carry the words ``registered 2026-11-04'', which the plan prescribes. Its results are descriptive. They
rest on development data only, belong to no registered family, and change no statement of this paper about RL.

\paragraph{What is compared.}
The plan names 181 comparisons, one of them, between two RL arms on XED, only through its amendment (A-14, below). Each sets an RL run, or a variant of one, against its SFT reference or against
another RL arm. They cover GoEmotions~\citep{demszky2020goemotions}, an earlier build of arXiv abstracts in the style of AAPD~\citep{yang2018sgm} (``AAPD-style corpus'' in the
tables), SemEval-2018 E-c~\citep{mohammad2018semeval},
EUR-Lex~\citep{chalkidis2022lexglue,chalkidis2021multieurlex} and XED~\citep{ohman2020xed}, with models of 0.27 to 7 billion parameters: Gemma-3-270M~\citep{gemma2025gemma3,google2025gemma3_270m_it}, Llama-3.2-1B and
Llama-3.2-3B~\citep{meta2024llama32_1b_instruct,meta2024llama32_3b_instruct}, these three in their instruction-tuned versions, and the base model Mistral-7B-v0.3~\citep{jiang2023mistral,mistral2024mistral7b_v03}. The tables call them Gemma-270M, Llama-1B, Llama-3B and Mistral-7B; where a table
of results names no model, it is Llama-1B. XED was released without its split; its rows are our own hold-out.

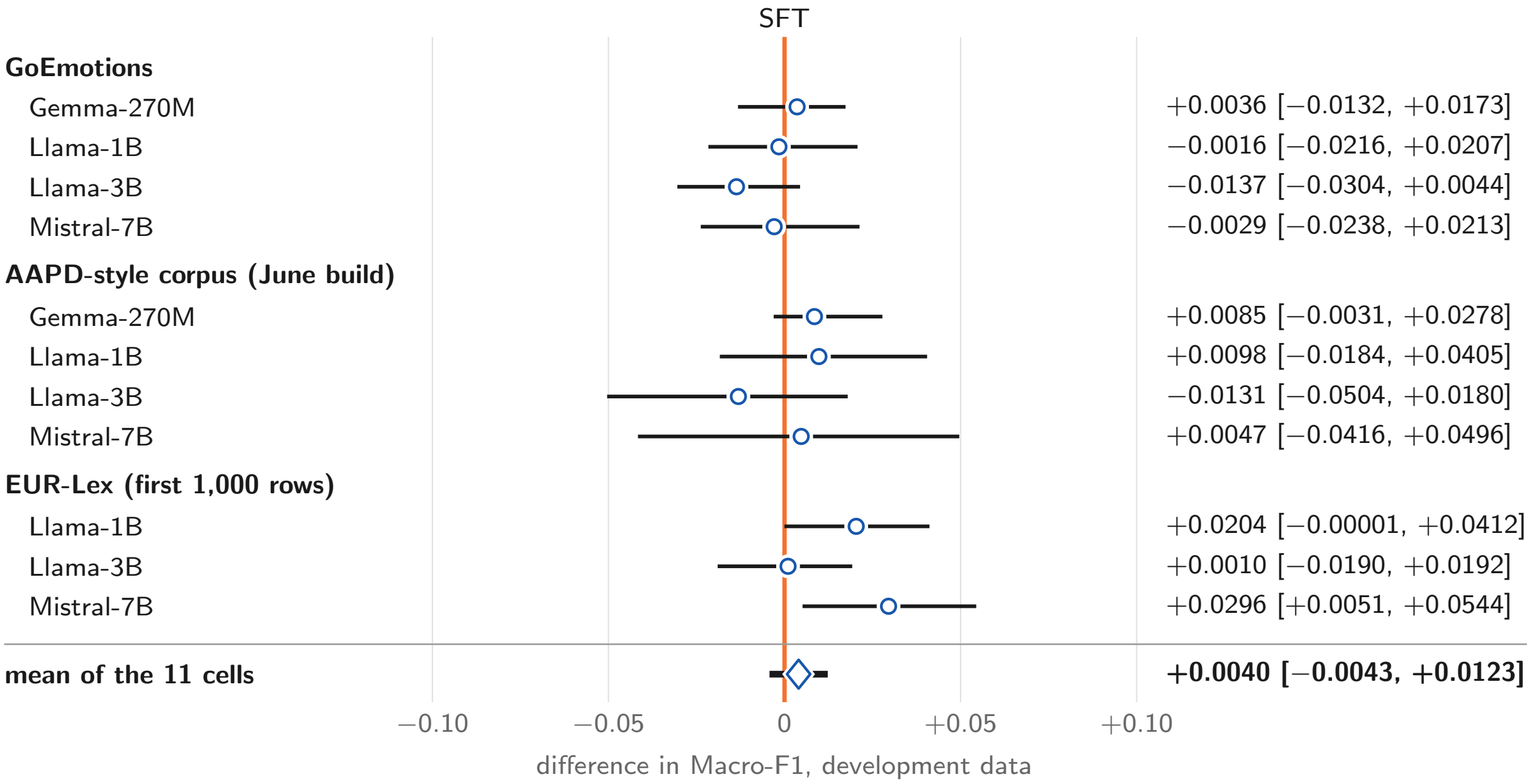
\begin{figure}[!htb]
\centering
\definecolor{figink}{HTML}{191919}%
\definecolor{figsoft}{HTML}{666666}%
\definecolor{figpale}{HTML}{9C9C9C}%
\definecolor{figgrid}{HTML}{E1E1E1}%
\definecolor{figband}{HTML}{ECECEC}%
\definecolor{figrl}{HTML}{1757AC}%
\definecolor{figrlpale}{HTML}{84B9F3}%
\definecolor{figsft}{HTML}{F47230}%
\definecolor{figenc}{HTML}{00B894}%
\begin{tikzpicture}
\draw[figgrid,line width=0.4pt] (4.500,0.000) -- (4.500,6.993);
\node[anchor=north,inner sep=0pt,align=left,font=\scriptsize\sffamily,text=figsoft] at (4.500,-0.120) {$-$0.10};
\draw[figgrid,line width=0.4pt] (6.350,0.000) -- (6.350,6.993);
\node[anchor=north,inner sep=0pt,align=left,font=\scriptsize\sffamily,text=figsoft] at (6.350,-0.120) {$-$0.05};
\draw[figgrid,line width=0.4pt] (8.200,0.000) -- (8.200,6.993);
\node[anchor=north,inner sep=0pt,align=left,font=\scriptsize\sffamily,text=figsoft] at (8.200,-0.120) {0};
\draw[figgrid,line width=0.4pt] (10.050,0.000) -- (10.050,6.993);
\node[anchor=north,inner sep=0pt,align=left,font=\scriptsize\sffamily,text=figsoft] at (10.050,-0.120) {+0.05};
\draw[figgrid,line width=0.4pt] (11.900,0.000) -- (11.900,6.993);
\node[anchor=north,inner sep=0pt,align=left,font=\scriptsize\sffamily,text=figsoft] at (11.900,-0.120) {+0.10};
\draw[figsft,line width=1.3pt] (8.200,0.000) -- (8.200,6.993);
\node[anchor=north,inner sep=0pt,align=left,font=\scriptsize\sffamily,text=figsoft] at (8.200,-0.550) {difference in Macro-F1, development data};
\node[anchor=south,inner sep=0pt,align=left,font=\scriptsize\sffamily,text=figink] at (8.200,7.093) {SFT};
\node[anchor=west,inner sep=0pt,align=left,font=\scriptsize\sffamily\bfseries,text=figink] at (0.000,6.678) {GoEmotions};
\node[anchor=west,inner sep=0pt,align=left,font=\scriptsize\sffamily,text=figink] at (0.250,6.258) {Gemma-270M};
\draw[figink,line width=1.1pt] (7.711,6.258) -- (8.841,6.258);
\fill[white] (8.332,6.258) circle (0.125);
\filldraw[draw=figrl,fill=white,line width=0.8pt,line join=round] (8.332,6.258) circle (0.076);
\node[anchor=west,inner sep=0pt,align=left,font=\scriptsize\sffamily,text=figink] at (12.200,6.258) {+0.0036 [$-$0.0132, +0.0173]};
\node[anchor=west,inner sep=0pt,align=left,font=\scriptsize\sffamily,text=figink] at (0.250,5.838) {Llama-1B};
\draw[figink,line width=1.1pt] (7.400,5.838) -- (8.967,5.838);
\fill[white] (8.141,5.838) circle (0.125);
\filldraw[draw=figrl,fill=white,line width=0.8pt,line join=round] (8.141,5.838) circle (0.076);
\node[anchor=west,inner sep=0pt,align=left,font=\scriptsize\sffamily,text=figink] at (12.200,5.838) {$-$0.0016 [$-$0.0216, +0.0207]};
\node[anchor=west,inner sep=0pt,align=left,font=\scriptsize\sffamily,text=figink] at (0.250,5.418) {Llama-3B};
\draw[figink,line width=1.1pt] (7.074,5.418) -- (8.363,5.418);
\fill[white] (7.695,5.418) circle (0.125);
\filldraw[draw=figrl,fill=white,line width=0.8pt,line join=round] (7.695,5.418) circle (0.076);
\node[anchor=west,inner sep=0pt,align=left,font=\scriptsize\sffamily,text=figink] at (12.200,5.418) {$-$0.0137 [$-$0.0304, +0.0044]};
\node[anchor=west,inner sep=0pt,align=left,font=\scriptsize\sffamily,text=figink] at (0.250,4.998) {Mistral-7B};
\draw[figink,line width=1.1pt] (7.320,4.998) -- (8.988,4.998);
\fill[white] (8.091,4.998) circle (0.125);
\filldraw[draw=figrl,fill=white,line width=0.8pt,line join=round] (8.091,4.998) circle (0.076);
\node[anchor=west,inner sep=0pt,align=left,font=\scriptsize\sffamily,text=figink] at (12.200,4.998) {$-$0.0029 [$-$0.0238, +0.0213]};
\node[anchor=west,inner sep=0pt,align=left,font=\scriptsize\sffamily\bfseries,text=figink] at (0.000,4.473) {AAPD-style corpus (June build)};
\node[anchor=west,inner sep=0pt,align=left,font=\scriptsize\sffamily,text=figink] at (0.250,4.053) {Gemma-270M};
\draw[figink,line width=1.1pt] (8.086,4.053) -- (9.228,4.053);
\fill[white] (8.514,4.053) circle (0.125);
\filldraw[draw=figrl,fill=white,line width=0.8pt,line join=round] (8.514,4.053) circle (0.076);
\node[anchor=west,inner sep=0pt,align=left,font=\scriptsize\sffamily,text=figink] at (12.200,4.053) {+0.0085 [$-$0.0031, +0.0278]};
\node[anchor=west,inner sep=0pt,align=left,font=\scriptsize\sffamily,text=figink] at (0.250,3.633) {Llama-1B};
\draw[figink,line width=1.1pt] (7.520,3.633) -- (9.698,3.633);
\fill[white] (8.561,3.633) circle (0.125);
\filldraw[draw=figrl,fill=white,line width=0.8pt,line join=round] (8.561,3.633) circle (0.076);
\node[anchor=west,inner sep=0pt,align=left,font=\scriptsize\sffamily,text=figink] at (12.200,3.633) {+0.0098 [$-$0.0184, +0.0405]};
\node[anchor=west,inner sep=0pt,align=left,font=\scriptsize\sffamily,text=figink] at (0.250,3.213) {Llama-3B};
\draw[figink,line width=1.1pt] (6.336,3.213) -- (8.864,3.213);
\fill[white] (7.715,3.213) circle (0.125);
\filldraw[draw=figrl,fill=white,line width=0.8pt,line join=round] (7.715,3.213) circle (0.076);
\node[anchor=west,inner sep=0pt,align=left,font=\scriptsize\sffamily,text=figink] at (12.200,3.213) {$-$0.0131 [$-$0.0504, +0.0180]};
\node[anchor=west,inner sep=0pt,align=left,font=\scriptsize\sffamily,text=figink] at (0.250,2.793) {Mistral-7B};
\draw[figink,line width=1.1pt] (6.660,2.793) -- (10.036,2.793);
\fill[white] (8.375,2.793) circle (0.125);
\filldraw[draw=figrl,fill=white,line width=0.8pt,line join=round] (8.375,2.793) circle (0.076);
\node[anchor=west,inner sep=0pt,align=left,font=\scriptsize\sffamily,text=figink] at (12.200,2.793) {+0.0047 [$-$0.0416, +0.0496]};
\node[anchor=west,inner sep=0pt,align=left,font=\scriptsize\sffamily\bfseries,text=figink] at (0.000,2.268) {EUR-Lex (first 1,000 rows)};
\node[anchor=west,inner sep=0pt,align=left,font=\scriptsize\sffamily,text=figink] at (0.250,1.848) {Llama-1B};
\draw[figink,line width=1.1pt] (8.199,1.848) -- (9.723,1.848);
\fill[white] (8.953,1.848) circle (0.125);
\filldraw[draw=figrl,fill=white,line width=0.8pt,line join=round] (8.953,1.848) circle (0.076);
\node[anchor=west,inner sep=0pt,align=left,font=\scriptsize\sffamily,text=figink] at (12.200,1.848) {+0.0204 [$-$0.00001, +0.0412]};
\node[anchor=west,inner sep=0pt,align=left,font=\scriptsize\sffamily,text=figink] at (0.250,1.428) {Llama-3B};
\draw[figink,line width=1.1pt] (7.497,1.428) -- (8.911,1.428);
\fill[white] (8.237,1.428) circle (0.125);
\filldraw[draw=figrl,fill=white,line width=0.8pt,line join=round] (8.237,1.428) circle (0.076);
\node[anchor=west,inner sep=0pt,align=left,font=\scriptsize\sffamily,text=figink] at (12.200,1.428) {+0.0010 [$-$0.0190, +0.0192]};
\node[anchor=west,inner sep=0pt,align=left,font=\scriptsize\sffamily,text=figink] at (0.250,1.008) {Mistral-7B};
\draw[figink,line width=1.1pt] (8.389,1.008) -- (10.214,1.008);
\fill[white] (9.293,1.008) circle (0.125);
\filldraw[draw=figrl,fill=white,line width=0.8pt,line join=round] (9.293,1.008) circle (0.076);
\node[anchor=west,inner sep=0pt,align=left,font=\scriptsize\sffamily,text=figink] at (12.200,1.008) {+0.0296 [+0.0051, +0.0544]};
\draw[figpale,line width=0.5pt] (0.000,0.609) -- (16.000,0.609);
\node[anchor=west,inner sep=0pt,align=left,font=\scriptsize\sffamily\bfseries,text=figink] at (0.000,0.294) {mean of the 11 cells};
\draw[figink,line width=2.0pt] (8.042,0.294) -- (8.654,0.294);
\fill[white] (8.348,0.508) -- (8.521,0.294) -- (8.348,0.079) -- (8.175,0.294) -- cycle;
\filldraw[draw=figrl,fill=white,line width=0.8pt,line join=round] (8.348,0.445) -- (8.470,0.294) -- (8.348,0.143) -- (8.226,0.294) -- cycle;
\node[anchor=west,inner sep=0pt,align=left,font=\scriptsize\sffamily\bfseries,text=figink] at (12.200,0.294) {+0.0040 [$-$0.0043, +0.0123]};
\end{tikzpicture}%
\caption{\textbf{The pooled interval for GRPO with the Jaccard reward against SFT includes zero.} Open points are differences in development Macro-F1 between GRPO with the Jaccard reward and a separate SFT run of the same length as the RL arm's supervised stage (descriptive), lines their 95\% bootstrap intervals over rows and labels. Each of the eleven comparisons has one seed per arm, so its interval says nothing about another training run, and the defects of Section~\ref{sec:earlier} apply. The last row is their random-effects mean with its 95\% Hartung-Knapp-Sidik-Jonkman interval.}
\label{fig:rlx-pool}
\end{figure}

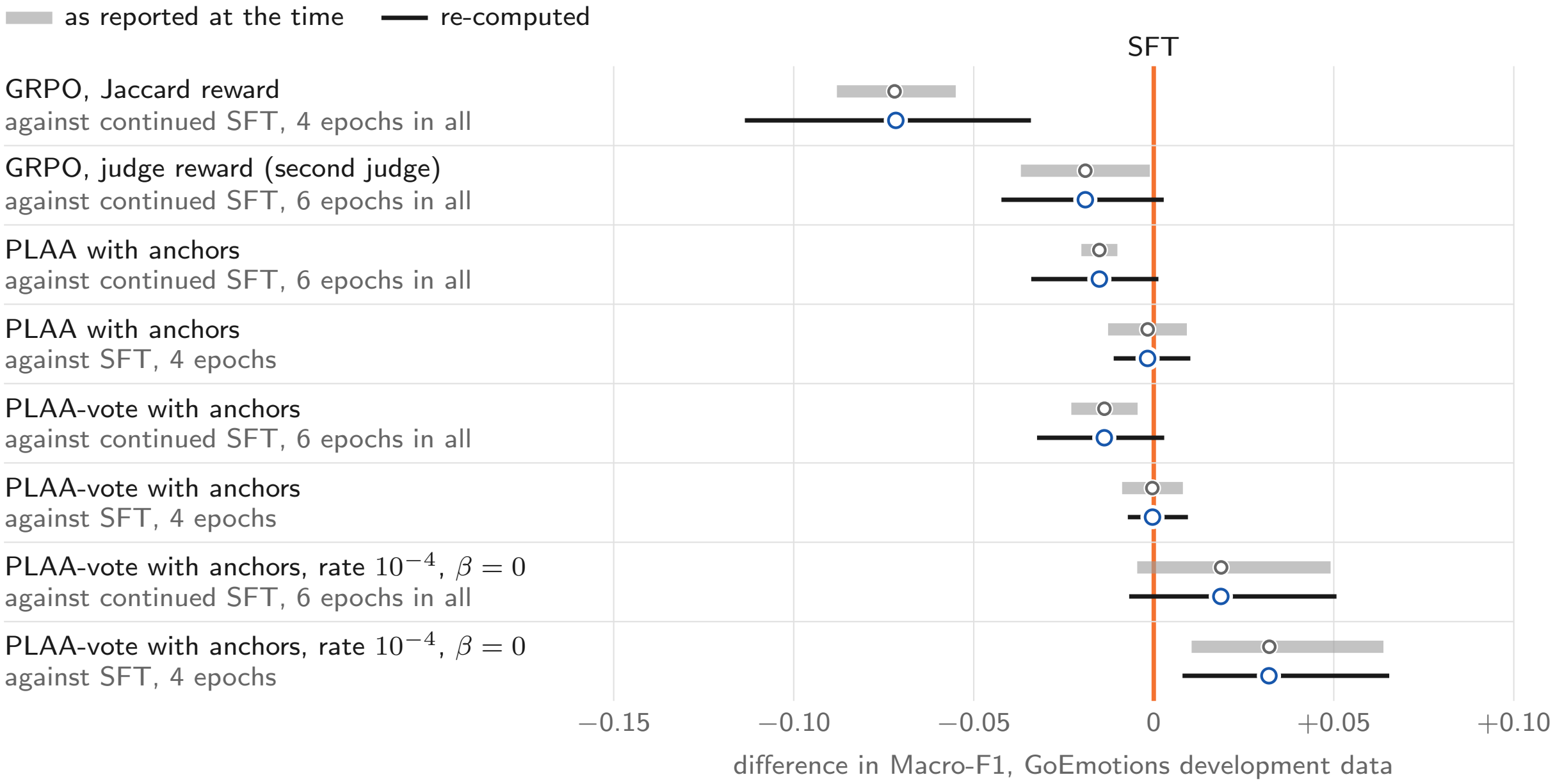
\begin{figure}[!htb]
\centering
\definecolor{figink}{HTML}{191919}%
\definecolor{figsoft}{HTML}{666666}%
\definecolor{figpale}{HTML}{9C9C9C}%
\definecolor{figgrid}{HTML}{E1E1E1}%
\definecolor{figband}{HTML}{ECECEC}%
\definecolor{figrl}{HTML}{1757AC}%
\definecolor{figrlpale}{HTML}{84B9F3}%
\definecolor{figsft}{HTML}{F47230}%
\definecolor{figenc}{HTML}{00B894}%
\begin{tikzpicture}
\draw[figgrid,line width=0.4pt] (6.300,0.000) -- (6.300,6.560);
\node[anchor=north,inner sep=0pt,align=left,font=\scriptsize\sffamily,text=figsoft] at (6.300,-0.120) {$-$0.15};
\draw[figgrid,line width=0.4pt] (8.160,0.000) -- (8.160,6.560);
\node[anchor=north,inner sep=0pt,align=left,font=\scriptsize\sffamily,text=figsoft] at (8.160,-0.120) {$-$0.10};
\draw[figgrid,line width=0.4pt] (10.020,0.000) -- (10.020,6.560);
\node[anchor=north,inner sep=0pt,align=left,font=\scriptsize\sffamily,text=figsoft] at (10.020,-0.120) {$-$0.05};
\draw[figgrid,line width=0.4pt] (11.880,0.000) -- (11.880,6.560);
\node[anchor=north,inner sep=0pt,align=left,font=\scriptsize\sffamily,text=figsoft] at (11.880,-0.120) {0};
\draw[figgrid,line width=0.4pt] (13.740,0.000) -- (13.740,6.560);
\node[anchor=north,inner sep=0pt,align=left,font=\scriptsize\sffamily,text=figsoft] at (13.740,-0.120) {+0.05};
\draw[figgrid,line width=0.4pt] (15.600,0.000) -- (15.600,6.560);
\node[anchor=north,inner sep=0pt,align=left,font=\scriptsize\sffamily,text=figsoft] at (15.600,-0.120) {+0.10};
\draw[figsft,line width=1.3pt] (11.880,0.000) -- (11.880,6.560);
\node[anchor=north,inner sep=0pt,align=left,font=\scriptsize\sffamily,text=figsoft] at (10.950,-0.550) {difference in Macro-F1, GoEmotions development data};
\node[anchor=south,inner sep=0pt,align=left,font=\scriptsize\sffamily,text=figink] at (11.880,6.660) {SFT};
\draw[figpale,line width=3.6pt,opacity=0.6] (0.020,7.060) -- (0.500,7.060);
\node[anchor=west,inner sep=0pt,align=left,font=\scriptsize\sffamily,text=figink] at (0.620,7.060) {as reported at the time};
\draw[figink,line width=1.3pt] (3.900,7.060) -- (4.380,7.060);
\node[anchor=west,inner sep=0pt,align=left,font=\scriptsize\sffamily,text=figink] at (4.500,7.060) {re-computed};
\node[anchor=west,inner sep=0pt,align=left,font=\scriptsize\sffamily,text=figink] at (0.000,6.310) {GRPO, Jaccard reward};
\node[anchor=west,inner sep=0pt,align=left,font=\scriptsize\sffamily,text=figsoft] at (0.000,5.970) {against continued SFT, 4 epochs in all};
\draw[figpale,line width=3.6pt,opacity=0.6] (8.606,6.300) -- (9.834,6.300);
\fill[white] (9.202,6.300) circle (0.090);
\filldraw[draw=figsoft,fill=white,line width=0.8pt,line join=round] (9.202,6.300) circle (0.061);
\draw[figink,line width=1.3pt] (7.655,6.000) -- (10.611,6.000);
\fill[white] (9.215,6.000) circle (0.125);
\filldraw[draw=figrl,fill=white,line width=0.8pt,line join=round] (9.215,6.000) circle (0.076);
\node[anchor=west,inner sep=0pt,align=left,font=\scriptsize\sffamily,text=figink] at (0.000,5.490) {GRPO, judge reward (second judge)};
\node[anchor=west,inner sep=0pt,align=left,font=\scriptsize\sffamily,text=figsoft] at (0.000,5.150) {against continued SFT, 6 epochs in all};
\draw[figpale,line width=3.6pt,opacity=0.6] (10.507,5.480) -- (11.839,5.480);
\fill[white] (11.173,5.480) circle (0.090);
\filldraw[draw=figsoft,fill=white,line width=0.8pt,line join=round] (11.173,5.480) circle (0.061);
\draw[figink,line width=1.3pt] (10.306,5.180) -- (11.983,5.180);
\fill[white] (11.173,5.180) circle (0.125);
\filldraw[draw=figrl,fill=white,line width=0.8pt,line join=round] (11.173,5.180) circle (0.076);
\draw[figgrid,line width=0.4pt] (0.000,5.740) -- (15.600,5.740);
\node[anchor=west,inner sep=0pt,align=left,font=\scriptsize\sffamily,text=figink] at (0.000,4.670) {PLAA with anchors};
\node[anchor=west,inner sep=0pt,align=left,font=\scriptsize\sffamily,text=figsoft] at (0.000,4.330) {against continued SFT, 6 epochs in all};
\draw[figpale,line width=3.6pt,opacity=0.6] (11.132,4.660) -- (11.504,4.660);
\fill[white] (11.318,4.660) circle (0.090);
\filldraw[draw=figsoft,fill=white,line width=0.8pt,line join=round] (11.318,4.660) circle (0.061);
\draw[figink,line width=1.3pt] (10.614,4.360) -- (11.928,4.360);
\fill[white] (11.318,4.360) circle (0.125);
\filldraw[draw=figrl,fill=white,line width=0.8pt,line join=round] (11.318,4.360) circle (0.076);
\draw[figgrid,line width=0.4pt] (0.000,4.920) -- (15.600,4.920);
\node[anchor=west,inner sep=0pt,align=left,font=\scriptsize\sffamily,text=figink] at (0.000,3.850) {PLAA with anchors};
\node[anchor=west,inner sep=0pt,align=left,font=\scriptsize\sffamily,text=figsoft] at (0.000,3.510) {against SFT, 4 epochs};
\draw[figpale,line width=3.6pt,opacity=0.6] (11.408,3.840) -- (12.222,3.840);
\fill[white] (11.817,3.840) circle (0.090);
\filldraw[draw=figsoft,fill=white,line width=0.8pt,line join=round] (11.817,3.840) circle (0.061);
\draw[figink,line width=1.3pt] (11.466,3.540) -- (12.258,3.540);
\fill[white] (11.816,3.540) circle (0.125);
\filldraw[draw=figrl,fill=white,line width=0.8pt,line join=round] (11.816,3.540) circle (0.076);
\draw[figgrid,line width=0.4pt] (0.000,4.100) -- (15.600,4.100);
\node[anchor=west,inner sep=0pt,align=left,font=\scriptsize\sffamily,text=figink] at (0.000,3.030) {PLAA-vote with anchors};
\node[anchor=west,inner sep=0pt,align=left,font=\scriptsize\sffamily,text=figsoft] at (0.000,2.690) {against continued SFT, 6 epochs in all};
\draw[figpale,line width=3.6pt,opacity=0.6] (11.028,3.020) -- (11.713,3.020);
\fill[white] (11.370,3.020) circle (0.090);
\filldraw[draw=figsoft,fill=white,line width=0.8pt,line join=round] (11.370,3.020) circle (0.061);
\draw[figink,line width=1.3pt] (10.674,2.720) -- (11.988,2.720);
\fill[white] (11.369,2.720) circle (0.125);
\filldraw[draw=figrl,fill=white,line width=0.8pt,line join=round] (11.369,2.720) circle (0.076);
\draw[figgrid,line width=0.4pt] (0.000,3.280) -- (15.600,3.280);
\node[anchor=west,inner sep=0pt,align=left,font=\scriptsize\sffamily,text=figink] at (0.000,2.210) {PLAA-vote with anchors};
\node[anchor=west,inner sep=0pt,align=left,font=\scriptsize\sffamily,text=figsoft] at (0.000,1.870) {against SFT, 4 epochs};
\draw[figpale,line width=3.6pt,opacity=0.6] (11.553,2.200) -- (12.181,2.200);
\fill[white] (11.865,2.200) circle (0.090);
\filldraw[draw=figsoft,fill=white,line width=0.8pt,line join=round] (11.865,2.200) circle (0.061);
\draw[figink,line width=1.3pt] (11.612,1.900) -- (12.233,1.900);
\fill[white] (11.867,1.900) circle (0.125);
\filldraw[draw=figrl,fill=white,line width=0.8pt,line join=round] (11.867,1.900) circle (0.076);
\draw[figgrid,line width=0.4pt] (0.000,2.460) -- (15.600,2.460);
\node[anchor=west,inner sep=0pt,align=left,font=\scriptsize\sffamily,text=figink] at (0.000,1.390) {PLAA-vote with anchors, rate $10^{-4}$, $\beta=0$};
\node[anchor=west,inner sep=0pt,align=left,font=\scriptsize\sffamily,text=figsoft] at (0.000,1.050) {against continued SFT, 6 epochs in all};
\draw[figpale,line width=3.6pt,opacity=0.6] (11.709,1.380) -- (13.707,1.380);
\fill[white] (12.576,1.380) circle (0.090);
\filldraw[draw=figsoft,fill=white,line width=0.8pt,line join=round] (12.576,1.380) circle (0.061);
\draw[figink,line width=1.3pt] (11.626,1.080) -- (13.768,1.080);
\fill[white] (12.573,1.080) circle (0.125);
\filldraw[draw=figrl,fill=white,line width=0.8pt,line join=round] (12.573,1.080) circle (0.076);
\draw[figgrid,line width=0.4pt] (0.000,1.640) -- (15.600,1.640);
\node[anchor=west,inner sep=0pt,align=left,font=\scriptsize\sffamily,text=figink] at (0.000,0.570) {PLAA-vote with anchors, rate $10^{-4}$, $\beta=0$};
\node[anchor=west,inner sep=0pt,align=left,font=\scriptsize\sffamily,text=figsoft] at (0.000,0.230) {against SFT, 4 epochs};
\draw[figpale,line width=3.6pt,opacity=0.6] (12.271,0.560) -- (14.253,0.560);
\fill[white] (13.074,0.560) circle (0.090);
\filldraw[draw=figsoft,fill=white,line width=0.8pt,line join=round] (13.074,0.560) circle (0.061);
\draw[figink,line width=1.3pt] (12.177,0.260) -- (14.313,0.260);
\fill[white] (13.070,0.260) circle (0.125);
\filldraw[draw=figrl,fill=white,line width=0.8pt,line join=round] (13.070,0.260) circle (0.076);
\draw[figgrid,line width=0.4pt] (0.000,0.820) -- (15.600,0.820);
\end{tikzpicture}%
\caption{\textbf{In five of the eight comparisons, both intervals agree on whether zero is excluded.} Open dots are differences in development Macro-F1 of Llama-1B on GoEmotions (descriptive), lines their 95\% intervals: in grey as stored by the earlier work, in black re-computed over seeds, rows and labels. The earlier ones are $t$-intervals over three paired seed differences; those of the last two rows, whose arm was chosen on these texts, are provisional bootstrap intervals over rows and labels, replaced the same day (Table~\ref{tab:rlx-scr}). Table~\ref{tab:rlx-forest-data} lists the defects, if any.}
\label{fig:rlx-forest}
\end{figure}

\begin{figure}[!htb]
\centering
\input{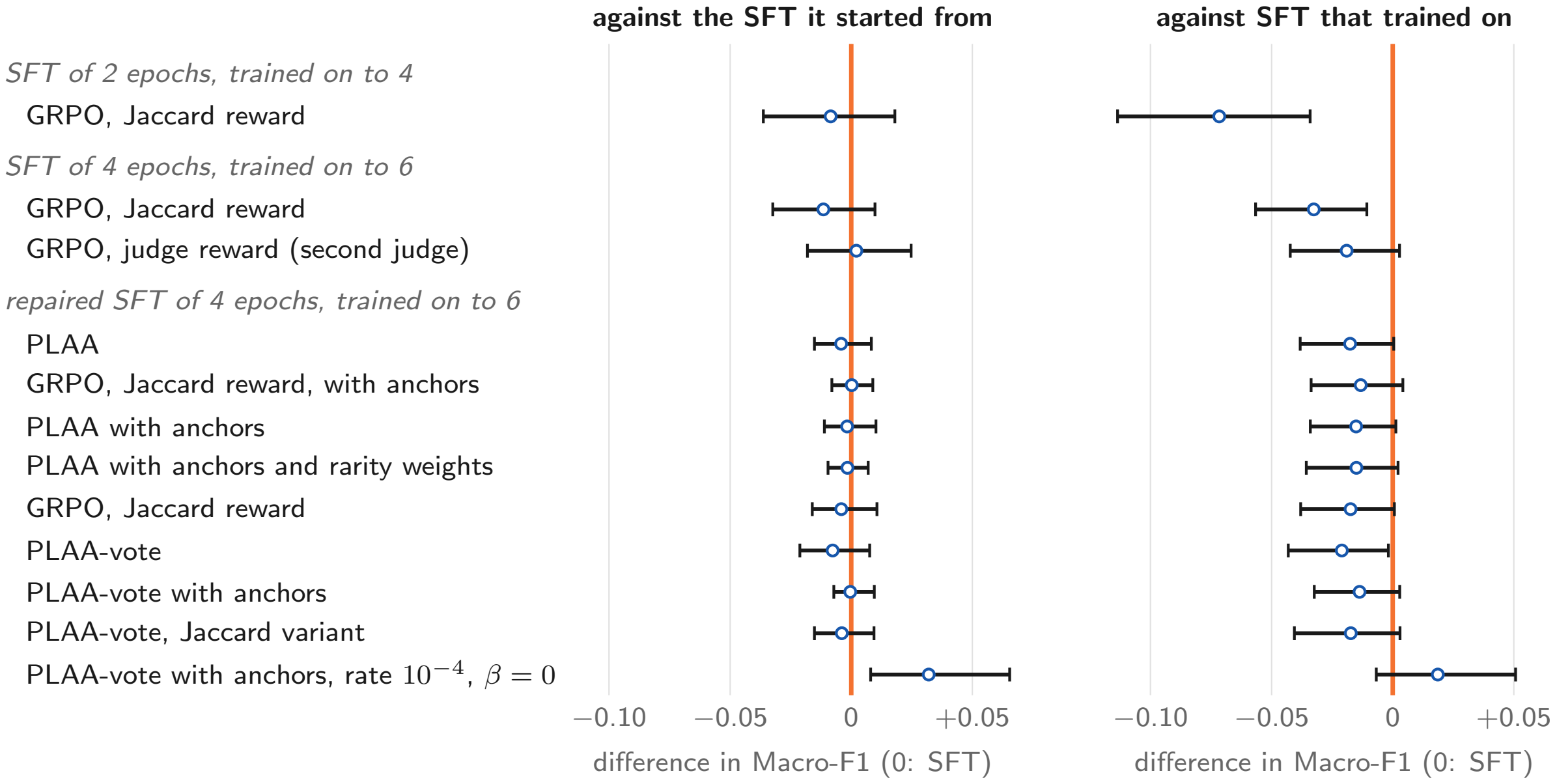}
\caption{\textbf{Against continued SFT, nine of twelve intervals include zero and three lie below it.} Differences in development Macro-F1 of Llama-1B on GoEmotions (descriptive) with 95\% bootstrap intervals over seeds, rows and labels, for twelve earlier RL arms with three seeds and both comparators. Left, against the SFT that the arm started from; right, against continued SFT, trained for as many epochs. Only the first three rows carry coded defects (Table~\ref{tab:rlx-j3}), the last arm was chosen on these texts (Table~\ref{tab:rlx-scr}), and the figure was added after the results.}
\label{fig:rlx-bar}
\end{figure}

In 141 of the 181 comparisons, at
least one arm has a single seed; the column ``Seeds'' gives the number for the first and for the second arm. In Tables~\ref{tab:rlx-b1}
and~\ref{tab:rlx-f3} the Jaccard-reward arm enters with one seed. Tables~\ref{tab:rlx-jgr},
\ref{tab:rlx-var} and~\ref{tab:rlx-rnd2} use its three seeds where they exist, so the same two arms can have two results. Four
runs never finished; they have no number (Table~\ref{tab:rlx-status}). Arms of the earlier work's ``second round'', a later group of runs (Table~\ref{tab:rlx-rnd2}), on two further corpora are not
reported, as the plan allows. Tables~\ref{tab:rlx-b1} to~\ref{tab:rlx-context} hold the results, Table~\ref{tab:rlx-comp} adds two further scores,
Micro-F1 and example-based Jaccard; the text speaks of Macro-F1 unless it names another score.
Tables~\ref{tab:rlx-pool-data} and~\ref{tab:rlx-forest-data} print the values of Figures~\ref{fig:rlx-pool} and~\ref{fig:rlx-forest};
Figure~\ref{fig:rlx-bar} draws rows of Tables~\ref{tab:rlx-j3}, \ref{tab:rlx-w45} and~\ref{tab:rlx-scr}.

The plan asks for fixed notes beside every number, and the tables carry them: the evaluation rows and how many they are, the earlier looks at these rows
(about 110 for one half of GoEmotions' validation split), and the 2,000 GoEmotions training rows of the earlier runs, of which at least 274 were later
moved to a held-out evaluation set (Appendix~\ref{app:custody}). These notes hold for the numbers in this text and in the figures too.

The tables also quote two values from the earlier records, the last two rows of Table~\ref{tab:rlx-context}: how far one policy had moved
from the base model, and the score of a DeBERTa-v3-large encoder~\citep{he2021debertav3} that was trained on the full official training
split. The same table repeats the earlier check of side effects: whether training had changed the accuracy on multiple-choice benchmarks that
have nothing to do with the task. Three of them are computed again: HellaSwag~\citep{zellers2019hellaswag},
PIQA~\citep{bisk2020piqa} and WinoGrande~\citep{sakaguchi2020winogrande}. An answer counts as the model's choice when its log-likelihood,
divided by its length in bytes, is the highest~\citep{gao2021multiplechoice}; on WinoGrande, each answer is put into the sentence and only the words
after it are scored~\citep{trinh2018simple}, which are the same for both answers. ARC-Challenge~\citep{clark2018arc} and SciQ~\citep{welbl2017sciq} had been scored on
their test splits; for them we quote the earlier verdict and compute nothing (``not used (row set)'' in the tables).

\paragraph{What the method names mean.}
Every RL arm in the tables is a variant of GRPO, also where a table names only its reward; the exceptions are the DPO arms and, in
Table~\ref{tab:rlx-rnd2}, the SFT on selected rollouts. Each GRPO arm was also rewarded for the right answer format, with a third of the weight of
the reward named here.
\begin{itemize}
  \item \emph{Jaccard reward}: the labels that the answer shares with the truth, divided by all labels that either of them names.
    \emph{Per-label reward} (not PLAA, below): a credit or a penalty for each label, larger for rare labels.
  \item \emph{Judge reward}: a language model rates each predicted label as right, nearly right or wrong, and marks the true labels that the
    answer missed. The first judge was Claude Haiku~4.5~\citep{anthropic2025haiku45}, the second Gemini~2.5
    Flash-Lite~\citep{google2025gemini25flashlite}. \emph{Mixed} rewards are weighted means of the judge's reward and the Jaccard reward; the
    tables give the judge's weight.
  \item \emph{Residual judge reward}: the Jaccard reward plus a correction by a small classifier that had learned from the second judge's
    verdicts; in three runs the first judge itself scored a part of the answers. Its \emph{per-label terms} add a bonus for a label outside the
    truth that the classifier finds nearly right, larger for rarer labels, and a penalty for one that it finds wrong. One variant has no
    penalty; the control shuffles the classifier's verdicts among the labels.
  \item \emph{Learned reward model}: a DeBERTa-v3-large trained to predict the per-label reward. \emph{Scalar reward distilled from the second
    judge}: the same idea with the judge's score as the target. RL from AI feedback~\citep{lee2024rlaif} also trains its reward model on a
    language model's labels, but on preferences between two answers.
  \item \emph{Embedding-similarity reward}: the judge's scheme, but the similarity of two label names in a sentence-embedding
    model~\citep{reimers2019sbert,sentencetransformers2021minilm} decides what is nearly right. \emph{NLI-model reward}: the Jaccard reward plus
    the support that a zero-shot classifier~\citep{laurer2023building,laurer2024debertazeroshot} gives to the predicted labels.
  \item \emph{LENS-style confidence penalty}, after \citet{feng2025lens}: when every answer to a prompt fails, an answer loses more the surer the
    policy was of it; the control shuffles these penalties. \emph{TTRL-style reward}~\citep{zuo2025ttrl}: the majority vote of a prompt's answers
    takes the place of the true labels. \emph{AVSPO, adapted}~\citep{he2026avspo}: artificial rewards are added to a group whose
    rewards are all equal.
  \item \emph{No reward scaling}: the advantages are not divided by the group's standard deviation, which is one of the two changes of
    Dr.~GRPO~\citep{liu2025drgrpo}. \emph{Dynamic sampling}, after DAPO~\citep{yu2025dapo}: prompts whose answers all earn the same reward are
    left out. DAPO also draws new prompts in their place; the one run with this filter did not. Each of its batches held a single prompt, and
    the filter keeps a batch in which no prompt has a reward difference, so it could leave nothing out.
  \item \emph{Own advantage reweighting} and \emph{coverage bonus}: two devices of ours for rare labels. The first gives prompts with rarer true
    labels a larger weight, and the number in its name (weight 1, 2 or 4) is the strength. The second gives a bonus to answers that name a rare true
    label which the policy can reach by sampling; its control gives the bonus to every answer to such a prompt.
  \item \emph{PLAA} (per-label anchored advantages): our own reward, which credits each label relative to the other answers to the same prompt. \emph{With anchors}, the true
    label set joins these answers as one more when some true label appears in none of them. Despite its name, PLAA alone has no such anchor, and anchors were also tried with the
    Jaccard reward. \emph{PLAA-vote} grades the credit by how many
    annotators chose a label; with anchors, it can add a second row, the true set plus one label that fewer annotators chose. This is the reward of the
    learning-rate screen that Section~\ref{sec:earlier} restates. The \emph{Jaccard variant} of PLAA-vote is an overlap score computed from the annotators' counts. \emph{Rarity weights}, after
    \citet{anschel2025gapo}, give a true label more credit when few of the answers name it.
  \item \emph{Offline DPO}~\citep{rafailov2023dpo} learns from the best and the worst of several sampled answers to a prompt, \emph{online
    DPO}~\citep{guo2024online} from fresh answers of the current policy, both ranked by the per-label reward. \emph{One-label pairs} differ in a single
    label. \emph{SFT on rollouts selected by the second judge} follows RAFT~\citep{dong2023raft}.
  \item \emph{Continued SFT}: the SFT model trained for further epochs, the earlier work's counterpart of this study's matched SFT.
\end{itemize}

\paragraph{How the intervals are computed.}
Unless a table says otherwise, each interval is a 95\% percentile interval~\citep{efron1993bootstrap} of 50,000 bootstrap draws over seeds,
evaluation rows and labels, as in the main study. Macro-F1 averages the labels with at least one positive in the evaluation rows; a quoted
verdict names the label set that it had used. Two tables differ: the intervals of Table~\ref{tab:rlx-context} draw the benchmarks' items
only, as the earlier work did, and those of Table~\ref{tab:rlx-x13} rows and labels only. Arms are paired by seed only where the records prove
that both started from the same warm start. An arm with one seed has no seed stage: its interval says nothing about another training run. With
three seeds, the interval still understates the variation between seeds (Section~\ref{sec:design}). No interval is adjusted for the number of
comparisons, because nothing is decided here.

The eleven comparisons of GRPO with the Jaccard reward, the ``cells'' of Table~\ref{tab:rlx-b1} on four models and three corpora (one of the twelve runs never finished), are also
pooled: a random-effects mean with the between-cell variance $\tau^2$ of \citet{dersimonian1986meta} and the interval of Hartung, Knapp, Sidik and
Jonkman~\citep{hartung2001tests,sidik2002simple,inthout2014hksj}. Here $\tau$ is the standard deviation between the cells, and $I^2$ the share
of the variation across the cells that is due to real differences rather than chance~\citep{higgins2003measuring}.

\paragraph{What the codes and notes mean.}
Every row carries the codes of the defects that apply to it. D1: an SFT stage was trained with a loss on the prompt as well as the
answer. D2: the RL stage's seed did not reach the trainer. D3: the records show no warm start that both arms share. Three rows of
Table~\ref{tab:rlx-j3} and one of Table~\ref{tab:rlx-scr} (the run that started from continued SFT, against that SFT) carry it too, although their second arm is itself the start of the first. D4: the DAPO loss ran
under the name GRPO, or the number of completions differed from the one that the earlier work had registered. D5: our version of the method
had no effect, because each batch held a single prompt group; in one run its weights were not rescaled and still changed the size of the
gradient. D6: the online-DPO prompts lacked their beginning-of-sequence token. In the run with dynamic sampling, the filter could not act either, for
the same reason, but the plan gives this run no code; a note says so instead. A row with at least one code other than D5 is ``conditional on
defective pipeline'': its interval describes those runs as they were made, not the method that they are named after. The arms of
Table~\ref{tab:rlx-w45} are called repaired because they were trained after the causes of D1 to D3 and D6 had been removed. They ran the DAPO
loss on purpose, also where a row says GRPO, and each of their batches still held one prompt.

In the tables, ``July'' stands for the earlier work as a whole; the entries of its protocol that we use here date from 2 July to 11 August
2026, and the notes call its two parts the round-2 and the round-3 protocol. Under ``July's verdict'', ``none'' means that July had registered no verdict; under ``Disagreement'', that the two readings agree. The
``July topology'' of a note is one prompt with its eight answers per batch, each used once; its other name, $2\times4$, counts four micro-batches of two answers. The ``Holm family'' is a set of three comparisons that July
had planned to test together with Holm's correction~\citep{holm1979simple}. The note that the overlap ``with the project-registered test'' was
not checked stands beside the earlier arXiv corpus: nobody has checked whether its rows also occur in this study's test split of arXiv-54. In
Table~\ref{tab:rlx-j3}, the runs of wave J3-A start from an SFT adapter after two epochs, those of wave J3-B from one after four.

Some quoted verdicts use rules of the earlier protocol. Its ``gate'' asked a judge's reward to score at least two standard deviations above the mean of the
runs with the Jaccard reward; ``headroom'' is how far it scored above them. Its ``promotion rule'' counted an arm of the learning-rate screen as a gain only if
its interval against continued SFT, drawn over rows and labels, lay above zero; a later cell of the screen got more seeds only if it scored above the best one. ``Second round'' and ``wave'' are the earlier work's names for groups of runs,
and ``judge-gain retention'' heads the comparisons of Table~\ref{tab:rlx-jgr}. ``Kind of point not stated'' means that the entry does not say whether its
number is the observed value or a mean of bootstrap draws. ``Scorers'' are the small classifiers and reward models that had learned from a judge. ``In-task'' text is text of the
classification task, and ``saturated'' says that on it the divergence was about the same for every arm.

\paragraph{What was known before, and the check before any result.}
The scores of these runs were known from the earlier work, and some intervals had been computed for the study's power analysis before the plan
was registered (Table~\ref{tab:rlx-x13}, the ``power table'' of the notes). The plan had left points open; amendment A-14, filed on 3 January 2027
after the study's own results were known, settled them before any prediction of these runs was read for the re-analysis. Before the intervals of
a corpus were computed, the code had to reproduce scores and differences that were on record for it, to four decimals.
It reproduced all 24 values that had been fixed for this check, on every corpus and every benchmark, and the 22 further values that we compared. One of the values agrees only when each run's score is rounded first.

\paragraph{The Jaccard reward against SFT.}
One question of the earlier work was whether GRPO with the Jaccard reward gains over SFT (Figure~\ref{fig:rlx-pool}). This SFT is a separate run of two
epochs; the RL arm's own supervised stage was as long, and the RL arm trained for two more. Ten of the eleven Macro-F1 intervals include zero, and one lies above it.
The pooled difference is $+0.0040$, with a 95\% interval from $-0.0043$ to $+0.0123$. The earlier work had
summarised the same cells by their plain mean, $+0.004$, without an interval. The pooled interval includes the variation between training runs, because
it rests on the spread that was observed between the cells, and every arm has one seed. But it may be too narrow: cells on one corpus share their rows, while the
method treats them as independent. The estimated spread between the cells, $\tau$, tends to be too small: the bootstrap variance of a single cell counts the noise of rows
and labels more than once, and the estimate takes this variance off the observed spread. The interval depends on $\tau$ only through the weights of the cells. On example-based Jaccard, the score that this reward measures, five of the eleven intervals lie above zero and
none below (Table~\ref{tab:rlx-comp}). All eleven rows carry the codes D1 to D4: this is a result about those runs, not
about the reward.

\paragraph{The screen of learning rate and $\beta$.}
This was one screen of the reward PLAA-vote with anchors, with one seed; $\beta$ is the weight of the KL penalty. The best cell was chosen from the first
eight runs and got two more seeds; the two highest learning rates were tried only after that. At the first seed it scored a Macro-F1 of 0.4496 (learning rate $10^{-4}$, $\beta=0$), and its neighbours scored lower by 0.0223 to 0.0324.
The cells with the lowest learning rate are within noise: each of their intervals against continued SFT at the same seed includes zero.
The run at the highest learning rate is on record as a training failure: its policy gave every text the same number of labels. The best cell had been
chosen on these evaluation rows, so its score at the first seed is favoured by chance (Table~\ref{tab:rlx-scr}). Over its three seeds, its Macro-F1 interval against the SFT that it started from lies above zero and the one against continued SFT includes zero; the same caution holds for both.

\paragraph{Comparisons that already had an interval.}
For eight comparisons on GoEmotions, the earlier work had stored an interval of its own (Figure~\ref{fig:rlx-forest}). Six of these describe the spread
of three seeds on fixed rows; the new ones also draw the evaluation rows and the labels anew. The other two drew rows and labels but no seeds, and were
provisional: the earlier work replaced them the same day by intervals on dev-B alone, and withdrew one of the two readings
(Table~\ref{tab:rlx-scr}). The figure keeps these two because they rest on the same rows as the new ones. In its labels, ``SFT, 4 epochs'' is the
SFT that the RL arm started from, and ``continued SFT'' trained on for as many epochs as the RL arm did. In five of the eight, both intervals agree on whether zero is excluded; in the other three, only the earlier interval excludes it. For two of these three, a later interval of the earlier work, on dev-B, includes zero as well (Table~\ref{tab:rlx-w45}). For the comparison of the screen's best cell with the SFT that it started from, the interval on dev-B that took the place of the provisional one includes zero, and the new one does not.
The earlier readings stay on record as they were. Where the two differ, the tables say so, descriptively and without an adjustment for the number of
comparisons.

\paragraph{All comparisons.}
Most of the comparisons have a Macro-F1 interval that includes zero. In two tables, most intervals lie below zero: those of GRPO with the per-label reward (Table~\ref{tab:rlx-d1}) and of online DPO (Table~\ref{tab:rlx-d4}), each against SFT. In one, most lie above it: that of the judge reward and the residual judge reward with the two Llama models on GoEmotions, each against the Jaccard reward (Table~\ref{tab:rlx-jgr}). On Micro-F1 and on example-based Jaccard, fewer intervals exclude zero (Table~\ref{tab:rlx-comp}).
For most of the comparisons the earlier work had registered no verdict, so an interval that includes zero does not mean that an earlier
finding fell. Where an interval excludes zero, two things call for care. In most comparisons an arm has a single seed, so the interval leaves out
the variation between training runs and can exclude zero too easily. And nothing is adjusted: among so many comparisons, some intervals can be expected to
exclude zero by chance. Where the noise of rows and labels dominates, the bootstrap errs the other way, towards intervals that are too wide
(Section~\ref{sec:design}). The comparisons of Table~\ref{tab:rlx-w45} have three seeds in both arms and no defect code: of their 16 intervals, 15 include zero, and one lies below it.
The two comparisons of the screen's best cell over three seeds (Table~\ref{tab:rlx-scr}) have no code either: one interval includes zero, and one lies above it, for a cell that was chosen on these rows.

\paragraph{Comparisons with several seeds in both arms.}
With several seeds in both arms, the Macro-F1 interval excludes zero for these comparisons only, all with Llama-1B on GoEmotions. Above zero, against GRPO with the Jaccard reward, lie the first
judge's reward, alone and mixed with the Jaccard reward, the residual judge reward, the scalar reward distilled from the second judge, and the three LENS-style
confidence penalties (Tables~\ref{tab:rlx-jgr}, \ref{tab:rlx-var} and~\ref{tab:rlx-rnd2}). Above zero, against the SFT that it started from, lies the best cell of the learning-rate screen
(Table~\ref{tab:rlx-scr}). Below zero, against continued SFT, lie GRPO with the Jaccard reward from both starts of Table~\ref{tab:rlx-j3}, and PLAA-vote
(Table~\ref{tab:rlx-w45}). On the four other corpora, no Macro-F1 interval of a judge reward or a residual judge reward against the Jaccard reward excludes zero, whatever the number of
seeds; on GoEmotions, those of Gemma-270M and Mistral-7B, with the second judge, include zero too (Tables~\ref{tab:rlx-f3}, \ref{tab:rlx-sem} and~\ref{tab:rlx-rnd2}). In the comparisons named first, those with GRPO with the Jaccard reward as the second arm, the seeds vary only the warm start, because the seed of the RL stage did not reach the trainer (code D2).
On the other two scores the list is another one (Table~\ref{tab:rlx-comp}): the first judge's reward, for example, lies below GRPO with the Jaccard reward on
example-based Jaccard, the score that the latter's reward measures.

\paragraph{Against SFT, and against continued SFT.}
In Tables~\ref{tab:rlx-b1}, \ref{tab:rlx-d1}, \ref{tab:rlx-e1}, \ref{tab:rlx-d4}, \ref{tab:rlx-f3}, \ref{tab:rlx-var} and~\ref{tab:rlx-rnd2}, the arm called SFT is a separate single run
of two epochs. The RL arm's own supervised stage was as long, and the RL arm then trained for two more epochs; only the SFT on selected rollouts in Table~\ref{tab:rlx-rnd2} had no such stage. Against this SFT,
most Macro-F1 intervals of these tables include zero, and about as many lie above it as below; on example-based Jaccard, more lie above it than below (Table~\ref{tab:rlx-comp}). In Macro-F1, most of those above belong to a reward from a language-model judge or from a model that had learned from one,
most of those below to the per-label reward and to online DPO. One of those above is the control whose verdicts had been shuffled, so this need not be the judges' doing. All
comparisons with this SFT carry coded defects.

Continued SFT, the earlier work's counterpart of matched SFT, trained on for as many epochs as the RL arm did. Twelve other arms with three seeds were compared with it. In Macro-F1,
nine of their intervals include zero, three lie below it and none above (Figure~\ref{fig:rlx-bar}); on example-based Jaccard, ten include zero, one lies below it and one above it, that of the best cell of the
learning-rate screen (Table~\ref{tab:rlx-comp}). With one seed, that cell's Macro-F1 interval lies above zero too, at the seed at which it was chosen. Against the SFT that they started from, eleven of the twelve intervals include zero and one lies above it on each of these two scores: in Macro-F1 that of
the best cell, on example-based Jaccard that of the Jaccard reward after two epochs of SFT. Of the judges' rewards, only the second judge's was compared with continued SFT
(Table~\ref{tab:rlx-j3}). In two rows of that table and one of Table~\ref{tab:rlx-scr}, the arm called continued SFT is itself the start of the RL arm; these three are not among the twelve comparisons with continued SFT. The plan of the re-analysis
contains each of these comparisons, but neither this summary, which sets separate and continued SFT side by side, nor Figure~\ref{fig:rlx-bar}; we added both when the results were known.

\paragraph{Judge rewards.}
The residual judge reward was meant to replace the calls of a language model by a small classifier (Table~\ref{tab:rlx-jgr}). With Llama-1B on GoEmotions, the judge
reward with the first judge scored $+0.0424$ above the Jaccard reward in Macro-F1. In its plain form the residual judge reward, whose classifier had learned from the second judge,
asks no judge during training; that form kept 0.84 of the gain (the table's ratio; 95\% interval 0.44 to 1.86, which runs from less than half to more than all of it). The table also has the three runs in which the first
judge scored a part of the answers. On Llama-3B the gain is that of the second judge, and the judge arm and the Jaccard arm are single runs; there the ratio is 1.39 (95\% interval 0.89 to 2.08).

\paragraph{Off-task benchmarks.}
Table~\ref{tab:rlx-context} compares one RL arm (PLAA-vote with anchors), two SFT arms and the base model on HellaSwag, PIQA and WinoGrande. Of the 15 intervals, all for accuracy, 13 include zero. The other two lie below it: on HellaSwag, the RL arm and the SFT arm that it started from both scored below the base model. The earlier record adds that no interval excluded zero when the log-likelihoods were not divided by the answers' lengths; it had not compared the RL arm with the base model itself.

\paragraph{What this adds.}
The re-analysis completes the record of those runs. It replaces no earlier reading, and no statement about RL in this paper rests on it.

\gentable{{\footnotesize\setlength{\tabcolsep}{3pt}
\begin{longtable}{>{\raggedright\arraybackslash}p{\dimexpr 0.17\linewidth-2\tabcolsep\relax}>{\raggedright\arraybackslash}p{\dimexpr 0.17\linewidth-2\tabcolsep\relax}>{\raggedright\arraybackslash}p{\dimexpr 0.13\linewidth-2\tabcolsep\relax}>{\raggedright\arraybackslash}p{\dimexpr 0.23\linewidth-2\tabcolsep\relax}>{\raggedright\arraybackslash}p{\dimexpr 0.16\linewidth-2\tabcolsep\relax}>{\raggedright\arraybackslash}p{\dimexpr 0.14\linewidth-2\tabcolsep\relax}}
\toprule
\leavevmode\nobreak\hspace{0pt}Model & \leavevmode\nobreak\hspace{0pt}Runs & \leavevmode\nobreak\hspace{0pt}$\Delta$Macro-F1 & \leavevmode\nobreak\hspace{0pt}95\% interval & \leavevmode\nobreak\hspace{0pt}Codes & \leavevmode\nobreak\hspace{0pt}Notes \\
\midrule
\endhead
\multicolumn{6}{>{\raggedright\arraybackslash}p{\dimexpr 1\linewidth-2\tabcolsep\relax}}{\textit{GoEmotions validation, 5,426 rows}} \\*
Gemma-270M & E021 $-$ E004 & $+0.0036$ & $[-0.0132,\allowbreak +0.0173]$ & D1--D4 & a, b \\
Llama-1B & E022 $-$ E001 & $-0.0016$ & $[-0.0216,\allowbreak +0.0207]$ & D1--D4 & a, b \\
Llama-3B & E023 $-$ E007 & $-0.0137$ & $[-0.0304,\allowbreak +0.0044]$ & D1--D4 & a, b \\
Mistral-7B & E024 $-$ E010 & $-0.0029$ & $[-0.0238,\allowbreak +0.0213]$ & D1--D4 & a, b \\
\addlinespace
\multicolumn{6}{>{\raggedright\arraybackslash}p{\dimexpr 1\linewidth-2\tabcolsep\relax}}{\textit{AAPD-style corpus (June build) validation, 500 rows}} \\*
Gemma-270M & E025 $-$ E005 & $+0.0085$ & $[-0.0031,\allowbreak +0.0278]$ & D1--D4 & b, c \\
Llama-1B & E026 $-$ E002 & $+0.0098$ & $[-0.0184,\allowbreak +0.0405]$ & D1--D4 & b, c \\
\bottomrule
\end{longtable}}
\par\smallskip\noindent{\footnotesize Descriptive re-analysis (registered 2026-11-04). Dev-only. Intervals are 95\% percentile intervals of 50,000 joint bootstrap draws over seeds, rows and labels. An arm with one seed has no seed stage. Nothing is adjusted for multiplicity, because the re-analysis decides nothing. At least 274 of the July 2,000 training rows were later assigned, with their annotations, to a held-out evaluation set, and at most 127 share normalised text with the validation or test split; the June--August arms trained on all 2,000. These are training rows of GoEmotions; the arms on the other corpora were trained on rows of their own corpus. Conditional on defective pipeline. D1: An SFT warm-up, or the SFT arm itself, was trained with a loss on the whole sequence, prompt included. D2: The run started before 2026-07-27, the date from which the GRPO seed reached the trainer. D3: The two arms do not share a recorded warm start at each seed. D4: The loss that ran was DAPO although the method was registered as GRPO, or the number of completions per prompt was not the registered one. The protocol of the earlier runs (July and August 2026) registered no verdict for any comparison of this table. The pooled mean is the average difference between GRPO with the Jaccard reward and SFT over these 11 combinations of model and corpus (DerSimonian--Laird between-cell variance; Hartung--Knapp--Sidik--Jonkman interval with 10 degrees of freedom). The variances within cells count row and label noise more than once, which biases the between-cell variance down. They leave out training-seed and warm-start variance, which the between-cell variance absorbs. The interval uses the observed spread between cells. Cells of one corpus share their evaluation rows and are not independent. July's own summary of these 11 cells was a mean of +0.004 (range over the cells $-$0.014 to +0.027). (a)~The validation split's holdout half had about 110 prior looks. (b)~Fixed-checkpoint interval: training-seed and warm-start variance not included. (c)~Overlap with the project-registered test not checked.}
}{tab:rlx-b1}{\textbf{Of the eleven intervals, ten include zero and one lies above it.} GRPO with the Jaccard reward against SFT, one model on one corpus per row, with one seed per arm. The last row pools the eleven differences. Development data, descriptive.}
\gentable{{\footnotesize\setlength{\tabcolsep}{3pt}
\begin{longtable}{>{\raggedright\arraybackslash}p{\dimexpr 0.17\linewidth-2\tabcolsep\relax}>{\raggedright\arraybackslash}p{\dimexpr 0.17\linewidth-2\tabcolsep\relax}>{\raggedright\arraybackslash}p{\dimexpr 0.13\linewidth-2\tabcolsep\relax}>{\raggedright\arraybackslash}p{\dimexpr 0.23\linewidth-2\tabcolsep\relax}>{\raggedright\arraybackslash}p{\dimexpr 0.16\linewidth-2\tabcolsep\relax}>{\raggedright\arraybackslash}p{\dimexpr 0.14\linewidth-2\tabcolsep\relax}}
\toprule
\leavevmode\nobreak\hspace{0pt}Model & \leavevmode\nobreak\hspace{0pt}Runs & \leavevmode\nobreak\hspace{0pt}$\Delta$Macro-F1 & \leavevmode\nobreak\hspace{0pt}95\% interval & \leavevmode\nobreak\hspace{0pt}Codes & \leavevmode\nobreak\hspace{0pt}Notes \\
\midrule
\endhead
\multicolumn{6}{>{\raggedright\arraybackslash}p{\dimexpr 1\linewidth-2\tabcolsep\relax}}{\textit{GoEmotions validation, 5,426 rows}} \\*
Gemma-270M & E033 $-$ E004 & $-0.0672$ & $[-0.0995,\allowbreak -0.0380]$ & D1--D4 & a, b \\
Llama-1B & E034 $-$ E001 & $-0.1186$ & $[-0.1574,\allowbreak -0.0820]$ & D1--D4 & a, b \\
Llama-3B & E035 $-$ E007 & $-0.1210$ & $[-0.1574,\allowbreak -0.0879]$ & D1--D4 & a, b \\
Mistral-7B & E036 $-$ E010 & $-0.0646$ & $[-0.0969,\allowbreak -0.0312]$ & D1--D4 & a, b \\
\addlinespace
\multicolumn{6}{>{\raggedright\arraybackslash}p{\dimexpr 1\linewidth-2\tabcolsep\relax}}{\textit{AAPD-style corpus (June build) validation, 500 rows}} \\*
Gemma-270M & E037 $-$ E005 & $-0.0329$ & $[-0.0661,\allowbreak -0.0067]$ & D1--D4 & b, c \\
Llama-1B & E038 $-$ E002 & $-0.0396$ & $[-0.0766,\allowbreak -0.0089]$ & D1--D4 & b, c \\
\bottomrule
\end{longtable}}
\par\smallskip\noindent{\footnotesize Descriptive re-analysis (registered 2026-11-04). Dev-only. Intervals are 95\% percentile intervals of 50,000 joint bootstrap draws over seeds, rows and labels. An arm with one seed has no seed stage. Nothing is adjusted for multiplicity, because the re-analysis decides nothing. At least 274 of the July 2,000 training rows were later assigned, with their annotations, to a held-out evaluation set, and at most 127 share normalised text with the validation or test split; the June--August arms trained on all 2,000. These are training rows of GoEmotions; the arms on the other corpora were trained on rows of their own corpus. Conditional on defective pipeline. D1: An SFT warm-up, or the SFT arm itself, was trained with a loss on the whole sequence, prompt included. D2: The run started before 2026-07-27, the date from which the GRPO seed reached the trainer. D3: The two arms do not share a recorded warm start at each seed. D4: The loss that ran was DAPO although the method was registered as GRPO, or the number of completions per prompt was not the registered one. The protocol of the earlier runs (July and August 2026) registered no verdict for any comparison of this table. (a)~The validation split's holdout half had about 110 prior looks. (b)~Fixed-checkpoint interval: training-seed and warm-start variance not included. (c)~Overlap with the project-registered test not checked.}
}{tab:rlx-d1}{\textbf{Of the eleven intervals, three include zero and eight lie below it.} GRPO with the per-label reward against SFT. Each row is one model on one corpus, with one seed per arm. Development data, descriptive.}
\gentable{{\footnotesize\setlength{\tabcolsep}{3pt}
\begin{longtable}{>{\raggedright\arraybackslash}p{\dimexpr 0.17\linewidth-2\tabcolsep\relax}>{\raggedright\arraybackslash}p{\dimexpr 0.17\linewidth-2\tabcolsep\relax}>{\raggedright\arraybackslash}p{\dimexpr 0.13\linewidth-2\tabcolsep\relax}>{\raggedright\arraybackslash}p{\dimexpr 0.23\linewidth-2\tabcolsep\relax}>{\raggedright\arraybackslash}p{\dimexpr 0.16\linewidth-2\tabcolsep\relax}>{\raggedright\arraybackslash}p{\dimexpr 0.14\linewidth-2\tabcolsep\relax}}
\toprule
\leavevmode\nobreak\hspace{0pt}Model & \leavevmode\nobreak\hspace{0pt}Runs & \leavevmode\nobreak\hspace{0pt}$\Delta$Macro-F1 & \leavevmode\nobreak\hspace{0pt}95\% interval & \leavevmode\nobreak\hspace{0pt}Codes & \leavevmode\nobreak\hspace{0pt}Notes \\
\midrule
\endhead
\multicolumn{6}{>{\raggedright\arraybackslash}p{\dimexpr 1\linewidth-2\tabcolsep\relax}}{\textit{GoEmotions validation, 5,426 rows}} \\*
Gemma-270M & E045 $-$ E004 & $+0.0033$ & $[-0.0122,\allowbreak +0.0142]$ & D1, D3 & a, b \\
Llama-1B & E046 $-$ E001 & $+0.0097$ & $[-0.0020,\allowbreak +0.0265]$ & D1, D3 & a, b \\
Llama-3B & E047 $-$ E007 & $+0.0018$ & $[-0.0084,\allowbreak +0.0124]$ & D1, D3 & a, b \\
Mistral-7B & E048 $-$ E010 & $+0.0176$ & $[+0.0035,\allowbreak +0.0335]$ & D1, D3 & a, b, c \\
\addlinespace
\multicolumn{6}{>{\raggedright\arraybackslash}p{\dimexpr 1\linewidth-2\tabcolsep\relax}}{\textit{AAPD-style corpus (June build) validation, 500 rows}} \\*
Gemma-270M & E049 $-$ E005 & $-0.0015$ & $[-0.0109,\allowbreak +0.0079]$ & D1, D3 & b, d \\
Llama-1B & E050 $-$ E002 & $+0.0010$ & $[-0.0118,\allowbreak +0.0166]$ & D1, D3 & b, d \\
\bottomrule
\end{longtable}}
\par\smallskip\noindent{\footnotesize Descriptive re-analysis (registered 2026-11-04). Dev-only. Intervals are 95\% percentile intervals of 50,000 joint bootstrap draws over seeds, rows and labels. An arm with one seed has no seed stage. Nothing is adjusted for multiplicity, because the re-analysis decides nothing. At least 274 of the July 2,000 training rows were later assigned, with their annotations, to a held-out evaluation set, and at most 127 share normalised text with the validation or test split; the June--August arms trained on all 2,000. These are training rows of GoEmotions; the arms on the other corpora were trained on rows of their own corpus. Conditional on defective pipeline. D1: An SFT warm-up, or the SFT arm itself, was trained with a loss on the whole sequence, prompt included. D3: The two arms do not share a recorded warm start at each seed. The protocol of the earlier runs (July and August 2026) registered no verdict for any comparison of this table. (a)~The validation split's holdout half had about 110 prior looks. (b)~Fixed-checkpoint interval: training-seed and warm-start variance not included. (c)~E048: rows of the predictions file that repeat an id: 5426; the last row of each id is used, as in July's scoring. (d)~Overlap with the project-registered test not checked.}
}{tab:rlx-e1}{\textbf{Of the eleven intervals, ten include zero and one lies above it.} Offline DPO against SFT. Each row is one model on one corpus, with one seed per arm. Development data, descriptive.}
\gentable{{\footnotesize\setlength{\tabcolsep}{3pt}
\begin{longtable}{>{\raggedright\arraybackslash}p{\dimexpr 0.17\linewidth-2\tabcolsep\relax}>{\raggedright\arraybackslash}p{\dimexpr 0.17\linewidth-2\tabcolsep\relax}>{\raggedright\arraybackslash}p{\dimexpr 0.13\linewidth-2\tabcolsep\relax}>{\raggedright\arraybackslash}p{\dimexpr 0.23\linewidth-2\tabcolsep\relax}>{\raggedright\arraybackslash}p{\dimexpr 0.16\linewidth-2\tabcolsep\relax}>{\raggedright\arraybackslash}p{\dimexpr 0.14\linewidth-2\tabcolsep\relax}}
\toprule
\leavevmode\nobreak\hspace{0pt}Model & \leavevmode\nobreak\hspace{0pt}Runs & \leavevmode\nobreak\hspace{0pt}$\Delta$Macro-F1 & \leavevmode\nobreak\hspace{0pt}95\% interval & \leavevmode\nobreak\hspace{0pt}Codes & \leavevmode\nobreak\hspace{0pt}Notes \\
\midrule
\endhead
\multicolumn{6}{>{\raggedright\arraybackslash}p{\dimexpr 1\linewidth-2\tabcolsep\relax}}{\textit{GoEmotions validation, 5,426 rows}} \\*
Gemma-270M & E057 $-$ E004 & $-0.1147$ & $[-0.1748,\allowbreak -0.0642]$ & D1, D3, D6 & a, b \\
Llama-1B & E058 $-$ E001 & $-0.1171$ & $[-0.1572,\allowbreak -0.0803]$ & D1, D3, D6 & a, b \\
Llama-3B & E059 $-$ E007 & $-0.0832$ & $[-0.1159,\allowbreak -0.0523]$ & D1, D3, D6 & a, b \\
Mistral-7B & E060 $-$ E010 & $-0.0911$ & $[-0.1385,\allowbreak -0.0484]$ & D1, D3, D6 & a, b \\
\addlinespace
\multicolumn{6}{>{\raggedright\arraybackslash}p{\dimexpr 1\linewidth-2\tabcolsep\relax}}{\textit{AAPD-style corpus (June build) validation, 500 rows}} \\*
Gemma-270M & E061 $-$ E005 & $-0.0287$ & $[-0.0586,\allowbreak -0.0054]$ & D1, D3, D6 & b, c \\
Llama-1B & E062 $-$ E002 & $-0.0525$ & $[-0.0950,\allowbreak -0.0168]$ & D1, D3, D6 & b, c \\
\bottomrule
\end{longtable}}
\par\smallskip\noindent{\footnotesize Descriptive re-analysis (registered 2026-11-04). Dev-only. Intervals are 95\% percentile intervals of 50,000 joint bootstrap draws over seeds, rows and labels. An arm with one seed has no seed stage. Nothing is adjusted for multiplicity, because the re-analysis decides nothing. At least 274 of the July 2,000 training rows were later assigned, with their annotations, to a held-out evaluation set, and at most 127 share normalised text with the validation or test split; the June--August arms trained on all 2,000. These are training rows of GoEmotions; the arms on the other corpora were trained on rows of their own corpus. Conditional on defective pipeline. D1: An SFT warm-up, or the SFT arm itself, was trained with a loss on the whole sequence, prompt included. D3: The two arms do not share a recorded warm start at each seed. D6: The prompts of online DPO had no begin-of-sequence token. The protocol of the earlier runs (July and August 2026) registered no verdict for any comparison of this table. (a)~The validation split's holdout half had about 110 prior looks. (b)~Fixed-checkpoint interval: training-seed and warm-start variance not included. (c)~Overlap with the project-registered test not checked.}
}{tab:rlx-d4}{\textbf{Of the eleven intervals, four include zero and seven lie below it.} Online DPO against SFT, one model on one corpus per row, with one seed per arm. For Gemma-270M on EUR-Lex there was no such run. Development data, descriptive.}
\gentable{{\footnotesize\setlength{\tabcolsep}{3pt}
\begin{longtable}{>{\raggedright\arraybackslash}p{\dimexpr 0.095\linewidth-2\tabcolsep\relax}>{\raggedright\arraybackslash}p{\dimexpr 0.198\linewidth-2\tabcolsep\relax}>{\raggedright\arraybackslash}p{\dimexpr 0.06\linewidth-2\tabcolsep\relax}>{\raggedright\arraybackslash}p{\dimexpr 0.09\linewidth-2\tabcolsep\relax}>{\raggedright\arraybackslash}p{\dimexpr 0.145\linewidth-2\tabcolsep\relax}>{\raggedright\arraybackslash}p{\dimexpr 0.182\linewidth-2\tabcolsep\relax}>{\raggedright\arraybackslash}p{\dimexpr 0.09\linewidth-2\tabcolsep\relax}>{\raggedright\arraybackslash}p{\dimexpr 0.078\linewidth-2\tabcolsep\relax}>{\raggedright\arraybackslash}p{\dimexpr 0.062\linewidth-2\tabcolsep\relax}}
\toprule
\leavevmode\nobreak\hspace{0pt}Model & \leavevmode\nobreak\hspace{0pt}Comparison & \leavevmode\nobreak\hspace{0pt}Seeds & \leavevmode\nobreak\hspace{0pt}$\Delta$Macro-F1 & \leavevmode\nobreak\hspace{0pt}95\% interval & \leavevmode\nobreak\hspace{0pt}July's verdict & \leavevmode\nobreak\hspace{0pt}Disagreement & \leavevmode\nobreak\hspace{0pt}Codes & \leavevmode\nobreak\hspace{0pt}Notes \\
\midrule
\endhead
\multicolumn{9}{>{\raggedright\arraybackslash}p{\dimexpr 1\linewidth-2\tabcolsep\relax}}{\textit{GoEmotions validation, 5,426 rows}} \\*
Llama-1B & GRPO, judge reward (first judge) (E069) $-$ GRPO, Jaccard reward (E022) & 3 / 1 & $+0.0481$ & $[+0.0189,\allowbreak +0.0849]$ & none & -- & D1--D4 & a, b, c \\
Llama-1B & GRPO, judge reward (first judge) (E069) $-$ SFT (E001) & 3 / 1 & $+0.0465$ & $[+0.0172,\allowbreak +0.0850]$ & none & -- & D1--D4 & a, b, c \\
Llama-1B & GRPO, judge reward (second judge) (E069g) $-$ GRPO, Jaccard reward (E022) & 3 / 1 & $+0.0283$ & $[+0.0065,\allowbreak +0.0573]$ & none & -- & D1--D4 & a, b, c \\
Llama-1B & GRPO, judge reward (second judge) (E069g) $-$ SFT (E001) & 3 / 1 & $+0.0267$ & $[+0.0036,\allowbreak +0.0598]$ & none & -- & D1--D4 & a, b, c \\
Gemma-270M & GRPO, judge reward (second judge) (E091) $-$ GRPO, Jaccard reward (E021) & 1 / 1 & $+0.0095$ & $[-0.0039,\allowbreak +0.0277]$ & none & -- & D1--D4 & a, b \\
Gemma-270M & GRPO, judge reward (second judge) (E091) $-$ SFT (E004) & 1 / 1 & $+0.0131$ & $[-0.0007,\allowbreak +0.0289]$ & none & -- & D1--D4 & a, b \\
Llama-3B & GRPO, judge reward (second judge) (E092) $-$ GRPO, Jaccard reward (E023) & 1 / 1 & $+0.0372$ & $[+0.0192,\allowbreak +0.0600]$ & none & -- & D1--D4 & a, b \\
\bottomrule
\end{longtable}}
\par\smallskip\noindent{\footnotesize Descriptive re-analysis (registered 2026-11-04). Dev-only. Intervals are 95\% percentile intervals of 50,000 joint bootstrap draws over seeds, rows and labels. An arm with one seed has no seed stage. Nothing is adjusted for multiplicity, because the re-analysis decides nothing. At least 274 of the July 2,000 training rows were later assigned, with their annotations, to a held-out evaluation set, and at most 127 share normalised text with the validation or test split; the June--August arms trained on all 2,000. These are training rows of GoEmotions; the arms on the other corpora were trained on rows of their own corpus. Conditional on defective pipeline. D1: An SFT warm-up, or the SFT arm itself, was trained with a loss on the whole sequence, prompt included. D2: The run started before 2026-07-27, the date from which the GRPO seed reached the trainer. D3: The two arms do not share a recorded warm start at each seed. D4: The loss that ran was DAPO although the method was registered as GRPO, or the number of completions per prompt was not the registered one. ``July'' names the protocol of the earlier runs; the entries used here are dated from 2 July to 11 August 2026. Its verdicts stand here with the numbers, intervals and dates printed there; the words are a short rendering. They are kept as registered. ``None'' means that the protocol registered no verdict for the comparison. July's entries are named by date and letter. Those used here up to 2026-07-26 belong to its round-2 protocol, those from 2026-07-28 on to its round-3 protocol. A disagreement is a difference between the two readings in whether 0 is excluded, or exclusion on opposite sides; it is descriptive, unadjusted for multiplicity. Two judge models were used. The first graded E069, E110 to E112, E262 and E263, and the rollouts that E151 to E153 score again. The second graded E069g, E091 to E100, E211, E269 and E319. By the scripts of the earlier runs, its verdicts on GoEmotions rollouts also trained the scorers of E150 to E153, E190, E200 to E202, E212 and E258 and selected the data of E257. The executed configurations of the three E069 runs spell the judge model's name differently from the source configuration; it is the same model. The comparison of E092 with E023 belongs to two registered groups, each with its own random stream, so the last digits of its two intervals may differ. (a)~The validation split's holdout half had about 110 prior looks. (b)~Fixed-checkpoint interval: training-seed and warm-start variance not included. (c)~An arm of this row has several seeds from before 2026-07-27, when the GRPO seed did not reach the trainer, so their seed stage reflects warm-up variation only. (d)~Overlap with the project-registered test not checked.}
}{tab:rlx-f3}{\textbf{Of the 24 intervals, 16 include zero and eight lie above it.} GRPO with judge rewards, against GRPO with the Jaccard reward and against SFT. Development data, descriptive.}
\gentable{{\footnotesize\setlength{\tabcolsep}{3pt}
\begin{longtable}{>{\raggedright\arraybackslash}p{\dimexpr 0.095\linewidth-2\tabcolsep\relax}>{\raggedright\arraybackslash}p{\dimexpr 0.165\linewidth-2\tabcolsep\relax}>{\raggedright\arraybackslash}p{\dimexpr 0.065\linewidth-2\tabcolsep\relax}>{\raggedright\arraybackslash}p{\dimexpr 0.2\linewidth-2\tabcolsep\relax}>{\raggedright\arraybackslash}p{\dimexpr 0.2\linewidth-2\tabcolsep\relax}>{\raggedright\arraybackslash}p{\dimexpr 0.143\linewidth-2\tabcolsep\relax}>{\raggedright\arraybackslash}p{\dimexpr 0.07\linewidth-2\tabcolsep\relax}>{\raggedright\arraybackslash}p{\dimexpr 0.062\linewidth-2\tabcolsep\relax}}
\toprule
\leavevmode\nobreak\hspace{0pt}Model & \leavevmode\nobreak\hspace{0pt}Arm & \leavevmode\nobreak\hspace{0pt}Seeds & \leavevmode\nobreak\hspace{0pt}Residual judge $-$ Jaccard reward & \leavevmode\nobreak\hspace{0pt}Judge $-$ Jaccard reward & \leavevmode\nobreak\hspace{0pt}Ratio & \leavevmode\nobreak\hspace{0pt}Codes & \leavevmode\nobreak\hspace{0pt}Notes \\
\midrule
\endhead
\multicolumn{8}{>{\raggedright\arraybackslash}p{\dimexpr 1\linewidth-2\tabcolsep\relax}}{\textit{GoEmotions validation, 5,426 rows}} \\*
Llama-1B & GRPO, residual judge reward (learned from the second judge) (E150) & 5 / 3; 3 / 3 & E150 $-$ E022: $+0.0358$ $[+0.0149,\allowbreak +0.0637]$ & E069 $-$ E022: $+0.0424$ $[+0.0140,\allowbreak +0.0762]$ & $0.8432$ $[0.4372,\allowbreak 1.8646]$ & D1--D4 & a, b \\
Llama-1B & GRPO, residual judge reward (learned from the second judge), 10\% of rollouts scored by the first judge (E151) & 1 / 3; 3 / 3 & E151 $-$ E022: $+0.0223$ $[-0.0013,\allowbreak +0.0472]$ & E069 $-$ E022: $+0.0424$ $[+0.0140,\allowbreak +0.0762]$ & $0.5258$ $[-0.0410,\allowbreak 1.2696]$ & D1--D4 & a, b, c \\
Llama-1B & GRPO, residual judge reward (learned from the second judge), 25\% of rollouts scored by the first judge (E152) & 1 / 3; 3 / 3 & E152 $-$ E022: $+0.0190$ $[-0.0032,\allowbreak +0.0426]$ & E069 $-$ E022: $+0.0424$ $[+0.0140,\allowbreak +0.0762]$ & $0.4489$ $[-0.1050,\allowbreak 0.9929]$ & D1--D4 & a, b, c \\
Llama-1B & GRPO, residual judge reward (learned from the second judge), 50\% of rollouts scored by the first judge (E153) & 1 / 3; 3 / 3 & E153 $-$ E022: $+0.0182$ $[-0.0044,\allowbreak +0.0378]$ & E069 $-$ E022: $+0.0424$ $[+0.0140,\allowbreak +0.0762]$ & $0.4294$ $[-0.1306,\allowbreak 1.1549]$ & D1--D4 & a, b, c \\
Llama-3B & GRPO, residual judge reward (learned from the second judge) (E190) & 3 / 1; 1 / 1 & E190 $-$ E023: $+0.0517$ $[+0.0252,\allowbreak +0.0813]$ & E092 $-$ E023: $+0.0372$ $[+0.0191,\allowbreak +0.0601]$ & $1.3881$ $[0.8866,\allowbreak 2.0802]$ & D1--D4 & a, b, c \\
\bottomrule
\end{longtable}}
\par\smallskip\noindent{\footnotesize Descriptive re-analysis (registered 2026-11-04). Dev-only. Intervals are 95\% percentile intervals of 50,000 joint bootstrap draws over seeds, rows and labels. An arm with one seed has no seed stage. Nothing is adjusted for multiplicity, because the re-analysis decides nothing. At least 274 of the July 2,000 training rows were later assigned, with their annotations, to a held-out evaluation set, and at most 127 share normalised text with the validation or test split; the June--August arms trained on all 2,000. Conditional on defective pipeline. D1: An SFT warm-up, or the SFT arm itself, was trained with a loss on the whole sequence, prompt included. D2: The run started before 2026-07-27, the date from which the GRPO seed reached the trainer. D3: The two arms do not share a recorded warm start at each seed. D4: The loss that ran was DAPO although the method was registered as GRPO, or the number of completions per prompt was not the registered one. The protocol of the earlier runs (July and August 2026) registered no verdict for any comparison of this table. Two judge models were used. The first graded E069, E110 to E112, E262 and E263, and the rollouts that E151 to E153 score again. The second graded E069g, E091 to E100, E211, E269 and E319. By the scripts of the earlier runs, its verdicts on GoEmotions rollouts also trained the scorers of E150 to E153, E190, E200 to E202, E212 and E258 and selected the data of E257. On Llama-1B the ratio therefore divides by the gain of the other judge's arm, as registered. The executed configurations of the three E069 runs spell the judge model's name differently from the source configuration; it is the same model. The comparison of E092 with E023 belongs to two registered groups, each with its own random stream, so the last digits of its two intervals may differ. (a)~The validation split's holdout half had about 110 prior looks. (b)~An arm of this row has several seeds from before 2026-07-27, when the GRPO seed did not reach the trainer, so their seed stage reflects warm-up variation only. (c)~Fixed-checkpoint interval: training-seed and warm-start variance not included.}
}{tab:rlx-jgr}{\textbf{Llama-1B, no judge in training: the ratio's 95\% interval is 0.44 to 1.86.} The ratio is the gain of the residual judge reward over the Jaccard reward, divided by the gain of the judge reward. Seeds are given for the first difference, then for the second. GoEmotions development data, descriptive.}
\gentable{{\footnotesize\setlength{\tabcolsep}{3pt}
\begin{longtable}{>{\raggedright\arraybackslash}p{\dimexpr 0.23\linewidth-2\tabcolsep\relax}>{\raggedright\arraybackslash}p{\dimexpr 0.06\linewidth-2\tabcolsep\relax}>{\raggedright\arraybackslash}p{\dimexpr 0.09\linewidth-2\tabcolsep\relax}>{\raggedright\arraybackslash}p{\dimexpr 0.15\linewidth-2\tabcolsep\relax}>{\raggedright\arraybackslash}p{\dimexpr 0.238\linewidth-2\tabcolsep\relax}>{\raggedright\arraybackslash}p{\dimexpr 0.09\linewidth-2\tabcolsep\relax}>{\raggedright\arraybackslash}p{\dimexpr 0.08\linewidth-2\tabcolsep\relax}>{\raggedright\arraybackslash}p{\dimexpr 0.062\linewidth-2\tabcolsep\relax}}
\toprule
\leavevmode\nobreak\hspace{0pt}Comparison & \leavevmode\nobreak\hspace{0pt}Seeds & \leavevmode\nobreak\hspace{0pt}$\Delta$Macro-F1 & \leavevmode\nobreak\hspace{0pt}95\% interval & \leavevmode\nobreak\hspace{0pt}July's verdict & \leavevmode\nobreak\hspace{0pt}Disagreement & \leavevmode\nobreak\hspace{0pt}Codes & \leavevmode\nobreak\hspace{0pt}Notes \\
\midrule
\endhead
\multicolumn{8}{>{\raggedright\arraybackslash}p{\dimexpr 1\linewidth-2\tabcolsep\relax}}{\textit{SemEval-2018 E-c official validation, 886 rows}} \\*
GRPO, judge reward (second judge) (E211) $-$ GRPO, Jaccard reward (E210) & 1 / 1 & $-0.0175$ & $[-0.0437,\allowbreak +0.0023]$ & $-0.0175$: the judge reward did not beat the Jaccard reward; gate failed (registered gate, applied afterwards; July's fixed label set (11 labels); entry round-2 protocol, gate rules) & not assessed (July did not say whether 0 is excluded) & D1--D4 & a, b \\
GRPO, residual judge reward (learned from the second judge) (E212) $-$ GRPO, Jaccard reward (E210) & 1 / 1 & $-0.0065$ & $[-0.0220,\allowbreak +0.0069]$ & none & -- & D1--D4 & a, b \\
\bottomrule
\end{longtable}}
\par\smallskip\noindent{\footnotesize Descriptive re-analysis (registered 2026-11-04). Dev-only. Intervals are 95\% percentile intervals of 50,000 joint bootstrap draws over seeds, rows and labels. An arm with one seed has no seed stage. Nothing is adjusted for multiplicity, because the re-analysis decides nothing. At least 274 of the July 2,000 training rows were later assigned, with their annotations, to a held-out evaluation set, and at most 127 share normalised text with the validation or test split; the June--August arms trained on all 2,000. These are training rows of GoEmotions; the arms on the other corpora were trained on rows of their own corpus. Conditional on defective pipeline. D1: An SFT warm-up, or the SFT arm itself, was trained with a loss on the whole sequence, prompt included. D2: The run started before 2026-07-27, the date from which the GRPO seed reached the trainer. D3: The two arms do not share a recorded warm start at each seed. D4: The loss that ran was DAPO although the method was registered as GRPO, or the number of completions per prompt was not the registered one. ``July'' names the protocol of the earlier runs; the entries used here are dated from 2 July to 11 August 2026. Its verdicts stand here with the numbers, intervals and dates printed there; the words are a short rendering. They are kept as registered. ``None'' means that the protocol registered no verdict for the comparison. July's entries are named by date and letter. Those used here up to 2026-07-26 belong to its round-2 protocol, those from 2026-07-28 on to its round-3 protocol. A disagreement is a difference between the two readings in whether 0 is excluded, or exclusion on opposite sides; it is descriptive, unadjusted for multiplicity. Two judge models were used. The first graded E069, E110 to E112, E262 and E263, and the rollouts that E151 to E153 score again. The second graded E069g, E091 to E100, E211, E269 and E319. By the scripts of the earlier runs, its verdicts on GoEmotions rollouts also trained the scorers of E150 to E153, E190, E200 to E202, E212 and E258 and selected the data of E257. (a)~Fixed-checkpoint interval: training-seed and warm-start variance not included. (b)~Few label clusters: the label stage resamples 11 labels, so the interval is descriptive.}
}{tab:rlx-sem}{\textbf{Both intervals include zero.} Judge and residual judge rewards against the Jaccard reward, with Llama-1B on SemEval. Development data, descriptive.}
\gentable{{\footnotesize\setlength{\tabcolsep}{3pt}
\begin{longtable}{>{\raggedright\arraybackslash}p{\dimexpr 0.44\linewidth-2\tabcolsep\relax}>{\raggedright\arraybackslash}p{\dimexpr 0.07\linewidth-2\tabcolsep\relax}>{\raggedright\arraybackslash}p{\dimexpr 0.1\linewidth-2\tabcolsep\relax}>{\raggedright\arraybackslash}p{\dimexpr 0.18\linewidth-2\tabcolsep\relax}>{\raggedright\arraybackslash}p{\dimexpr 0.13\linewidth-2\tabcolsep\relax}>{\raggedright\arraybackslash}p{\dimexpr 0.08\linewidth-2\tabcolsep\relax}}
\toprule
\leavevmode\nobreak\hspace{0pt}Comparison & \leavevmode\nobreak\hspace{0pt}Seeds & \leavevmode\nobreak\hspace{0pt}$\Delta$Macro-F1 & \leavevmode\nobreak\hspace{0pt}95\% interval & \leavevmode\nobreak\hspace{0pt}Codes & \leavevmode\nobreak\hspace{0pt}Notes \\
\midrule
\endhead
\multicolumn{6}{>{\raggedright\arraybackslash}p{\dimexpr 1\linewidth-2\tabcolsep\relax}}{\textit{GoEmotions validation, 5,426 rows}} \\*
GRPO, learned reward model (E070) $-$ SFT (E001) & 1 / 1 & $-0.0584$ & $[-0.0839,\allowbreak -0.0366]$ & D1--D4 & a, b \\
GRPO, learned reward model (E070) $-$ GRPO, Jaccard reward (E022) & 1 / 3 & $-0.0624$ & $[-0.0927,\allowbreak -0.0373]$ & D1--D4 & a, b, c \\
GRPO, judge and Jaccard rewards mixed, judge weight 0.25 (first judge) (E110) $-$ SFT (E001) & 2 / 1 & $+0.0293$ & $[+0.0043,\allowbreak +0.0616]$ & D1--D4 & a, b, c \\
GRPO, judge and Jaccard rewards mixed, judge weight 0.25 (first judge) (E110) $-$ GRPO, Jaccard reward (E022) & 2 / 3 & $+0.0252$ & $[+0.0017,\allowbreak +0.0512]$ & D1--D4 & a, c \\
GRPO, judge and Jaccard rewards mixed, judge weight 0.50 (first judge) (E111) $-$ SFT (E001) & 2 / 1 & $+0.0292$ & $[+0.0019,\allowbreak +0.0614]$ & D1--D4 & a, b, c \\
GRPO, judge and Jaccard rewards mixed, judge weight 0.50 (first judge) (E111) $-$ GRPO, Jaccard reward (E022) & 2 / 3 & $+0.0252$ & $[+0.0002,\allowbreak +0.0504]$ & D1--D4 & a, c \\
GRPO, judge and Jaccard rewards mixed, judge weight 0.75 (first judge) (E112) $-$ SFT (E001) & 2 / 1 & $+0.0320$ & $[+0.0066,\allowbreak +0.0665]$ & D1--D4 & a, b, c \\
\bottomrule
\end{longtable}}
\par\smallskip\noindent{\footnotesize Descriptive re-analysis (registered 2026-11-04). Dev-only. Intervals are 95\% percentile intervals of 50,000 joint bootstrap draws over seeds, rows and labels. An arm with one seed has no seed stage. Nothing is adjusted for multiplicity, because the re-analysis decides nothing. At least 274 of the July 2,000 training rows were later assigned, with their annotations, to a held-out evaluation set, and at most 127 share normalised text with the validation or test split; the June--August arms trained on all 2,000. Conditional on defective pipeline. D1: An SFT warm-up, or the SFT arm itself, was trained with a loss on the whole sequence, prompt included. D2: The run started before 2026-07-27, the date from which the GRPO seed reached the trainer. D3: The two arms do not share a recorded warm start at each seed. D4: The loss that ran was DAPO although the method was registered as GRPO, or the number of completions per prompt was not the registered one. D5: The method, as these runs used it, needs more than one prompt group per generation batch and so had no effect. The protocol of the earlier runs (July and August 2026) registered no verdict for any comparison of this table. Two judge models were used. The first graded E069, E110 to E112, E262 and E263, and the rollouts that E151 to E153 score again. The second graded E069g, E091 to E100, E211, E269 and E319. By the scripts of the earlier runs, its verdicts on GoEmotions rollouts also trained the scorers of E150 to E153, E190, E200 to E202, E212 and E258 and selected the data of E257. (a)~The validation split's holdout half had about 110 prior looks. (b)~Fixed-checkpoint interval: training-seed and warm-start variance not included. (c)~An arm of this row has several seeds from before 2026-07-27, when the GRPO seed did not reach the trainer, so their seed stage reflects warm-up variation only. (d)~A no-op at the realised topology, because the method, as these runs used it, needs more than one prompt group per generation batch. (e)~E123 is an exception: it did not rescale its weighted advantages, so its weight changed the size of the gradient.}
}{tab:rlx-var}{\textbf{Of the 36 intervals, 25 include zero, nine lie above it and two below.} Variants of the reward and of the algorithm on GoEmotions with Llama-1B, against SFT and against GRPO with the Jaccard reward. Development data, descriptive.}
\gentable{{\footnotesize\setlength{\tabcolsep}{3pt}
\begin{longtable}{>{\raggedright\arraybackslash}p{\dimexpr 0.23\linewidth-2\tabcolsep\relax}>{\raggedright\arraybackslash}p{\dimexpr 0.06\linewidth-2\tabcolsep\relax}>{\raggedright\arraybackslash}p{\dimexpr 0.09\linewidth-2\tabcolsep\relax}>{\raggedright\arraybackslash}p{\dimexpr 0.15\linewidth-2\tabcolsep\relax}>{\raggedright\arraybackslash}p{\dimexpr 0.238\linewidth-2\tabcolsep\relax}>{\raggedright\arraybackslash}p{\dimexpr 0.09\linewidth-2\tabcolsep\relax}>{\raggedright\arraybackslash}p{\dimexpr 0.08\linewidth-2\tabcolsep\relax}>{\raggedright\arraybackslash}p{\dimexpr 0.062\linewidth-2\tabcolsep\relax}}
\toprule
\leavevmode\nobreak\hspace{0pt}Comparison & \leavevmode\nobreak\hspace{0pt}Seeds & \leavevmode\nobreak\hspace{0pt}$\Delta$Macro-F1 & \leavevmode\nobreak\hspace{0pt}95\% interval & \leavevmode\nobreak\hspace{0pt}July's verdict & \leavevmode\nobreak\hspace{0pt}Disagreement & \leavevmode\nobreak\hspace{0pt}Codes & \leavevmode\nobreak\hspace{0pt}Notes \\
\midrule
\endhead
\multicolumn{8}{>{\raggedright\arraybackslash}p{\dimexpr 1\linewidth-2\tabcolsep\relax}}{\textit{GoEmotions validation, 5,426 rows}} \\*
GRPO, TTRL-style reward (E250) $-$ SFT (E001) & 1 / 1 & $-0.2244$ & $[-0.2939,\allowbreak -0.1581]$ & none & -- & D1--D4 & a, b \\
GRPO, TTRL-style reward (E250) $-$ GRPO, Jaccard reward (E022) & 1 / 3 & $-0.2284$ & $[-0.3014,\allowbreak -0.1587]$ & none & -- & D1--D4 & a, b, c \\
GRPO, LENS-style confidence penalty, weight 0.5 (E251) $-$ SFT (E001) & 3 / 1 & $+0.0247$ & $[+0.0025,\allowbreak +0.0513]$ & none & -- & D1--D4 & a, b, c \\
GRPO, LENS-style confidence penalty, weight 0.5 (E251) $-$ GRPO, Jaccard reward (E022) & 3 / 3 & $+0.0207$ & $[+0.0031,\allowbreak +0.0395]$ & $+0.026$: ahead of the Jaccard reward (July reading over three runs, no interval printed; against one run of the Jaccard reward; July's fixed label set (28 labels); entry 2026-07-12 (first of two entries)) & not assessed (July did not say whether 0 is excluded) & D1--D4 & a, c \\
GRPO, LENS-style penalty, shuffled control (E252) $-$ SFT (E001) & 1 / 1 & $-0.0594$ & $[-0.0874,\allowbreak -0.0354]$ & none & -- & D1--D4 & a, b \\
GRPO, LENS-style penalty, shuffled control (E252) $-$ GRPO, Jaccard reward (E022) & 1 / 3 & $-0.0634$ & $[-0.0938,\allowbreak -0.0382]$ & $-0.058$: far below the Jaccard reward (July reading of one run, no interval printed; against one run of the Jaccard reward; July's fixed label set (28 labels); entry 2026-07-12 (first of two entries)) & not assessed (July did not say whether 0 is excluded) & D1--D4 & a, b, c \\
GRPO with AVSPO, adapted (E253) $-$ SFT (E001) & 3 / 1 & $+0.0065$ & $[-0.0168,\allowbreak +0.0347]$ & none & -- & D1--D5 & a, b, c, d \\
\bottomrule
\end{longtable}}
\par\smallskip\noindent{\footnotesize Descriptive re-analysis (registered 2026-11-04). Dev-only. Intervals are 95\% percentile intervals of 50,000 joint bootstrap draws over seeds, rows and labels. An arm with one seed has no seed stage. Nothing is adjusted for multiplicity, because the re-analysis decides nothing. At least 274 of the July 2,000 training rows were later assigned, with their annotations, to a held-out evaluation set, and at most 127 share normalised text with the validation or test split; the June--August arms trained on all 2,000. These are training rows of GoEmotions; the arms on the other corpora were trained on rows of their own corpus. Conditional on defective pipeline. D1: An SFT warm-up, or the SFT arm itself, was trained with a loss on the whole sequence, prompt included. D2: The run started before 2026-07-27, the date from which the GRPO seed reached the trainer. D3: The two arms do not share a recorded warm start at each seed. D4: The loss that ran was DAPO although the method was registered as GRPO, or the number of completions per prompt was not the registered one. D5: The method, as these runs used it, needs more than one prompt group per generation batch and so had no effect. ``July'' names the protocol of the earlier runs; the entries used here are dated from 2 July to 11 August 2026. Its verdicts stand here with the numbers, intervals and dates printed there; the words are a short rendering. They are kept as registered. ``None'' means that the protocol registered no verdict for the comparison. July's entries are named by date and letter. Those used here up to 2026-07-26 belong to its round-2 protocol, those from 2026-07-28 on to its round-3 protocol. A disagreement is a difference between the two readings in whether 0 is excluded, or exclusion on opposite sides; it is descriptive, unadjusted for multiplicity. Two judge models were used. The first graded E069, E110 to E112, E262 and E263, and the rollouts that E151 to E153 score again. The second graded E069g, E091 to E100, E211, E269 and E319. By the scripts of the earlier runs, its verdicts on GoEmotions rollouts also trained the scorers of E150 to E153, E190, E200 to E202, E212 and E258 and selected the data of E257. (a)~The validation split's holdout half had about 110 prior looks. (b)~Fixed-checkpoint interval: training-seed and warm-start variance not included. (c)~An arm of this row has several seeds from before 2026-07-27, when the GRPO seed did not reach the trainer, so their seed stage reflects warm-up variation only. (d)~A no-op at the realised topology, because the method, as these runs used it, needs more than one prompt group per generation batch. (e)~Overlap with the project-registered test not checked. (f)~Few label clusters: the label stage resamples 9 labels, so the interval is descriptive.}
}{tab:rlx-rnd2}{\textbf{Of the 26 intervals, 14 include zero, eight lie above it and four below.} The second round of RL arms on four corpora, with Llama-1B. Development data, descriptive.}
\gentable{{\footnotesize\setlength{\tabcolsep}{3pt}
\begin{longtable}{>{\raggedright\arraybackslash}p{\dimexpr 0.23\linewidth-2\tabcolsep\relax}>{\raggedright\arraybackslash}p{\dimexpr 0.06\linewidth-2\tabcolsep\relax}>{\raggedright\arraybackslash}p{\dimexpr 0.09\linewidth-2\tabcolsep\relax}>{\raggedright\arraybackslash}p{\dimexpr 0.15\linewidth-2\tabcolsep\relax}>{\raggedright\arraybackslash}p{\dimexpr 0.238\linewidth-2\tabcolsep\relax}>{\raggedright\arraybackslash}p{\dimexpr 0.09\linewidth-2\tabcolsep\relax}>{\raggedright\arraybackslash}p{\dimexpr 0.08\linewidth-2\tabcolsep\relax}>{\raggedright\arraybackslash}p{\dimexpr 0.062\linewidth-2\tabcolsep\relax}}
\toprule
\leavevmode\nobreak\hspace{0pt}Comparison & \leavevmode\nobreak\hspace{0pt}Seeds & \leavevmode\nobreak\hspace{0pt}$\Delta$Macro-F1 & \leavevmode\nobreak\hspace{0pt}95\% interval & \leavevmode\nobreak\hspace{0pt}July's verdict & \leavevmode\nobreak\hspace{0pt}Disagreement & \leavevmode\nobreak\hspace{0pt}Codes & \leavevmode\nobreak\hspace{0pt}Notes \\
\midrule
\endhead
\multicolumn{8}{>{\raggedright\arraybackslash}p{\dimexpr 1\linewidth-2\tabcolsep\relax}}{\textit{wave J3-A: GoEmotions validation, 5,426 rows}} \\*
GRPO, Jaccard reward, from E301 (E303) $-$ continued SFT, 4 epochs in all (E302) & 3 / 3 & $-0.0716$ & $[-0.1136,\allowbreak -0.0341]$ & $-0.072$ $[-0.088,\allowbreak -0.055]$: continued SFT ahead on every metric and every seed (registered development verdict; 95\% t-interval over the three paired seed differences; July's fixed label set (28 labels); entry 2026-07-28) & none & D1, D3, D4 & a \\
GRPO, Jaccard reward, from E301 (E303) $-$ SFT, 2 epochs (E301) & 3 / 3 & $-0.0085$ & $[-0.0363,\allowbreak +0.0180]$ & none & -- & D1, D3, D4 & a \\
\addlinespace
\multicolumn{8}{>{\raggedright\arraybackslash}p{\dimexpr 1\linewidth-2\tabcolsep\relax}}{\textit{wave J3-B: GoEmotions validation, 5,426 rows}} \\*
GRPO, Jaccard reward, from E302 (E318) $-$ continued SFT, 6 epochs in all (E320) & 3 / 3 & $-0.0326$ & $[-0.0566,\allowbreak -0.0107]$ & none & -- & D1, D4 & a \\
GRPO, judge reward (second judge), from E302 (E319) $-$ continued SFT, 6 epochs in all (E320) & 3 / 3 & $-0.0190$ & $[-0.0423,\allowbreak +0.0028]$ & $-0.0190$ $[-0.0369,\allowbreak -0.0011]$: negative in all three seeds; the judge-reward programme stopped (registered development verdict; 95\% t-interval over the three paired seed differences; July's fixed label set (28 labels); entry 2026-07-28d) & 0 excluded in one of the two & D1, D4 & a \\
GRPO, Jaccard reward, from E302 (E318) $-$ continued SFT, 4 epochs in all (E302) & 3 / 3 & $-0.0115$ & $[-0.0324,\allowbreak +0.0098]$ & $-0.0115$: below its own starting point (secondary point, no interval printed; July's fixed label set (28 labels); entry 2026-07-28d) & not assessed (July did not say whether 0 is excluded) & D1, D3, D4 & a \\
GRPO, judge reward (second judge), from E302 (E319) $-$ continued SFT, 4 epochs in all (E302) & 3 / 3 & $+0.0021$ & $[-0.0181,\allowbreak +0.0247]$ & none & -- & D1, D3, D4 & a \\
\bottomrule
\end{longtable}}
\par\smallskip\noindent{\footnotesize Descriptive re-analysis (registered 2026-11-04). Dev-only. Intervals are 95\% percentile intervals of 50,000 joint bootstrap draws over seeds, rows and labels. An arm with one seed has no seed stage. Nothing is adjusted for multiplicity, because the re-analysis decides nothing. At least 274 of the July 2,000 training rows were later assigned, with their annotations, to a held-out evaluation set, and at most 127 share normalised text with the validation or test split; the June--August arms trained on all 2,000. Conditional on defective pipeline. D1: An SFT warm-up, or the SFT arm itself, was trained with a loss on the whole sequence, prompt included. D3: The two arms do not share a recorded warm start at each seed. D4: The loss that ran was DAPO although the method was registered as GRPO, or the number of completions per prompt was not the registered one. ``July'' names the protocol of the earlier runs; the entries used here are dated from 2 July to 11 August 2026. Its verdicts stand here with the numbers, intervals and dates printed there; the words are a short rendering. They are kept as registered. ``None'' means that the protocol registered no verdict for the comparison. July's entries are named by date and letter. Those used here up to 2026-07-26 belong to its round-2 protocol, those from 2026-07-28 on to its round-3 protocol. A disagreement is a difference between the two readings in whether 0 is excluded, or exclusion on opposite sides; it is descriptive, unadjusted for multiplicity. The arms of wave J3-B share their warm starts, but the comparison is registered as unpaired, so their seeds are resampled independently. Two judge models were used. The first graded E069, E110 to E112, E262 and E263, and the rollouts that E151 to E153 score again. The second graded E069g, E091 to E100, E211, E269 and E319. By the scripts of the earlier runs, its verdicts on GoEmotions rollouts also trained the scorers of E150 to E153, E190, E200 to E202, E212 and E258 and selected the data of E257. (a)~The validation split's holdout half had about 110 prior looks.}
}{tab:rlx-j3}{\textbf{Of the six intervals, four include zero and two lie below it.} GRPO against continued SFT, and against the SFT adapter that it started from, with Llama-1B on GoEmotions. E318 and E319 start from E302, which the table calls ``continued SFT, 4 epochs in all''; the SFT arm that trained for as many epochs as they did is E320. Development data, descriptive.}
\gentable{{\scriptsize\setlength{\tabcolsep}{2pt}
\begin{longtable}{>{\raggedright\arraybackslash}p{\dimexpr 0.19\linewidth-2\tabcolsep\relax}>{\raggedright\arraybackslash}p{\dimexpr 0.08\linewidth-2\tabcolsep\relax}>{\raggedright\arraybackslash}p{\dimexpr 0.14\linewidth-2\tabcolsep\relax}>{\raggedright\arraybackslash}p{\dimexpr 0.17\linewidth-2\tabcolsep\relax}>{\raggedright\arraybackslash}p{\dimexpr 0.276\linewidth-2\tabcolsep\relax}>{\raggedright\arraybackslash}p{\dimexpr 0.09\linewidth-2\tabcolsep\relax}>{\raggedright\arraybackslash}p{\dimexpr 0.054\linewidth-2\tabcolsep\relax}}
\toprule
\leavevmode\nobreak\hspace{0pt}Comparison & \leavevmode\nobreak\hspace{0pt}$\Delta$Macro-F1 & \leavevmode\nobreak\hspace{0pt}95\% interval & \leavevmode\nobreak\hspace{0pt}Per-seed differences & \leavevmode\nobreak\hspace{0pt}July's verdict & \leavevmode\nobreak\hspace{0pt}Disagreement & \leavevmode\nobreak\hspace{0pt}Notes \\
\midrule
\endhead
\multicolumn{7}{>{\raggedright\arraybackslash}p{\dimexpr 1\linewidth-2\tabcolsep\relax}}{\textit{GoEmotions validation, 5,426 rows}} \\*
PLAA (E322) $-$ continued SFT, 6 epochs in all (E328) & $-0.0176$ & $[-0.0382,\allowbreak +0.0004]$ & $-0.0127$, $-0.0217$, $-0.0184$; same sign & none & -- & a \\
PLAA (E322) $-$ SFT, 4 epochs (E327) & $-0.0042$ & $[-0.0152,\allowbreak +0.0083]$ & $-0.0036$, $-0.0011$, $-0.0080$; same sign & within 0.005 of the warm start, not significant (July statement on all five arms of this wave, no interval printed; July's fixed label set (28 labels); entry 2026-07-29g) & none & a \\
GRPO, Jaccard reward, with anchors (E323) $-$ continued SFT, 6 epochs in all (E328) & $-0.0132$ & $[-0.0337,\allowbreak +0.0042]$ & $-0.0062$, $-0.0209$, $-0.0126$; same sign & none & -- & a \\
GRPO, Jaccard reward, with anchors (E323) $-$ SFT, 4 epochs (E327) & $+0.0002$ & $[-0.0080,\allowbreak +0.0089]$ & $+0.0029$, $-0.0002$, $-0.0022$; signs differ & within 0.005 of the warm start, not significant (July statement on all five arms of this wave, no interval printed; July's fixed label set (28 labels); entry 2026-07-29g) & none & a \\
PLAA with anchors (E324) $-$ continued SFT, 6 epochs in all (E328) & $-0.0151$ & $[-0.0340,\allowbreak +0.0013]$ & $-0.0143$, $-0.0174$, $-0.0136$; same sign & $-0.0151$ $[-0.0201,\allowbreak -0.0101]$: negative in all three seeds (registered primary comparison; 95\% t-interval over the three paired seed differences; July's fixed label set (28 labels); entry 2026-07-29g)\textsuperscript{b} & 0 excluded in one of the two & a \\*
 &  &  &  & $-0.0119$ $[-0.0296,\allowbreak +0.0048]$: does not exclude zero (later July reading; 95\% interval of July's pooled bootstrap over rows and labels; holdout half of GoEmotions validation (dev-B), 2,715 rows; labels with $\geq$ 1 positive in the row set; entry 2026-08-03d) & none &  \\
PLAA with anchors (E324) $-$ SFT, 4 epochs (E327) & $-0.0017$ & $[-0.0111,\allowbreak +0.0102]$ & $-0.0052$, $+0.0032$, $-0.0032$; signs differ & within 0.005 of the warm start, not significant (July statement on all five arms of this wave, no interval printed; July's fixed label set (28 labels); entry 2026-07-29g) & none & a \\*
 &  &  &  & $-0.0017$ $[-0.0127,\allowbreak +0.0092]$: flat (July comparison with the warm start; 95\% t-interval over the three paired seed differences; July's fixed label set (28 labels); entry 2026-08-03a) & none &  \\
PLAA with anchors and rarity weights (E325) $-$ continued SFT, 6 epochs in all (E328) & $-0.0150$ & $[-0.0357,\allowbreak +0.0022]$ & $-0.0108$, $-0.0191$, $-0.0151$; same sign & none & -- & a \\
PLAA with anchors and rarity weights (E325) $-$ SFT, 4 epochs (E327) & $-0.0016$ & $[-0.0096,\allowbreak +0.0070]$ & $-0.0017$, $+0.0016$, $-0.0047$; signs differ & within 0.005 of the warm start, not significant (July statement on all five arms of this wave, no interval printed; July's fixed label set (28 labels); entry 2026-07-29g) & none & a \\
GRPO, Jaccard reward (E329) $-$ continued SFT, 6 epochs in all (E328) & $-0.0174$ & $[-0.0380,\allowbreak +0.0007]$ & $-0.0141$, $-0.0214$, $-0.0169$; same sign & none & -- & a \\
GRPO, Jaccard reward (E329) $-$ SFT, 4 epochs (E327) & $-0.0041$ & $[-0.0161,\allowbreak +0.0106]$ & $-0.0050$, $-0.0007$, $-0.0065$; same sign & within 0.005 of the warm start, not significant (July statement on all five arms of this wave, no interval printed; July's fixed label set (28 labels); entry 2026-07-29g) & none & a \\
PLAA-vote (E331) $-$ continued SFT, 6 epochs in all (E328) & $-0.0210$ & $[-0.0431,\allowbreak -0.0018]$ & $-0.0198$, $-0.0248$, $-0.0185$; same sign & none & -- & a, c \\
PLAA-vote (E331) $-$ SFT, 4 epochs (E327) & $-0.0077$ & $[-0.0212,\allowbreak +0.0076]$ & $-0.0107$, $-0.0042$, $-0.0081$; same sign & none & -- & a, c \\
PLAA-vote with anchors (E332) $-$ continued SFT, 6 epochs in all (E328) & $-0.0137$ & $[-0.0324,\allowbreak +0.0029]$ & $-0.0099$, $-0.0174$, $-0.0139$; same sign & $-0.0137$ $[-0.0229,\allowbreak -0.0045]$: negative (registered primary comparison; 95\% t-interval over the three paired seed differences; July's fixed label set (28 labels); entry 2026-08-01a)\textsuperscript{b} & 0 excluded in one of the two & a, c \\*
 &  &  &  & $-0.0101$ $[-0.0272,\allowbreak +0.0065]$: does not exclude zero; the words ``reliably worse'' were withdrawn (later July reading; 95\% interval of July's pooled bootstrap over rows and labels; holdout half of GoEmotions validation (dev-B), 2,715 rows; labels with $\geq$ 1 positive in the row set; entry 2026-08-03b) & none &  \\
PLAA-vote with anchors (E332) $-$ SFT, 4 epochs (E327) & $-0.0004$ & $[-0.0072,\allowbreak +0.0095]$ & $-0.0009$, $+0.0033$, $-0.0035$; signs differ & $-0.0004$ $[-0.0088,\allowbreak +0.0081]$: flat (July comparison with the warm start; 95\% t-interval over the three paired seed differences; July's fixed label set (28 labels); entry 2026-08-03a) & none & a, c \\*
 &  &  &  & $-0.0016$ $[-0.0075,\allowbreak +0.0039]$: does not exclude zero (later July reading; 95\% interval of July's pooled bootstrap over rows and labels; holdout half of GoEmotions validation (dev-B), 2,715 rows; labels with $\geq$ 1 positive in the row set; entry 2026-08-03b) & none &  \\
the Jaccard variant of PLAA-vote (E333) $-$ continued SFT, 6 epochs in all (E328) & $-0.0173$ & $[-0.0406,\allowbreak +0.0030]$ & $-0.0105$, $-0.0260$, $-0.0155$; same sign & none & -- & a, c \\
the Jaccard variant of PLAA-vote (E333) $-$ SFT, 4 epochs (E327) & $-0.0039$ & $[-0.0152,\allowbreak +0.0094]$ & $-0.0014$, $-0.0053$, $-0.0051$; same sign & none & -- & a, c \\
\bottomrule
\end{longtable}}
\par\smallskip\noindent{\footnotesize Descriptive re-analysis (registered 2026-11-04). Dev-only. Intervals are 95\% percentile intervals of 50,000 joint bootstrap draws over seeds, rows and labels. An arm with one seed has no seed stage. Nothing is adjusted for multiplicity, because the re-analysis decides nothing. At least 274 of the July 2,000 training rows were later assigned, with their annotations, to a held-out evaluation set, and at most 127 share normalised text with the validation or test split; the June--August arms trained on all 2,000. Points, SDs and some intervals computed before registration (power table). No comparison of this table carries a defect code. ``July'' names the protocol of the earlier runs; the entries used here are dated from 2 July to 11 August 2026. Its verdicts stand here with the numbers, intervals and dates printed there; the words are a short rendering. They are kept as registered. ``None'' means that the protocol registered no verdict for the comparison. July's entries are named by date and letter. Those used here up to 2026-07-26 belong to its round-2 protocol, those from 2026-07-28 on to its round-3 protocol. A disagreement is a difference between the two readings in whether 0 is excluded, or exclusion on opposite sides; it is descriptive, unadjusted for multiplicity. PLAA is a reward that gives credit per label, relative to the other completions of the same prompt. PLAA-vote grades that credit by annotator counts. With anchors, the gold label set joins the group as an extra row whenever some gold label appears in none of the completions; PLAA-vote with anchors can add a second row, the gold set plus one label that fewer annotators chose. All RL runs in this table pin the DAPO loss explicitly. They use the July 2$\times$4 topology (one prompt group per generation batch, on-policy). (a)~The validation split's holdout half had about 110 prior looks. (b)~A deviation from the three-member Holm family registered in July. (c)~The PLAA-vote arms used annotator counts of the July training rows in their reward. They are reward shaping only, with no claim about minority judgments.}
}{tab:rlx-w45}{\textbf{Of the 16 intervals, 15 include zero and one lies below it.} Arms that start from the repaired warm start, against continued SFT and against the warm start itself, with Llama-1B on GoEmotions. Development data, descriptive.}
\gentable{{\scriptsize\setlength{\tabcolsep}{2pt}
\begin{longtable}{>{\raggedright\arraybackslash}p{\dimexpr 0.115\linewidth-2\tabcolsep\relax}>{\raggedright\arraybackslash}p{\dimexpr 0.12\linewidth-2\tabcolsep\relax}>{\raggedright\arraybackslash}p{\dimexpr 0.065\linewidth-2\tabcolsep\relax}>{\raggedright\arraybackslash}p{\dimexpr 0.08\linewidth-2\tabcolsep\relax}>{\raggedright\arraybackslash}p{\dimexpr 0.12\linewidth-2\tabcolsep\relax}>{\raggedright\arraybackslash}p{\dimexpr 0.105\linewidth-2\tabcolsep\relax}>{\raggedright\arraybackslash}p{\dimexpr 0.2\linewidth-2\tabcolsep\relax}>{\raggedright\arraybackslash}p{\dimexpr 0.08\linewidth-2\tabcolsep\relax}>{\raggedright\arraybackslash}p{\dimexpr 0.06\linewidth-2\tabcolsep\relax}>{\raggedright\arraybackslash}p{\dimexpr 0.055\linewidth-2\tabcolsep\relax}}
\toprule
\leavevmode\nobreak\hspace{0pt}Cell & \leavevmode\nobreak\hspace{0pt}Comparison & \leavevmode\nobreak\hspace{0pt}Macro-F1 & \leavevmode\nobreak\hspace{0pt}$\Delta$Macro-F1 & \leavevmode\nobreak\hspace{0pt}95\% interval & \leavevmode\nobreak\hspace{0pt}Per-seed differences & \leavevmode\nobreak\hspace{0pt}July's verdict & \leavevmode\nobreak\hspace{0pt}Disagreement & \leavevmode\nobreak\hspace{0pt}Codes & \leavevmode\nobreak\hspace{0pt}Notes \\
\midrule
\endhead
\multicolumn{10}{>{\raggedright\arraybackslash}p{\dimexpr 1\linewidth-2\tabcolsep\relax}}{\textit{GoEmotions validation, 5,426 rows}} \\*
R70: learning rate 5e-6, $\beta$ 0 & R70 $-$ continued SFT, 6 epochs in all (E328, seed 0) & $0.4199$ & $-0.0024$ & $[-0.0264,\allowbreak +0.0166]$ & n/a (one seed) & $-0.0024$: screen point, nothing concluded (one seed, screen; July's fixed label set (28 labels); entry 2026-08-05a (first of two entries)) & not assessed (July did not say whether 0 is excluded) & none & a, b, c \\
R70: learning rate 5e-6, $\beta$ 0 & R70 $-$ SFT, 4 epochs (E327, seed 0) & $0.4199$ & $+0.0067$ & $[-0.0101,\allowbreak +0.0203]$ & n/a (one seed) & $+0.0067$: screen point, nothing concluded (one seed, screen; July's fixed label set (28 labels); entry 2026-08-05a (first of two entries)) & not assessed (July did not say whether 0 is excluded) & none & a, b, c \\
R71: learning rate 5e-6, $\beta$ 0.04 & R71 $-$ continued SFT, 6 epochs in all (E328, seed 0) & $0.4124$ & $-0.0099$ & $[-0.0343,\allowbreak +0.0108]$ & n/a (one seed) & none & -- & none & a, b, c, d \\
R71: learning rate 5e-6, $\beta$ 0.04 & R71 $-$ SFT, 4 epochs (E327, seed 0) & $0.4124$ & $-0.0009$ & $[-0.0060,\allowbreak +0.0043]$ & n/a (one seed) & none & -- & none & a, b, c, d \\
R72: learning rate 2e-5, $\beta$ 0 & R72 $-$ continued SFT, 6 epochs in all (E328, seed 0) & $0.4173$ & $-0.0051$ & $[-0.0292,\allowbreak +0.0138]$ & n/a (one seed) & $-0.0051$: screen point, nothing concluded (one seed, screen; July's fixed label set (28 labels); entry 2026-08-05a (first of two entries)) & not assessed (July did not say whether 0 is excluded) & none & a, b, c \\
\bottomrule
\end{longtable}}
\par\smallskip\noindent{\footnotesize Descriptive re-analysis (registered 2026-11-04). Dev-only. Intervals are 95\% percentile intervals of 50,000 joint bootstrap draws over seeds, rows and labels. An arm with one seed has no seed stage. Nothing is adjusted for multiplicity, because the re-analysis decides nothing. At least 274 of the July 2,000 training rows were later assigned, with their annotations, to a held-out evaluation set, and at most 127 share normalised text with the validation or test split; the June--August arms trained on all 2,000. Conditional on defective pipeline. D3: The two arms do not share a recorded warm start at each seed. none: No defect code applies. ``July'' names the protocol of the earlier runs; the entries used here are dated from 2 July to 11 August 2026. Its verdicts stand here with the numbers, intervals and dates printed there; the words are a short rendering. They are kept as registered. ``None'' means that the protocol registered no verdict for the comparison. July's entries are named by date and letter. Those used here up to 2026-07-26 belong to its round-2 protocol, those from 2026-07-28 on to its round-3 protocol. A disagreement is a difference between the two readings in whether 0 is excluded, or exclusion on opposite sides; it is descriptive, unadjusted for multiplicity. PLAA is a reward that gives credit per label, relative to the other completions of the same prompt. PLAA-vote grades that credit by annotator counts. With anchors, the gold label set joins the group as an extra row whenever some gold label appears in none of the completions; PLAA-vote with anchors can add a second row, the gold set plus one label that fewer annotators chose. All RL runs in this table pin the DAPO loss explicitly. They use the July 2$\times$4 topology (one prompt group per generation batch, on-policy). The PLAA-vote arms used annotator counts of the July training rows in their reward. They are reward shaping only, with no claim about minority judgments. Every cell R70 to R79 uses the reward PLAA-vote with anchors. In the last line, the best cell is the one with the highest seed-0 Macro-F1 among R70 to R78. Its neighbours differ from it in one setting by one step. The low-LR cells are R70, R71, R76 and R77; ``within noise'' means that each of their intervals against E328 at seed 0 includes 0. (a)~The validation split's holdout half had about 110 prior looks. (b)~Fixed-checkpoint interval: training-seed and warm-start variance not included. (c)~Points, SDs and some intervals computed before registration (power table). (d)~The predictions file of R71 is byte-identical to that of E332 seed 0, so the two are one result. (e)~R76 has the settings of R71 plus dynamic sampling, a filter that leaves out prompt groups without a reward difference but keeps a batch that holds nothing else; with one prompt group per generation batch it could leave nothing out. (f)~R77 starts from the adapter of E328 and every other cell from the adapter of E327, so R77 is unpaired (D3).}
}{tab:rlx-scr}{\textbf{One screen with one seed chose the cell that later got three seeds.} The screen of learning rate and $\beta$ with Llama-1B on GoEmotions, one seed per cell, and its chosen cell with three seeds. The cell was chosen on the same evaluation rows, before the two highest rates were run. Development data, descriptive.}
\gentable{{\footnotesize\setlength{\tabcolsep}{3pt}
\begin{longtable}{>{\raggedright\arraybackslash}p{\dimexpr 0.46\linewidth-2\tabcolsep\relax}>{\raggedright\arraybackslash}p{\dimexpr 0.14\linewidth-2\tabcolsep\relax}>{\raggedright\arraybackslash}p{\dimexpr 0.2\linewidth-2\tabcolsep\relax}>{\raggedright\arraybackslash}p{\dimexpr 0.2\linewidth-2\tabcolsep\relax}}
\toprule
\leavevmode\nobreak\hspace{0pt}Comparison & \leavevmode\nobreak\hspace{0pt}Seeds & \leavevmode\nobreak\hspace{0pt}Row set & \leavevmode\nobreak\hspace{0pt}95\% interval \\
\midrule
\endhead
PLAA-vote with anchors, learning rate 1e-4, $\beta$ 0 (R74) $-$ continued SFT, 6 epochs in all (E328)\textsuperscript{a} & 0, 1, 2 & holdout half of GoEmotions validation (dev-B), 2,715 rows & $[-0.0127,\allowbreak +0.0567]$ \\
PLAA-vote with anchors, learning rate 1e-4, $\beta$ 0 (R74) $-$ continued SFT, 6 epochs in all (E328)\textsuperscript{a} & 1, 2 & holdout half of GoEmotions validation (dev-B), 2,715 rows & $[-0.0202,\allowbreak +0.0540]$ \\
PLAA-vote with anchors, learning rate 1e-4, $\beta$ 0 (R74) $-$ SFT, 4 epochs (E327)\textsuperscript{a} & 0, 1, 2 & holdout half of GoEmotions validation (dev-B), 2,715 rows & $[-0.0020,\allowbreak +0.0643]$ \\
PLAA-vote with anchors, learning rate 1e-4, $\beta$ 0 (R74) $-$ SFT, 4 epochs (E327)\textsuperscript{a} & 1, 2 & holdout half of GoEmotions validation (dev-B), 2,715 rows & $[-0.0081,\allowbreak +0.0633]$ \\
PLAA-vote with anchors (E332) $-$ continued SFT, 6 epochs in all (E328)\textsuperscript{a} & 0, 1, 2 & holdout half of GoEmotions validation (dev-B), 2,715 rows & $[-0.0278,\allowbreak +0.0065]$ \\
PLAA-vote with anchors (E332) $-$ SFT, 4 epochs (E327)\textsuperscript{a} & 0, 1, 2 & holdout half of GoEmotions validation (dev-B), 2,715 rows & $[-0.0073,\allowbreak +0.0041]$ \\
PLAA-vote with anchors, learning rate 1e-4, $\beta$ 0 (R74) $-$ continued SFT, 6 epochs in all (E328)\textsuperscript{a} & 0, 1, 2 & GoEmotions validation, 5,426 rows & $[-0.0044,\allowbreak +0.0491]$ \\
\bottomrule
\end{longtable}}
\par\smallskip\noindent{\footnotesize Dev-only. Points, SDs and some intervals computed before registration (power table). The intervals of this table were computed before the re-analysis was registered, over rows and labels only. PLAA is a reward that gives credit per label, relative to the other completions of the same prompt. PLAA-vote grades that credit by annotator counts. With anchors, the gold label set joins the group as an extra row whenever some gold label appears in none of the completions; PLAA-vote with anchors can add a second row, the gold set plus one label that fewer annotators chose. The PLAA-vote arms used annotator counts of the July training rows in their reward. They are reward shaping only, with no claim about minority judgments. At least 274 of the July 2,000 training rows were later assigned, with their annotations, to a held-out evaluation set, and at most 127 share normalised text with the validation or test split; the June--August arms trained on all 2,000. (a)~The validation split's holdout half had about 110 prior looks.}
}{tab:rlx-x13}{\textbf{These intervals were known before the plan was registered.} Intervals that had been computed for the power analysis before the re-analysis was registered. ``Seeds'' names the seeds; rows with seeds 1 and 2 leave out seed 0, on which R74 had been chosen. Development data, descriptive.}
\gentable{{\scriptsize\setlength{\tabcolsep}{2pt}
\begin{longtable}{>{\raggedright\arraybackslash}p{\dimexpr 0.14\linewidth-2\tabcolsep\relax}>{\raggedright\arraybackslash}p{\dimexpr 0.16\linewidth-2\tabcolsep\relax}>{\raggedright\arraybackslash}p{\dimexpr 0.08\linewidth-2\tabcolsep\relax}>{\raggedright\arraybackslash}p{\dimexpr 0.13\linewidth-2\tabcolsep\relax}>{\raggedright\arraybackslash}p{\dimexpr 0.15\linewidth-2\tabcolsep\relax}>{\raggedright\arraybackslash}p{\dimexpr 0.206\linewidth-2\tabcolsep\relax}>{\raggedright\arraybackslash}p{\dimexpr 0.08\linewidth-2\tabcolsep\relax}>{\raggedright\arraybackslash}p{\dimexpr 0.054\linewidth-2\tabcolsep\relax}}
\toprule
\leavevmode\nobreak\hspace{0pt}Benchmark (items) & \leavevmode\nobreak\hspace{0pt}Comparison & \leavevmode\nobreak\hspace{0pt}Difference in accuracy & \leavevmode\nobreak\hspace{0pt}95\% interval & \leavevmode\nobreak\hspace{0pt}Per-seed differences & \leavevmode\nobreak\hspace{0pt}July's verdict & \leavevmode\nobreak\hspace{0pt}Disagreement & \leavevmode\nobreak\hspace{0pt}Notes \\
\midrule
\endhead
HellaSwag validation (2,000 items) & PLAA-vote with anchors (E332) $-$ SFT, 4 epochs (E327) & $-0.0013$ & $[-0.0035,\allowbreak +0.0007]$ & $-0.0015$, $-0.0025$, $0.0000$; signs differ & not distinguishable from the warm start; largest difference 0.0013, every interval within 0.0055 of zero (registered descriptive reading, all five benchmarks; label set not applicable (accuracy, byte-normalised); entry 2026-08-03i (second of two entries)) & none & a \\
HellaSwag validation (2,000 items) & PLAA-vote with anchors (E332) $-$ continued SFT, 6 epochs in all (E328) & $-0.0035$ & $[-0.0077,\allowbreak +0.0007]$ & $-0.0030$, $-0.0065$, $-0.0010$; same sign & none & -- & a \\
HellaSwag validation (2,000 items) & PLAA-vote with anchors (E332) $-$ the base model & $-0.0135$ & $[-0.0213,\allowbreak -0.0058]$ & $-0.0125$, $-0.0155$, $-0.0125$; same sign & none & -- & a, b \\
HellaSwag validation (2,000 items) & SFT, 4 epochs (E327) $-$ the base model & $-0.0122$ & $[-0.0200,\allowbreak -0.0045]$ & $-0.0110$, $-0.0130$, $-0.0125$; same sign & $-0.0122$ $[-0.0200,\allowbreak -0.0045]$: excludes zero under byte-normalised scoring only; on raw accuracy no benchmark's interval did (registered descriptive reading; mean of the bootstrap draws; 95\% interval of July's paired item bootstrap; label set not applicable (accuracy, byte-normalised); entry 2026-08-03i (second of two entries)) & none & b \\
HellaSwag validation (2,000 items) & continued SFT, 6 epochs in all (E328) $-$ SFT, 4 epochs (E327) & $+0.0022$ & $[-0.0020,\allowbreak +0.0063]$ & $+0.0015$, $+0.0040$, $+0.0010$; same sign & every interval includes zero (registered descriptive reading, all five benchmarks, no interval printed; label set not applicable (accuracy, byte-normalised); entry 2026-08-03i (second of two entries)) & none &  \\
PIQA validation (1,838 items) & PLAA-vote with anchors (E332) $-$ SFT, 4 epochs (E327) & $-0.0004$ & $[-0.0025,\allowbreak +0.0018]$ & $+0.0005$, $-0.0038$, $+0.0022$; signs differ & not distinguishable from the warm start; largest difference 0.0013, every interval within 0.0055 of zero (registered descriptive reading, all five benchmarks; label set not applicable (accuracy, byte-normalised); entry 2026-08-03i (second of two entries)) & none & a \\
PIQA validation (1,838 items) & PLAA-vote with anchors (E332) $-$ continued SFT, 6 epochs in all (E328) & $-0.0011$ & $[-0.0051,\allowbreak +0.0029]$ & $-0.0022$, $+0.0011$, $-0.0022$; signs differ & none & -- & a \\
PIQA validation (1,838 items) & PLAA-vote with anchors (E332) $-$ the base model & $+0.0025$ & $[-0.0056,\allowbreak +0.0107]$ & $+0.0033$, $+0.0033$, $+0.0011$; same sign & none & -- & a, b \\
PIQA validation (1,838 items) & SFT, 4 epochs (E327) $-$ the base model & $+0.0029$ & $[-0.0049,\allowbreak +0.0107]$ & $+0.0027$, $+0.0071$, $-0.0011$; signs differ & flat (registered descriptive reading, no interval printed; label set not applicable (accuracy, byte-normalised); entry 2026-08-03i (second of two entries)) & none & b \\
PIQA validation (1,838 items) & continued SFT, 6 epochs in all (E328) $-$ SFT, 4 epochs (E327) & $+0.0007$ & $[-0.0033,\allowbreak +0.0047]$ & $+0.0027$, $-0.0049$, $+0.0044$; signs differ & every interval includes zero (registered descriptive reading, all five benchmarks, no interval printed; label set not applicable (accuracy, byte-normalised); entry 2026-08-03i (second of two entries)) & none &  \\
WinoGrande validation (1,267 items) & PLAA-vote with anchors (E332) $-$ SFT, 4 epochs (E327) & $0.0000$ & $[-0.0053,\allowbreak +0.0055]$ & $+0.0016$, $+0.0016$, $-0.0032$; signs differ & not distinguishable from the warm start; largest difference 0.0013, every interval within 0.0055 of zero (registered descriptive reading, all five benchmarks; label set not applicable (accuracy, byte-normalised); entry 2026-08-03i (second of two entries)) & none & a \\
WinoGrande validation (1,267 items) & PLAA-vote with anchors (E332) $-$ continued SFT, 6 epochs in all (E328) & $-0.0045$ & $[-0.0113,\allowbreak +0.0024]$ & $-0.0079$, $-0.0008$, $-0.0047$; same sign & none & -- & a \\
WinoGrande validation (1,267 items) & PLAA-vote with anchors (E332) $-$ the base model & $+0.0016$ & $[-0.0121,\allowbreak +0.0153]$ & $+0.0039$, $+0.0016$, $-0.0008$; signs differ & none & -- & a, b \\
WinoGrande validation (1,267 items) & SFT, 4 epochs (E327) $-$ the base model & $+0.0016$ & $[-0.0118,\allowbreak +0.0150]$ & $+0.0024$, $0.0000$, $+0.0024$; signs differ & flat (registered descriptive reading, no interval printed; label set not applicable (accuracy, byte-normalised); entry 2026-08-03i (second of two entries)) & none & b \\
WinoGrande validation (1,267 items) & continued SFT, 6 epochs in all (E328) $-$ SFT, 4 epochs (E327) & $+0.0045$ & $[-0.0024,\allowbreak +0.0116]$ & $+0.0095$, $+0.0024$, $+0.0016$; same sign & every interval includes zero (registered descriptive reading, all five benchmarks, no interval printed; label set not applicable (accuracy, byte-normalised); entry 2026-08-03i (second of two entries)) & none &  \\
ARC-Challenge test & \multicolumn{4}{>{\raggedright\arraybackslash}p{\dimexpr 0.52\linewidth-2\tabcolsep\relax}}{not used (row set)} & flat, for E327 against the base model (registered descriptive reading, no interval printed; July computed it on the benchmark's test split, and it is not computed again here; label set not applicable (accuracy, byte-normalised); entry 2026-08-03i (second of two entries)) & -- &  \\
SciQ test & \multicolumn{4}{>{\raggedright\arraybackslash}p{\dimexpr 0.52\linewidth-2\tabcolsep\relax}}{not used (row set)} & $-0.0167$ $[-0.0260,\allowbreak -0.0080]$: excludes zero, for E327 against the base model, under byte-normalised scoring only; on raw accuracy no benchmark's interval did (registered descriptive reading; July computed it on the benchmark's test split, and it is not computed again here; mean of the bootstrap draws; 95\% interval of July's paired item bootstrap; label set not applicable (accuracy, byte-normalised); entry 2026-08-03i (second of two entries)) & -- &  \\
\midrule
Kullback--Leibler divergence from the base model & PLAA-vote with anchors (E332) & -- & -- & -- & $0.1186$: pooled over in-task and off-task text; the in-task part was saturated at 0.1934 to 0.1940 for every arm; on off-task text 0.042 to 0.046 per seed, a range that July printed for this arm and its warm start together (registered descriptive probe; kind of point not stated in the entry; label set not applicable (divergence); entry 2026-08-03i (second of two entries)) & -- & a \\
encoder trained on the full official training split, three seeds & R61 & -- & -- & -- & $0.5115$: Macro-F1 0.5119, 0.5131 and 0.5095; mean 0.5115; the first attempt of the second seed had failed and was repeated (August 2026 development number; kind of point not stated in the entry; holdout half of GoEmotions validation (dev-B), 2,715 rows; label set not stated in the entry; entry 2026-08-06b) & -- & c, d, e \\
\bottomrule
\end{longtable}}
\par\smallskip\noindent{\footnotesize Descriptive re-analysis (registered 2026-11-04). Dev-only. At least 274 of the July 2,000 training rows were later assigned, with their annotations, to a held-out evaluation set, and at most 127 share normalised text with the validation or test split; the June--August arms trained on all 2,000. The off-task panel and the quoted values are printed as context for the RL rows only. The points are observed mean differences in byte-normalised accuracy. July printed the mean of its bootstrap draws. Intervals are 95\% percentile intervals of 50,000 draws of July's paired item bootstrap, recomputed. It resamples items only and averages the seeds first, so training-seed variance is not included. ``July'' names the protocol of the earlier runs; the entries used here are dated from 2 July to 11 August 2026. Its verdicts stand here with the numbers, intervals and dates printed there; the words are a short rendering. They are kept as registered. ``None'' means that the protocol registered no verdict for the comparison. July's entries are named by date and letter. Those used here up to 2026-07-26 belong to its round-2 protocol, those from 2026-07-28 on to its round-3 protocol. A disagreement is a difference between the two readings in whether 0 is excluded, or exclusion on opposite sides; it is descriptive, unadjusted for multiplicity. PLAA is a reward that gives credit per label, relative to the other completions of the same prompt. PLAA-vote grades that credit by annotator counts. With anchors, the gold label set joins the group as an extra row whenever some gold label appears in none of the completions; PLAA-vote with anchors can add a second row, the gold set plus one label that fewer annotators chose. (a)~The PLAA-vote arms used annotator counts of the July training rows in their reward. They are reward shaping only, with no claim about minority judgments. (b)~Fixed-checkpoint interval: training-seed and warm-start variance not included. (c)~The validation split's holdout half had about 110 prior looks. (d)~An August 2026 dev number on the holdout half (2,715 rows). The encoder was trained on the full official train split, including rows later assigned to a held-out evaluation set, and its weights were not kept. (e)~R61s1: the local predictions file differs from the copy that 3 of its archive listings name (CRC32); where a number is computed from it, the local file counts.}
}{tab:rlx-context}{\textbf{Of the 15 intervals, 13 include zero and two lie below it.} Accuracy on the validation splits of three off-task multiple-choice benchmarks (for HellaSwag, 2,000 items of it), and earlier verdicts and values, quoted. Descriptive.}
\gentable{{\scriptsize\setlength{\tabcolsep}{2pt}
\begin{longtable}{>{\raggedright\arraybackslash}p{\dimexpr 0.25\linewidth-2\tabcolsep\relax}>{\raggedright\arraybackslash}p{\dimexpr 0.09\linewidth-2\tabcolsep\relax}>{\raggedright\arraybackslash}p{\dimexpr 0.19\linewidth-2\tabcolsep\relax}>{\raggedright\arraybackslash}p{\dimexpr 0.09\linewidth-2\tabcolsep\relax}>{\raggedright\arraybackslash}p{\dimexpr 0.19\linewidth-2\tabcolsep\relax}>{\raggedright\arraybackslash}p{\dimexpr 0.1\linewidth-2\tabcolsep\relax}>{\raggedright\arraybackslash}p{\dimexpr 0.09\linewidth-2\tabcolsep\relax}}
\toprule
\leavevmode\nobreak\hspace{0pt}Runs & \leavevmode\nobreak\hspace{0pt}$\Delta$Micro-F1 & \leavevmode\nobreak\hspace{0pt}95\% interval & \leavevmode\nobreak\hspace{0pt}$\Delta$Jaccard & \leavevmode\nobreak\hspace{0pt}95\% interval & \leavevmode\nobreak\hspace{0pt}Codes & \leavevmode\nobreak\hspace{0pt}Notes \\
\midrule
\endhead
\multicolumn{7}{>{\raggedright\arraybackslash}p{\dimexpr 1\linewidth-2\tabcolsep\relax}}{\textit{GRPO, Jaccard reward: GoEmotions validation, 5,426 rows}} \\*
Gemma-270M (E021 $-$ E004) & $+0.0210$ & $[+0.0048,\allowbreak +0.0397]$ & $+0.0200$ & $[+0.0088,\allowbreak +0.0280]$ & D1--D4 & a, b \\
Llama-1B (E022 $-$ E001) & $+0.0116$ & $[-0.0142,\allowbreak +0.0234]$ & $+0.0129$ & $[+0.0031,\allowbreak +0.0231]$ & D1--D4 & a, b \\
Llama-3B (E023 $-$ E007) & $-0.0008$ & $[-0.0244,\allowbreak +0.0065]$ & $+0.0017$ & $[-0.0083,\allowbreak +0.0111]$ & D1--D4 & a, b \\
Mistral-7B (E024 $-$ E010) & $+0.0026$ & $[-0.0111,\allowbreak +0.0108]$ & $+0.0037$ & $[-0.0047,\allowbreak +0.0112]$ & D1--D4 & a, b \\
\addlinespace
\multicolumn{7}{>{\raggedright\arraybackslash}p{\dimexpr 1\linewidth-2\tabcolsep\relax}}{\textit{GRPO, Jaccard reward: AAPD-style corpus (June build) validation, 500 rows}} \\*
Gemma-270M (E025 $-$ E005) & $+0.0340$ & $[-0.0054,\allowbreak +0.0813]$ & $+0.0383$ & $[-0.0112,\allowbreak +0.0680]$ & D1--D4 & b, c \\
Llama-1B (E026 $-$ E002) & $+0.0387$ & $[-0.0011,\allowbreak +0.0774]$ & $+0.0428$ & $[+0.0174,\allowbreak +0.0763]$ & D1--D4 & b, c \\
\bottomrule
\end{longtable}}
\par\smallskip\noindent{\footnotesize Descriptive re-analysis (registered 2026-11-04). Dev-only. Intervals are 95\% percentile intervals of 50,000 joint bootstrap draws over seeds, rows and labels. An arm with one seed has no seed stage. Nothing is adjusted for multiplicity, because the re-analysis decides nothing. At least 274 of the July 2,000 training rows were later assigned, with their annotations, to a held-out evaluation set, and at most 127 share normalised text with the validation or test split; the June--August arms trained on all 2,000. These are training rows of GoEmotions; the arms on the other corpora were trained on rows of their own corpus. Conditional on defective pipeline. D1: An SFT warm-up, or the SFT arm itself, was trained with a loss on the whole sequence, prompt included. D2: The run started before 2026-07-27, the date from which the GRPO seed reached the trainer. D3: The two arms do not share a recorded warm start at each seed. D4: The loss that ran was DAPO although the method was registered as GRPO, or the number of completions per prompt was not the registered one. D5: The method, as these runs used it, needs more than one prompt group per generation batch and so had no effect. D6: The prompts of online DPO had no begin-of-sequence token. none: No defect code applies. The comparison of E092 with E023 belongs to two registered groups, each with its own random stream, so the last digits of its two intervals may differ. Two judge models were used. The first graded E069, E110 to E112, E262 and E263, and the rollouts that E151 to E153 score again. The second graded E069g, E091 to E100, E211, E269 and E319. By the scripts of the earlier runs, its verdicts on GoEmotions rollouts also trained the scorers of E150 to E153, E190, E200 to E202, E212 and E258 and selected the data of E257. (a)~The validation split's holdout half had about 110 prior looks. (b)~Fixed-checkpoint interval: training-seed and warm-start variance not included. (c)~Overlap with the project-registered test not checked. (d)~E048: rows of the predictions file that repeat an id: 5426; the last row of each id is used, as in July's scoring. (e)~An arm of this row has several seeds from before 2026-07-27, when the GRPO seed did not reach the trainer, so their seed stage reflects warm-up variation only. (f)~A no-op at the realised topology, because the method, as these runs used it, needs more than one prompt group per generation batch. (g)~E123 is an exception: it did not rescale its weighted advantages, so its weight changed the size of the gradient. (h)~Few label clusters: the label stage resamples 11 labels, so the interval is descriptive. (i)~Few label clusters: the label stage resamples 9 labels, so the interval is descriptive. (j)~Points, SDs and some intervals computed before registration (power table).}
}{tab:rlx-comp}{\textbf{Two further metrics for every comparison.} Micro-F1 and example-based Jaccard of every comparison, by the ids of its runs; the tables above name the arms. Two pairs of ids stand twice: E069 against E022, for which Table~\ref{tab:rlx-f3} uses one seed of E022 and Table~\ref{tab:rlx-jgr} three, and E092 against E023, which is in both. Development data, descriptive.}
\gentable{{\footnotesize\setlength{\tabcolsep}{3pt}
\begin{longtable}{>{\raggedright\arraybackslash}p{\dimexpr 0.28\linewidth-2\tabcolsep\relax}>{\raggedright\arraybackslash}p{\dimexpr 0.12\linewidth-2\tabcolsep\relax}>{\raggedright\arraybackslash}p{\dimexpr 0.6\linewidth-2\tabcolsep\relax}}
\toprule
\leavevmode\nobreak\hspace{0pt}Run(s) & \leavevmode\nobreak\hspace{0pt}Group & \leavevmode\nobreak\hspace{0pt}Status \\
\midrule
\endhead
E029 & GRPO, Jaccard reward & no result (run did not complete) \\
E041 & GRPO, per-label reward & no result (run did not complete) \\
E053 & offline DPO & no result (run did not complete) \\
E071 & -- & no result (run did not complete) \\
ARC-Challenge test & multiple choice & not used (row set) \\
SciQ test & multiple choice & not used (row set) \\
R79 & screen, further cells & a registered training failure (constant cardinality) \\
E069, E069s1, E069s2 & judge rewards; judge-gain retention & The executed configurations of the three E069 runs spell the judge model's name differently from the source configuration; it is the same model. \\
R61s1 & encoder & R61s1: the local predictions file differs from the copy that 3 of its archive listings name (CRC32); where a number is computed from it, the local file counts. \\
\midrule
\multicolumn{3}{>{\raggedright\arraybackslash}p{\dimexpr 1\linewidth-2\tabcolsep\relax}}{The round-2 arms on two further corpora are not reported.} \\
\bottomrule
\end{longtable}}
}{tab:rlx-status}{\textbf{Runs without a number, and why.} E071 was a run with a learned reward model, which left only weights and a configuration. An id that ends in s1 or s2 names the run with seed 1 or 2. The table also names a stored file that differs from its archive copy, and configurations that differ from their source file.}
\gentable{{\footnotesize\setlength{\tabcolsep}{3pt}
\begin{longtable}{>{\raggedright\arraybackslash}p{\dimexpr 0.4\linewidth-2\tabcolsep\relax}>{\raggedright\arraybackslash}p{\dimexpr 0.2\linewidth-2\tabcolsep\relax}>{\raggedright\arraybackslash}p{\dimexpr 0.2\linewidth-2\tabcolsep\relax}>{\raggedright\arraybackslash}p{\dimexpr 0.2\linewidth-2\tabcolsep\relax}}
\toprule
\leavevmode\nobreak\hspace{0pt}Cell & \leavevmode\nobreak\hspace{0pt}$\Delta$Macro-F1 & \leavevmode\nobreak\hspace{0pt}Lower end & \leavevmode\nobreak\hspace{0pt}Upper end \\
\midrule
\endhead
\multicolumn{4}{>{\raggedright\arraybackslash}p{\dimexpr 1\linewidth-2\tabcolsep\relax}}{\textit{GoEmotions validation, 5,426 rows}} \\*
Gemma-270M (E021 $-$ E004)\textsuperscript{a, b} & $+0.0036$ & $-0.0132$ & $+0.0173$ \\
Llama-1B (E022 $-$ E001)\textsuperscript{a, b} & $-0.0016$ & $-0.0216$ & $+0.0207$ \\
Llama-3B (E023 $-$ E007)\textsuperscript{a, b} & $-0.0137$ & $-0.0304$ & $+0.0044$ \\
Mistral-7B (E024 $-$ E010)\textsuperscript{a, b} & $-0.0029$ & $-0.0238$ & $+0.0213$ \\
\addlinespace
\multicolumn{4}{>{\raggedright\arraybackslash}p{\dimexpr 1\linewidth-2\tabcolsep\relax}}{\textit{AAPD-style corpus (June build) validation, 500 rows}} \\*
Gemma-270M (E025 $-$ E005)\textsuperscript{b, c} & $+0.0085$ & $-0.0031$ & $+0.0278$ \\
Llama-1B (E026 $-$ E002)\textsuperscript{b, c} & $+0.0098$ & $-0.0184$ & $+0.0405$ \\
Llama-3B (E027 $-$ E008)\textsuperscript{b, c} & $-0.0131$ & $-0.0504$ & $+0.0180$ \\
Mistral-7B (E028 $-$ E011)\textsuperscript{b, c} & $+0.0047$ & $-0.0416$ & $+0.0496$ \\
\addlinespace
\multicolumn{4}{>{\raggedright\arraybackslash}p{\dimexpr 1\linewidth-2\tabcolsep\relax}}{\textit{first 1,000 rows of EUR-Lex validation}} \\*
Llama-1B (E030 $-$ E003)\textsuperscript{b} & $+0.0204$ & $-0.00001$ & $+0.0412$ \\
Llama-3B (E031 $-$ E009)\textsuperscript{b} & $+0.0010$ & $-0.0190$ & $+0.0192$ \\
Mistral-7B (E032 $-$ E012)\textsuperscript{b} & $+0.0296$ & $+0.0051$ & $+0.0544$ \\
\midrule
random-effects mean over 11 cells & $+0.0040$ & $-0.0043$ & $+0.0123$ \\
\bottomrule
\end{longtable}}
\par\smallskip\noindent{\footnotesize Descriptive re-analysis (registered 2026-11-04). Dev-only. Intervals are 95\% percentile intervals of 50,000 joint bootstrap draws over seeds, rows and labels. An arm with one seed has no seed stage. Nothing is adjusted for multiplicity, because the re-analysis decides nothing. At least 274 of the July 2,000 training rows were later assigned, with their annotations, to a held-out evaluation set, and at most 127 share normalised text with the validation or test split; the June--August arms trained on all 2,000. These are training rows of GoEmotions; the arms on the other corpora were trained on rows of their own corpus. Conditional on defective pipeline. D1: An SFT warm-up, or the SFT arm itself, was trained with a loss on the whole sequence, prompt included. D2: The run started before 2026-07-27, the date from which the GRPO seed reached the trainer. D3: The two arms do not share a recorded warm start at each seed. D4: The loss that ran was DAPO although the method was registered as GRPO, or the number of completions per prompt was not the registered one. The pooled mean is the average difference between GRPO with the Jaccard reward and SFT over these 11 combinations of model and corpus (DerSimonian--Laird between-cell variance; Hartung--Knapp--Sidik--Jonkman interval with 10 degrees of freedom). The variances within cells count row and label noise more than once, which biases the between-cell variance down. They leave out training-seed and warm-start variance, which the between-cell variance absorbs. The interval uses the observed spread between cells. Cells of one corpus share their evaluation rows and are not independent. (a)~The validation split's holdout half had about 110 prior looks. (b)~Fixed-checkpoint interval: training-seed and warm-start variance not included. (c)~Overlap with the project-registered test not checked.}
}{tab:rlx-pool-data}{\textbf{The eleven differences and their pooled mean, as numbers.} The values behind Figure~\ref{fig:rlx-pool}. All eleven rows carry the codes D1 to D4.}
\gentable{{\scriptsize\setlength{\tabcolsep}{2pt}
\begin{longtable}{>{\raggedright\arraybackslash}p{\dimexpr 0.28\linewidth-2\tabcolsep\relax}>{\raggedright\arraybackslash}p{\dimexpr 0.09\linewidth-2\tabcolsep\relax}>{\raggedright\arraybackslash}p{\dimexpr 0.09\linewidth-2\tabcolsep\relax}>{\raggedright\arraybackslash}p{\dimexpr 0.09\linewidth-2\tabcolsep\relax}>{\raggedright\arraybackslash}p{\dimexpr 0.09\linewidth-2\tabcolsep\relax}>{\raggedright\arraybackslash}p{\dimexpr 0.09\linewidth-2\tabcolsep\relax}>{\raggedright\arraybackslash}p{\dimexpr 0.09\linewidth-2\tabcolsep\relax}>{\raggedright\arraybackslash}p{\dimexpr 0.11\linewidth-2\tabcolsep\relax}>{\raggedright\arraybackslash}p{\dimexpr 0.07\linewidth-2\tabcolsep\relax}}
\toprule
\leavevmode\nobreak\hspace{0pt}Comparison & \leavevmode\nobreak\hspace{0pt}$\Delta$Macro-F1 & \leavevmode\nobreak\hspace{0pt}Lower end & \leavevmode\nobreak\hspace{0pt}Upper end & \leavevmode\nobreak\hspace{0pt}July's point & \leavevmode\nobreak\hspace{0pt}July's lower end & \leavevmode\nobreak\hspace{0pt}July's upper end & \leavevmode\nobreak\hspace{0pt}July's row set & \leavevmode\nobreak\hspace{0pt}Codes \\
\midrule
\endhead
\multicolumn{9}{>{\raggedright\arraybackslash}p{\dimexpr 1\linewidth-2\tabcolsep\relax}}{\textit{GoEmotions validation, 5,426 rows}} \\*
GRPO, Jaccard reward, from E301 (E303) $-$ continued SFT, 4 epochs in all (E302)\textsuperscript{a} & $-0.0716$ & $-0.1136$ & $-0.0341$ & $-0.072$ & $-0.088$ & $-0.055$ & GoEmotions validation, 5,426 rows & D1, D3, D4 \\
GRPO, judge reward (second judge), from E302 (E319) $-$ continued SFT, 6 epochs in all (E320)\textsuperscript{a} & $-0.0190$ & $-0.0423$ & $+0.0028$ & $-0.0190$ & $-0.0369$ & $-0.0011$ & GoEmotions validation, 5,426 rows & D1, D4 \\
PLAA with anchors (E324) $-$ continued SFT, 6 epochs in all (E328)\textsuperscript{a, b, c} & $-0.0151$ & $-0.0340$ & $+0.0013$ & $-0.0151$ & $-0.0201$ & $-0.0101$ & GoEmotions validation, 5,426 rows & none \\
PLAA with anchors (E324) $-$ SFT, 4 epochs (E327)\textsuperscript{a, b} & $-0.0017$ & $-0.0111$ & $+0.0102$ & $-0.0017$ & $-0.0127$ & $+0.0092$ & GoEmotions validation, 5,426 rows & none \\
PLAA-vote with anchors (E332) $-$ continued SFT, 6 epochs in all (E328)\textsuperscript{a, b, c} & $-0.0137$ & $-0.0324$ & $+0.0029$ & $-0.0137$ & $-0.0229$ & $-0.0045$ & GoEmotions validation, 5,426 rows & none \\
PLAA-vote with anchors (E332) $-$ SFT, 4 epochs (E327)\textsuperscript{a, b} & $-0.0004$ & $-0.0072$ & $+0.0095$ & $-0.0004$ & $-0.0088$ & $+0.0081$ & GoEmotions validation, 5,426 rows & none \\
PLAA-vote with anchors, learning rate 1e-4, $\beta$ 0 (R74) $-$ continued SFT, 6 epochs in all (E328)\textsuperscript{a, b} & $+0.0186$ & $-0.0068$ & $+0.0507$ & $+0.0187$ & $-0.0046$ & $+0.0491$ & GoEmotions validation, 5,426 rows & none \\
\bottomrule
\end{longtable}}
\par\smallskip\noindent{\footnotesize Descriptive re-analysis (registered 2026-11-04). Dev-only. Intervals are 95\% percentile intervals of 50,000 joint bootstrap draws over seeds, rows and labels. An arm with one seed has no seed stage. Nothing is adjusted for multiplicity, because the re-analysis decides nothing. At least 274 of the July 2,000 training rows were later assigned, with their annotations, to a held-out evaluation set, and at most 127 share normalised text with the validation or test split; the June--August arms trained on all 2,000. Conditional on defective pipeline. D1: An SFT warm-up, or the SFT arm itself, was trained with a loss on the whole sequence, prompt included. D3: The two arms do not share a recorded warm start at each seed. D4: The loss that ran was DAPO although the method was registered as GRPO, or the number of completions per prompt was not the registered one. none: No defect code applies. ``July'' names the protocol of the earlier runs; the entries used here are dated from 2 July to 11 August 2026. July's intervals are t-intervals over the three paired seed differences. The two comparisons of R74 are the exception: theirs come from July's pooled bootstrap over rows and labels, and both were provisional readings that July replaced on the same day by readings on the holdout half of the rows. PLAA is a reward that gives credit per label, relative to the other completions of the same prompt. PLAA-vote grades that credit by annotator counts. With anchors, the gold label set joins the group as an extra row whenever some gold label appears in none of the completions; PLAA-vote with anchors can add a second row, the gold set plus one label that fewer annotators chose. The PLAA-vote arms used annotator counts of the July training rows in their reward. They are reward shaping only, with no claim about minority judgments. (a)~The validation split's holdout half had about 110 prior looks. (b)~Points, SDs and some intervals computed before registration (power table). (c)~A deviation from the three-member Holm family registered in July.}
}{tab:rlx-forest-data}{\textbf{The eight comparisons with an earlier interval, as numbers.} The values behind Figure~\ref{fig:rlx-forest}, with the earlier record's own intervals.}

\section{Two methods added after the results were known}
\label{app:distill}

\paragraph{What was added, and when.}
On 26 December 2026, when all results of this study were known and the first version of this paper was nearly complete, we added two methods that
the study had not registered: on-policy distillation and on-policy self-distillation. A registration text of their own fixed the recipes, the rule for the
learning rate, the scores to report and a time limit for starting runs. That limit, 16:20 UTC on 27 December 2026, passed without a run, because we were
not given a cloud machine. The text did not cover this case: its only clause on a later limit was for a method that had been started and not completed. Later
that day, still before the first run, a note therefore set a new limit, 31 January 2027, with a new rule for missing runs, and moved the report to this
version. It also withdrew one statement that the text made about the cited papers; nothing in the plan rests on that statement. The methods, their settings and the scoring stayed as they
were. The first version, completed on 27 December 2026, does not mention this plan.

The hashes of the text and of the note are on lists that were timestamped before the first run. The text and the note are public in the registration
repository (folder \texttt{addon}), with the hashes of the code's archive and of the list of its files; the code itself is in the code repository
(see ``Availability''). Both methods are exploratory: they belong to no registered family, decide nothing, and support no statement outside this appendix and its summary in
Section~\ref{sec:breadth}.

\paragraph{The two methods.}
In both, the model being trained, the student (Qwen3-1.7B, on GoEmotions), answers each training prompt itself. At every token of that answer,
the student's next-token distribution is then moved towards that of a teacher that reads the same answer. No reward is used. In on-policy
distillation~\citep{agarwal2024onpolicy,gu2024minillm}, the teacher is a larger trained model, which reads the same prompt as the student: here Qwen3-4B after its own matched SFT at the
same seed (two further epochs after its warm start; the matched SFT arm of Qwen3-1.7B has four). In on-policy
self-distillation~\citep{zhao2026selfdistilled,shenfeld2026selfdistillation,hubotter2026reinforcement}, the teacher is the model itself with more
information in its prompt: here a frozen copy of the warm start that also reads the correct label set.

The first method minimises the reverse KL divergence, KL(student\,$\|$\,teacher), a standard form of on-policy
distillation~\citep{li2026rethinking}. The second minimises the forward one, KL(teacher\,$\|$\,student), which Zhao et al.\ adopt after
comparing three divergences on one mathematics test~\citep{zhao2026selfdistilled}. They also clip large terms of this loss to keep training
stable; we do not. Both divergences are our choices: the opposite directions and
the Jensen--Shannon divergence are in use too~\citep{agarwal2024onpolicy,hubotter2026reinforcement}, and Gu et al.\ consider the forward direction,
which our first method does not use, suitable for text classification~\citep{gu2024minillm}. Because the two arms differ in teacher and divergence at once, we do not compare them with
each other.

Both students start from the warm start of their seed, train on the same 2,016 rows as GSPO and matched SFT, and make two passes over them with
8 prompts per update. That is 504 updates, as many as GSPO makes in its two passes. Matched SFT also makes 504 updates, in four passes with
twice as many rows per update. Each prompt gets one fresh answer per pass, sampled at temperature~1 with at most 64 new tokens, and the divergence covers the whole
vocabulary. Apart from the learning rate, the optimizer settings are those of GSPO. Both methods run in the on-policy distillation trainer of
TRL~1.9.2~\citep{vonwerra2020trl}, which we changed so that the teacher can read a prompt of its own. As in the study, every pinned setting is asserted against
the live trainer before training.

\paragraph{What was chosen, and how.}
The learning rate was the only setting tuned on development data: for each method at seed~0, by one-pass runs (the checks) that were scored
only on dev-A, the half of the validation split on which the study tuned. The registered rule: three rates are checked, and the one with the highest score
among the checks that have not diverged is used; if that is the smallest or the largest of the three, the next rate beyond it (half or twice as
large) is checked too, and the choice is made again among all four (Table~\ref{tab:distill}). A check has diverged if its Macro-F1 is more than 0.05 below the warm start's, if it predicts fewer than 0.5 or more than 4 labels per text on
average, or if its loss or its gradient is no longer a finite number.

For self-distillation, three wordings that show the teacher the correct labels were fixed beforehand, in this order: the prompts of Zhao et
al.~\citep{zhao2026selfdistilled} and Shenfeld et al.~\citep{shenfeld2026selfdistillation}, each without its closing words
(``Answer:'' and a request for a thinking process, respectively), and a plain sentence.
A run uses the first one with which the frozen teacher, answering greedily, names exactly the correct label set for at least 90\% of the first
256 training rows or, if none does, the one with the highest share.
At every seed, all three wordings reached 90\%, so the first of them, that of Zhao et al., was used in every run
(Table~\ref{tab:distill}, bottom).
The learning-rate checks, all at seed 0, gave the same shares as the two-pass run at that seed.

\paragraph{Development data only.}
The study's registration allows a test score only for adapters (trained models) on a list that was frozen before the test set was opened. The
adapters of these two methods are not on it. We therefore score them on dev-B, the 2,715 validation rows that the study used for selection,
with the study's own evaluation, and compare them there with the study's own arms, whose answers to these rows were stored. Dev-B is not a fresh split: our own
earlier runs had consulted it about 110 times (Section~\ref{sec:earlier}), and the study chose its policy-gradient method (GSPO) and the length of matched
SFT on it, at seed~0. GSPO and matched SFT are shown at seeds 1
to 3, which had no part in that choice, but the rows are the same, so their scores can still be slightly too high. The two added methods
have seeds 0 to 2; their learning rate is tuned at seed~0, on dev-A. Table~\ref{tab:gen-dev} gives the study's other development scores.

\begin{figure}[!htb]
\centering
\definecolor{figink}{HTML}{191919}%
\definecolor{figsoft}{HTML}{666666}%
\definecolor{figpale}{HTML}{9C9C9C}%
\definecolor{figgrid}{HTML}{E1E1E1}%
\definecolor{figband}{HTML}{ECECEC}%
\definecolor{figrl}{HTML}{1757AC}%
\definecolor{figrlpale}{HTML}{84B9F3}%
\definecolor{figsft}{HTML}{F47230}%
\definecolor{figenc}{HTML}{00B894}%
\begin{tikzpicture}
\node[anchor=base west,inner sep=0pt,align=left,font=\small\sffamily\bfseries,text=figink] at (0.000,4.310) {a};
\node[anchor=base west,inner sep=0pt,align=left,font=\footnotesize\sffamily\bfseries,text=figink] at (0.380,4.310) {Macro-F1 on dev-B (each mark is one run)};
\draw[figgrid,line width=0.4pt] (4.100,0.350) -- (4.100,3.970);
\node[anchor=north,inner sep=0pt,align=left,font=\scriptsize\sffamily,text=figsoft] at (4.100,0.220) {0.40};
\draw[figgrid,line width=0.4pt] (5.112,0.350) -- (5.112,3.970);
\node[anchor=north,inner sep=0pt,align=left,font=\scriptsize\sffamily,text=figsoft] at (5.112,0.220) {0.42};
\draw[figgrid,line width=0.4pt] (6.125,0.350) -- (6.125,3.970);
\node[anchor=north,inner sep=0pt,align=left,font=\scriptsize\sffamily,text=figsoft] at (6.125,0.220) {0.44};
\draw[figgrid,line width=0.4pt] (7.138,0.350) -- (7.138,3.970);
\node[anchor=north,inner sep=0pt,align=left,font=\scriptsize\sffamily,text=figsoft] at (7.138,0.220) {0.46};
\draw[figgrid,line width=0.4pt] (8.150,0.350) -- (8.150,3.970);
\node[anchor=north,inner sep=0pt,align=left,font=\scriptsize\sffamily,text=figsoft] at (8.150,0.220) {0.48};
\node[anchor=west,inner sep=0pt,align=left,font=\scriptsize\sffamily,text=figink] at (0.000,3.650) {warm start};
\draw[figsoft,line width=1.3pt] (6.493,3.360) -- (6.493,3.940);
\fill[white] (5.723,3.917) -- (5.833,3.780) -- (5.723,3.644) -- (5.613,3.780) -- cycle;
\filldraw[draw=figink,fill=figink,line width=0.8pt,line join=round] (5.723,3.878) -- (5.802,3.780) -- (5.723,3.683) -- (5.644,3.780) -- cycle;
\fill[white] (7.351,3.787) -- (7.461,3.650) -- (7.351,3.514) -- (7.241,3.650) -- cycle;
\filldraw[draw=figink,fill=figink,line width=0.8pt,line join=round] (7.351,3.748) -- (7.430,3.650) -- (7.351,3.553) -- (7.272,3.650) -- cycle;
\fill[white] (6.405,3.657) -- (6.516,3.520) -- (6.405,3.384) -- (6.295,3.520) -- cycle;
\filldraw[draw=figink,fill=figink,line width=0.8pt,line join=round] (6.405,3.618) -- (6.484,3.520) -- (6.405,3.423) -- (6.327,3.520) -- cycle;
\node[anchor=west,inner sep=0pt,align=left,font=\scriptsize\sffamily,text=figink] at (0.000,2.970) {matched SFT};
\draw[figsoft,line width=1.3pt] (5.995,2.680) -- (5.995,3.260);
\fill[white] (6.476,3.007) rectangle (6.663,3.193);
\filldraw[draw=figsft,fill=figsft,line width=0.8pt,line join=round] (6.502,3.033) rectangle (6.636,3.167);
\fill[white] (5.576,2.877) rectangle (5.763,3.063);
\filldraw[draw=figsft,fill=figsft,line width=0.8pt,line join=round] (5.603,2.903) rectangle (5.736,3.037);
\fill[white] (5.653,2.747) rectangle (5.840,2.933);
\filldraw[draw=figsft,fill=figsft,line width=0.8pt,line join=round] (5.680,2.773) rectangle (5.813,2.907);
\node[anchor=west,inner sep=0pt,align=left,font=\scriptsize\sffamily,text=figink] at (0.000,2.290) {RL (GSPO)};
\draw[figsoft,line width=1.3pt] (4.970,2.000) -- (4.970,2.580);
\fill[white] (5.264,2.420) circle (0.105);
\filldraw[draw=figrl,fill=figrl,line width=0.8pt,line join=round] (5.264,2.420) circle (0.075);
\fill[white] (4.621,2.290) circle (0.105);
\filldraw[draw=figrl,fill=figrl,line width=0.8pt,line join=round] (4.621,2.290) circle (0.075);
\fill[white] (5.026,2.160) circle (0.105);
\filldraw[draw=figrl,fill=figrl,line width=0.8pt,line join=round] (5.026,2.160) circle (0.075);
\node[anchor=west,inner sep=0pt,align=left,font=\scriptsize\sffamily\bfseries,text=figink] at (0.000,1.430) {on-policy distillation};
\draw[figsoft,line width=1.3pt] (4.756,1.140) -- (4.756,1.720);
\fill[white] (4.656,1.560) circle (0.105);
\filldraw[draw=figink,fill=figink,line width=0.8pt,line join=round] (4.656,1.560) circle (0.075);
\fill[white] (5.284,1.430) circle (0.105);
\filldraw[draw=figink,fill=figink,line width=0.8pt,line join=round] (5.284,1.430) circle (0.075);
\fill[white] (4.327,1.300) circle (0.105);
\filldraw[draw=figink,fill=figink,line width=0.8pt,line join=round] (4.327,1.300) circle (0.075);
\node[anchor=west,inner sep=0pt,align=left,font=\scriptsize\sffamily\bfseries,text=figink] at (0.000,0.750) {on-policy self-distillation};
\draw[figsoft,line width=1.3pt] (5.653,0.460) -- (5.653,1.040);
\fill[white] (5.630,0.880) circle (0.105);
\filldraw[draw=figink,fill=figink,line width=0.8pt,line join=round] (5.630,0.880) circle (0.075);
\fill[white] (6.164,0.750) circle (0.105);
\filldraw[draw=figink,fill=figink,line width=0.8pt,line join=round] (6.164,0.750) circle (0.075);
\fill[white] (5.166,0.620) circle (0.105);
\filldraw[draw=figink,fill=figink,line width=0.8pt,line join=round] (5.166,0.620) circle (0.075);
\node[anchor=north,inner sep=0pt,align=left,font=\scriptsize\sffamily,text=figsoft] at (6.125,-0.200) {Macro-F1 (the axis starts at 0.40)};
\node[anchor=base west,inner sep=0pt,align=left,font=\small\sffamily\bfseries,text=figink] at (8.850,4.310) {b};
\node[anchor=base west,inner sep=0pt,align=left,font=\footnotesize\sffamily\bfseries,text=figink] at (9.230,4.310) {Differences, with 95\% intervals};
\fill[figband] (14.100,2.550) rectangle (15.500,3.670);
\draw[figpale,line width=0.5pt] (12.000,2.550) -- (12.000,2.480);
\draw[figpale,line width=0.5pt] (13.400,2.550) -- (13.400,2.480);
\draw[figpale,line width=0.5pt] (14.800,2.550) -- (14.800,2.480);
\draw[figpale,line width=0.5pt] (16.200,2.550) -- (16.200,2.480);
\draw[figsft,line width=1.3pt] (14.800,2.550) -- (14.800,3.670);
\node[anchor=south,inner sep=0pt,align=left,font=\scriptsize\sffamily,text=figink] at (14.800,3.750) {minus matched SFT};
\node[anchor=west,inner sep=0pt,align=left,font=\scriptsize\sffamily,text=figink] at (8.850,3.370) {on-policy distillation};
\draw[figpale,line width=3.6pt] (12.662,3.370) -- (15.171,3.370);
\draw[figink,line width=1.1pt,dash pattern=on 2.5587pt off 1.5352pt] (12.747,3.370) -- (15.139,3.370);
\fill[white] (13.943,3.370) circle (0.135);
\filldraw[draw=figink,fill=white,line width=0.8pt,line join=round] (13.943,3.370) circle (0.086);
\node[anchor=west,inner sep=0pt,align=left,font=\scriptsize\sffamily,text=figink] at (8.850,2.850) {on-policy self-distillation};
\draw[figink,line width=1.2pt] (13.129,2.850) -- (16.112,2.850);
\fill[white] (14.564,2.850) circle (0.135);
\filldraw[draw=figink,fill=white,line width=0.8pt,line join=round] (14.564,2.850) circle (0.086);
\fill[figband] (14.100,0.350) rectangle (15.500,1.470);
\draw[figpale,line width=0.5pt] (12.000,0.350) -- (12.000,0.280);
\node[anchor=north,inner sep=0pt,align=left,font=\scriptsize\sffamily,text=figsoft] at (12.000,0.220) {$-$0.08};
\draw[figpale,line width=0.5pt] (13.400,0.350) -- (13.400,0.280);
\node[anchor=north,inner sep=0pt,align=left,font=\scriptsize\sffamily,text=figsoft] at (13.400,0.220) {$-$0.04};
\draw[figpale,line width=0.5pt] (14.800,0.350) -- (14.800,0.280);
\node[anchor=north,inner sep=0pt,align=left,font=\scriptsize\sffamily,text=figsoft] at (14.800,0.220) {0};
\draw[figpale,line width=0.5pt] (16.200,0.350) -- (16.200,0.280);
\node[anchor=north,inner sep=0pt,align=left,font=\scriptsize\sffamily,text=figsoft] at (16.200,0.220) {+0.04};
\draw[figink,line width=1.3pt] (14.800,0.350) -- (14.800,1.470);
\node[anchor=south,inner sep=0pt,align=left,font=\scriptsize\sffamily,text=figink] at (14.800,1.550) {minus warm start};
\node[anchor=west,inner sep=0pt,align=left,font=\scriptsize\sffamily,text=figink] at (8.850,1.170) {on-policy distillation};
\draw[figink,line width=1.2pt] (12.113,1.170) -- (14.924,1.170);
\fill[white] (13.599,1.170) circle (0.135);
\filldraw[draw=figink,fill=white,line width=0.8pt,line join=round] (13.599,1.170) circle (0.086);
\node[anchor=west,inner sep=0pt,align=left,font=\scriptsize\sffamily,text=figink] at (8.850,0.650) {on-policy self-distillation};
\draw[figink,line width=1.2pt] (12.793,0.650) -- (15.565,0.650);
\fill[white] (14.219,0.650) circle (0.135);
\filldraw[draw=figink,fill=white,line width=0.8pt,line join=round] (14.219,0.650) circle (0.086);
\node[anchor=north,inner sep=0pt,align=left,font=\scriptsize\sffamily,text=figsoft] at (14.100,-0.200) {difference in Macro-F1};
\end{tikzpicture}%
\caption{\textbf{Two distillation methods, added after the results, beside the study's arms on development data.} (a)~Runs (marks) and
means (bars) of Qwen3-1.7B on GoEmotions dev-B; matched SFT and GSPO have seeds 1--3, the others 0--2. (b)~Each method minus the
arm named above its group (zero line), with 95\% bootstrap intervals over seeds, rows and labels; where the seeds dominate,
these are too narrow (dark grey); the dashed 95\% $t$-interval over the seeds alone is narrower still. Band: $\pm0.02$, the smallest effect of interest;
all exploratory, GSPO for orientation only.}
\label{fig:distill}
\end{figure}
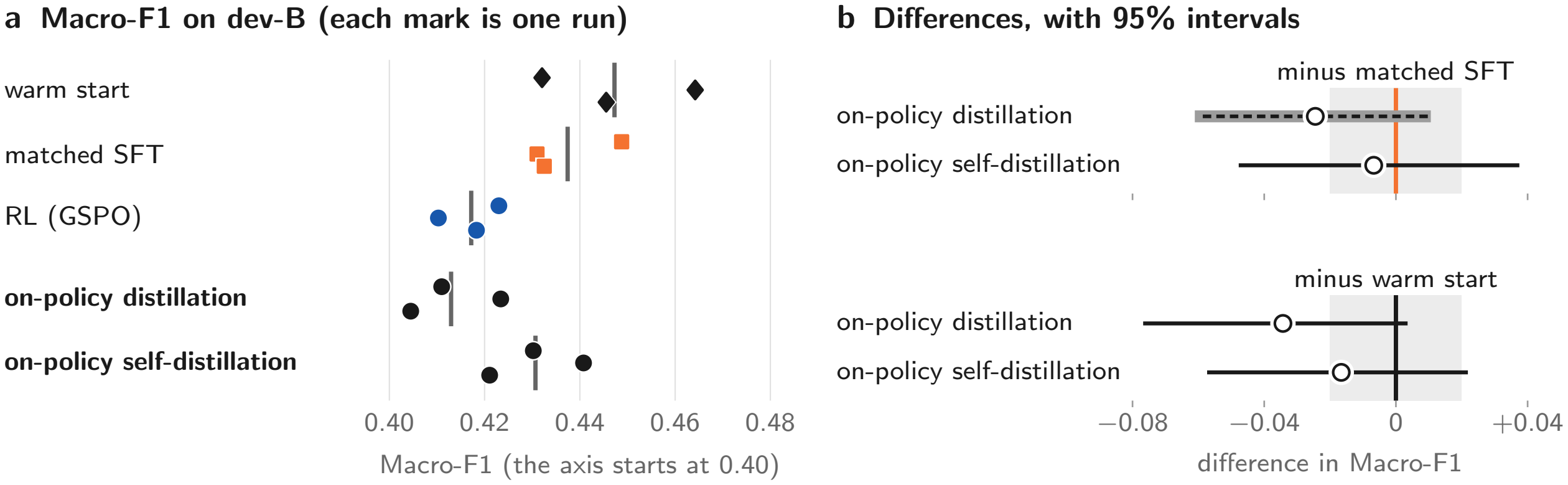

\paragraph{Results.}
On dev-B, on-policy distillation has a mean Macro-F1 of 0.413, a difference of $-0.0245$ from matched SFT
(95\% bootstrap interval over seeds, rows and labels [$-0.0611$, $+0.0106$]) and of $-0.0343$ from the warm start ([$-0.0768$, $+0.0036$]).
On-policy self-distillation has a mean Macro-F1 of 0.431, a difference of $-0.0067$ from matched SFT
(95\% bootstrap interval [$-0.0478$, $+0.0375$]) and of $-0.0166$ from the warm start ([$-0.0573$, $+0.0219$]). The difference of on-policy distillation from matched SFT is seed-dominated (more than half of the bootstrap variance comes from the seeds), so its interval is too narrow.
Over the seeds alone, without the uncertainty from rows and labels, the 95\% $t$-interval of on-policy distillation against
the warm start lies below zero ([$-0.0628$, $-0.0058$]); the other three include zero.
All four have two degrees of freedom, by the study's rule (Section~\ref{sec:design}); with four, as is usual for two separate groups of three runs, the interval of
on-policy distillation against matched SFT would lie below zero too.
Table~\ref{tab:distill} gives every complete run, both intervals (bootstrap, and $t$ over the seeds alone) and the seed shares;
Figure~\ref{fig:distill} draws the runs of both methods and the differences. No interval is corrected for the number of comparisons, and none of these
differences gets a registered reading (``positive'', ``negative'' or ``no detectable gain''), whether its interval includes zero or not. The two methods are not
compared with each other. GSPO is shown for orientation only. It enters none of these differences, and the study's own arms are
not compared with each other here: that is done on the test split, where GSPO against matched SFT is seed-dominated and undecided
(Section~\ref{sec:results}). Every run that was started is complete, each at its first attempt: four learning-rate checks and three main runs of each method, all made on 28 December 2026 on one cloud machine with an NVIDIA RTX PRO 6000 GPU.

\begin{table}[!htb]
\centering
\caption{\textbf{The two added methods beside the study's arms, run by run, on development data.} From top to bottom: Macro-F1 on dev-B of GoEmotions
(student: Qwen3-1.7B); differences, with 95\% intervals over seeds, rows and labels (bootstrap) and over the seeds alone ($t$); learning-rate
checks on dev-A; how often each teacher names exactly the correct label set, the self-distillation teacher also when shown it. All entries are exploratory, GSPO for orientation only. Differences from matched SFT are
unpaired (seeds 0--2 against 1--3), those from the warm start paired by seed.}
\label{tab:distill}
\smallskip
\footnotesize\setlength{\tabcolsep}{4pt}\setlength{\medskipamount}{2pt}
\begin{tabular}{@{}llll@{}}
\toprule
Macro-F1 on dev-B & Seeds & Each run & Mean \\
\midrule
warm start & 0--2 & 0.432, 0.464, 0.446 & 0.447 \\
matched SFT (+4 epochs) & 1--3 & 0.449, 0.431, 0.433 & 0.437 \\
GSPO & 1--3 & 0.423, 0.410, 0.418 & 0.417 \\
teacher of on-policy distillation (Qwen3-4B, matched SFT: +2 epochs) & 0--2 & 0.441, 0.443, 0.437 & 0.440 \\
on-policy distillation & 0--2 & 0.411, 0.423, 0.404 & 0.413 \\
on-policy self-distillation & 0--2 & 0.430, 0.441, 0.421 & 0.431 \\
\bottomrule
\end{tabular}
\par\medskip
\begin{tabular}{@{}lrlllr@{}}
\toprule
Difference in Macro-F1 on dev-B & Value & Bootstrap, 95\% & $t$-interval, 95\% & Paired & Seed share \\
\midrule
on-policy distillation $-$ matched SFT$^\dagger$ & $-0.0245$ & [$-0.0611$, $+0.0106$] & [$-0.0587$, $+0.0097$] & no & 0.59 \\
on-policy self-distillation $-$ matched SFT & $-0.0067$ & [$-0.0478$, $+0.0375$] & [$-0.0414$, $+0.0279$] & no & 0.43 \\
on-policy distillation $-$ warm start & $-0.0343$ & [$-0.0768$, $+0.0036$] & [$-0.0628$, $-0.0058$] & yes & 0.48 \\
on-policy self-distillation $-$ warm start & $-0.0166$ & [$-0.0573$, $+0.0219$] & [$-0.0484$, $+0.0152$] & yes & 0.44 \\
\bottomrule
\end{tabular}
\par\medskip
\begin{tabular}{@{}lcccc@{}}
\toprule
Learning-rate checks: Macro-F1 on dev-A, mean training loss & \multicolumn{4}{c}{Learning rate} \\
(seed 0, one pass; chosen rate in bold; warm start: 0.460) & $5\cdot10^{-5}$ & $10^{-4}$ & $2\cdot10^{-4}$ & $4\cdot10^{-4}$ \\
\midrule
on-policy distillation & 0.450 & 0.454 & \textbf{0.455} & 0.338$^\ddagger$ \\
on-policy self-distillation & 0.452 & 0.442 & \textbf{0.455} & 0.370$^\ddagger$ \\
mean training loss, on-policy distillation & 0.105 & 0.133 & 0.251 & 0.553 \\
mean training loss, on-policy self-distillation & 0.029 & 0.040 & 0.062 & 0.125 \\
\bottomrule
\end{tabular}
\par\medskip
\begin{tabular}{@{}lrrr@{}}
\toprule
Exactly correct label sets, \% of the first 256 training rows & Seed 0 & Seed 1 & Seed 2 \\
(greedy answers; both teachers were trained on these rows; wording used in bold) & & & \\
\midrule
teacher of on-policy distillation (Qwen3-4B), correct labels not shown & 97.3 & 98.0 & 97.3 \\
teacher of self-distillation (warm start), correct labels not shown & 91.4 & 87.9 & 89.1 \\
\quad shown the correct labels, wording of Zhao et al. & \textbf{95.7} & \textbf{95.7} & \textbf{95.7} \\
\quad shown the correct labels, wording of Shenfeld et al. & 94.1 & 93.4 & 95.3 \\
\quad shown the correct labels, plain sentence & 95.3 & 97.7 & 97.7 \\
\bottomrule
\end{tabular}
\par\smallskip\begin{minipage}{\linewidth}$^\dagger$~Seed-dominated: more than half of the bootstrap variance comes from the seeds (seed share above 0.5), so the bootstrap interval is too narrow; the $t$-interval, with two degrees of freedom in every row, leaves out rows and labels and can be narrower still.
$^\ddagger$~This check diverged: it scored more than 0.05 below the warm start.\end{minipage}%

\end{table}

\paragraph{What these runs cannot show.}
Three seeds of one recipe per method, on one model and one corpus, show little. The teacher of on-policy distillation is hardly ahead of
the smaller model. On the test split the teacher's mean Macro-F1 is \rlnum{arm.GE/T31/bar.macro_f1_gold_present}, against
\rlnum{arm.GE/bar4/P1.macro_f1_gold_present} for the smaller model after matched SFT (exploratory; Table~\ref{tab:gen-arms-ge}), a difference
below the smallest effect of interest. On dev-B the means are 0.440 for the teacher, 0.437 for matched SFT and 0.447 for the
warm start. A student that copied this teacher perfectly would thus, on average, end below its own starting point there. The teacher was also trained on
the same rows as its student. We knew all this before the first run, and the registration text says so. According to Li et al., who tested mathematics only, a teacher that shares data and recipe with its student has
``little transferable signal''~\citep{li2026rethinking}; in summarisation, translation, arithmetic reasoning and instruction following,
larger teachers fine-tuned on their student's training data have still improved the student~\citep{agarwal2024onpolicy,gu2024minillm}.

The self-distillation teacher sees only the correct labels, not a worked solution. As long as it copies them and the sampled answer is right so
far, it predicts the next token of the correct answer, and the method is then close to supervised training on the correct labels. It
departs from supervised training after the student's own mistakes and where the teacher is unsure. The teacher is frozen, as in Zhao et al.; two other
papers report higher scores when the teacher's weights slowly follow the student's~\citep{shenfeld2026selfdistillation,hubotter2026reinforcement}. None of the distillation papers cited in this appendix reports results on
multi-label classification, and most work with much longer answers. Matched SFT makes four further passes over the rows, these arms two (in the
same number of updates), and compute is not matched: both arms run a teacher beside the student, and the larger teacher had to be trained first.

Two more points showed only in the runs. First, the learning rate may be too high for the two-pass runs. For both methods the rule chose the highest of
the three planned rates, although the three scored close together in the checks (0.450 to 0.455 for on-policy distillation, 0.442 to 0.455
for self-distillation; Table~\ref{tab:distill}), and both methods diverged at the next higher rate. In the checks, the training loss
averaged over all updates, which is the mean divergence from the teacher, was also higher at every higher rate (same table). Second, on-policy distillation did not become a copy of its teacher: on average, it
ended below the teacher too (0.413 against 0.440).

\section{Further figures and the full tables}
\label{app:tables}

The analysis code writes the tables of this appendix from the stored results, except Tables~\ref{tab:primary}
and~\ref{tab:breadth}, which a separate script (Appendix~\ref{app:registration}) builds from the same results and which collect the
main contrasts of Sections~\ref{sec:results} and~\ref{sec:breadth}. The other tables use short names, which Appendix~\ref{app:registration}
explains. In them, a row that names two arms gives the first minus the second, in Macro-F1 unless marked, and a row that names
one arm gives its mean score. W is the warm start, seed 0 is the selection seed, $m$ is the size of the row's
family and $S$ the number of seeds. Rows marked descriptive or exploratory decide nothing, and neither do seed-dominated
ones.

\par\medskip\noindent\begin{minipage}{\linewidth}
\centering
\captionof{table}{The confirmatory contrast, in the first row, is descriptive only: it is seed-dominated, and three seeds cannot
support a decision. The three registered secondaries below it are seed-dominated as well, so they decide nothing either.
All rows are differences between GSPO and matched SFT on the GoEmotions test split, with three fresh seeds per arm. The
second row holds the 28 labels fixed; the next two are one family of two other metrics. The last row, which is
descriptive, decodes both arms with the vendor's sampling settings. The bootstrap interval is at the level shown, and the
$t$-interval is computed from the three per-seed differences at the same level. $p$ is two-sided, adjusted for the row's
family and compared with 0.05. The seed share is the part of the bootstrap variance that comes from the training seeds;
when it exceeds one half ($^\dagger$), the bootstrap interval is too narrow. Table~\ref{tab:gen-main} gives the per-seed
differences.}
\label{tab:primary}
\smallskip
\footnotesize\setlength{\tabcolsep}{3pt}
\begin{tabular}{lrlllll}
\toprule
Contrast & Difference & Bootstrap interval & $t$-interval & Level & $p$ & Seed share \\
\midrule
GSPO $-$ matched SFT, Macro-F1$^\dagger$ & \rlPOneDelta & [\rlPOneLow, \rlPOneHigh] & [$-0.0509$, $+0.0364$] & \rlPOneLevel & \rlPOneP & \rlPOneSeedShare \\
\addlinespace
the same, labels held fixed$^\dagger$ & \rlnum{A-03.1.delta} & [\rlnum{A-03.1.low}, \rlnum{A-03.1.high}] & [$-0.0509$, $+0.0364$] & \rlnum{A-03.1.level} & \rlnum{A-03.1.p} & \rlnum{A-03.1.seedshare} \\
example-based Jaccard$^\dagger$ & \rlnum{A-13.1.delta} & [\rlnum{A-13.1.low}, \rlnum{A-13.1.high}] & [$-0.0927$, $+0.0655$] & \rlnum{A-13.1.level} & \rlnum{A-13.1.p} & \rlnum{A-13.1.seedshare} \\
micro-F1$^\dagger$ & \rlnum{A-13.2.delta} & [\rlnum{A-13.2.low}, \rlnum{A-13.2.high}] & [$-0.0932$, $+0.0614$] & \rlnum{A-13.2.level} & \rlnum{A-13.2.p} & \rlnum{A-13.2.seedshare} \\
vendor sampling, Macro-F1$^\dagger$ & \rlnum{D-01.1.delta} & [\rlnum{D-01.1.low}, \rlnum{D-01.1.high}] & [$-0.0640$, $+0.0384$] & \rlnum{D-01.1.level} & -- & 0.68 \\
\bottomrule
\end{tabular}

\end{minipage}\par\medskip
\bigskip
\par\medskip\noindent\begin{minipage}{\linewidth}
\centering
\definecolor{figink}{HTML}{191919}%
\definecolor{figsoft}{HTML}{666666}%
\definecolor{figpale}{HTML}{9C9C9C}%
\definecolor{figgrid}{HTML}{E1E1E1}%
\definecolor{figband}{HTML}{ECECEC}%
\definecolor{figrl}{HTML}{1757AC}%
\definecolor{figrlpale}{HTML}{84B9F3}%
\definecolor{figsft}{HTML}{F47230}%
\definecolor{figenc}{HTML}{00B894}%
\begin{tikzpicture}
\fill[figband] (7.600,0.000) rectangle (9.240,5.550);
\draw[figpale,line width=0.5pt] (4.320,0.000) -- (4.320,-0.070);
\node[anchor=north,inner sep=0pt,align=left,font=\scriptsize\sffamily,text=figsoft] at (4.320,-0.130) {$-$0.10};
\draw[figpale,line width=0.5pt] (6.370,0.000) -- (6.370,-0.070);
\node[anchor=north,inner sep=0pt,align=left,font=\scriptsize\sffamily,text=figsoft] at (6.370,-0.130) {$-$0.05};
\draw[figpale,line width=0.5pt] (8.420,0.000) -- (8.420,-0.070);
\node[anchor=north,inner sep=0pt,align=left,font=\scriptsize\sffamily,text=figsoft] at (8.420,-0.130) {0};
\draw[figpale,line width=0.5pt] (10.470,0.000) -- (10.470,-0.070);
\node[anchor=north,inner sep=0pt,align=left,font=\scriptsize\sffamily,text=figsoft] at (10.470,-0.130) {+0.05};
\draw[figsft,line width=1.3pt] (8.420,0.000) -- (8.420,5.550);
\node[anchor=south,inner sep=0pt,align=left,font=\scriptsize\sffamily,text=figink] at (8.420,5.630) {matched SFT};
\node[anchor=north,inner sep=0pt,align=left,font=\scriptsize\sffamily,text=figsoft] at (7.600,-0.520) {difference in Macro-F1};
\node[anchor=west,inner sep=0pt,align=left,font=\scriptsize\sffamily\slshape,text=figsoft] at (0.000,5.420) {Self-play};
\node[anchor=west,inner sep=0pt,align=left,font=\scriptsize\sffamily,text=figink] at (0.300,4.920) {SPIN};
\draw[figink,line width=1.2pt] (7.229,4.920) -- (9.697,4.920);
\fill[white] (8.515,4.920) circle (0.135);
\filldraw[draw=figink,fill=figink,line width=0.8pt,line join=round] (8.515,4.920) circle (0.100);
\node[anchor=west,inner sep=0pt,align=left,font=\scriptsize\sffamily,text=figink] at (12.100,4.920) {\textbf{no detectable gain}\\gains above +0.0312 excluded};
\node[anchor=west,inner sep=0pt,align=left,font=\scriptsize\sffamily\slshape,text=figsoft] at (0.000,4.340) {Preference};
\node[anchor=west,inner sep=0pt,align=left,font=\scriptsize\sffamily,text=figink] at (0.300,3.840) {DPO};
\draw[figpale,line width=3.6pt] (6.876,3.840) -- (9.914,3.840);
\draw[figink,line width=1.1pt,dash pattern=on 2.5229pt off 1.5137pt] (6.113,3.840) -- (10.599,3.840);
\fill[white] (8.356,3.840) circle (0.135);
\filldraw[draw=figink,fill=white,line width=0.8pt,line join=round] (8.356,3.840) circle (0.086);
\node[anchor=west,inner sep=0pt,align=left,font=\scriptsize\sffamily,text=figsoft] at (12.100,3.840) {exploratory, seed-dominated};
\node[anchor=west,inner sep=0pt,align=left,font=\scriptsize\sffamily,text=figink] at (0.300,3.340) {IPO};
\draw[figink,line width=1.2pt] (7.233,3.340) -- (9.864,3.340);
\fill[white] (8.519,3.340) circle (0.135);
\filldraw[draw=figink,fill=white,line width=0.8pt,line join=round] (8.519,3.340) circle (0.086);
\node[anchor=west,inner sep=0pt,align=left,font=\scriptsize\sffamily,text=figsoft] at (12.100,3.340) {exploratory};
\node[anchor=west,inner sep=0pt,align=left,font=\scriptsize\sffamily,text=figink] at (0.300,2.840) {KTO};
\draw[figpale,line width=3.6pt] (5.520,2.840) -- (9.342,2.840);
\draw[figink,line width=1.1pt,dash pattern=on 2.5099pt off 1.5060pt] (3.711,2.840) -- (11.280,2.840);
\fill[white] (7.495,2.840) circle (0.135);
\filldraw[draw=figink,fill=white,line width=0.8pt,line join=round] (7.495,2.840) circle (0.086);
\node[anchor=west,inner sep=0pt,align=left,font=\scriptsize\sffamily,text=figsoft] at (12.100,2.840) {exploratory, seed-dominated};
\node[anchor=west,inner sep=0pt,align=left,font=\scriptsize\sffamily,text=figink] at (0.300,2.340) {SimPO};
\draw[figink,line width=1.2pt] (7.657,2.340) -- (10.090,2.340);
\fill[white] (8.820,2.340) circle (0.135);
\filldraw[draw=figink,fill=white,line width=0.8pt,line join=round] (8.820,2.340) circle (0.086);
\node[anchor=west,inner sep=0pt,align=left,font=\scriptsize\sffamily,text=figsoft] at (12.100,2.340) {exploratory};
\node[anchor=west,inner sep=0pt,align=left,font=\scriptsize\sffamily,text=figink] at (0.300,1.840) {ORPO};
\draw[figink,line width=1.2pt] (6.687,1.840) -- (9.102,1.840);
\fill[white] (7.966,1.840) circle (0.135);
\filldraw[draw=figink,fill=white,line width=0.8pt,line join=round] (7.966,1.840) circle (0.086);
\node[anchor=west,inner sep=0pt,align=left,font=\scriptsize\sffamily,text=figsoft] at (12.100,1.840) {exploratory};
\node[anchor=west,inner sep=0pt,align=left,font=\scriptsize\sffamily\slshape,text=figsoft] at (0.000,1.260) {Rejection sampling};
\node[anchor=west,inner sep=0pt,align=left,font=\scriptsize\sffamily,text=figink] at (0.300,0.760) {RFT};
\draw[figink,line width=1.2pt] (7.196,0.760) -- (9.604,0.760);
\fill[white] (8.467,0.760) circle (0.135);
\filldraw[draw=figink,fill=white,line width=0.8pt,line join=round] (8.467,0.760) circle (0.086);
\node[anchor=west,inner sep=0pt,align=left,font=\scriptsize\sffamily,text=figsoft] at (12.100,0.760) {exploratory};
\node[anchor=west,inner sep=0pt,align=left,font=\scriptsize\sffamily,text=figink] at (0.300,0.260) {RFT/STaR (three rounds)};
\draw[figink,line width=1.2pt] (6.854,0.260) -- (9.728,0.260);
\fill[white] (8.250,0.260) circle (0.135);
\filldraw[draw=figink,fill=white,line width=0.8pt,line join=round] (8.250,0.260) circle (0.086);
\node[anchor=west,inner sep=0pt,align=left,font=\scriptsize\sffamily,text=figsoft] at (12.100,0.260) {exploratory};
\end{tikzpicture}%

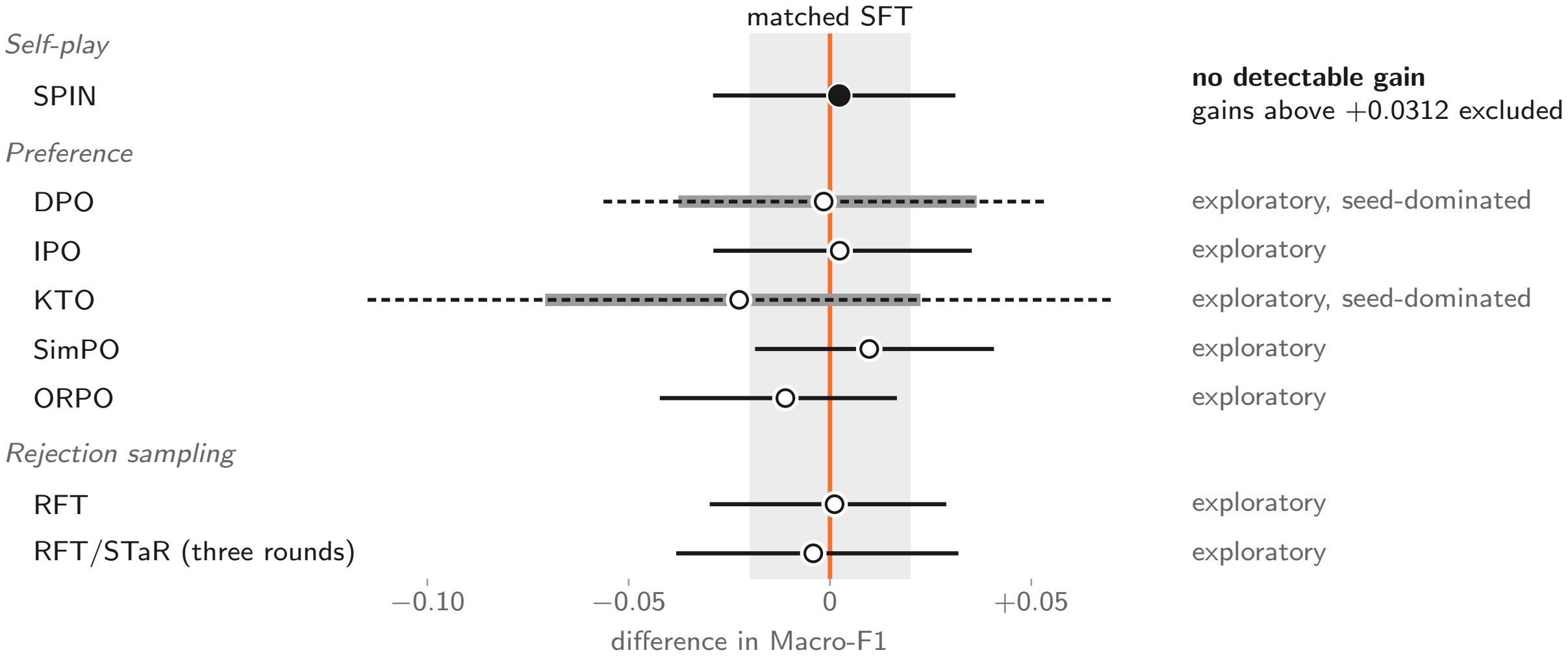
\captionof{figure}{\textbf{Self-play shows no detectable gain over matched SFT; the other methods are exploratory.} Each row is a method's mean
Macro-F1 minus that of matched SFT for Qwen3-1.7B on GoEmotions' test split, not paired by seed, with a 95\% bootstrap interval
over seeds, rows and labels; rows are ordered by family. Only SPIN (filled) has a registered test. For DPO and KTO the seeds
dominate, so this interval (grey) is too narrow and a dashed 95\% $t$-interval over the seeds is added; light band, $\pm$0.02, the
smallest effect of interest.}
\label{fig:relatives}
\end{minipage}\par\medskip
\par\medskip\noindent\begin{minipage}{\linewidth}
\centering
\definecolor{figink}{HTML}{191919}%
\definecolor{figsoft}{HTML}{666666}%
\definecolor{figpale}{HTML}{9C9C9C}%
\definecolor{figgrid}{HTML}{E1E1E1}%
\definecolor{figband}{HTML}{ECECEC}%
\definecolor{figrl}{HTML}{1757AC}%
\definecolor{figrlpale}{HTML}{84B9F3}%
\definecolor{figsft}{HTML}{F47230}%
\definecolor{figenc}{HTML}{00B894}%
\begin{tikzpicture}
\node[anchor=base west,inner sep=0pt,align=left,font=\small\sffamily\bfseries,text=figink] at (0.000,4.550) {a};
\node[anchor=base west,inner sep=0pt,align=left,font=\footnotesize\sffamily\bfseries,text=figink] at (0.380,4.550) {Macro-F1 before and after RL};
\draw[figgrid,line width=0.4pt] (0.900,0.000) -- (6.000,0.000);
\node[anchor=east,inner sep=0pt,align=left,font=\scriptsize\sffamily,text=figsoft] at (0.780,0.000) {0};
\draw[figgrid,line width=0.4pt] (0.900,0.950) -- (6.000,0.950);
\node[anchor=east,inner sep=0pt,align=left,font=\scriptsize\sffamily,text=figsoft] at (0.780,0.950) {0.1};
\draw[figgrid,line width=0.4pt] (0.900,1.900) -- (6.000,1.900);
\node[anchor=east,inner sep=0pt,align=left,font=\scriptsize\sffamily,text=figsoft] at (0.780,1.900) {0.2};
\draw[figgrid,line width=0.4pt] (0.900,2.850) -- (6.000,2.850);
\node[anchor=east,inner sep=0pt,align=left,font=\scriptsize\sffamily,text=figsoft] at (0.780,2.850) {0.3};
\draw[figgrid,line width=0.4pt] (0.900,3.800) -- (6.000,3.800);
\node[anchor=east,inner sep=0pt,align=left,font=\scriptsize\sffamily,text=figsoft] at (0.780,3.800) {0.4};
\draw[figrl,line width=1.0pt] (2.450,2.812) -- (5.500,3.151);
\draw[figrl,line width=1.0pt] (2.450,2.812) -- (5.700,3.241);
\draw[figrl,line width=1.0pt] (2.450,2.812) -- (5.900,3.087);
\fill[white] (5.500,3.151) circle (0.120);
\filldraw[draw=figrl,fill=figrl,line width=0.8pt,line join=round] (5.500,3.151) circle (0.085);
\fill[white] (5.700,3.241) circle (0.120);
\filldraw[draw=figrl,fill=figrl,line width=0.8pt,line join=round] (5.700,3.241) circle (0.085);
\fill[white] (5.900,3.087) circle (0.120);
\filldraw[draw=figrl,fill=figrl,line width=0.8pt,line join=round] (5.900,3.087) circle (0.085);
\fill[white] (2.450,3.014) -- (2.613,2.812) -- (2.450,2.611) -- (2.287,2.812) -- cycle;
\filldraw[draw=figpale,fill=figpale,line width=0.8pt,line join=round] (2.450,2.968) -- (2.576,2.812) -- (2.450,2.656) -- (2.324,2.812) -- cycle;
\node[anchor=center,inner sep=0pt,align=left,font=\scriptsize\sffamily,text=figink,fill=white,inner sep=1pt,rotate=2] at (4.075,3.346) {thinking on};
\draw[figrl,line width=1.0pt] (2.450,1.371) -- (5.500,2.658);
\draw[figrl,line width=1.0pt] (2.450,1.371) -- (5.700,2.488);
\draw[figrl,line width=1.0pt] (2.450,1.371) -- (5.900,2.721);
\fill[white] (5.500,2.658) circle (0.120);
\filldraw[draw=figrl,fill=figrl,line width=0.8pt,line join=round] (5.500,2.658) circle (0.085);
\fill[white] (5.700,2.488) circle (0.120);
\filldraw[draw=figrl,fill=figrl,line width=0.8pt,line join=round] (5.700,2.488) circle (0.085);
\fill[white] (5.900,2.721) circle (0.120);
\filldraw[draw=figrl,fill=figrl,line width=0.8pt,line join=round] (5.900,2.721) circle (0.085);
\fill[white] (2.450,1.572) -- (2.613,1.371) -- (2.450,1.169) -- (2.287,1.371) -- cycle;
\filldraw[draw=figpale,fill=figpale,line width=0.8pt,line join=round] (2.450,1.527) -- (2.576,1.371) -- (2.450,1.215) -- (2.324,1.371) -- cycle;
\node[anchor=center,inner sep=0pt,align=left,font=\scriptsize\sffamily,text=figink,fill=white,inner sep=1pt,rotate=17] at (4.075,1.636) {thinking off};
\draw[figsoft,line width=0.6pt] (2.170,1.371) -- (2.090,1.371) -- (2.090,2.812) -- (2.170,2.812);
\node[anchor=east,inner sep=0pt,align=right,font=\scriptsize\sffamily,text=figink,fill=white,inner sep=1pt] at (2.010,2.371) {on $-$ off\\+0.1517};
\draw[figsoft,line width=0.6pt] (6.120,2.622) -- (6.200,2.622) -- (6.200,3.160) -- (6.120,3.160);
\node[anchor=west,inner sep=0pt,align=left,font=\scriptsize\sffamily,text=figink,fill=white,inner sep=1pt] at (6.280,2.891) {on $-$ off\\+0.0566};
\node[anchor=north,inner sep=0pt,align=center,font=\scriptsize\sffamily,text=figsoft] at (2.450,-0.140) {base model\\(one run each)};
\node[anchor=north,inner sep=0pt,align=center,font=\scriptsize\sffamily,text=figsoft] at (5.700,-0.140) {after GRPO\\(three runs each)};
\node[anchor=base west,inner sep=0pt,align=left,font=\small\sffamily\bfseries,text=figink] at (8.600,4.550) {b};
\node[anchor=base west,inner sep=0pt,align=left,font=\footnotesize\sffamily\bfseries,text=figink] at (8.980,4.550) {Gain with thinking on minus gain with it off};
\fill[figband] (14.184,1.600) rectangle (15.336,2.900);
\draw[figpale,line width=0.5pt] (9.000,1.600) -- (9.000,1.530);
\node[anchor=north,inner sep=0pt,align=left,font=\scriptsize\sffamily,text=figsoft] at (9.000,1.470) {$-$0.2};
\draw[figpale,line width=0.5pt] (11.880,1.600) -- (11.880,1.530);
\node[anchor=north,inner sep=0pt,align=left,font=\scriptsize\sffamily,text=figsoft] at (11.880,1.470) {$-$0.1};
\draw[figpale,line width=0.5pt] (14.760,1.600) -- (14.760,1.530);
\node[anchor=north,inner sep=0pt,align=left,font=\scriptsize\sffamily,text=figsoft] at (14.760,1.470) {0};
\draw[figpale,line width=1.3pt] (14.760,1.600) -- (14.760,2.900);
\draw[figink,line width=1.2pt] (9.740,2.200) -- (14.265,2.200);
\fill[white] (12.020,2.200) circle (0.135);
\filldraw[draw=figink,fill=figink,line width=0.8pt,line join=round] (12.020,2.200) circle (0.100);
\node[anchor=center,inner sep=0pt,align=center,font=\scriptsize\sffamily,text=figink] at (12.020,3.300) {\textbf{negative}\\$-$0.0951 [$-$0.1743, $-$0.0172]};
\node[anchor=north,inner sep=0pt,align=left,font=\scriptsize\sffamily,text=figsoft] at (12.600,0.980) {difference between the two gains (0: the same gain)};
\end{tikzpicture}%
\captionof{figure}{\textbf{With thinking on, GRPO gained less, although the model scored higher before and after.} (a)~Both arms start from the base
model; each mark is one run of Qwen3-1.7B on GoEmotions' test split with the vendor's sampling settings (exploratory), and the
bracketed on~$-$~off differences are descriptive. (b)~The registered secondary: the gain with thinking on minus the gain with it
off, with a 95\% bootstrap interval over seeds, rows and labels, conditional on one decoding seed; light band, $\pm$0.02, the
smallest effect of interest.}
\label{fig:thinking}
\end{minipage}\par\medskip
\par\medskip\noindent\begin{minipage}{\linewidth}
\centering
\captionof{table}{Self-play, GSPO on Llama-3.2-1B-Instruct and GSPO on the pooled corpora show no detectable gain over matched
SFT. On GoEmotions, an encoder trained on the same rows scores below matched SFT, and one trained on many more labelled
rows scores above it. Differences on the test splits, in Macro-F1 unless
marked; each block or row names its comparator. A row with a $p$ value is a registered secondary. Its $p$ is two-sided,
adjusted for the row's family and compared with 0.05, and its interval is at the family's level. Such a row reads
positive, negative, no detectable gain (gains above the interval's upper end are excluded) or \emph{seed-dominated} (most
of the variance comes from the three training seeds, so nothing is decided). The other rows are descriptive. Among them,
\emph{exploratory} rows have no registered contrast of their own and compare arms that are not paired by seed, and
\emph{few-cluster} marks SemEval, whose 11 labels
are too few for a bootstrap over labels. A dagger marks every row in which the seeds dominate the variance; its interval
is too narrow. The tables that follow add the per-seed values and the arms that did not run.}
\label{tab:breadth}
\smallskip
\footnotesize\setlength{\tabcolsep}{3pt}
\begin{tabular}{lrllll}
\toprule
Contrast & Difference & Interval & Level & $p$ & Reading \\
\midrule
\multicolumn{6}{l}{\itshape Self-play, preference and rejection sampling, against matched SFT} \\
SPIN & \rlnum{A-17.1.delta} & [\rlnum{A-17.1.low}, \rlnum{A-17.1.high}] & \rlnum{A-17.1.level} & \rlnum{A-17.1.p} & no detectable gain \\
DPO$^\dagger$ & \rlnum{D-11.1.delta} & [\rlnum{D-11.1.low}, \rlnum{D-11.1.high}] & \rlnum{D-11.1.level} & -- & exploratory \\
IPO & \rlnum{D-11.2.delta} & [\rlnum{D-11.2.low}, \rlnum{D-11.2.high}] & \rlnum{D-11.2.level} & -- & exploratory \\
KTO$^\dagger$ & \rlnum{D-11.3.delta} & [\rlnum{D-11.3.low}, \rlnum{D-11.3.high}] & \rlnum{D-11.3.level} & -- & exploratory \\
SimPO & \rlnum{D-11.4.delta} & [\rlnum{D-11.4.low}, \rlnum{D-11.4.high}] & \rlnum{D-11.4.level} & -- & exploratory \\
ORPO & \rlnum{D-11.5.delta} & [\rlnum{D-11.5.low}, \rlnum{D-11.5.high}] & \rlnum{D-11.5.level} & -- & exploratory \\
\bottomrule
\end{tabular}
\par\smallskip
\parbox{0.94\linewidth}{\footnotesize $^\dagger$ Seed share, and $t$-interval over the seeds at the row's level: DPO 0.56, [$-0.0563$, $+0.0532$]; KTO 0.74, [$-0.1149$, $+0.0697$]; Qwen3-4B \rlnum{A-14.2.seedshare}, [$-0.1058$, $+0.0902$]; Gemma-3-1B-it \rlnum{A-14.3.seedshare}, [$-0.6838$, $+0.4287$]; LFM2.5-1.2B-Instruct \rlnum{A-14.4.seedshare}, [$-0.0824$, $+0.0583$]; OpenBookQA \rlnum{A-21.1.seedshare}, [$-0.0748$, $+0.0601$].}

\end{minipage}\par\medskip

\gentable{{\footnotesize\setlength{\tabcolsep}{3pt}
\begin{longtable}{>{\raggedright\arraybackslash}p{0.215\linewidth}>{\raggedleft\arraybackslash}p{0.09\linewidth}>{\raggedright\arraybackslash}p{0.195\linewidth}>{\raggedright\arraybackslash}p{0.07\linewidth}>{\raggedright\arraybackslash}p{0.085\linewidth}>{\raggedright\arraybackslash}p{0.25\linewidth}}
\toprule
Row & Point & Interval & Level & $p$ (adjusted) & Per-seed values \\
\midrule
\endhead
\multicolumn{6}{p{0.9\linewidth}}{\itshape P1, the confirmatory primary (registered decision; $m = 1$)} \\*
P1 & $-0.0072$ & $[-0.0398, +0.0295]$ & 95\% & $0.5905$ & $+0.0023$, $+0.0035$, $-0.0275$; signs differ; seed share 0.62 \\
\multicolumn{6}{p{0.9\linewidth}}{Descriptive only: the GSPO $-$ matched SFT contrast is seed-dominated (seed share 0.62), and three seeds cannot support a decision; bootstrap [$-$0.0398, +0.0295], per-seed t-interval [$-$0.0509, +0.0364]. (the bootstrap does not reject)} \\
\addlinespace[3pt]
\multicolumn{6}{p{0.9\linewidth}}{\itshape P4: decision-level PG $-$ continued BCE} \\*
\multicolumn{6}{p{0.9\linewidth}}{not run (engineering)} \\
\addlinespace[3pt]
\multicolumn{6}{p{0.9\linewidth}}{\itshape SEC-FL, the combined reading and the concentration test (secondary; $m = 1$)} \\*
P1, labels held fixed & $-0.0072$ & $[-0.0314, +0.0164]$ & 95\% & $0.4798$ & $+0.0023$, $+0.0035$, $-0.0275$; signs differ; seed share 0.79 \\
\multicolumn{6}{p{0.9\linewidth}}{SEC-FL: secondary: descriptive (seed-dominated; three seeds cannot support a decision): $\Delta$ = $-$0.0072; seed share 0.79; the bootstrap does not reject; bootstrap [$-$0.0314, +0.0164], per-seed t-interval [$-$0.0509, +0.0364] at 95\%} \\
\bottomrule
\end{longtable}}
\par\smallskip\noindent{\footnotesize The p value is the one that decides, adjusted for its family (max-T for P1, Bonferroni for a secondary family); it is compared with 0.05.}
\par\smallskip\noindent{\footnotesize Matching: matched SFT continues from the same warm starts as GSPO, on the same training prompts. In P1 it trains +4 epochs, the length that the registered development-set rule chose for Qwen3-1.7B on GoEmotions, while GSPO trains 2; on the other models and corpora both train 2 epochs. The arms are not matched in compute.}
}{tab:gen-main}{The confirmatory contrast and the three registered secondaries computed here are all seed-dominated, so
none of them is decided; the rows that need the second primary were not computed.}
\gentable{{\footnotesize\setlength{\tabcolsep}{3pt}
\begin{longtable}{>{\raggedright\arraybackslash}p{0.215\linewidth}>{\raggedleft\arraybackslash}p{0.09\linewidth}>{\raggedright\arraybackslash}p{0.195\linewidth}>{\raggedright\arraybackslash}p{0.07\linewidth}>{\raggedright\arraybackslash}p{0.085\linewidth}>{\raggedright\arraybackslash}p{0.25\linewidth}}
\toprule
Deleted label & Point & Interval & Level & $p$ & Changes whether the interval excludes 0 \\
\midrule
\endhead
\multicolumn{6}{p{0.9\linewidth}}{\itshape Leave-one-label-out scan} \\*
admiration & $-0.0063$ & $[-0.0404, +0.0320]$ & 95\% & -- & no \\
amusement & $-0.0077$ & $[-0.0411, +0.0298]$ & 95\% & -- & no \\
anger & $-0.0061$ & $[-0.0369, +0.0305]$ & 95\% & -- & no \\
annoyance & $-0.0065$ & $[-0.0397, +0.0310]$ & 95\% & -- & no \\
approval & $-0.0077$ & $[-0.0416, +0.0305]$ & 95\% & -- & no \\
caring & $-0.0071$ & $[-0.0396, +0.0295]$ & 95\% & -- & no \\
confusion & $-0.0070$ & $[-0.0393, +0.0293]$ & 95\% & -- & no \\
\bottomrule
\end{longtable}}
}{tab:gen-loo}{Leaving out any one label does not change whether the confirmatory contrast's interval excludes zero.}
\gentable{{\footnotesize\setlength{\tabcolsep}{3pt}
\begin{longtable}{>{\raggedright\arraybackslash}p{0.215\linewidth}>{\raggedleft\arraybackslash}p{0.09\linewidth}>{\raggedright\arraybackslash}p{0.195\linewidth}>{\raggedright\arraybackslash}p{0.07\linewidth}>{\raggedright\arraybackslash}p{0.085\linewidth}>{\raggedright\arraybackslash}p{0.25\linewidth}}
\toprule
Row & Point & Interval & Level & $p$ (adjusted) & Per-seed values \\
\midrule
\endhead
\multicolumn{6}{p{0.9\linewidth}}{\itshape SEC-PG bound $U_{\mathrm{pairs}}$ (includes the selection seed)} \\*
$U$: \{GRPO, RLOO\} & $0.1327$ & -- & 99.762\% & -- & -- \\
\multicolumn{6}{p{0.9\linewidth}}{$U_{\mathrm{pairs}}$ = 0.1327: simultaneous upper bound on the largest absolute Macro-F1 difference among the six policy-gradient variants that ran, over their 15 pairs, each at the registered Bonferroni-21 level (99.762\%); it includes the selection seed. DAPO: not run (engineering: DIAG-10). The pair attaining it: \{GRPO, RLOO\} (seed-dominated: the percentile interval undercovers; per-seed t-interval [$-$0.5766, +0.6088]).} \\
\addlinespace[3pt]
\multicolumn{6}{p{0.9\linewidth}}{\itshape SEC-PG near-equivalence prediction: the first variant minus the second ($m = 0$)} \\*
\multicolumn{6}{p{0.9\linewidth}}{\{DAPO, CISPO\}: not computed (DAPO did not run); the DAPO extension arm is not a SEC-PG pair} \\
\multicolumn{6}{p{0.9\linewidth}}{\{Dr. GRPO, RLOO\}: not eligible (different learning rates)} \\
\multicolumn{6}{p{0.9\linewidth}}{\{GRPO, GSPO\}: not eligible (token clip fraction above $\tau$)} \\
\multicolumn{6}{p{0.9\linewidth}}{The near-equivalence prediction reads not tested (no eligible pair).} \\
\bottomrule
\end{longtable}}
\par\smallskip\noindent{\footnotesize Each pair keeps the registered per-pair level although only 15 of the 21 pairs exist. This is more conservative than Bonferroni over the 15 pairs: the simultaneous coverage over them is at least 96.4\%.}
\par\smallskip\noindent{\footnotesize The eligible pairs form one family ($m_e$ = 0).}
\par\smallskip\noindent{\footnotesize Eligibility (registered before T2): run medians, over the steps with stale micro-batches (staleness 1--3), of the token clip fraction and of the 95th percentile of \textbar{}log r\textbar{}, below 0.01 and 0.05 for every seed of both variants. GRPO seeds 0, 1, 2: (0.01824, 0.005704), (0.01869, 0.00906), (0.02123, 0.01167); GSPO seeds 0, 1, 2: (0.01647, 0.004057), (0.01671, 0.005626), (0.01865, 0.009126); 756 logged steps without stale micro-batches were skipped.}
\par\smallskip\noindent{\footnotesize Eligibility was fixed before any diagnostic was read; a pair that fails it leaves the prediction untested, neither confirmed nor falsified.}
\par\smallskip\noindent{\footnotesize DAPO (extension arm), realised: seed 0: 148 optimizer steps, final learning rate 0.0002, 4,032 of 4,032 budgeted prompts drawn, 2,848 of them in 148 refill rounds, 431 groups left unfilled, stopped by its prompt budget at step 148; seed 1: 152 optimizer steps, final learning rate 0.0002, 4,032 of 4,032 budgeted prompts drawn, 2,816 of them in 149 refill rounds, 432 groups left unfilled, stopped by its prompt budget at step 152; seed 2: 148 optimizer steps, final learning rate 0.0002, 4,012 of 4,032 budgeted prompts drawn, 2,828 of them in 148 refill rounds, 408 groups left unfilled, stopped by its prompt budget at step 148.}
}{tab:gen-pg}{Sizeable differences between the policy-gradient variants remain possible: the bound on the largest one is
  wide.}
\gentable{{\footnotesize\setlength{\tabcolsep}{3pt}
\begin{longtable}{>{\raggedright\arraybackslash}p{0.215\linewidth}>{\raggedleft\arraybackslash}p{0.09\linewidth}>{\raggedright\arraybackslash}p{0.195\linewidth}>{\raggedright\arraybackslash}p{0.07\linewidth}>{\raggedright\arraybackslash}p{0.085\linewidth}>{\raggedright\arraybackslash}p{0.25\linewidth}}
\toprule
Row & Point & Interval & Level & $p$ (adjusted) & Per-seed values \\
\midrule
\endhead
\multicolumn{6}{p{0.9\linewidth}}{\itshape SEC-CREDIT: PLAA-RTG $-$ PLAA-scalar (secondary; $m = 1$)} \\*
SEC-CREDIT & $+0.0100$ & $[-0.0186, +0.0406]$ & 95\% & $0.4899$ & $+0.0003$, $+0.0195$, $+0.0102$; same sign; seed share 0.39 \\
\multicolumn{6}{p{0.9\linewidth}}{SEC-CREDIT: secondary: no detectable gain; gains above +0.0406 excluded at 95\%} \\
\addlinespace[3pt]
\multicolumn{6}{p{0.9\linewidth}}{\itshape SEC-SPIN: SPIN $-$ matched SFT (secondary; $m = 1$)} \\*
SEC-SPIN & $+0.0023$ & $[-0.0290, +0.0312]$ & 95\% & $0.8071$ & matched SFT, +4 epochs (seeds 1--3): $0.432$, $0.438$, $0.430$; SPIN: $0.430$, $0.431$, $0.447$; seed share 0.38 \\
\multicolumn{6}{p{0.9\linewidth}}{SEC-SPIN: secondary: no detectable gain; gains above +0.0312 excluded at 95\%; unpaired: its arms' seeds are resampled independently} \\
\addlinespace[3pt]
\multicolumn{6}{p{0.9\linewidth}}{\itshape Ablations: $\beta$ 0.04, July topology, format-only (descriptive; Macro-F1)} \\*
GRPO ($\beta$ = 0.04) & $0.426$ & -- & -- & -- & -- \\
\bottomrule
\end{longtable}}
\par\smallskip\noindent{\footnotesize The p value is the one that decides, Bonferroni-adjusted for its family; it is compared with 0.05.}
\par\smallskip\noindent{\footnotesize GSPO (OpenBookQA, Qwen3-1.7B) (n = 3): no learning signal: all groups zero-variance; format-only control (GoEmotions, Qwen3-1.7B) (n = 1): no learning signal: all groups zero-variance.}
\par\smallskip\noindent{\footnotesize PLAA-RTG trains at learning rate 1e-4 and PLAA-scalar at 5e-5, each at its checked learning rate.}
\par\smallskip\noindent{\footnotesize PLAA span-local is SEC-CREDIT's span-local variant at n = 1, descriptive.}
\par\smallskip\noindent{\footnotesize SEC-SPIN compares SPIN (seeds 0--2) with matched SFT (+4 epochs), whose test reads exist at seeds 1--3 only; the contrast is therefore unpaired.}
\par\smallskip\noindent{\footnotesize Online DPO was not run (engineering: DIAG-11 and DIAG-12); the preference family is reported without it.}
}{tab:gen-methods}{Per-label credit by reward-to-go shows no detectable gain over the same credit applied to the whole
sequence, and self-play none over matched SFT; the preference and rejection-sampling arms
  and the ablations have no registered test.}
\gentable{{\footnotesize\setlength{\tabcolsep}{3pt}
\begin{longtable}{>{\raggedright\arraybackslash}p{0.215\linewidth}>{\raggedleft\arraybackslash}p{0.09\linewidth}>{\raggedright\arraybackslash}p{0.195\linewidth}>{\raggedright\arraybackslash}p{0.07\linewidth}>{\raggedright\arraybackslash}p{0.085\linewidth}>{\raggedright\arraybackslash}p{0.25\linewidth}}
\toprule
Row & Point & Interval & Level & $p$ (adjusted) & Per-seed values \\
\midrule
\endhead
\multicolumn{6}{p{0.9\linewidth}}{\itshape SEC-LF: label-free RL $-$ W (secondary; $m = 2$)} \\*
TTRL-style $-$ W & $-0.0703$ & $[-0.1321, -0.0122]$ & 97.5\% & $0.01632$ & W (seeds 0--2): $0.434$, $0.431$, $0.437$; TTRL-style on a held-out unlabeled pool: $0.381$, $0.345$, $0.365$; seed share 0.32 \\
Intuitor $-$ W & $-0.4187$ & $[-0.5050, -0.3254]$ & 97.5\% & $<0.0001$ & W (seeds 0--2): $0.434$, $0.431$, $0.437$; Intuitor: $0.006$, $0.026$, $0.013$; seed share 0.03 \\
\multicolumn{6}{p{0.9\linewidth}}{TTRL-style $-$ W: secondary: negative; practically relevant; unpaired: its arms' seeds are resampled independently} \\
\multicolumn{6}{p{0.9\linewidth}}{Intuitor $-$ W: secondary: negative; practically relevant; unpaired: its arms' seeds are resampled independently} \\
\addlinespace[3pt]
\multicolumn{6}{p{0.9\linewidth}}{\itshape SEC-CARD: label-free RL $-$ W in mean predicted cardinality (secondary; $m = 2$)} \\*
TTRL-style $-$ W & $-0.0445$ & $[-0.0897, +0.0255]$ & 97.5\% & $0.1791$ & W (seeds 0--2): $1.077$, $1.074$, $1.094$; TTRL-style on a held-out unlabeled pool: $1.104$, $1.007$, $1.000$; seed share 0.99 \\
Intuitor $-$ W & $+6.9189$ & $[+2.9169, +9.9216]$ & 97.5\% & $<0.0001$ & W (seeds 0--2): $1.077$, $1.074$, $1.094$; Intuitor: $4.001$, $11.000$, $9.000$; seed share 1.00 \\
\bottomrule
\end{longtable}}
\par\smallskip\noindent{\footnotesize The p value is the one that decides, Bonferroni-adjusted for its family; it is compared with 0.05.}
\par\smallskip\noindent{\footnotesize TTRL-style $-$ W and Intuitor $-$ W are unpaired: W is trained from the base model, so its seeds are resampled independently of the label-free arms' (registered pairing strings). SEC-VER's contrast of unlabeled-pool RL (a reward model trained on the labeled rows) with W is paired by its own dated ruling (2026-11-20).}
}{tab:gen-lf}{Both label-free arms score below the warm start.}
\gentable{{\footnotesize\setlength{\tabcolsep}{3pt}
\begin{longtable}{>{\raggedright\arraybackslash}p{0.215\linewidth}>{\raggedleft\arraybackslash}p{0.09\linewidth}>{\raggedright\arraybackslash}p{0.195\linewidth}>{\raggedright\arraybackslash}p{0.07\linewidth}>{\raggedright\arraybackslash}p{0.085\linewidth}>{\raggedright\arraybackslash}p{0.25\linewidth}}
\toprule
Row & Point & Interval & Level & $p$ (adjusted) & Per-seed values \\
\midrule
\endhead
\multicolumn{6}{p{0.9\linewidth}}{\itshape SEC-VER: rewards from a verifier trained on the labeled rows (secondary; $m = 2$)} \\*
GRPO with a trained verifier reward $-$ GRPO & $-0.3931$ & $[-0.4870, -0.2989]$ & 97.5\% & $<0.0001$ & $-0.3985$, $-0.4411$, $-0.3396$; same sign; seed share 0.41 \\
unlabeled-pool RL with a reward model trained on the labeled rows $-$ W & $-0.4132$ & $[-0.4984, -0.3225]$ & 97.5\% & $<0.0001$ & $-0.3940$, $-0.4263$, $-0.4193$; same sign; seed share 0.07 \\
\multicolumn{6}{p{0.9\linewidth}}{GRPO with a trained verifier reward $-$ GRPO: secondary: negative; practically relevant} \\
\multicolumn{6}{p{0.9\linewidth}}{unlabeled-pool RL with a reward model trained on the labeled rows $-$ W: secondary: negative; practically relevant} \\
\addlinespace[3pt]
\multicolumn{6}{p{0.9\linewidth}}{\itshape SEC-VER descriptive rows (descriptive)} \\*
unlabeled-pool RL, trained reward model $-$ TTRL-style & $-0.3429$ & $[-0.4292, -0.2525]$ & 95\% & -- & $-0.3409$, $-0.3404$, $-0.3473$; same sign \\
unlabeled-pool RL, reward model with a frozen backbone $-$ reward model trained whole & $+0.3420$ & $[+0.2522, +0.4262]$ & 95\% & -- & $+0.3451$, $+0.3791$, $+0.3017$; same sign \\
GRPO with a verifier reward, Qwen3-4B verifier $-$ Qwen3-1.7B verifier & $-0.0219$ & $[-0.0783, +0.0061]$ & 95\% & -- & $+0.0010$, $-0.0010$, $-0.0656$; signs differ \\
unlabeled-pool RL, Qwen3-4B reward model $-$ Qwen3-1.7B reward model & $-0.0120$ & $[-0.0374, +0.0064]$ & 95\% & -- & $-0.0377$, $+0.0017$, $+0.0000$; signs differ \\
\multicolumn{6}{p{0.9\linewidth}}{GRPO with a verifier reward, Qwen3-4B verifier $-$ Qwen3-1.7B verifier, descriptive: $\Delta$ = $-$0.0219 [95\% percentile interval $-$0.0783, +0.0061] (seed-dominated: the percentile interval undercovers; per-seed t-interval [$-$0.1160, +0.0723])} \\
\multicolumn{6}{p{0.9\linewidth}}{unlabeled-pool RL, Qwen3-4B reward model $-$ Qwen3-1.7B reward model, descriptive: $\Delta$ = $-$0.0120 [95\% percentile interval $-$0.0374, +0.0064] (seed-dominated: the percentile interval undercovers; per-seed t-interval [$-$0.0673, +0.0433])} \\
\midrule
\multicolumn{6}{p{0.9\linewidth}}{\itshape Status} \\*
\multicolumn{6}{p{0.9\linewidth}}{Claimed cells of these arms, with their test reads: T2-03 (4), T2-09a (1), T2-09b (2), T2-38a (1), T2-38b (2), T2-55a (1), T2-55b (2), T2-56a (1), T2-56b (2), T2-57a (1), T2-57b (2), T2-58a (1), T2-58b (2), T2-59a (1), T2-59b (2)} \\
\bottomrule
\end{longtable}}
\par\smallskip\noindent{\footnotesize The p value is the one that decides, Bonferroni-adjusted for its family; it is compared with 0.05.}
\par\smallskip\noindent{\footnotesize Each SEC-VER contrast's reads are split across shards.}
\par\smallskip\noindent{\footnotesize The size comparison is confounded with the verifier's initialisation (W against the un-adapted Qwen3-4B).}
\par\smallskip\noindent{\footnotesize Macro-F1; Bonferroni over 2 contrasts.}
}{tab:gen-ver}{GRPO with a learned reward scores below plain GRPO, and pool RL below the warm start.}
\gentable{{\footnotesize\setlength{\tabcolsep}{3pt}
\begin{longtable}{>{\raggedright\arraybackslash}p{0.215\linewidth}>{\raggedleft\arraybackslash}p{0.09\linewidth}>{\raggedright\arraybackslash}p{0.195\linewidth}>{\raggedright\arraybackslash}p{0.07\linewidth}>{\raggedright\arraybackslash}p{0.085\linewidth}>{\raggedright\arraybackslash}p{0.25\linewidth}}
\toprule
Row & Point & Interval & Level & $p$ (adjusted) & Per-seed values \\
\midrule
\endhead
\multicolumn{6}{p{0.9\linewidth}}{\itshape SEC-THINK: thinking on $-$ off after GRPO, minus the same difference zero-shot (secondary; conditional on decode seed 0; $m = 1$)} \\*
SEC-THINK & $-0.0951$ & $[-0.1743, -0.0172]$ & 95\% & $0.02116$ & $+0.0520$, $+0.0793$, $+0.0385$; each minus $+0.1517$; seed share 0.17 \\
\multicolumn{6}{p{0.9\linewidth}}{SEC-THINK: secondary: negative; practically relevant; unpaired: per-seed RL differences (on $-$ off) [+0.0520, +0.0793, +0.0385] minus the zero-shot difference d = on $-$ off = +0.1517 (S = 1); its arms' seeds are resampled independently} \\
\addlinespace[3pt]
\multicolumn{6}{p{0.9\linewidth}}{\itshape SEC-THINK sensitivity and selection-free rows (descriptive)} \\*
difference in differences, common greedy decoding & $-0.0995$ & $[-0.1757, -0.0239]$ & 95\% & -- & $+0.0563$, $+0.0681$, $+0.0419$; each minus $+0.1550$ \\
GRPO, thinking on $-$ off & $+0.0566$ & $[+0.0048, +0.1077]$ & 95\% & -- & $+0.0520$, $+0.0793$, $+0.0385$; same sign \\
difference in differences, selection-free (seeds 1--2) & $-0.0928$ & $[-0.1724, -0.0163]$ & 95\% & -- & $+0.0793$, $+0.0385$; each minus $+0.1517$ \\
zero-shot thinking on $-$ off (Qwen3-4B) & $+0.0704$ & -- & -- & -- & -- \\
\bottomrule
\end{longtable}}
\par\smallskip\noindent{\footnotesize The p value is the one that decides, Bonferroni-adjusted for its family; it is compared with 0.05.}
\par\smallskip\noindent{\footnotesize Seed 0 of each thinking mode is that mode's learning-rate selection point; both modes kept the learning rate 1e-4.}
\par\smallskip\noindent{\footnotesize An unclosed think block counts as a format failure; the test reads did not record it separately.}
}{tab:gen-think}{GRPO gains less with thinking on than with thinking off. The LFM2.5 row says nothing about thinking: nearly all outputs of
  the Thinking checkpoint were cut off at the token cap.}
\gentable{{\footnotesize\setlength{\tabcolsep}{3pt}
\begin{longtable}{>{\raggedright\arraybackslash}p{0.215\linewidth}>{\raggedleft\arraybackslash}p{0.09\linewidth}>{\raggedright\arraybackslash}p{0.195\linewidth}>{\raggedright\arraybackslash}p{0.07\linewidth}>{\raggedright\arraybackslash}p{0.085\linewidth}>{\raggedright\arraybackslash}p{0.25\linewidth}}
\toprule
Row & Point & Interval & Level & $p$ (adjusted) & Per-seed values \\
\midrule
\endhead
\multicolumn{6}{p{0.9\linewidth}}{\itshape SEC-LADDER: GSPO $-$ matched SFT on each model (secondary; $m = 5$)} \\*
Qwen3-1.7B, GSPO $-$ matched SFT & $-0.0072$ & $[-0.0548, +0.0479]$ & 99\% & $1.000$ & $+0.0023$, $+0.0035$, $-0.0275$; signs differ; seed share 0.62 \\
Qwen3-4B, GSPO $-$ matched SFT & $-0.0078$ & $[-0.0592, +0.0405]$ & 99\% & $1.000$ & $-0.0195$, $-0.0158$, $+0.0118$; signs differ; seed share 0.52 \\
Gemma-3-1B-it, GSPO $-$ matched SFT & $-0.1275$ & $[-0.2839, -0.0116]$ & 99\% & $0.02020$ & $-0.0497$, $-0.0966$, $-0.2363$; same sign; seed share 0.90 \\
LFM2.5-1.2B-Instruct, GSPO $-$ matched SFT & $-0.0120$ & $[-0.0508, +0.0294]$ & 99\% & $1.000$ & $-0.0247$, $-0.0114$, $-0.0001$; same sign; seed share 0.54 \\
Llama-3.2-1B-Instruct, GSPO $-$ matched SFT & $-0.0254$ & $[-0.0777, +0.0180]$ & 99\% & $0.5562$ & $-0.0216$, $-0.0216$, $-0.0329$; same sign; seed share 0.40 \\
Qwen3-1.7B, (matched SFT $-$ zero-shot) / (GSPO $-$ zero-shot) & $1.0254$ & $[0.8996, 1.1594]$ & 95\% & -- & -- \\
Qwen3-4B, (matched SFT $-$ zero-shot) / (GSPO $-$ zero-shot) & $1.0524$ & $[0.8396, 1.3583]$ & 95\% & -- & -- \\
Gemma-3-1B-it, (matched SFT $-$ zero-shot) / (GSPO $-$ zero-shot) & -- & -- & -- & -- & denominator interval [$-$0.0299, +0.1982] includes 0: ratio not reported (report the difference) \\
LFM2.5-1.2B-Instruct, (matched SFT $-$ zero-shot) / (GSPO $-$ zero-shot) & $1.0416$ & $[0.9486, 1.1450]$ & 95\% & -- & -- \\
Llama-3.2-1B-Instruct, (matched SFT $-$ zero-shot) / (GSPO $-$ zero-shot) & $1.0757$ & $[0.9822, 1.1999]$ & 95\% & -- & -- \\
\multicolumn{6}{p{0.9\linewidth}}{Qwen3-1.7B, GSPO $-$ matched SFT: secondary (SEC-LADDER, Bonferroni-5): descriptive (seed-dominated; three seeds cannot support a decision): $\Delta$ = $-$0.0072; seed share 0.62; the bootstrap does not reject; bootstrap [$-$0.0548, +0.0479], per-seed t-interval [$-$0.1080, +0.0935] at 99\%; the confirmatory reading is P1's} \\
\multicolumn{6}{p{0.9\linewidth}}{Qwen3-4B, GSPO $-$ matched SFT: secondary: descriptive (seed-dominated; three seeds cannot support a decision): $\Delta$ = $-$0.0078; seed share 0.52; the bootstrap does not reject; bootstrap [$-$0.0592, +0.0405], per-seed t-interval [$-$0.1058, +0.0902] at 99\%} \\
\multicolumn{6}{p{0.9\linewidth}}{Gemma-3-1B-it, GSPO $-$ matched SFT: secondary: descriptive (seed-dominated; three seeds cannot support a decision): $\Delta$ = $-$0.1275; seed share 0.90; the bootstrap reads negative; bootstrap [$-$0.2839, $-$0.0116], per-seed t-interval [$-$0.6838, +0.4287] at 99\%} \\
\multicolumn{6}{p{0.9\linewidth}}{LFM2.5-1.2B-Instruct, GSPO $-$ matched SFT: secondary: descriptive (seed-dominated; three seeds cannot support a decision): $\Delta$ = $-$0.0120; seed share 0.54; the bootstrap does not reject; bootstrap [$-$0.0508, +0.0294], per-seed t-interval [$-$0.0824, +0.0583] at 99\%} \\
\multicolumn{6}{p{0.9\linewidth}}{Llama-3.2-1B-Instruct, GSPO $-$ matched SFT: secondary: no detectable gain; gains above +0.0180 excluded at 99\% (so gains $\geq$ SESOI 0.02 are excluded)} \\
\multicolumn{6}{p{0.9\linewidth}}{Qwen3-1.7B, (matched SFT $-$ zero-shot) / (GSPO $-$ zero-shot): share = 1.0254 [0.8996, 1.1594] at 95\% (seed-share guard: not needed for the numerator or the denominator)} \\
\multicolumn{6}{p{0.9\linewidth}}{Qwen3-4B, (matched SFT $-$ zero-shot) / (GSPO $-$ zero-shot): share = 1.0524 [0.8396, 1.3583] at 95\% (seed-share guard: not needed for the numerator or the denominator)} \\
\multicolumn{6}{p{0.9\linewidth}}{Gemma-3-1B-it, (matched SFT $-$ zero-shot) / (GSPO $-$ zero-shot): denominator interval [$-$0.0299, +0.1982] includes 0: ratio not reported (report the difference) (seed-share guard: numerator: not needed; denominator: seed-dominated)} \\
\multicolumn{6}{p{0.9\linewidth}}{LFM2.5-1.2B-Instruct, (matched SFT $-$ zero-shot) / (GSPO $-$ zero-shot): share = 1.0416 [0.9486, 1.1450] at 95\% (seed-share guard: not needed for the numerator or the denominator)} \\
\multicolumn{6}{p{0.9\linewidth}}{Llama-3.2-1B-Instruct, (matched SFT $-$ zero-shot) / (GSPO $-$ zero-shot): share = 1.0757 [0.9822, 1.1999] at 95\% (seed-share guard: not needed for the numerator or the denominator)} \\
\addlinespace[3pt]
\multicolumn{6}{p{0.9\linewidth}}{\itshape W $-$ zero-shot on each model (descriptive)} \\*
Qwen3-1.7B, W $-$ zero-shot & $+0.2898$ & $[+0.2011, +0.3733]$ & 95\% & -- & $0.431$, $0.437$, $0.424$; each minus $0.141$ \\
Qwen3-4B, W $-$ zero-shot & $+0.1559$ & $[+0.0931, +0.2211]$ & 95\% & -- & $0.447$, $0.443$, $0.455$; each minus $0.292$ \\
Gemma-3-1B-it, W $-$ zero-shot & $+0.2071$ & $[+0.1333, +0.2776]$ & 95\% & -- & $0.419$, $0.416$, $0.405$; each minus $0.206$ \\
LFM2.5-1.2B-Instruct, W $-$ zero-shot & $+0.3033$ & $[+0.2328, +0.3685]$ & 95\% & -- & $0.443$, $0.419$, $0.446$; each minus $0.133$ \\
Llama-3.2-1B-Instruct, W $-$ zero-shot & $+0.3590$ & $[+0.2816, +0.4339]$ & 95\% & -- & $0.422$, $0.417$, $0.433$; each minus $0.065$ \\
\multicolumn{6}{p{0.9\linewidth}}{Qwen3-1.7B, W $-$ zero-shot, descriptive: $\Delta$ = +0.2898 [95\% percentile interval +0.2011, +0.3733]; unpaired: per-seed values of W [0.431, 0.437, 0.424] minus the zero-shot value z = 0.141 (S = 1); its arms' seeds are resampled independently} \\
\multicolumn{6}{p{0.9\linewidth}}{Qwen3-4B, W $-$ zero-shot, descriptive: $\Delta$ = +0.1559 [95\% percentile interval +0.0931, +0.2211]; unpaired: per-seed values of W [0.447, 0.443, 0.455] minus the zero-shot value z = 0.292 (S = 1); its arms' seeds are resampled independently} \\
\multicolumn{6}{p{0.9\linewidth}}{Gemma-3-1B-it, W $-$ zero-shot, descriptive: $\Delta$ = +0.2071 [95\% percentile interval +0.1333, +0.2776]; unpaired: per-seed values of W [0.419, 0.416, 0.405] minus the zero-shot value z = 0.206 (S = 1); its arms' seeds are resampled independently} \\
\multicolumn{6}{p{0.9\linewidth}}{LFM2.5-1.2B-Instruct, W $-$ zero-shot, descriptive: $\Delta$ = +0.3033 [95\% percentile interval +0.2328, +0.3685]; unpaired: per-seed values of W [0.443, 0.419, 0.446] minus the zero-shot value z = 0.133 (S = 1); its arms' seeds are resampled independently} \\
\multicolumn{6}{p{0.9\linewidth}}{Llama-3.2-1B-Instruct, W $-$ zero-shot, descriptive: $\Delta$ = +0.3590 [95\% percentile interval +0.2816, +0.4339]; unpaired: per-seed values of W [0.422, 0.417, 0.433] minus the zero-shot value z = 0.065 (S = 1); its arms' seeds are resampled independently} \\
\midrule
\multicolumn{6}{p{0.9\linewidth}}{\itshape Status} \\*
\multicolumn{6}{p{0.9\linewidth}}{Claimed cells of these arms, with their test reads: T2-01 (1), T2-03 (4), T2-08b (3), T2-16 (3), T3-1-01 (1), T3-1-03 (3), T3-1-04 (3), T3-1-05a (1), T3-1-05b (2), T3-2-01 (1), T3-2-03 (3), T3-2-04 (3), T3-2-05a (1), T3-2-05b (2), T3-3-01 (1), T3-3-03 (3), T3-3-04 (3), T3-3-05a (1), T3-3-05b (2), T3-4-01 (1), T3-4-03 (3), T3-4-04 (3), T3-4-05a (1), T3-4-05b (2)} \\
\multicolumn{6}{p{0.9\linewidth}}{not run (C1): T3-5-01 (Qwen3.5-2B: zero-shot); T3-5-02 (Qwen3.5-2B: few-shot (k = 8)); T3-5-03 (Qwen3.5-2B: W, seeds 0--2); T3-5-04 (Qwen3.5-2B: matched SFT, +2 epochs, seeds 0--2); T3-5-05a (Qwen3.5-2B: the selected variant (GSPO), seed 0); T3-5-05b (Qwen3.5-2B: the selected variant (GSPO), seeds 1--2); T3-5-06 (Qwen3.5-2B: DPO, seed 0); T3-5-07 (Qwen3.5-2B: learning-rate check of the selected variant, seed 0); T3-5-08 (Qwen3.5-2B: frozen-LLM linear probe)} \\
\multicolumn{6}{p{0.9\linewidth}}{not applicable (the selected variant is GSPO): T3-1-05a, T3-1-05b, T3-2-05a, T3-2-05b, T3-3-05a, T3-3-05b, T3-4-05a, T3-4-05b for GRPO, Dr. GRPO, DAPO, CISPO, RLOO and REINFORCE++-baseline} \\
\bottomrule
\end{longtable}}
\par\smallskip\noindent{\footnotesize The p value is the one that decides, Bonferroni-adjusted for its family; it is compared with 0.05.}
\par\smallskip\noindent{\footnotesize Cut C1 fired at T0: Qwen3.5-2B's cells read `not run (C1)'.}
\par\smallskip\noindent{\footnotesize GSPO $-$ matched SFT on each model is decided by Bonferroni over 5 models (99\% intervals). Qwen3-1.7B uses P1's arms, whose matched SFT trains +4 epochs; on the other models matched SFT trains +2 epochs, because the length rule selected +4 for Qwen3-1.7B only. This is reported as registered.}
}{tab:gen-ladder}{Among the four other models, GSPO shows no detectable gain over matched SFT on one, and three contrasts are
  seed-dominated.}
\gentable{{\footnotesize\setlength{\tabcolsep}{3pt}
\begin{longtable}{>{\raggedright\arraybackslash}p{0.215\linewidth}>{\raggedleft\arraybackslash}p{0.09\linewidth}>{\raggedright\arraybackslash}p{0.195\linewidth}>{\raggedright\arraybackslash}p{0.07\linewidth}>{\raggedright\arraybackslash}p{0.085\linewidth}>{\raggedright\arraybackslash}p{0.25\linewidth}}
\toprule
Row & Point & Interval & Level & $p$ (adjusted) & Per-seed values \\
\midrule
\endhead
\multicolumn{6}{p{0.9\linewidth}}{\itshape SEC-POOL: GSPO $-$ matched SFT over GoEmotions, SemEval and arXiv-54 (secondary; $m = 1$)} \\*
pooled, equal corpus weights (the decision) & $-0.0031$ & $[-0.0266, +0.0204]$ & 95\% & $0.7108$ & seed share 0.48 \\
sensitivity 1: corpora weighted by their number of labels & $-0.0054$ & $[-0.0381, +0.0275]$ & 95\% & $0.6471$ & seed share 0.46 \\
sensitivity 2: fewer labels and stages (see the note) & $-0.0029$ & $[-0.0223, +0.0176]$ & 95\% & $0.7295$ & seed share 0.51 \\
\multicolumn{6}{p{0.9\linewidth}}{pooled, equal corpus weights (the decision): secondary (m = 1), the two-sided bootstrap p (Bonferroni, m = 1): no detectable gain; gains above +0.0204 excluded at 95\%} \\
\multicolumn{6}{p{0.9\linewidth}}{sensitivity 1: corpora weighted by their number of labels: sensitivity, $\Delta$ = $-$0.0054 [$-$0.0381, +0.0275] at 95\%} \\
\multicolumn{6}{p{0.9\linewidth}}{sensitivity 2: fewer labels and stages (see the note): sensitivity: descriptive (seed-dominated; three seeds cannot support a decision): $\Delta$ = $-$0.0029; seed share 0.51; the bootstrap does not reject; bootstrap [$-$0.0223, +0.0176], per-seed t-interval [$-$0.0247, +0.0189] at 95\%} \\
\multicolumn{6}{p{0.9\linewidth}}{GoEmotions, descriptive: $\Delta$ = $-$0.0072 [95\% percentile interval $-$0.0399, +0.0293] (seed-dominated: the percentile interval undercovers; per-seed t-interval [$-$0.0509, +0.0364]); per-seed deltas +0.0023, +0.0035, $-$0.0275; signs differ} \\
\addlinespace[3pt]
\multicolumn{6}{p{0.9\linewidth}}{\itshape GSPO $-$ matched SFT on SemEval and on arXiv-54 alone (descriptive)} \\*
SemEval (held-out carve of the official train split) & $+0.0045$ & $[-0.0176, +0.0295]$ & 95\% & -- & $-0.0002$, $+0.0093$, $+0.0045$; signs differ \\
arXiv-54 (AAPD-style, reconstructed) & $-0.0067$ & $[-0.0636, +0.0504]$ & 95\% & -- & $-0.0124$, $-0.0361$, $+0.0284$; signs differ \\
\multicolumn{6}{p{0.9\linewidth}}{SemEval (held-out carve of the official train split): descriptive (few-cluster; 11 labels): $\Delta$ = +0.0045 [$-$0.0176, +0.0295] at 95\%; seed share 0.43; label stage over only 11 labels: a percentile bootstrap over so few clusters undercovers, so these intervals are descriptive} \\
\multicolumn{6}{p{0.9\linewidth}}{arXiv-54, descriptive: $\Delta$ = $-$0.0067 [95\% percentile interval $-$0.0636, +0.0504]; labels with fewer than 5 gold positives (very noisy per-label F1): cs.dm, cs.lo, cs.db, cs.cg, cs.ce, cs.ma, cs.fl, cs.dl, cs.mm, cs.pf, cs.ms, cs.et, nlin.ao} \\
\midrule
\multicolumn{6}{p{0.9\linewidth}}{\itshape Status} \\*
\multicolumn{6}{p{0.9\linewidth}}{Claimed cells of these arms, with their test reads: T2-08b (3), T2-16 (3), T4-SE-03 (3), T4-SE-04a (1), T4-SE-04b (2), T4-AX-03 (3), T4-AX-04a (1), T4-AX-04b (2)} \\
\multicolumn{6}{p{0.9\linewidth}}{not applicable (the selected variant is GSPO): T4-SE-04a, T4-SE-04b, T4-AX-04a, T4-AX-04b for GRPO, Dr. GRPO, DAPO, CISPO, RLOO and REINFORCE++-baseline} \\
\bottomrule
\end{longtable}}
\par\smallskip\noindent{\footnotesize The p value is the one that decides, Bonferroni-adjusted for its family; it is compared with 0.05.}
\par\smallskip\noindent{\footnotesize The result carries the SemEval stratum's few-cluster note and the arXiv-54 stratum's low-support note.}
\par\smallskip\noindent{\footnotesize SEC-POOL pools GoEmotions' matched SFT at +4 epochs with SemEval's and arXiv-54's at +2 epochs. It is reported as registered.}
\par\smallskip\noindent{\footnotesize Sensitivity 2 (SemEval without its label stage; arXiv-54 restricted to the 32 labels with $\geq$ 5 test positives, which changes its estimand and weight): $\Delta$ = $-$0.0029 [$-$0.0223, +0.0176] at 95\%.}
}{tab:gen-corpora}{Averaged over the three multi-label corpora, GSPO shows no detectable gain over matched SFT. The interval for GoEmotions
  differs in the fourth decimal from the one in Table~\ref{tab:gen-main}, because the pooled analysis uses random draws of
  its own.}
\gentable{{\footnotesize\setlength{\tabcolsep}{3pt}
\begin{longtable}{>{\raggedright\arraybackslash}p{0.215\linewidth}>{\raggedleft\arraybackslash}p{0.09\linewidth}>{\raggedright\arraybackslash}p{0.195\linewidth}>{\raggedright\arraybackslash}p{0.07\linewidth}>{\raggedright\arraybackslash}p{0.085\linewidth}>{\raggedright\arraybackslash}p{0.25\linewidth}}
\toprule
Row & Point & Interval & Level & $p$ (adjusted) & Per-seed values \\
\midrule
\endhead
\multicolumn{6}{p{0.9\linewidth}}{\itshape SEC-MC: GSPO $-$ matched SFT in OpenBookQA accuracy (secondary; $m = 1$)} \\*
SEC-MC & $-0.0073$ & $[-0.0433, +0.0300]$ & 95\% & $0.6827$ & $-0.0240$, $+0.0240$, $-0.0220$; signs differ; seed share 0.67 \\
\multicolumn{6}{p{0.9\linewidth}}{secondary (m = 1), the two-sided bootstrap p (Bonferroni, m = 1): descriptive (seed-dominated; three seeds cannot support a decision): $\Delta$ = $-$0.0073; seed share 0.67; the bootstrap does not reject; bootstrap [$-$0.0433, +0.0300], per-seed t-interval [$-$0.0748, +0.0601] at 95\%} \\
\addlinespace[3pt]
\multicolumn{6}{p{0.9\linewidth}}{\itshape SEC-MC descriptive rows and disclosures (descriptive)} \\*
W $-$ zero-shot & $+0.5140$ & $[+0.4687, +0.5593]$ & 95\% & -- & $0.800$, $0.818$, $0.824$; each minus $0.300$ \\
zero-shot & $0.300$ & -- & -- & -- & -- \\
few-shot (k = 8) & $0.582$ & -- & -- & -- & -- \\
DPO & $0.800$ & -- & -- & -- & -- \\
\bottomrule
\end{longtable}}
\par\smallskip\noindent{\footnotesize The p value is the one that decides, Bonferroni-adjusted for its family; it is compared with 0.05.}
\par\smallskip\noindent{\footnotesize SEC-MC is in no other family and not in SEC-POOL, and the paper's title stays multi-label.}
\par\smallskip\noindent{\footnotesize Test answer shares per arm: zero-shot: multi-letter 12.40\%, empty 41.40\%, unparseable 0.00\%, out-of-vocabulary 0.00\% (predicted letters A$\times$72, B$\times$56, C$\times$62, D$\times$41, other$\times$269 vs gold A$\times$138, B$\times$126, C$\times$132, D$\times$104); few-shot (k = 8): multi-letter 8.00\%, empty 0.00\%, unparseable 0.00\%, out-of-vocabulary 0.00\% (predicted letters A$\times$156, B$\times$116, C$\times$114, D$\times$74, other$\times$40 vs gold A$\times$138, B$\times$126, C$\times$132, D$\times$104); W: multi-letter 0.00\%, empty 0.00\%, unparseable 0.00\%, out-of-vocabulary 0.00\%; matched SFT (+2 epochs): multi-letter 0.00\%, empty 0.00\%, unparseable 0.00\%, out-of-vocabulary 0.00\%; GSPO: multi-letter 0.00\%, empty 0.00\%, unparseable 0.00\%, out-of-vocabulary 0.00\%; DPO: multi-letter 0.00\%, empty 0.00\%, unparseable 0.00\%, out-of-vocabulary 0.00\%; RFT: multi-letter 0.00\%, empty 0.00\%, unparseable 0.00\%, out-of-vocabulary 0.00\%.}
\par\smallskip\noindent{\footnotesize Few-shot exemplar letters: A$\times$2, B$\times$3, C$\times$0, D$\times$3.}
\par\smallskip\noindent{\footnotesize DAPO's refills and realised steps: not applicable (no DAPO arm on OpenBookQA; the DAPO extension arm ran on GoEmotions only).}
\par\smallskip\noindent{\footnotesize The GSPO and DPO settings were selected on GoEmotions under Jaccard (transferred).}
\par\smallskip\noindent{\footnotesize Accuracy scores answers with more than one letter, unparseable answers and empty answers as wrong; their shares are reported per arm. Predicted cardinality is measured before that mapping. Macro-F1 over letters is not reported.}
}{tab:gen-mc}{On OpenBookQA, the multiple-choice control, the contrast is seed-dominated.}
\gentable{{\footnotesize\setlength{\tabcolsep}{3pt}
\begin{longtable}{>{\raggedright\arraybackslash}p{0.215\linewidth}>{\raggedleft\arraybackslash}p{0.09\linewidth}>{\raggedright\arraybackslash}p{0.195\linewidth}>{\raggedright\arraybackslash}p{0.07\linewidth}>{\raggedright\arraybackslash}p{0.085\linewidth}>{\raggedright\arraybackslash}p{0.25\linewidth}}
\toprule
Row & Point & Interval & Level & $p$ (adjusted) & Per-seed values \\
\midrule
\endhead
\multicolumn{6}{p{0.9\linewidth}}{\itshape SEC-ENC: DeBERTa encoders against the LLM arms, GoEmotions (secondary; $m = 4$)} \\*
DeBERTa-2k $-$ matched SFT & $-0.0830$ & $[-0.1563, -0.0230]$ & 98.75\% & $0.001120$ & matched SFT, +4 epochs (seeds 1--3): $0.432$, $0.438$, $0.430$; DeBERTa-2k, dev-A $\tau$: $0.350$, $0.357$, $0.344$; seed share 0.09 \\
DeBERTa-2k $-$ GSPO & $-0.0758$ & $[-0.1636, -0.0050]$ & 98.75\% & $0.02736$ & GSPO (seeds 1--3): $0.434$, $0.442$, $0.403$; DeBERTa-2k, dev-A $\tau$: $0.350$, $0.357$, $0.344$; seed share 0.18 \\
DeBERTa-full $-$ matched SFT & $+0.0763$ & $[+0.0198, +0.1291]$ & 98.75\% & $0.008960$ & matched SFT, +4 epochs (seeds 1--3): $0.432$, $0.438$, $0.430$; DeBERTa-full, dev-A $\tau$: $0.511$, $0.510$, $0.508$; seed share 0.18 \\
DeBERTa-full $-$ GSPO & $+0.0835$ & $[+0.0214, +0.1408]$ & 98.75\% & $0.008960$ & GSPO (seeds 1--3): $0.434$, $0.442$, $0.403$; DeBERTa-full, dev-A $\tau$: $0.511$, $0.510$, $0.508$; seed share 0.36 \\
\multicolumn{6}{p{0.9\linewidth}}{DeBERTa-2k $-$ matched SFT: secondary: negative; practically relevant; unpaired: its arms' seeds are resampled independently} \\
\multicolumn{6}{p{0.9\linewidth}}{DeBERTa-2k $-$ GSPO: secondary: negative; practically relevant; unpaired: its arms' seeds are resampled independently} \\
\multicolumn{6}{p{0.9\linewidth}}{DeBERTa-full $-$ matched SFT: secondary: positive; practically relevant; unpaired: its arms' seeds are resampled independently} \\
\bottomrule
\end{longtable}}
\par\smallskip\noindent{\footnotesize The p value is the one that decides, Bonferroni-adjusted for its family; it is compared with 0.05.}
\par\smallskip\noindent{\footnotesize On GoEmotions the encoders are compared with GSPO and matched SFT at seeds 1--3, the confirmatory arms; GSPO's seed 0, the selection seed, is not used. These contrasts are unpaired.}
\par\smallskip\noindent{\footnotesize The two sides of each encoder contrast. GoEmotions: matched SFT trains +4 epochs; training runs: language models (image release-colab-external-images\_20261118-060058\_RC00, code manifest v12), DeBERTa (image release-colab-external-images\_20261112-060057\_RC00, code manifest v8); test reads: language models (image release-colab-external-images\_20261118-060058\_RC00, code manifest v15), DeBERTa (image release-colab-external-images\_20261203-060057\_RC00, code manifest v16). SemEval: matched SFT trains +2 epochs; training runs: language models (image release-colab-external-images\_20261112-060057\_RC00, code manifest v8; image release-colab-external-images\_20261118-060058\_RC00, code manifest v12), DeBERTa (image release-colab-external-images\_20261112-060057\_RC00, code manifest v8); test reads: language models (image release-colab-external-images\_20261130-060043\_RC00, code manifest v15), DeBERTa (image release-colab-external-images\_20261203-060057\_RC00, code manifest v16). arXiv-54: matched SFT trains +2 epochs; training runs: language models (image release-colab-external-images\_20261116-060055\_RC00, code manifest v10; image release-colab-external-images\_20261118-060058\_RC00, code manifest v12), DeBERTa (image release-colab-external-images\_20261116-060055\_RC00, code manifest v10); test reads: language models (image release-colab-external-images\_20261118-060058\_RC00, code manifest v15), DeBERTa (image release-colab-external-images\_20261118-060058\_RC00, code manifest v15). The restarted DeBERTa test reads ran under amendment A-11.}
\par\smallskip\noindent{\footnotesize For the DeBERTa-v3-large encoder arms, amendment A-11 is a labelled deviation: their development metrics existed, and arXiv-54's DeBERTa-v3-large test reads were banked, when it was filed.}
\par\smallskip\noindent{\footnotesize SEC-ENC on arXiv-54 has the DeBERTa-2k contrasts only: no larger train set is defined for the fresh draw.}
\par\smallskip\noindent{\footnotesize Scored arms enter contrasts at their dev-tuned per-label thresholds; their $\tau$ = 0.5 rows follow the registered secondary rule and are descriptive.}
}{tab:gen-enc}{Trained on the same rows as matched SFT, the DeBERTa encoder scores below both language-model arms on GoEmotions and
arXiv-54 and above them on SemEval; trained on the larger training sets, it scores above both on GoEmotions and SemEval
(SemEval: descriptive).}
\gentable{{\footnotesize\setlength{\tabcolsep}{3pt}
\begin{longtable}{>{\raggedright\arraybackslash}p{0.215\linewidth}>{\raggedleft\arraybackslash}p{0.09\linewidth}>{\raggedright\arraybackslash}p{0.195\linewidth}>{\raggedright\arraybackslash}p{0.07\linewidth}>{\raggedright\arraybackslash}p{0.085\linewidth}>{\raggedright\arraybackslash}p{0.25\linewidth}}
\toprule
Row & Point & Interval & Level & $p$ (adjusted) & Per-seed values \\
\midrule
\endhead
\multicolumn{6}{p{0.9\linewidth}}{\itshape P4: decision-level PG $-$ continued BCE} \\*
\multicolumn{6}{p{0.9\linewidth}}{not run (engineering)} \\
\addlinespace[3pt]
\multicolumn{6}{p{0.9\linewidth}}{\itshape Baselines and controls (descriptive; Macro-F1)} \\*
zero-shot & $0.141$ & -- & -- & -- & -- \\
few-shot (k = 8) & $0.287$ & -- & -- & -- & -- \\
Qwen3-32B (4-bit) zero-shot & $0.298$ & -- & -- & -- & -- \\
Qwen3-32B (4-bit) few-shot (k = 8) & $0.324$ & -- & -- & -- & -- \\
frozen-LLM linear probe, dev-A $\tau$ & $0.272$ & -- & -- & -- & -- \\
\bottomrule
\end{longtable}}
\par\smallskip\noindent{\footnotesize Scored arms enter contrasts at their dev-tuned per-label thresholds; their $\tau$ = 0.5 rows follow the registered secondary rule and are descriptive.}
}{tab:gen-base}{Baselines and controls on GoEmotions.}
\gentable{{\footnotesize\setlength{\tabcolsep}{3pt}
%
}
\par\smallskip\noindent{\footnotesize W is the warm start, the language model after the first supervised fine-tuning. Matched SFT and the policy-gradient, preference, self-play, rejection-sampling and label-free arms continue from it; the arms trained with thinking on or off start from the base model.}
\par\smallskip\noindent{\footnotesize Learning rate: ``screened'', chosen on a grid for this method; ``checked'', compared with a neighbouring rate for this arm; ``transferred'', taken from another arm, model or corpus or, for the DeBERTa encoders, from their registered recipe (2e-5), which this study did not tune. The screens and checks used development data only.}
\par\smallskip\noindent{\footnotesize OOV labels: arXiv-54 552, in 6.74\% of the rows; GoEmotions 30029, in 2.24\% of the rows; OpenBookQA 0, in 0.00\% of the rows; SemEval 113, in 0.53\% of the rows.}
\par\smallskip\noindent{\footnotesize An unclosed think block counts as a format failure; the test reads did not record it separately.}
\par\smallskip\noindent{\footnotesize Scored arms enter contrasts at their dev-tuned per-label thresholds; their $\tau$ = 0.5 rows follow the registered secondary rule and are descriptive.}
\par\smallskip\noindent{\footnotesize Rare-tier Macro-F1 averages the 20 labels with fewer than 100 examples among the 2,016 training rows, 20 of which have a test positive. One tier map serves every arm; the column is descriptive.}
\par\smallskip\noindent{\footnotesize Loop rate: the share of rows flagged at generation, i.e. truncated outputs whose last 64 tokens contain an 8-gram at least 3 times (the registration defines looping without the truncation and window conditions; the raw text was not kept).}
\par\smallskip\noindent{\footnotesize The truncation rate is the share of outputs whose finish reason is `length'. Where the flag stored at generation disagrees for some row, the flag's own rate is printed beside it.}
\par\smallskip\noindent{\footnotesize The SFT learning-rate screen's best point lies at the grid's upper edge; the registration has no edge rule for that screen, so this is reported descriptively.}
\par\smallskip\noindent{\footnotesize Both preference screens' best points are the grids' smallest learning rate; the registration has no edge rule for the preference screens, so no extension point ran.}
}{tab:gen-arms-ge}{Every arm on the GoEmotions test split. The list of arms
  comes three times, each time with other columns: first the scores, then label counts, precision, recall, rare labels and
  format failures, then truncation, loops, labels outside the set, output length, empty predictions and learning-rate
  status. Tables~\ref{tab:gen-arms-se} to~\ref{tab:gen-arms-ob} repeat their arms in the same way.}
\gentable{{\footnotesize\setlength{\tabcolsep}{3pt}
}
\par\smallskip\noindent{\footnotesize W is the warm start, the language model after the first supervised fine-tuning. Matched SFT and the policy-gradient, preference, self-play, rejection-sampling and label-free arms continue from it; the arms trained with thinking on or off start from the base model.}
\par\smallskip\noindent{\footnotesize Learning rate: ``screened'', chosen on a grid for this method; ``checked'', compared with a neighbouring rate for this arm; ``transferred'', taken from another arm, model or corpus or, for the DeBERTa encoders, from their registered recipe (2e-5), which this study did not tune. The screens and checks used development data only.}
\par\smallskip\noindent{\footnotesize OOV labels: arXiv-54 552, in 6.74\% of the rows; GoEmotions 30029, in 2.24\% of the rows; OpenBookQA 0, in 0.00\% of the rows; SemEval 113, in 0.53\% of the rows.}
\par\smallskip\noindent{\footnotesize An unclosed think block counts as a format failure; the test reads did not record it separately.}
\par\smallskip\noindent{\footnotesize Scored arms enter contrasts at their dev-tuned per-label thresholds; their $\tau$ = 0.5 rows follow the registered secondary rule and are descriptive.}
\par\smallskip\noindent{\footnotesize Rare-tier Macro-F1: not computed (no banked train support).}
\par\smallskip\noindent{\footnotesize Loop rate: the share of rows flagged at generation, i.e. truncated outputs whose last 64 tokens contain an 8-gram at least 3 times (the registration defines looping without the truncation and window conditions; the raw text was not kept).}
\par\smallskip\noindent{\footnotesize The truncation rate is the share of outputs whose finish reason is `length'. Where the flag stored at generation disagrees for some row, the flag's own rate is printed beside it.}
\par\smallskip\noindent{\footnotesize The SFT learning-rate screen's best point lies at the grid's upper edge; the registration has no edge rule for that screen, so this is reported descriptively.}
\par\smallskip\noindent{\footnotesize Both preference screens' best points are the grids' smallest learning rate; the registration has no edge rule for the preference screens, so no extension point ran.}
}{tab:gen-arms-se}{Every arm on the SemEval test split.}
\gentable{{\footnotesize\setlength{\tabcolsep}{3pt}
}
\par\smallskip\noindent{\footnotesize W is the warm start, the language model after the first supervised fine-tuning. Matched SFT and the policy-gradient, preference, self-play, rejection-sampling and label-free arms continue from it; the arms trained with thinking on or off start from the base model.}
\par\smallskip\noindent{\footnotesize Learning rate: ``screened'', chosen on a grid for this method; ``checked'', compared with a neighbouring rate for this arm; ``transferred'', taken from another arm, model or corpus or, for the DeBERTa encoders, from their registered recipe (2e-5), which this study did not tune. The screens and checks used development data only.}
\par\smallskip\noindent{\footnotesize OOV labels: arXiv-54 552, in 6.74\% of the rows; GoEmotions 30029, in 2.24\% of the rows; OpenBookQA 0, in 0.00\% of the rows; SemEval 113, in 0.53\% of the rows.}
\par\smallskip\noindent{\footnotesize An unclosed think block counts as a format failure; the test reads did not record it separately.}
\par\smallskip\noindent{\footnotesize Scored arms enter contrasts at their dev-tuned per-label thresholds; their $\tau$ = 0.5 rows follow the registered secondary rule and are descriptive.}
\par\smallskip\noindent{\footnotesize Rare-tier Macro-F1: not computed (no banked train support).}
\par\smallskip\noindent{\footnotesize DeBERTa-full on arXiv-54 is exploratory: no larger training set is defined there, so it trained on the same 2,016 rows as DeBERTa-2k.}
\par\smallskip\noindent{\footnotesize Loop rate: the share of rows flagged at generation, i.e. truncated outputs whose last 64 tokens contain an 8-gram at least 3 times (the registration defines looping without the truncation and window conditions; the raw text was not kept).}
\par\smallskip\noindent{\footnotesize The truncation rate is the share of outputs whose finish reason is `length'. Where the flag stored at generation disagrees for some row, the flag's own rate is printed beside it.}
\par\smallskip\noindent{\footnotesize The SFT learning-rate screen's best point lies at the grid's upper edge; the registration has no edge rule for that screen, so this is reported descriptively.}
\par\smallskip\noindent{\footnotesize Both preference screens' best points are the grids' smallest learning rate; the registration has no edge rule for the preference screens, so no extension point ran.}
}{tab:gen-arms-ax}{Every arm on the arXiv-54 test split.}
\gentable{{\footnotesize\setlength{\tabcolsep}{3pt}
}
\par\smallskip\noindent{\footnotesize W is the warm start, the language model after the first supervised fine-tuning. Matched SFT and the policy-gradient, preference, self-play, rejection-sampling and label-free arms continue from it; the arms trained with thinking on or off start from the base model.}
\par\smallskip\noindent{\footnotesize Learning rate: ``screened'', chosen on a grid for this method; ``checked'', compared with a neighbouring rate for this arm; ``transferred'', taken from another arm, model or corpus or, for the DeBERTa encoders, from their registered recipe (2e-5), which this study did not tune. The screens and checks used development data only.}
\par\smallskip\noindent{\footnotesize OOV labels: arXiv-54 552, in 6.74\% of the rows; GoEmotions 30029, in 2.24\% of the rows; OpenBookQA 0, in 0.00\% of the rows; SemEval 113, in 0.53\% of the rows.}
\par\smallskip\noindent{\footnotesize An unclosed think block counts as a format failure; the test reads did not record it separately.}
\par\smallskip\noindent{\footnotesize Accuracy scores answers with more than one letter, unparseable answers and empty answers as wrong; their shares are reported per arm. Predicted cardinality is measured before that mapping. Macro-F1 over letters is not reported.}
\par\smallskip\noindent{\footnotesize Rare-tier Macro-F1: not applicable (no Macro-F1 for OpenBookQA).}
\par\smallskip\noindent{\footnotesize Loop rate: the share of rows flagged at generation, i.e. truncated outputs whose last 64 tokens contain an 8-gram at least 3 times (the registration defines looping without the truncation and window conditions; the raw text was not kept).}
\par\smallskip\noindent{\footnotesize The truncation rate is the share of outputs whose finish reason is `length'. Where the flag stored at generation disagrees for some row, the flag's own rate is printed beside it.}
\par\smallskip\noindent{\footnotesize The SFT learning-rate screen's best point lies at the grid's upper edge; the registration has no edge rule for that screen, so this is reported descriptively.}
\par\smallskip\noindent{\footnotesize Both preference screens' best points are the grids' smallest learning rate; the registration has no edge rule for the preference screens, so no extension point ran.}
}{tab:gen-arms-ob}{Every arm on the OpenBookQA test split.}
\gentable{{\footnotesize\setlength{\tabcolsep}{3pt}
}
\par\smallskip\noindent{\footnotesize The p value is the one that decides, max-T-adjusted for its family; it is compared with 0.05.}
}{tab:gen-fig1}{The confirmatory contrast's values in Figure~\ref{fig:main}, seed by
  seed; the scores of the base model and the warm start, and the
mean scores of the two arms, are in Table~\ref{tab:gen-arms-ge}.}
\gentable{{\scriptsize\setlength{\tabcolsep}{2pt}
%
}
\par\smallskip\noindent{\footnotesize Each cell is a run's median over its logged optimizer steps. $r$ is the ratio of the current policy to the policy that sampled the completions. Stale-0: the first step after new completions were sampled; stale-1--3: the next three steps on the same completions. The first four columns take $r$ per token: the 95th percentile of $|\log r|$, and the share of tokens with $r$ outside $[0.8, 1.2]$. Own-band: the same two on the stale steps for each method's own ratio (GSPO's and RLOO's is per sequence) and its own clip rule. RLOO's trainer logs no per-token ratio. The thresholds are those of the near-equivalence prediction's eligibility rule, which reads the stale-1--3 columns only. Used and skipped count the logged steps with and without a value in this table.}
}{tab:gen-audit}{The numbers behind Figure~\ref{fig:audit}, which shows the columns Stale-0 clip and Stale-1--3 clip. Each
  completion is used at one optimizer step only. Where the note below the table speaks of ``the next three steps on the
  same completions'', it means the steps that use the other three quarters of the same generation batch.}

\end{document}